%% file: main_arxiv.tex
\documentclass[10pt,twocolumn,letterpaper]{article}

\usepackage[pagenumbers]{preprint}      %
\usepackage{booktabs}        %
\usepackage{tabularx}        %
\usepackage{threeparttable}  %
\usepackage{array}
\usepackage{multirow}
\usepackage{caption}
\input{preamble}

\definecolor{linkblue}{rgb}{0.21,0.49,0.74}
\usepackage[pagebackref,breaklinks,colorlinks,allcolors=linkblue]{hyperref}

\title{SonoMeasure: Beyond Visual Recognition Toward Quantitative Ultrasound Understanding}

\author{Yasamin Medghalchi$^{1*\dagger}$ \quad Ali Balapour$^{1*}$ \quad Mohammad Asadi$^{2}$ \\
Moein Heidari$^{1}$ \quad Faraz Hach$^{1}$ \quad Ilker Hacihaliloglu$^{1}$\\[6pt]
{\normalsize $^{1}$University of British Columbia, Vancouver, Canada}\\
{\normalsize $^{2}$Stanford University, CA, USA}\\[4pt]
{\small $^{*}$Equal contribution \quad $^{\dagger}$Corresponding author: {\tt yasimed@student.ubc.ca}}
}

\begin{document}
\maketitle

\input{sec/0_abstract}
\input{sec/1_intro}
\input{sec/Related_Works}
\input{sec/method}
\input{sec/results}

\input{sec/Discussion}

{
    \small
    \bibliographystyle{ieeenat_fullname}
    \bibliography{main}
}

\input{sec/X_suppl}

\end{document}

%% file: preamble.tex
\usepackage[utf8]{inputenc}
\usepackage{sonoreason_supp}  %

%% file: sec/0_abstract.tex
\begin{abstract}

\noindent Vision-language models (VLMs) have shown promising performance in ultrasound understanding, yet existing benchmarks primarily assess categorical recognition and reasoning, leaving their quantitative measurement capabilities largely unexplored. We introduce SonoMeasure, a benchmark comprising 33,577 ultrasound images from 22 public datasets and 140,552 continuous question–answer pairs. SonoMeasure evaluates two complementary task families: radiomic-style lesion quantification, covering geometric and regional intensity-based features, and anatomical biometry across diverse clinical applications. To investigate the role of localization in quantitative measurement, we evaluate each question with and without expert-provided spatial guidance (segmentation masks or measurement overlays). Across 15 general-purpose and medical VLMs, spatial guidance substantially improves geometric quantification for stronger models, reducing GPT-6-Sol's geometry error from 23.0\% to 4.5\%, while intensity-based errors remain largely unchanged. Medical domain adaptation provides inconsistent benefits, and models frequently produce prompt-driven numerical defaults rather than image-grounded estimates. These findings reveal that accurate localization does not necessarily translate into reliable quantitative measurement, particularly for regional intensity statistics, highlighting persistent limitations in VLMs' quantitative ultrasound understanding.
Data and code will be publicly released.

\end{abstract}

%% file: sec/1_intro.tex
\begin{figure*}[t]
  \centering
  \includegraphics[width=\linewidth]{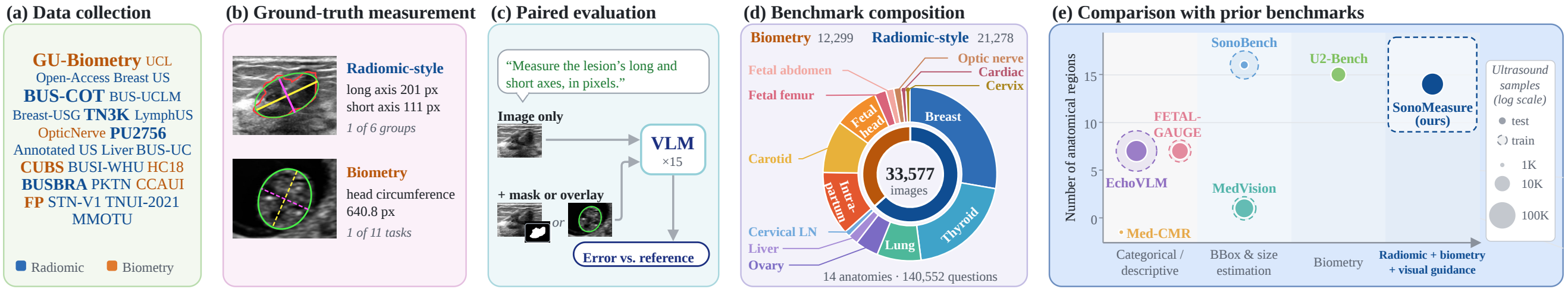}
\caption{\textbf{Overview of SonoMeasure.}
\textbf{(a)} Collection of 33,577 images from 22 public ultrasound datasets, covering radiomic-style and biometry tasks.
\textbf{(b)} Ground-truth measurements derived from expert segmentation masks and annotations.
\textbf{(c)} Paired evaluation of 15 VLMs using image-only and image+mask/overlay inputs, with predictions compared against ground truth.
\textbf{(d)} Benchmark composition: 140,552 questions across 14 anatomies, grouped by task family (inner ring) and anatomy (outer ring).
\textbf{(e)} Comparison with prior ultrasound VLM benchmarks by answer type, anatomical coverage, and dataset size (bubble area, log scale; solid: test, dashed: train). SonoMeasure uniquely combines radiomic-style quantification, anatomical biometry, and visual guidance. For SonoBench and Med-CMR, sample counts refer to questions; Med-CMR does not report anatomical coverage. MedVision includes only cardiac ultrasound from CAMUS.}

  \label{fig:teaser}
\end{figure*}
\section{Introduction}
Ultrasound is a widely used medical imaging modality, valued for its real-time imaging capability, portability, absence of ionizing radiation, and relatively low cost. Its clinical use continues to expand across radiology, emergency medicine, critical care, primary care, and other specialties, particularly through point-of-care ultrasound (POCUS)~\citep{oto2024best,park2024essential}.
A recent multicenter study across 11 public hospitals reported nearly 700,000 ultrasound examinations (13.3\% of over 5.2 million imaging examinations) between 2018 and 2023 \citep{o2025longitudinal}.
Despite its widespread clinical use, ultrasound remains highly operator-dependent, with both image acquisition and interpretation strongly influenced by the examiner's experience and expertise \citep{chawla2019canadian}. This dependence introduces inter-observer variability in the recognition and characterization of sonographic findings, affecting the reproducibility and consistency of clinical assessments~\citep{prins2026interobserver}. Addressing these limitations by simply expanding the trained workforce is unlikely to be sufficient, as developing ultrasound expertise requires substantial time and resources. Together, these challenges motivate the development of scalable and intelligent solutions that can support consistent, high-quality ultrasound interpretation and broaden access to expert-level imaging assessment.

\noindent Recent advances in vision--language models (VLMs) offer a promising approach to addressing these challenges by integrating visual perception with natural-language reasoning~\citep{zhou2024evaluating,goktas2024large,sellergren2025medgemma}. Unlike conventional task-specific deep learning methods, VLMs provide a unified framework for diverse medical imaging tasks, including classification, localization, segmentation, report generation, and visual question answering. Recent studies have also demonstrated their potential in ultrasound imaging~\citep{she2026echovlm,guo2024llava}, highlighting opportunities to improve interpretation consistency, reduce reliance on operator expertise, and support clinical decision-making.
Recent benchmarks have begun evaluating vision--language models (VLMs) in medical imaging and ultrasound, primarily focusing on categorical and qualitative tasks such as anatomical recognition, disease classification, visual question answering, and report generation~\citep{ICLR2026_0df3d25c,alasmawi2026fetal,wang2026multimodal}. While these benchmarks provide valuable insights into model performance, they largely overlook an important aspect of ultrasound understanding: the extraction and reasoning over quantitative imaging properties. Even U2-Bench~\citep{ICLR2026_0df3d25c}, the only one with numeric targets, devotes about 7\% of its items to a single value per image, such as ejection fraction or head circumference, and none of these benchmarks shows the model the region to be measured. Beyond categorical interpretation, ultrasound provides rich quantitative information, ranging from clinically established biometric measurements, such as anatomical dimensions and distances, to radiomics-inspired features that characterize tissue morphology and intensity. Such features can capture imaging biomarkers beyond visual assessment, potentially supporting lesion characterization and diagnosis~\citep{jia2022ultrasound,azam2024automated,salmanpour2026clinically}. However, the ability of VLMs to extract and reason over these quantitative properties in ultrasound remains insufficiently explored. Importantly, assessing these capabilities requires distinguishing between two potential sources of error: the inability to identify relevant anatomical structures or regions of interest, and the inability to derive accurate quantitative features even when these regions are explicitly indicated. \\
To address these gaps, we introduce \textbf{SonoMeasure}, a benchmark for evaluating quantitative ultrasound understanding in VLMs (\cref{fig:teaser}). SonoMeasure comprises two complementary task families: \textbf{radiomic-style quantification}, which assesses lesion geometry (size, orientation, and boundary characteristics) and regional intensity statistics (margin, echogenicity, and posterior acoustic features), and \textbf{anatomical biometry}, which evaluates clinically relevant measurements of anatomical structures, including lengths, diameters, areas, and angles. We evaluate VLMs in two settings: \textbf{image-only}, requiring independent localization and measurement, and \textbf{image+mask/overlay-guided}, providing explicit spatial guidance to investigate the role of localization in quantitative estimation. \cref{fig:teaser}e compares SonoMeasure with existing ultrasound benchmarks.
Our main contributions are:
\begin{itemize}
\item \textbf{A comprehensive benchmark for quantitative ultrasound measurement.} SonoMeasure aggregates \textbf{33,577 images from 22 public datasets} and \textbf{140,552 question--answer pairs}, covering lesion shape, gray-level statistics across lesion borders, interiors, and posterior acoustic regions, and anatomical biometry across cardiac, fetal, carotid, optic nerve, and intrapartum imaging, going beyond the whole-image scalar values typically evaluated in prior ultrasound benchmarks.
  \item \textbf{A paired evaluation framework for disentangling localization and quantification errors.} We introduce a dual-setting evaluation in which each question is assessed using the raw image alone and then with expert-provided spatial guidance (mask or caliper overlay). Improvements with visual guidance suggest localization difficulties, while persistent errors across both settings indicate limitations in quantitative measurement itself.
  \item \textbf{An analysis of 15 general-purpose and medical VLMs.} Spatial guidance largely solves size estimation for the strongest models but leaves intensity statistics nearly unchanged, medical domain adaptation offers no consistent benefit, and many errors are prompt-driven defaults, such as the midpoint of the requested range, a numeric analogue of the round-value bias in gauge reading~\citep{lin2026vision}.
\end{itemize}

%% file: sec/Related_Works.tex
\section{Related Works}
\noindent Medical VLM benchmarks have grown into large-scale visual question answering (VQA) suites aggregated from public datasets across modalities~\cite{hu2024omnimedvqa,chen2024gmai} and into expert-level clinical reasoning~\cite{gong2026med}.
Several of these studies report that medically fine-tuned models underperform their general-purpose counterparts~\cite{hu2024omnimedvqa,chen2024gmai,gong2026med}.
\noindent However, they adopt categorical answer formats, posing even size- and count-related questions as multiple-choice.
Quantitative evaluation has emerged only recently: MedVision~\cite{yao-etal-2026-medvision} evaluates lesion size, distance, and angle estimation on CT, MRI, and X-ray, identifying perception rather than arithmetic as the main bottleneck, while DeepTumorVQA~\cite{chen2025vision} measures organ volume and mean Hounsfield units in abdominal CT.
Both focus on volumetric modalities and provide no spatial guidance to the model.
In ultrasound, instruction-tuned assistants~\cite{guo2024llava,she2026echovlm} are primarily evaluated on diagnosis, VQA, and report generation.
Dedicated ultrasound benchmarks remain limited in quantitative scope.
U2-Bench~\cite{ICLR2026_0df3d25c} covers 15 anatomical regions, yet its 521 clinical-value estimation items (${\sim}7\%$ of the benchmark) require a single scalar per image (\eg, ejection fraction or head circumference), and its localization tasks reduce to selecting one of nine image sectors.
FETAL-GAUGE~\cite{alasmawi2026fetal} overlays bounding boxes on fetal scans only to query the enclosed structure, SonoBench~\cite{wang2026multimodal} restricts numeric outputs to bounding boxes, ultrasound accounts for ${\sim}4\%$ of Med-CMR~\cite{gong2026med}, and UltraG-Bench~\cite{zhu2026ultrag} targets pixel-level grounding without measurement; none of them quantifies lesion appearance (\cref{fig:teaser}).
Beyond medical imaging, BLINK~\cite{fu2024blink} highlights VLM limitations in visual perception tasks such as relative depth and correspondence, but relies on multiple-choice questions rather than free-form numerical estimates that allow measurement errors to be quantified.
Continuous answers are evaluated in instrument reading, where MeasureBench~\cite{lin2026vision} reports that models favor round values over the actual scale reading.
Visual prompts such as set-of-mark labels~\cite{yang2023set} are mainly used to refer to image regions.
Closest to our design, EndoBench~\cite{liu2025endobench} varies box and contour prompts in endoscopy and shows that boxes substantially improve polyp counting, although its answers remain categorical.

%% file: sec/method.tex
\begin{figure*}[t]
    \centering
    \includegraphics[width=0.8\linewidth]{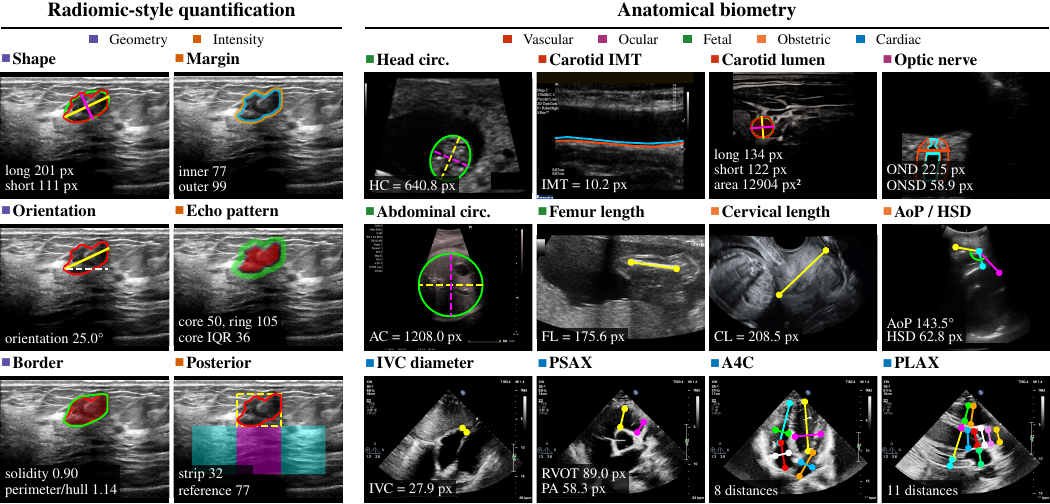}
    \caption{Examples of quantitative measurement tasks in SonoMeasure. The benchmark covers two task categories: (left) radiomic-style quantification, including geometry-based (shape, orientation, and border) and intensity-based (margin, echo pattern, and posterior features) measurements; and (right) anatomical biometry, including fetal, vascular, ocular, obstetric, and cardiac measurements. Colored annotations illustrate the regions and landmarks used to derive the ground-truth measurements.}
    \label{fig:SonoMeasure_tasks}
\end{figure*}
\section{SonoMeasure}
\label{sec:SonoMeasure}

SonoMeasure is a multi-anatomy ultrasound benchmark
designed to evaluate the quantitative visual measurement
capabilities of vision--language models (VLMs).
The benchmark brings together two task
families: radiomic-style feature quantification and
anatomical biometry.

\subsection{Dataset Construction and Curation}
\label{sec:dataset_construction}

\noindent We curate SonoMeasure from publicly available ultrasound
datasets covering diverse anatomical structures and clinical
applications. Dataset-specific licenses, usage restrictions, and original sources are documented in the supplementary material \cref{sec:dataset}. Following dataset-specific preprocessing and
quality filtering, which removes 341 lesion images whose
mask contains more than one lesion (Supplementary
Sec.~\ref{app:multi_region}), the final benchmark contains 33,577 unique
ultrasound images. These samples comprise 21,278 radiomic-style
quantification instances from 15 lesion-focused datasets and
12,299 anatomical biometry instances spanning 12 tasks from
seven data sources.

\noindent The radiomic-style component focuses on quantifying
lesion characteristics in breast, thyroid, lung, ovarian,
liver, and cervical lymph-node ultrasound images. In parallel,
the anatomical biometry component evaluates measurements of
anatomical structures in optic nerve, carotid, fetal, cardiac,
cervical, and intrapartum ultrasound imaging.
Table~\ref{tab:dataset_details} in the supplementary summarizes the datasets
included in each component.

\subsection{Radiomic-Style Feature Quantification}
\label{sec:radiomic_features}
\noindent Radiomic-style features quantitatively characterize tissue and lesion appearance, potentially revealing imaging biomarkers beyond visual assessment that may aid disease diagnosis~\cite{jia2022ultrasound}. Geometric and intensity-based descriptors have also been investigated for ultrasound lesion characterization~\cite{azam2024automated,salmanpour2026clinically}.
\noindent Inspired by categorical sonographic descriptors in
BI-RADS~\cite{d2018balasmawi2026fetalreast} and TI-RADS~\cite{tessler2017acr},
SonoMeasure defines six groups of continuous radiomic-style
measurements: shape, orientation, margin, border, echo pattern,
and posterior acoustic characteristics. We evaluate whether
VLMs can estimate these image-derived measurements, providing
a fine-grained assessment of their quantitative visual
reasoning capabilities.

\noindent\textbf{Ground-Truth Measurement Construction.}
Reference measurements are derived from the original
ultrasound images and expert-annotated lesion masks using
image-processing operations. Images without lesion annotations are excluded. Geometric features (shape, orientation, border) are computed from masks alone, while intensity features (margin, echo pattern, posterior) use masks to define regions measured in the original images. \Cref{fig:SonoMeasure_tasks} shows the region used
for each feature (\eg, the strips below and beside the lesion for the
posterior feature).
Appendix~\ref{app:radiomic_details} provides the implementation details.

\noindent\textbf{Shape and Orientation.}
Lesion morphology is quantified using an ellipse fitted
to the largest contour of the segmentation mask.
The fitted major and minor axes represent lesion
dimensions in pixels, while orientation is measured
as the acute angle between the major axis and the
horizontal image axis, ranging from $0^\circ$ to
$90^\circ$.

\noindent\textbf{Margin.}
Margin appearance reflects the intensity transition
between a lesion and surrounding tissue, which has been
investigated in quantitative ultrasound analysis
~\cite{moon2013quantitative,baek2022improving}.
We characterize this transition using narrow bands
immediately inside and outside the lesion boundary,
constructed through morphological erosion and dilation.
The evaluated measurements include the median grayscale
intensity of each band and the lesion minor-axis length.

\noindent\textbf{Border.}
Lesion border morphology can be characterized through quantitative measures of convexity, concavity, and contour irregularity, as investigated in ultrasound studies~\cite{baek2022improving,zhang2022development}. We compare the largest lesion contour with its convex hull to compute two dimensionless descriptors: solidity (lesion-to-hull area ratio) and perimeter ratio (lesion-to-hull perimeter ratio), capturing concavity and irregularity, respectively.\\
\noindent\textbf{Echo Pattern.}
Echogenicity and internal echo variation are important
characteristics of ultrasound lesion appearance.
Previous studies have investigated lesion-to-background
grayscale differences for quantitative echo-pattern
analysis~\cite{moon2013quantitative,klimonda2019breast}.
We define an interior lesion core and a surrounding
reference ring using morphological operations.
Their median grayscale intensities characterize relative
echogenicity, while the lesion-core interquartile range
(IQR) describes internal intensity variation.
The evaluated measurements include these intensity
statistics and the lesion minor-axis length.\\
\noindent\textbf{Posterior Acoustic Features.}
Posterior acoustic shadowing and enhancement are commonly
assessed through changes in image appearance below a
lesion. We quantify the corresponding grayscale patterns
by comparing a region directly below the lesion with
lateral reference regions at the same imaging depth.
The evaluated measurements comprise the lesion
bounding-box width and height, posterior median
intensity, and lateral reference median intensity.

\subsection{Anatomical Biometry}
\label{sec:biometry}
\noindent SonoMeasure's anatomical biometry task assesses VLMs' ability to extract clinically relevant measurements from ultrasound images, including lengths, diameters, circumferences, areas, and angles.

\noindent\textbf{Ground-Truth Measurement Construction.}
Reference values are either directly obtained from the
source datasets or computed from their expert-provided
landmarks and segmentation annotations using geometric
operations. Where dataset-provided measurements and
corresponding annotations are both available, we verify
their consistency through independent calculations.
Samples with inconsistent measurements are excluded.
Spatial measurements are reported in pixels (or squared pixels), and angles in degrees.

\noindent As illustrated in Fig.~\ref{fig:SonoMeasure_tasks},
the tasks cover vascular geometry and wall thickness,
optic nerve diameters, fetal biometry, intrapartum
measurements, and cardiac dimensions. Depending on
the task, reference values are derived from ellipse
fitting, landmark distances, boundary comparisons,
or dataset-provided measurements. Detailed definitions
are summarized in Appendix~\ref{app:biometry_details}.

\subsection{Evaluation Protocol}
\label{sec:evaluation_protocol}

\noindent We evaluate 15 VLMs (7 medical, 8 general-purpose) using
VLMEvalKit~\cite{duan2024vlmevalkit}, extended with SonoMeasure
tasks and additional model adapters.
Decoding is greedy
and temperature 0 for all models.
Images retain their original resolution, and prompts specify
image dimensions and request JSON outputs containing measurements
followed by a short \texttt{reasoning} field explaining how the
model located the target and estimated the values
(full prompts in Supplementary \cref{sec:supp-examples}).
In guided settings, lesion masks are provided as separate
pixel-aligned images, while biometry annotations are overlaid
on the original images.

\noindent\textbf{Metric.}
To account for scale differences, mean absolute error (MAE) is normalized by the dataset-level mean ground truth for each measurement and capped at 100\%, with non-numeric responses assigned 100\% error. Summary tables report mean relative error (lower is better) and numeric response coverage (Cov.). Formulas and per-dataset MAEs in original units are provided in Supplementary Sec.~\ref{app:eval_details} and supplementary tables, respectively.

%% file: sec/results.tex
\section{Results}
The evaluation results of different VLMs on radiomic-style quantification and anatomical biometry are presented in \cref{tab:summary_tumor,tab:summary_biometry}, respectively, with the Image + Mask/Overlay setting in (a) and the Image Only setting in (b). In the following sections, we analyze these results by addressing several key research questions.

\input{tables/tumor_results}
\input{tables/biometry_results}

%% file: tables/tumor_results.tex
\begin{table*}[h]
\centering
\caption{Summary of radiomic-style results with (a) \textbf{Image + Mask} and (b) \textbf{Image Only}. Values show mean relative error (\%): MAE normalized by the dataset-level mean ground truth, capped at 100\%, with nonnumeric responses assigned 100\% error. \textbf{All}: overall error; \textbf{Cov.}: numeric response rate, aggregated across all radiomic-style samples. Lower is better. \textbf{Bold}: best; \underline{underline}: second best; Rank: by All; all three within (a) and (b) separately.}
\label{tab:summary_tumor}
\phantomsubcaption\label{tab:summary_tumor_mask}%
\phantomsubcaption\label{tab:summary_tumor_image_only}%
\scriptsize
\setlength{\tabcolsep}{2.4pt}
\resizebox{0.85\textwidth}{!}{%
\begin{tabular}{l cc c ccc cc cccc cccc c c c}
\toprule
\textbf{(a) Image + Mask}& \multicolumn{2}{c}{\textbf{Shape}} & \textbf{Orient.} & \multicolumn{3}{c}{\textbf{Margin}} & \multicolumn{2}{c}{\textbf{Border}} & \multicolumn{4}{c}{\textbf{Echo Pattern}} & \multicolumn{4}{c}{\textbf{Posterior Feature}} & & & \\
\cmidrule(lr){2-3}\cmidrule(lr){4-4}\cmidrule(lr){5-7}\cmidrule(lr){8-9}\cmidrule(lr){10-13}\cmidrule(lr){14-17}
\textbf{Model} & \shortstack{Long\\Axis} & \shortstack{Short\\Axis} & $\theta$ & \shortstack{Short\\Axis} & \shortstack{Inner\\Med.} & \shortstack{Outer\\Med.} & \shortstack{Sol.\\Proxy} & \shortstack{Perim./\\Hull} & \shortstack{Short\\Axis} & \shortstack{Core\\Med.} & \shortstack{Ref.\\Med.} & IQR & \shortstack{BBox\\W} & \shortstack{BBox\\H} & \shortstack{Post.\\Med.} & \shortstack{Ref.\\Med.} & \textbf{All} & Cov. & Rank \\
\midrule
\multicolumn{20}{l}{\textit{Medical VLMs}} \\
QoQ-Med-VL-7B~\cite{dai2025qoqmed} & 56.0 & 55.1 & 95.9 & 67.7 & 37.2 & 59.5 & 13.3 & 13.2 & 48.6 & 80.9 & 49.7 & 57.2 & 44.7 & 44.9 & 68.7 & 84.6 & 54.8 & 100.0 & 11 \\
QoQ-Med-VL-32B~\cite{dai2025qoqmed} & 56.5 & 51.3 & 98.0 & 49.4 & 54.6 & 39.6 & 12.9 & 16.6 & 46.7 & 88.2 & 39.3 & 47.3 & 55.0 & 45.4 & 53.6 & 73.5 & 51.7 & 96.9 & 9 \\
HuatuoGPT-Vision-7B~\cite{chen2024towards} & 52.3 & 54.4 & 97.7 & 72.2 & 84.8 & 70.0 & 9.3 & 13.2 & 65.8 & 94.3 & 42.4 & 71.2 & 72.2 & 76.6 & 85.9 & 91.8 & 65.9 & 91.9 & 13 \\
HuatuoGPT-Vision-34B~\cite{chen2024towards} & 65.6 & 63.9 & 99.1 & 75.6 & 65.8 & 53.6 & 9.2 & 12.2 & 75.2 & 94.2 & 72.8 & 97.1 & 54.9 & 69.8 & 94.6 & 96.4 & 68.7 & 84.4 & 14 \\
MedGemma-1.5-4B~\cite{sellergren2025medgemma} & 57.7 & 57.5 & 98.1 & 84.7 & 73.9 & 36.1 & 100.0 & 100.0 & 100.0 & 100.0 & 99.9 & 100.0 & 100.0 & 100.0 & 100.0 & 100.0 & 88.0 & 37.4 & 15 \\
MedGemma-27B~\cite{sellergren2025medgemma} & 50.7 & 47.9 & 98.4 & 41.0 & 79.0 & 37.8 & 11.6 & 16.2 & 42.1 & 95.8 & 62.0 & 77.3 & 54.2 & 42.3 & 81.5 & 93.5 & 58.2 & 100.0 & 12 \\
EchoVLM-v2-9B~\cite{she2026echovlm} & 20.9 & 21.2 & 92.0 & 33.9 & 72.4 & 44.0 & 9.6 & 4.7 & 36.7 & 68.9 & 49.1 & 63.0 & 37.9 & 36.2 & 80.2 & 94.5 & 47.8 & 100.0 & 7 \\
\midrule
\multicolumn{20}{l}{\textit{General-purpose VLMs}} \\
Qwen3-VL-235B-A22B~\cite{qwen3_vl} & 33.4 & 29.1 & 85.3 & 41.4 & 54.2 & 36.9 & 4.9 & 5.6 & 34.1 & 85.2 & 41.1 & 62.4 & 34.0 & 32.7 & 71.4 & 88.5 & 46.2 & 99.1 & 6 \\
Qwen3.8-27B~\cite{qwen38} & 36.8 & 33.3 & 57.5 & 34.5 & 43.4 & \underline{25.3} & 2.9 & 7.0 & 39.5 & 56.2 & \underline{26.4} & \textbf{40.2} & 17.5 & 19.1 & \underline{43.8} & 67.4 & 34.4 & 100.0 & 3 \\
Qwen3.5-9B~\cite{qwen35} & 30.6 & 29.0 & 91.6 & 28.7 & 48.5 & 32.5 & 11.3 & 4.3 & 29.5 & 51.8 & 37.0 & 44.9 & 23.8 & 27.0 & 65.7 & 89.3 & 40.3 & 100.0 & 5 \\
GPT-6-Sol~\cite{gpt6sol} & \textbf{3.2} & \textbf{3.6} & \textbf{19.5} & \textbf{4.3} & \textbf{22.9} & \textbf{18.2} & \textbf{1.9} & \textbf{3.1} & \textbf{4.3} & \textbf{28.4} & \textbf{18.0} & 43.6 & \textbf{0.4} & \textbf{0.7} & \textbf{21.6} & \textbf{32.2} & \textbf{14.1} & 100.0 & 1 \\
Claude-Sonnet-4.5~\cite{claude45sonnet} & 24.3 & 23.5 & 74.8 & 30.8 & 43.4 & 41.3 & 4.9 & \underline{3.6} & 34.4 & 52.0 & 33.1 & \underline{43.2} & 18.5 & 21.7 & 59.1 & \underline{61.8} & 35.6 & 100.0 & 4 \\
Gemma-3-27B~\cite{gemma_2025} & 54.9 & 54.5 & 97.6 & 62.5 & \underline{30.7} & 45.2 & 19.4 & 12.6 & 52.0 & \underline{45.5} & 29.6 & 52.8 & 63.0 & 57.2 & 51.3 & 64.0 & 49.5 & 100.0 & 8 \\
Gemma-4-31B-it~\cite{googledeepmind2026gemma4} & \underline{13.1} & \underline{15.7} & \underline{47.0} & \underline{20.4} & 42.4 & 26.0 & \underline{2.3} & 5.4 & \underline{22.2} & 59.7 & 33.4 & 53.1 & \underline{11.5} & \underline{17.0} & 51.1 & 77.2 & \underline{31.1} & 100.0 & 2 \\
GLM-4.6V-Flash~\cite{glm46vflash} & 36.8 & 31.4 & 95.6 & 32.5 & 58.5 & 45.0 & 24.3 & 18.0 & 53.4 & 90.4 & 56.3 & 69.4 & 33.5 & 34.3 & 72.0 & 86.7 & 52.4 & 92.1 & 10 \\
\midrule[\heavyrulewidth]
\multicolumn{20}{l}{\textbf{(b) Image Only}} \\
\midrule
\multicolumn{20}{l}{\textit{Medical VLMs}} \\
QoQ-Med-VL-7B~\cite{dai2025qoqmed} & 62.9 & 62.2 & 96.3 & 68.4 & 46.7 & 56.9 & 14.7 & 11.1 & 53.7 & 84.5 & 47.0 & 53.9 & 51.7 & 46.2 & 77.1 & 91.1 & 57.8 & 100.0 & 10 \\
QoQ-Med-VL-32B~\cite{dai2025qoqmed} & 55.2 & 52.7 & 95.0 & 48.9 & 57.7 & 33.8 & 12.6 & 17.0 & 46.6 & 91.6 & 37.3 & 48.1 & 53.7 & 44.9 & 60.8 & 78.2 & 52.1 & 99.3 & 8 \\
HuatuoGPT-Vision-7B~\cite{chen2024towards} & 57.6 & 57.5 & 97.5 & 60.7 & 82.8 & 42.7 & 13.1 & 16.3 & 52.6 & 94.5 & 37.8 & 56.1 & 68.0 & 73.2 & 89.1 & 94.0 & 62.1 & 99.6 & 13 \\
HuatuoGPT-Vision-34B~\cite{chen2024towards} & 73.7 & 71.9 & 98.6 & 70.5 & 58.3 & 44.5 & 12.2 & 11.9 & 62.5 & 83.6 & 47.1 & 87.9 & 58.5 & 59.4 & 92.1 & 96.0 & 64.3 & 98.1 & 14 \\
MedGemma-1.5-4B~\cite{sellergren2025medgemma} & 47.3 & 45.6 & 98.3 & 75.6 & 71.2 & 39.5 & 100.0 & 100.0 & 85.6 & 99.5 & 79.1 & 78.1 & 100.0 & 100.0 & 100.0 & 100.0 & 82.5 & 49.2 & 15 \\
MedGemma-27B~\cite{sellergren2025medgemma} & 55.9 & 54.4 & 98.9 & 52.2 & 89.9 & 29.2 & 14.2 & 16.2 & 42.8 & 95.9 & 61.6 & 77.5 & 60.3 & 51.8 & 80.7 & 93.3 & 60.9 & 100.0 & 12 \\
EchoVLM-v2-9B~\cite{she2026echovlm} & 33.2 & 32.9 & 97.8 & 43.1 & 64.7 & 50.2 & 16.4 & 6.9 & 43.2 & 74.7 & 56.7 & 53.8 & 41.9 & 34.2 & 83.0 & 96.0 & 51.8 & 100.0 & 7 \\
\midrule
\multicolumn{20}{l}{\textit{General-purpose VLMs}} \\
Qwen3-VL-235B-A22B~\cite{qwen3_vl} & 46.3 & 43.5 & 93.2 & 54.8 & 56.5 & 33.7 & 12.9 & 8.7 & 40.9 & 82.9 & 46.1 & 64.0 & 46.6 & 41.7 & 65.5 & 90.5 & 51.7 & 96.5 & 6 \\
Qwen3.8-27B~\cite{qwen38} & 42.4 & 39.5 & 93.5 & 46.7 & 37.0 & \underline{25.4} & \underline{7.7} & 13.9 & 44.8 & \underline{42.7} & \underline{26.5} & \textbf{41.1} & 36.3 & 33.7 & \underline{47.9} & 77.2 & 41.0 & 100.0 & 3 \\
Qwen3.5-9B~\cite{qwen35} & 47.7 & 46.3 & 100.0 & 43.6 & 57.6 & 42.5 & 29.0 & 24.7 & 41.8 & 56.2 & 45.7 & 65.0 & 38.1 & 36.2 & 77.7 & 92.7 & 52.8 & 92.5 & 9 \\
GPT-6-Sol~\cite{gpt6sol} & \textbf{20.5} & \textbf{20.0} & \textbf{72.8} & \textbf{20.5} & \textbf{24.4} & \textbf{18.8} & \textbf{6.6} & \underline{4.7} & \textbf{20.8} & \textbf{25.4} & \textbf{19.2} & 48.6 & \textbf{21.1} & \textbf{19.8} & \textbf{27.8} & \textbf{45.2} & \textbf{26.0} & 100.0 & 1 \\
Claude-Sonnet-4.5~\cite{claude45sonnet} & 45.0 & 43.2 & \underline{84.5} & 48.3 & 45.6 & 49.2 & 8.4 & 5.4 & 50.0 & 45.7 & 37.0 & \underline{43.3} & 45.4 & 46.0 & 58.2 & \underline{61.7} & 44.8 & 100.0 & 4 \\
Gemma-3-27B~\cite{gemma_2025} & 57.1 & 56.9 & 97.9 & 55.2 & \underline{30.8} & 36.5 & 26.9 & 16.2 & 51.3 & 44.9 & 30.7 & 54.0 & 54.9 & 52.4 & 50.6 & 66.4 & 48.9 & 100.0 & 5 \\
Gemma-4-31B-it~\cite{googledeepmind2026gemma4} & \underline{32.6} & \underline{29.7} & 90.3 & \underline{28.3} & 37.5 & 28.1 & \underline{7.7} & \textbf{4.6} & \underline{28.1} & 51.5 & 31.6 & 51.4 & \underline{32.2} & \underline{30.0} & 58.8 & 85.1 & \underline{39.2} & 99.9 & 2 \\
GLM-4.6V-Flash~\cite{glm46vflash} & 59.6 & 54.6 & 95.5 & 50.1 & 63.6 & 56.4 & 30.8 & 24.7 & 55.9 & 83.8 & 55.6 & 59.6 & 51.7 & 49.2 & 75.6 & 89.7 & 59.8 & 96.0 & 11 \\
\bottomrule
\end{tabular}}
\end{table*}

%% file: tables/biometry_results.tex
\begin{table*}[h]
\centering
\caption{Summary of biometry results with (a) \textbf{Image + Overlay} and (b) \textbf{Image Only}. Values show mean relative error (\%): MAE normalized by the dataset-level mean ground truth, capped at 100\%, with nonnumeric responses assigned 100\% error. \textbf{All}: overall error; \textbf{Cov.}: numeric response rate, aggregated across all biometry samples. Lower is better. \textbf{Bold}: best; \underline{underline}: second best; Rank: by All; all three within (a) and (b) separately.}
\label{tab:summary_biometry}
\phantomsubcaption\label{tab:summary_biometry_overlay}%
\phantomsubcaption\label{tab:summary_biometry_image_only}%
\scriptsize
\setlength{\tabcolsep}{2.6pt}
\resizebox{0.85\textwidth}{!}{%
\begin{tabular}{l ccccccc cccccccc ccc}
\toprule
\textbf{(a) Image + Overlay}& \multicolumn{7}{c}{\textbf{Anatomical Biometry}} & \multicolumn{8}{c}{\textbf{GU-Biometry}} & & & \\
\cmidrule(lr){2-8}\cmidrule(lr){9-16}
 & \multicolumn{2}{c}{Optic Nerve} & \multicolumn{3}{c}{Carotid Lumen} & Carotid & Fetal & \multicolumn{4}{c}{Cardiac} & \multicolumn{2}{c}{Fetal} & \multicolumn{2}{c}{Cervix / Intrap.} & & & \\
\cmidrule(lr){2-3}\cmidrule(lr){4-6}\cmidrule(lr){7-7}\cmidrule(lr){8-8}\cmidrule(lr){9-12}\cmidrule(lr){13-14}\cmidrule(lr){15-16}
\textbf{Model} & OND & ONSD & \shortstack{Long\\Axis} & \shortstack{Short\\Axis} & Area & IMT & HC & A4C & PLAX & PSAX & IVC & FA & Femur & FUGC & AoP & \textbf{All} & Cov. & Rank \\
\midrule
\multicolumn{19}{l}{\textit{Medical VLMs}} \\
QoQ-Med-VL-7B~\cite{dai2025qoqmed} & 56.4 & 58.3 & 78.3 & 80.9 & 97.8 & 94.0 & 83.6 & 71.3 & 77.1 & 75.1 & 56.4 & 89.7 & 70.1 & 47.9 & 28.3 & 60.7 & 100.0 & 13 \\
QoQ-Med-VL-32B~\cite{dai2025qoqmed} & 29.8 & 44.7 & 64.7 & 65.0 & 93.5 & 55.7 & 73.6 & 29.1 & 34.8 & 36.7 & 100.0 & 72.2 & 18.2 & 23.2 & 38.5 & 50.2 & 100.0 & 9 \\
HuatuoGPT-Vision-7B~\cite{chen2024towards} & 57.1 & 65.6 & 70.1 & 68.6 & 82.8 & 94.6 & 90.7 & 50.4 & 83.4 & 65.6 & 66.4 & 96.7 & 47.7 & 59.6 & 33.3 & 60.9 & 100.0 & 14 \\
HuatuoGPT-Vision-34B~\cite{chen2024towards} & 59.0 & 73.4 & 78.9 & 83.7 & 93.5 & 88.3 & 79.7 & 99.0 & 83.0 & 78.2 & 100.0 & 82.7 & 79.9 & 54.7 & 47.5 & 69.2 & 99.2 & 15 \\
MedGemma-1.5-4B~\cite{sellergren2025medgemma} & 37.6 & 71.6 & 26.6 & \underline{9.3} & 56.8 & 93.9 & 45.4 & 71.9 & 76.7 & 92.1 & 98.1 & 26.7 & 71.6 & 90.8 & 56.1 & 56.7 & 100.0 & 10 \\
MedGemma-27B~\cite{sellergren2025medgemma} & 65.3 & 72.0 & \underline{13.7} & 31.0 & 43.0 & 100.0 & 84.3 & 30.3 & 29.0 & 35.9 & 100.0 & 85.8 & 30.3 & 41.7 & 59.0 & 59.2 & 100.0 & 12 \\
EchoVLM-v2-9B~\cite{she2026echovlm} & 60.3 & 65.9 & 21.7 & 22.0 & 42.2 & 61.5 & 34.1 & 54.7 & 60.5 & 47.9 & 37.8 & 53.5 & 38.2 & 21.8 & 59.9 & 50.0 & 100.0 & 8 \\
\midrule
\multicolumn{19}{l}{\textit{General-purpose VLMs}} \\
Qwen3-VL-235B-A22B~\cite{qwen3_vl} & 58.0 & 67.0 & 66.3 & 64.8 & 87.8 & 69.7 & 53.8 & 24.9 & 43.2 & 41.7 & 42.4 & 52.1 & 17.9 & 14.7 & 25.6 & 44.4 & 95.4 & 5 \\
Qwen3.8-27B~\cite{qwen38} & 22.3 & 17.4 & 22.6 & 18.5 & 37.3 & 57.5 & 46.9 & \underline{20.4} & \underline{22.1} & \underline{14.1} & 28.9 & 57.1 & \underline{5.0} & \underline{10.7} & \underline{20.7} & 29.2 & 100.0 & 3 \\
Qwen3.5-9B~\cite{qwen35} & 60.9 & 67.9 & 46.4 & 46.5 & 71.7 & 59.8 & 50.2 & 35.8 & 61.4 & 27.7 & 38.4 & 41.5 & 15.7 & 11.3 & 43.5 & 47.9 & 99.1 & 6 \\
GPT-6-Sol~\cite{gpt6sol} & \textbf{10.4} & \textbf{5.3} & \textbf{1.7} & \textbf{1.7} & \textbf{1.7} & \textbf{8.3} & \textbf{0.2} & \textbf{5.8} & \textbf{5.6} & \textbf{2.5} & \textbf{5.9} & \textbf{0.4} & \textbf{1.0} & \textbf{1.9} & \textbf{0.7} & \textbf{2.4} & 100.0 & 1 \\
Claude-Sonnet-4.5~\cite{claude45sonnet} & 20.8 & 30.1 & 15.2 & 21.1 & \underline{31.8} & \underline{30.1} & 48.3 & 23.8 & 35.6 & 25.2 & 100.0 & 39.7 & 5.2 & 12.6 & 29.8 & 30.3 & 100.0 & 4 \\
Gemma-3-27B~\cite{gemma_2025} & 34.3 & 50.5 & 65.6 & 73.9 & 95.3 & 34.0 & 84.7 & 25.7 & 43.2 & 33.8 & 33.9 & 81.7 & 61.5 & 55.0 & 54.2 & 58.6 & 100.0 & 11 \\
Gemma-4-31B-it~\cite{googledeepmind2026gemma4} & \underline{14.7} & \underline{14.4} & 16.3 & 19.5 & 33.1 & 45.7 & \underline{12.2} & 28.1 & 25.5 & 26.7 & \underline{23.3} & \underline{10.2} & 12.7 & 22.0 & 28.6 & \underline{25.4} & 99.9 & 2 \\
GLM-4.6V-Flash~\cite{glm46vflash} & 59.5 & 63.6 & 74.6 & 75.5 & 91.4 & 45.0 & 73.3 & 31.1 & 64.9 & 70.4 & 54.2 & 56.8 & 61.3 & 62.2 & 25.8 & 49.4 & 99.9 & 7 \\
\midrule[\heavyrulewidth]
\multicolumn{19}{l}{\textbf{(b) Image Only}} \\
\midrule
\multicolumn{19}{l}{\textit{Medical VLMs}} \\
QoQ-Med-VL-7B~\cite{dai2025qoqmed} & 60.2 & 61.8 & 77.2 & 82.4 & 97.4 & 95.8 & 81.6 & 64.3 & 78.2 & 77.8 & 56.8 & 83.1 & 59.9 & 52.1 & 41.5 & 65.2 & 98.4 & 10 \\
QoQ-Med-VL-32B~\cite{dai2025qoqmed} & 44.1 & 54.7 & 35.0 & 46.7 & 67.6 & 52.1 & 75.9 & 31.8 & 47.7 & 44.1 & 100.0 & 75.7 & 41.6 & 37.4 & 62.0 & 57.7 & 98.4 & 5 \\
HuatuoGPT-Vision-7B~\cite{chen2024towards} & 56.7 & 66.9 & 26.6 & 13.9 & 51.1 & 93.3 & 71.6 & 81.2 & 83.7 & 69.5 & 80.3 & 97.2 & 58.2 & 60.9 & 80.8 & 71.4 & 77.4 & 12 \\
HuatuoGPT-Vision-34B~\cite{chen2024towards} & 100.0 & 100.0 & 31.2 & 34.5 & 54.1 & 75.3 & 80.5 & 95.6 & 89.0 & 83.6 & 100.0 & 84.4 & 98.9 & 99.1 & 98.6 & 83.4 & 45.4 & 15 \\
MedGemma-1.5-4B~\cite{sellergren2025medgemma} & 49.0 & 66.1 & 25.3 & \textbf{7.5} & 56.7 & 93.8 & 50.0 & 73.8 & 70.9 & 83.5 & 70.1 & \underline{26.4} & 66.2 & 92.8 & 59.3 & 58.0 & 100.0 & 6 \\
MedGemma-27B~\cite{sellergren2025medgemma} & 36.1 & 47.0 & 42.6 & 15.6 & 60.9 & 67.6 & 79.5 & 35.8 & 77.2 & 78.7 & 100.0 & 79.8 & 38.4 & 56.3 & \underline{40.6} & 51.5 & 100.0 & 4 \\
EchoVLM-v2-9B~\cite{she2026echovlm} & 65.2 & 77.1 & 28.0 & 25.9 & \underline{43.2} & 84.3 & 52.0 & 26.8 & 62.8 & 42.0 & \textbf{47.3} & 55.6 & 32.2 & \textbf{19.0} & 92.1 & 67.0 & 99.2 & 11 \\
\midrule
\multicolumn{19}{l}{\textit{General-purpose VLMs}} \\
Qwen3-VL-235B-A22B~\cite{qwen3_vl} & 90.3 & 90.3 & 51.5 & 53.6 & 64.2 & 63.4 & 38.4 & \underline{22.5} & 50.6 & 40.1 & 93.4 & 92.5 & 80.0 & 84.4 & 65.1 & 60.0 & 61.3 & 8 \\
Qwen3.8-27B~\cite{qwen38} & 61.2 & 68.9 & 36.2 & 35.3 & 57.3 & 58.2 & 39.8 & 33.5 & 44.3 & 42.2 & 66.5 & 54.5 & 19.2 & 46.5 & 90.6 & 62.8 & 100.0 & 9 \\
Qwen3.5-9B~\cite{qwen35} & 91.3 & 94.4 & 65.3 & 69.3 & 90.9 & 73.7 & 54.2 & 51.1 & 85.1 & 77.0 & 74.3 & 73.3 & 52.0 & 54.1 & 99.2 & 80.6 & 51.4 & 13 \\
GPT-6-Sol~\cite{gpt6sol} & \underline{25.3} & \textbf{22.2} & \textbf{10.0} & \underline{8.4} & \textbf{18.3} & \textbf{31.7} & \textbf{3.5} & \textbf{19.1} & \textbf{26.5} & \underline{32.6} & 91.8 & \textbf{11.5} & \textbf{9.6} & \underline{25.4} & 55.4 & \textbf{31.6} & 99.9 & 1 \\
Claude-Sonnet-4.5~\cite{claude45sonnet} & 45.1 & 52.9 & 35.1 & 39.5 & 59.5 & 65.8 & 32.2 & 33.5 & 44.5 & \textbf{32.3} & \underline{47.9} & 55.0 & 78.4 & 69.0 & \textbf{39.4} & \underline{44.6} & 100.0 & 2 \\
Gemma-3-27B~\cite{gemma_2025} & 46.5 & 60.1 & \underline{22.3} & 34.9 & 56.3 & 50.7 & 84.2 & 34.2 & 47.9 & 41.9 & 60.8 & 82.0 & 59.4 & 63.9 & 62.7 & 58.4 & 100.0 & 7 \\
Gemma-4-31B-it~\cite{googledeepmind2026gemma4} & \textbf{25.0} & \underline{44.3} & 25.7 & 34.0 & 48.4 & 67.5 & \underline{9.3} & 25.1 & \underline{36.3} & 35.0 & 95.4 & 48.7 & \underline{16.9} & 50.1 & 66.1 & 46.8 & 99.2 & 3 \\
GLM-4.6V-Flash~\cite{glm46vflash} & 80.2 & 83.0 & 75.9 & 79.5 & 94.4 & \underline{44.5} & 78.6 & 28.6 & 63.8 & 72.8 & 89.3 & 63.4 & 84.8 & 74.5 & 99.8 & 81.1 & 58.5 & 14 \\
\bottomrule
\end{tabular}}
\end{table*}

%% file: sec/Discussion.tex
\begin{figure}[ht]
    \centering
    \includegraphics[width=0.85\linewidth]{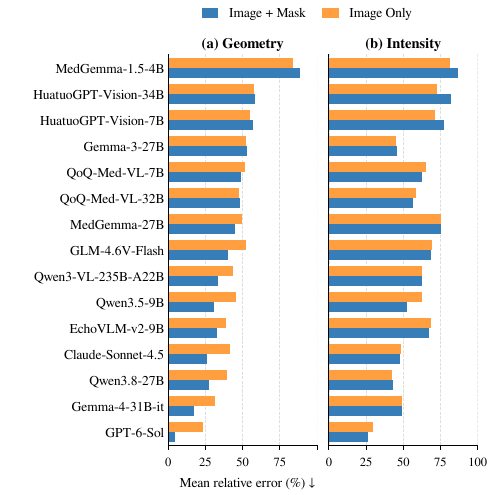}
    \caption{Geometry- and intensity-based radiomic errors across VLMs. (a) Geometry and (b) Intensity. Bars compare Image Only and Image + Mask inputs.}
    \label{fig:Geometry_intensity_comparison}
\end{figure}
\subsection{Does Visual Guidance Improve Quantitative Measurement?}
\label{sec:visual-guidance}
For radiomic-style quantification, segmentation masks reduce overall relative error for 11 of 15 VLMs, including 7 of 8 general-purpose models but only 4 of 7 medical models, suggesting that general-purpose models are better positioned to exploit spatial guidance. To understand where these gains arise, we divide radiomic features into geometry-based (axes, orientation, margin width, shape descriptors, and bounding-box dimensions) and intensity-based (median intensities and IQR across lesion border, interior, and posterior acoustic regions) categories.

\noindent As shown in \cref{fig:Geometry_intensity_comparison}, improvements are concentrated in geometry.
Stronger general-purpose VLMs benefit substantially from mask guidance (e.g., GPT-6-Sol's geometry error drops from 23.0\% to 4.5\%), suggesting that accurate localization remains the primary bottleneck for geometry tasks.
In contrast, most other
medical VLMs show limited benefits from masks, even for
geometry-based measurements. This is somewhat unexpected, as medical adaptation might be expected to improve the use of anatomical guidance. Instead, the limited gains suggest that medical training does not necessarily translate into an improved ability to leverage explicit spatial guidance, particularly when presented as an additional mask image.

\noindent In contrast, intensity-based features show little improvement with masks: 11 of 15 models change by less than 4 points (\cref{fig:Geometry_intensity_comparison}b), with even the strongest models retaining 25–50\% relative error when told exactly where to look. For HuatuoGPT-Vision-7B/34B and MedGemma-1.5-4B, masks increase intensity errors by 6--9 points, potentially acting as visual distractors rather than useful guidance (consistent with prior findings~\cite{liu-etal-2024-mibench}).
For anatomical biometry, which involves geometry-based measurements, overlays improve performance for 13 of 15 VLMs, including 6 of 7 medical models (\cref{tab:summary_biometry}).
Together, these results reveal a fundamental limitation of current VLMs: they can measure geometry reliably when shown where to look, but cannot reason about pixel intensity distributions even within a known region.

\subsection{Do Models Prefer Certain Anatomies?}
\begin{figure}[ht]
    \centering
    \includegraphics[width=1.0\linewidth]{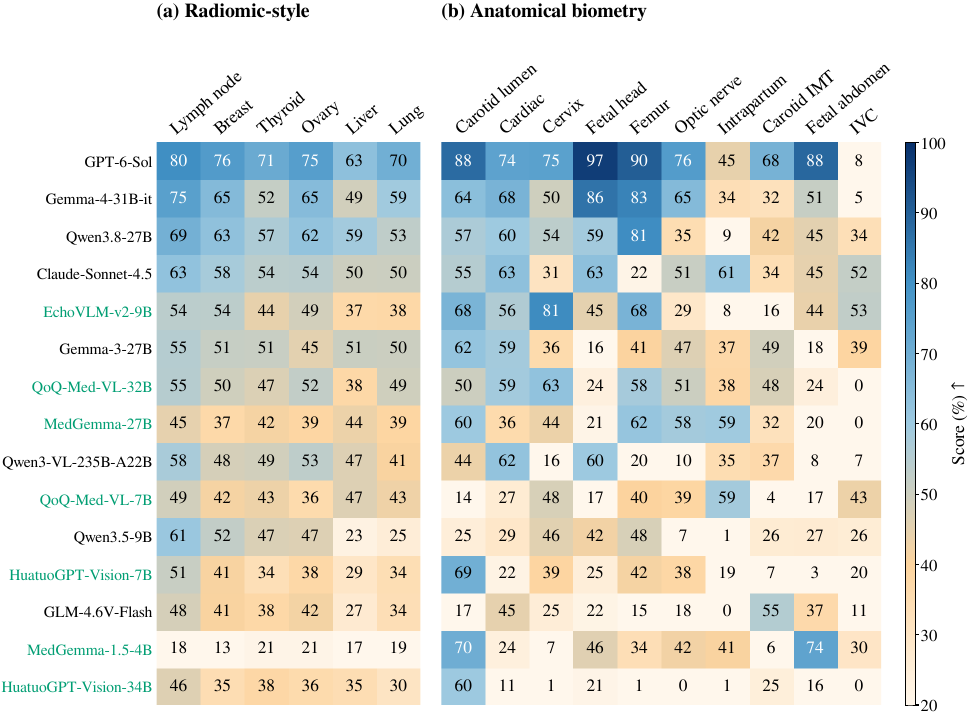}
    \caption{Score changes across VLMs and anatomies for two categories: radiomic-style quantification and anatomical biometry. Scores are defined as $100-$ relative error (capped at 100\%; unanswered samples count as 100\%), with higher values indicating better performance. Medical VLMs are highlighted in \textcolor{green}{green}.}
    \label{fig:anatomy_preference}
\end{figure}
\noindent For radiomic-style quantification, models largely agree on anatomy difficulty: lymph-node lesions are the
easiest for 14 of 15 models, and liver and lung lesions the hardest
(\cref{fig:anatomy_preference}a). This consensus likely reflects differences in lesion contrast and boundary clarity—lymph-node lesions tend to be well-defined against surrounding tissue, whereas liver and lung lesions present with lower contrast and more ambiguous borders in ultrasound. This is also consistent with our benchmark's ground-truth statistics (\cref{sec:detailed_results} in supplementary), showing greater differences between lesion-core and surrounding-reference (echo pattern) median intensities in lymph nodes (54.17 gray levels) than in lung (29.01) or liver lesions (5.83), alongside more irregular lung lesion boundaries (perimeter-to-hull ratio: 1.071 vs. 1.055 for lymph nodes). \\
\noindent For anatomical biometry, no anatomy is consistently the hardest across models, and failure patterns are largely model-specific (\cref{fig:anatomy_preference}b). GPT-6-Sol struggles with IVC measurements, while EchoVLM-v2 struggles with intrapartum measurements.
Despite these overall trends, substantial variation across models suggests that anatomical characteristics alone cannot explain the observed differences. These model-specific failure patterns may reflect differences in training exposure to particular imaging planes and measurement conventions.
\subsection{How Does Medical-Specific Training Affect VLM Measurement Performance?}

Medical domain adaptation does not reliably improve quantitative ultrasound understanding, and in some cases actively degrades it.
We examine two medical VLMs with different training domains. MedGemma was adapted on radiology, dermatology, ophthalmology, and histopathology without dedicated ultrasound data \citep{sellergren2025medgemma}, whereas EchoVLM was trained on ultrasound frames across seven anatomical systems using clinical report-derived instructions \citep{she2026echovlm}.

\noindent\textbf{General medical training transfers unevenly to ultrasound quantification.}
In the Image Only setting (\cref{tab:summary_tumor_image_only}), MedGemma-27B underperforms its base model, Gemma-3-27B, in radiomic-style quantification, with overall error increasing from 48.9\% to 60.9\%, particularly in intensity-based features such as echo-pattern core median (44.9\% to 95.9\%) and margin inner median (30.8\% to 89.9\%). However, biometry performance improves overall (58.4\% to 51.5\%; \cref{tab:summary_biometry_image_only}), particularly in femur length estimation (59.4\% to 38.4\%), despite substantial degradation in cardiac measurements such as PLAX (47.9\% to 77.2\%) and PSAX (41.9\% to 78.7\%). These findings suggest that general medical training provides limited transfer to quantitative ultrasound tasks and may compromise certain numerical capabilities during multimodal fine-tuning, potentially reflecting catastrophic forgetting \citep{zhai2023investigating}.

\noindent\textbf{Ultrasound-specific training primarily improves size estimation.}
Ultrasound-specific training offers more targeted but still incomplete benefits. In the image-only setting, EchoVLM-v2 improves biometry over its base model, Qwen3.5-9B, reducing overall error from 80.6\% to 67.0\% (\cref{tab:summary_biometry_image_only}), alongside substantially higher response coverage (51.4\% to 99.2\%), suggesting that improved target identification and response reliability contribute to the gain. Radiomic improvements are marginal (52.8\% to 51.8\% overall error; \cref{tab:summary_tumor_image_only}), despite notable gains in lesion dimensions (long-axis error: 47.7\% to 33.2\%) and border features, including solidity (29.0\% to 16.4\%).
 However, intensity-based measurements deteriorate, particularly echo-pattern core median (56.2\% to 74.7\%), reinforcing the finding from \cref{sec:visual-guidance} that intensity quantification remains a bottleneck that domain adaptation does not resolve. One concern is that these gains stem from data overlap, as some SonoMeasure images also appear in the public EchoVLM release (Supplementary~\cref{tab:overlap_details}). However, those images are paired with clinical reports rather than numerical measurements, and radiomic gains are similar on overlapping and non-overlapping subsets (Supplementary~\cref{app:overlap}), so contamination is unlikely to be the main cause.

\noindent Overall, ultrasound-specific adaptation offers more targeted benefits than general medical adaptation, but neither guarantees broad quantitative improvements. Across both models, intensity reasoning remains poor regardless of adaptation strategy, suggesting limitations in VLMs' pixel-level processing that task-label training alone may not address.

\subsubsection{How Far Are VLMs from Human Experts in Ultrasound Biometry?}

\begin{figure}
    \centering
    \includegraphics[width=\linewidth]{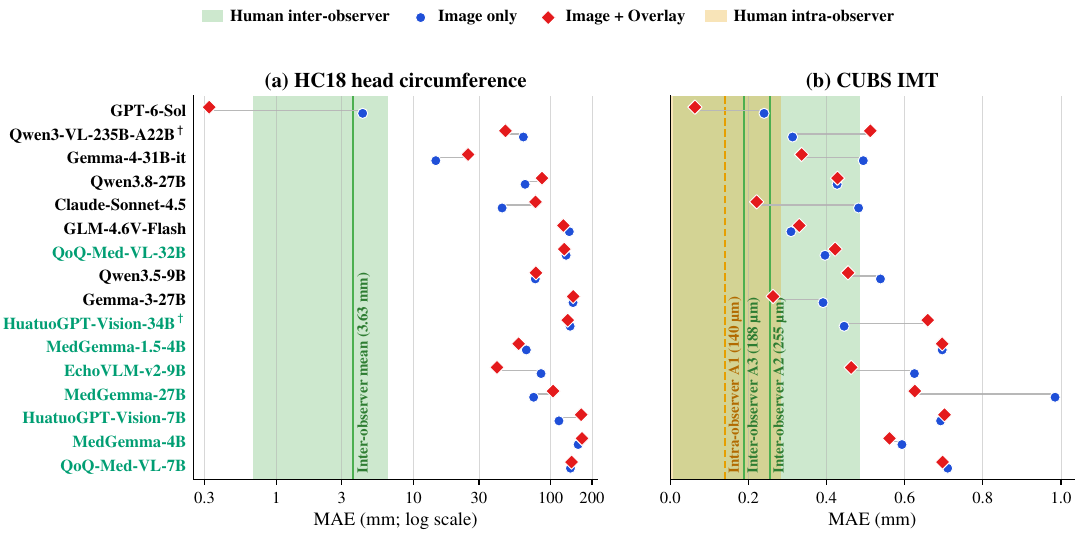}
    \caption{VLM error relative to human-expert variability in two biometry tasks. MAE for fetal head circumference (HC18 \citep{van2018automated}; left) and carotid IMT (CUBS \citep{meiburger2021carotid}; right). Blue and red markers use the image alone and the image with overlay, respectively. Green and dashed yellow lines show radiologist inter- and intra-observer error.}
    \label{fig:human_vlm_comparison}
\end{figure}

To contextualize VLM measurement errors, we consider two datasets in SonoMeasure, HC18 \citep{van2018automated} and CUBS \citep{meiburger2021carotid}, for which prior studies report human measurement variability. HC18 provides interobserver differences between two ultrasound experts, while CUBS reports both interobserver and intraobserver variability, reflecting differences between experts and repeated measurements by the same expert, respectively. We use these values as human-reference error ranges and compare them with VLM MAEs (\cref{fig:human_vlm_comparison}).

\noindent For {fetal head circumference}, nearly all VLMs exhibit substantially larger errors than the human interobserver range, with only GPT-6-Sol falling within it. In contrast, for { carotid IMT}, approximately half of the VLMs fall within the reported human interobserver range, although fewer approach the intraobserver reference, highlighting that the gap between VLMs and human experts can vary across different anatomies. Since human-reference values reflect observer variability rather than ground-truth error, these comparisons are indicative rather than direct measures of human-level accuracy.
\subsection{Common Wrong Outputs Among Models}
\label{sec:error_analysis}

\begin{figure}
    \centering
    \includegraphics[width=0.95\linewidth]{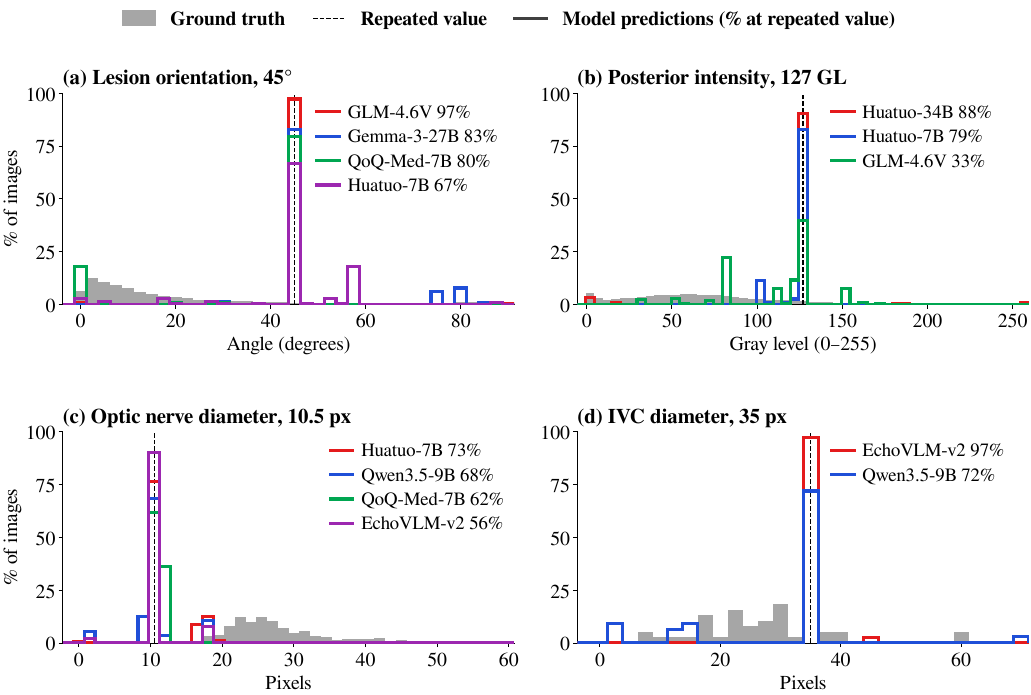}
    \caption{\textbf{Common repeated predictions in the image-only setting.}
    Gray histograms show ground-truth distributions, while colored outlines show model predictions. Dashed lines indicate frequently repeated values, with percentages showing their frequency. Examples illustrate midpoint defaults (a,b), values shared across models (c), and defaults retained after fine-tuning (d).}
    \label{fig:common_wrong_outputs}
\end{figure}

\noindent Several VLMs repeatedly produce identical values across different images (\cref{fig:common_wrong_outputs}), revealing a systematic failure mode in which predictions appear driven by prompt structure or learned priors rather than visual evidence.

\noindent\textbf{Prompt-driven defaults.}
Models frequently predict prompt-specified range midpoints, such as 45$^\circ$ for lesion orientation (0--90$^\circ$) and 127 for grayscale intensity (0--255; Supplementary \cref{fig:supp-constants}), suggesting reliance on numerical defaults rather than visual evidence.

\noindent\textbf{Defaults shared across models.}
 Repeated predictions also occur across models that share Qwen-based foundations but have no common fine-tuning. EchoVLM-v2 and its base model, Qwen3.5-9B, frequently predict an IVC diameter of 35 px, suggesting that ultrasound fine-tuning may reinforce an existing numerical bias. Similarly, several Qwen-based models converge on an optic nerve diameter of 10.5 px, despite larger ground-truth values, suggesting that these shared defaults may originate from common pretraining data. Similar numerical biases appear in MeasureBench~\citep{lin2026vision}, where VLMs favor specific numbers.

\noindent Overall, these patterns reveal that many VLM errors on SonoMeasure are not merely imprecise estimates but repeated defaults that appear independent of visual evidence. This failure mode extends beyond localization and quantification errors and requires greater attention in future work to ensure that numerical predictions are grounded in image content.

\section{Conclusion}
Quantitative measurement is a core clinical function of ultrasound, yet existing benchmarks evaluate VLMs almost exclusively on categorical tasks. SonoMeasure addresses this gap with 33,577 images and 140,552  question–answer pairs spanning radiomic-style lesion quantification and anatomical biometry across fourteen anatomical areas. Evaluating questions with and without spatial guidance reveals that guidance substantially improves geometric measurements for the strongest models, while intensity estimation remains largely unchanged. This suggests that accurate localization alone is insufficient for reliable pixel-level quantification. Medical adaptation offers inconsistent benefits, sometimes degrading quantitative performance, while many models rely on prompt-driven numerical defaults rather than visual evidence.
SonoMeasure has limitations worth noting. Although its radiomic-style measurements quantify lesion characteristics inspired by established clinical descriptors (e.g., BI-RADS), whether accurate estimation of these features improves clinical characterization or diagnosis remains to be validated.
Furthermore, our guidance formats differ by task: radiomic-style quantification uses separate, pixel-aligned masks to preserve image intensities, whereas biometry uses overlays to indicate measurement landmarks. While appropriate for their respective tasks, these formats may introduce different input-processing demands that were not independently evaluated.  Future work should assess alternative guidance formats and the clinical utility of quantitative VLM measurements.
Finally, persistent intensity errors may reflect limitations of vision encoders, whose patch-based embeddings may not preserve fine-grained pixel statistics needed for accurate quantification. Future work could explore higher-fidelity visual representations or agentic frameworks that integrate image-processing tools for precise numerical measurements, combining VLM reasoning with explicit pixel-level analysis.

%% file: sec/X_suppl.tex
\clearpage
\setcounter{page}{1}
\maketitlesupplementary

\section{Datasets}
\label{sec:dataset}
The datasets used to construct SonoMeasure are summarized in \cref{Tab:dataset_deatails}.
\begin{table}[h]
\centering
\caption{\textbf{Ultrasound datasets included in SonoMeasure,
grouped by quantitative task family.}}
\label{tab:dataset_details}

\footnotesize
\setlength{\tabcolsep}{4pt}
\renewcommand{\arraystretch}{0.95}

\begin{tabular}{@{}llr@{}}
\toprule
\multicolumn{3}{c}{\textbf{Radiomic-Style Quantification}} \\
\midrule
\textbf{Dataset} & \textbf{Anat.} & \textbf{N} \\
\midrule
BUS-COT \citep{yu2026chain} & Breast & 4,987 \\
BUS-UC \citep{iqbal2024memory} & Breast & 808 \\
BUS-UCLM \citep{vallez2025bus} & Breast & 244 \\
BUSBRA \citep{gomez2024bus} & Breast & 1,875 \\
Open-Access Breast US \citep{ardakani2023open}
    & Breast & 232 \\
BUSI-WHU \citep{huang2023busi_whu} & Breast & 909 \\
Breast-USG \citep{pawlowska2024curated} & Breast & 252 \\
TN3K \citep{gong2023thyroid} & Thyroid & 3,210 \\
STN-V1 \citep{yu2026cmcnet} & Thyroid & 1,198 \\
PKTN \citep{sun2025clip} & Thyroid & 1,004 \\
TNUI-2021 \citep{tnui2021} & Thyroid & 1,381 \\
LymphUS \citep{mohammadi2026lymphus} & Cervical LN & 338 \\
MMOTU \citep{DBLP:journals/corr/abs-2207-06799}
    & Ovary & 1,451 \\
Annotated US Liver \citep{xu_yiming_2022_7272660}
    & Liver & 634 \\
PU2756 \citep{jiang2026pulmonary} & Lung & 2,755 \\
\midrule
\textbf{Total} & & \textbf{21,278} \\

\addlinespace[6pt]
\toprule
\multicolumn{3}{c}{\textbf{Anatomical Biometry}} \\
\midrule
\textbf{Dataset} & \textbf{Anat.} & \textbf{N} \\
\midrule
OpticNerve \citep{marzola2023development}
    & Optic nerve & 464 \\
CCAUI \citep{momot2022common} & Carotid & 1,100 \\
CUBS \citep{meiburger2021carotid} & Carotid & 2,176 \\
HC18 \citep{van2018automated} & Fetal head & 999 \\
FP \citep{burgos2020evaluation} & Fetal head & 1,632 \\
UCL \citep{di2026multicentre} & Fetal head & 159 \\
\multicolumn{3}{@{}l}{
\textit{GU-Biometry} \citep{bai2026ultrasoundbiometry}} \\
\quad GU-Echo (A4C) & Cardiac & 108 \\
\quad GU-Echo (PLAX) & Cardiac & 87 \\
\quad GU-Echo (PSAX) & Cardiac & 49 \\
\quad GU-Echo (IVC) & Cardiac & 38 \\
\quad GU-FA & Fetal abdomen & 500 \\
\quad GU-Femur & Fetal femur & 727 \\
\quad GU-FUGC & Cervix & 260 \\
\quad GU-AoP & Intrapartum & 4,000 \\
\midrule
\textbf{Total} & & \textbf{12,299} \\
\bottomrule
\end{tabular}
\label{Tab:dataset_deatails}
\end{table}

\subsection{Dataset Licenses}
\label{sec:dataset_licenses}

SonoMeasure is constructed from 22 publicly available
ultrasound datasets. Table~\ref{tab:dataset_licenses}
summarizes the identified licenses or usage conditions.
All data come from publicly released, de-identified datasets used under their
terms; no new images were collected and no human subjects were recruited.

\begin{table}[h]
\centering
\caption{\textbf{Licensing and access information
for datasets used in SonoMeasure.}
Publicly available indicates datasets for which
an explicit image-data license could not be verified.}
\label{tab:dataset_licenses}

\scriptsize
\setlength{\tabcolsep}{4pt}
\renewcommand{\arraystretch}{1.05}

\begin{tabular}{@{}p{0.45\columnwidth}l@{}}
\toprule
\textbf{Dataset} & \textbf{License / Terms} \\
\midrule
\multicolumn{2}{c}{\textbf{Radiomic-Style Quantification}}\\
\midrule
BUS-COT               & CC BY 4.0 \\
BUS-UC                & CC BY 4.0 \\
BUS-UCLM              & CC BY 4.0 \\
BUSBRA                & CC BY 4.0 \\
Open-Access Breast US & CC BY-NC 4.0 \\
BUSI-WHU              & CC BY 4.0 \\
Breast-USG            & CC BY-NC 4.0 \\
TN3K                  & Publicly available; license unspecified \\
STN-V1                & CC BY-NC 4.0 \\
PKTN                  & Publicly available; license unspecified \\
TNUI-2021             & Publicly available; license unspecified \\
LymphUS               & CC BY-NC 4.0 \\
MMOTU                 & CC BY 4.0 \\
Annotated US Liver    & CC BY 4.0 \\
PU2756                & CC BY 4.0 \\
\midrule
\multicolumn{2}{c}{\textbf{Anatomical Biometry}}\\
\midrule
OpticNerve            & CC BY 4.0 \\
CCAUI                 & CC BY 4.0 \\
CUBS                  & CC BY 4.0 \\
HC18                  & CC BY 4.0 \\
FP                    & CC BY 4.0 \\
UCL                   & CC BY-NC-SA 4.0 \\
GU-Biometry           & CC BY 4.0 \\
\bottomrule
\end{tabular}
\end{table}

\section{Evaluation Details}
\label{app:eval_details}

\subsection{Evaluated Models}
\cref{tab:evaluated_models} lists the 15 VLMs in the summary tables.
\Cref{sec:supp-examples} reproduces the prompts verbatim and shows examples of model outputs.
Some HuatuoGPT-Vision runs pad each image to a square with the CLIP mean color, as the model's own
preprocessing does, and the prompt then states the padded size. Padding does not rescale the image,
so pixel lengths are unchanged.

\paragraph{MedGemma-4B.} \Cref{fig:human_vlm_comparison} also
includes MedGemma-4B~\cite{sellergren2025medgemma}, an earlier release than MedGemma-1.5-4B.
It is not in the main result tables because its runs cover only 14 of the 15
radiomic-style datasets (all except TNUI-2021) and the six anatomical biometry datasets other
than GU-Biometry. \Cref{tab:medgemma4b} reports it on this subset, next to MedGemma-1.5-4B on the
same datasets.

\begin{table}[h]
\centering
\caption{\textbf{The 15 VLMs evaluated in SonoMeasure.} Open: weights are public;
API: queried through the provider's API.}
\label{tab:evaluated_models}
\scriptsize
\setlength{\tabcolsep}{4pt}
\begin{tabular}{@{}llc@{}}
\toprule
\textbf{Model} & \textbf{Access} & \textbf{Ref.} \\
\midrule
\multicolumn{3}{@{}l}{\textit{Medical VLMs}} \\
QoQ-Med-VL-7B        & Open & \cite{dai2025qoqmed} \\
QoQ-Med-VL-32B       & Open & \cite{dai2025qoqmed} \\
HuatuoGPT-Vision-7B  & Open & \cite{chen2024towards} \\
HuatuoGPT-Vision-34B & Open & \cite{chen2024towards} \\
MedGemma-1.5-4B      & Open & \cite{sellergren2025medgemma} \\
MedGemma-27B         & Open & \cite{sellergren2025medgemma} \\
EchoVLM-v2-9B        & Open & \cite{she2026echovlm} \\
\midrule
\multicolumn{3}{@{}l}{\textit{General-purpose VLMs}} \\
Qwen3-VL-235B-A22B   & Open & \cite{qwen3_vl} \\
Qwen3.8-27B          & Open & \cite{qwen38} \\
Qwen3.5-9B           & Open & \cite{qwen35} \\
GPT-6-Sol            & API  & \cite{gpt6sol} \\
Claude-Sonnet-4.5    & API  & \cite{claude45sonnet} \\
Gemma-3-27B          & Open & \cite{gemma_2025} \\
Gemma-4-31B-it       & Open & \cite{googledeepmind2026gemma4} \\
GLM-4.6V-Flash       & Open & \cite{glm46vflash} \\
\bottomrule
\end{tabular}
\end{table}

\subsection{Relative Error and Coverage}
For dataset $d$ and measurement $k$, let $n_{d,k}$ be the number of
samples, $v_{d,k}$ the number of answers with a number, and
$\mathrm{MAE}_{d,k}$ the mean absolute error over those answers.
With $\bar{y}_{d,k}$ the mean ground-truth value of the measurement in
the dataset, the capped relative error is
\begin{equation}
e_{d,k} = \min\!\left(1,\;
\frac{\mathrm{MAE}_{d,k}}{\bar{y}_{d,k}}\right),
\label{eq:rel_error}
\end{equation}
with $e_{d,k}=1$ when $v_{d,k}=0$.
We normalize by the dataset mean rather than by each sample's ground
truth because some sample values are close to zero (\eg, the orientation
of a nearly horizontal lesion), where per-sample ratios are unstable.
The cap keeps a single measurement with very large errors from dominating
the average. Each measurement column of the summary tables reports
\begin{equation}
E_k = \frac{\sum_d \left[v_{d,k}\, e_{d,k} + (n_{d,k} - v_{d,k})\right]}
{\sum_d n_{d,k}},
\label{eq:col_error}
\end{equation}
so an answer without a number contributes an error of 1.
\emph{All} applies the same average over all datasets and measurements
of a table, and coverage is $\sum_{d,k} v_{d,k} / \sum_{d,k} n_{d,k}$.

\section{Anatomical Biometry Reference Measurement}
\label{app:biometry_details}
Reference measurements are derived from dataset-provided values or computed from expert annotations using geometric operations, including landmark distances, ellipse fitting, and contour-based measurements. Where both reference values and annotations are available, we independently recompute the measurements to verify consistency. \Cref{tab:biometry_definitions} summarizes the evaluated measurements for each anatomy, their source annotations, reference construction methods, implementations, and consistency checks. In the Image + Overlay setting, the overlay draws the reference measurement on the image, so this setting tests whether a model can read a measurement it is shown; errors in this setting cannot be attributed to localization.
\input{tables/Biometry_reference_measurement}

\section{Radiomic-Style Measurement Details}
\label{app:radiomic_details}

\noindent Table~\ref{tab:radiomic_implementation}
summarizes the image-processing operations used to
construct the radiomic-style reference measurements.
All geometric features are derived from binary lesion
masks, while intensity statistics are computed from
the original 8-bit grayscale ultrasound images without
smoothing.
Each prompt spells out the procedure so that the requested
quantity is unambiguous; the definitions follow standard
radiomic shape, margin, echo-pattern and posterior-feature
computations (\cref{tab:radiomic_implementation}).

\input{tables/radiomic_style_measurement}

\section{Excluded Multi-Lesion Images}
\label{app:multi_region}

\noindent
SonoMeasure evaluates quantitative measurement of a single target lesion:
each radiomic-style question refers to one lesion, and its reference value
is computed for that lesion. To keep the task unambiguous, we restrict the
benchmark to images whose expert mask annotates a single lesion, and exclude
341 images in which the mask contains more than one lesion. In such images
the question would first require identifying which lesion is meant, which is
a separate problem from measurement. Extending SonoMeasure to multi-lesion
images, with the target lesion specified in the prompt (e.g., by location or
by highlighting it in the mask), is a natural direction for future work.
Table~\ref{tab:multi_region_summary} reports the number of excluded images
per dataset.

\begin{table}[t]
\centering
\caption{\textbf{Lesion images removed because their mask contains more than one lesion.}}
\label{tab:multi_region_summary}
\scriptsize
\setlength{\tabcolsep}{4pt}
\begin{tabular}{@{}llrrr@{}}
\toprule
\textbf{Dataset} & \textbf{Anatomy} & \textbf{Images} & \textbf{Removed} & \textbf{Evaluated} \\
\midrule
BUS-COT & Breast & 4,991 & 4 & 4,987 \\
BUS-UCLM & Breast & 260 & 16 & 244 \\
BUSI-WHU & Breast & 927 & 18 & 909 \\
TN3K & Thyroid & 3,493 & 283 & 3,210 \\
PKTN & Thyroid & 1,005 & 1 & 1,004 \\
MMOTU & Ovary & 1,469 & 18 & 1,451 \\
Annotated US Liver & Liver & 635 & 1 & 634 \\
\midrule
\textbf{Total} & & \textbf{12,780} & \textbf{341} & \textbf{12,439} \\
\bottomrule
\end{tabular}
\end{table}

\section{Dataset Overlap with EchoVLM}
\label{app:overlap}
We compared the SonoMeasure source datasets with the public EchoVLM
dataset release
(\texttt{chaoyinshe/EchoVLM-Dataset} on Hugging Face).
Five datasets were identified in both collections, covering breast,
liver, and carotid ultrasound. The names of the overlapping datasets,
their corresponding anatomical regions, and overlap statistics
are summarized in Table~\ref{tab:overlap_details}.
Since the training data for EchoVLM-v2 have not been documented,
these findings indicate potential data exposure rather than
confirmed training contamination.

\begin{table*}[ht]
\centering
\caption{\textbf{SonoMeasure sources also in the public EchoVLM dataset release.}}
\label{tab:overlap_details}
\scriptsize
\setlength{\tabcolsep}{4pt}
\begin{tabular}{@{}llllr@{}}
\toprule
\textbf{Source dataset} & \textbf{EchoVLM folder} & \textbf{Anatomy} &
\textbf{Task} & \textbf{Samples} \\
\midrule
BUS-BRA            & \texttt{BUS-BRA}            & Breast  & Radiomic & 1,875$^{\ast}$ \\
BUS\_UC            & \texttt{BUS\_UC}            & Breast  & Radiomic &   808$^{\ast}$ \\
BrEaST-Lesions-USG & \texttt{BrEaST-Lesions\_USG} & Breast  & Radiomic &   252$^{\ast}$ \\
Annotated US Liver & \texttt{Annotated Ultrasound Liver images} & Liver & Radiomic & 634 \\
CCAUI              & \texttt{CCAUS}              & Carotid & Biometry & 1,100$^{\ast}$ \\
\midrule
\multicolumn{4}{@{}l}{Total (of 33,577; radiomic 3,569/21,278, biometry 1,100/12,299)} & 4,669 (13.9\%) \\
\bottomrule
\end{tabular}

\parbox{0.96\linewidth}{\raggedright\tiny
$^{\ast}$Every SonoMeasure image filename in this source is present in the
EchoVLM folder. Annotated US Liver uses different file naming, so its match
is by dataset name only.}
\end{table*}

\noindent To test whether this overlap explains the gains of EchoVLM-v2, we compare EchoVLM-v2-9B
with its base model, Qwen3.5-9B, separately on the four overlapping radiomic-style sources
(BUSBRA, BUS-UC, Breast-USG, Annotated US Liver; 3,569 images) and on the other 11 lesion
datasets (17,709 images). In the Image Only setting, EchoVLM-v2 lowers the overall relative
error by 1.2 points on the overlapping subset (49.9\% to 48.7\%) and by 1.0 point on the
non-overlapping subset (53.4\% to 52.4\%). This suggests that the gains are not confined to the overlapping
sources; it cannot rule out training-data contamination.

\section{Details of Results}
\label{sec:detailed_results}
Detailed results for radiomic-style quantification and anatomical
biometry across all 15 evaluated VLMs are presented in
\cref{tab:medvlm_mask_measurements}-\ref{tab:gu_biometry_general_vlm_image_only}, covering both Image Only and Image + Mask/Overlay
settings. These tables report dataset-level mean absolute errors
(MAEs) in the original measurement units, along with mean
ground-truth values and numeric response coverage for each
measurement.
\input{tables/results_image_mask}
\input{tables/results_image_only}

\section{Model-Specific Default Outputs}
\label{app:model_defaults}

Section~\ref{sec:error_analysis} shows that several wrong values recur across models. Here
we characterise this behaviour per model, in the image-only setting.
A model that measures gives varied answers that follow the ground truth; a model that falls
back on a default gives the same number for most images regardless of what they show.

\noindent \Cref{tab:model_defaults} shows one row per model with four columns that separate these two
behaviours:
\begin{itemize}
  \item \emph{Same-answer rate}: how often the model repeats its most frequent answer
        (high = defaulting);
  \item \emph{Dominated}: on how many measurements a single answer covers at least half of
        the images;
  \item \emph{Median $\rho$}: how well the answers follow the ground truth
        (high = measuring);
  \item \emph{Most repeated answer}: one concrete default per model, next to the range of the
        true values.
\end{itemize}
\noindent For instance, Gemma-3-27B answers $45^\circ$ for 85\% of the angle-of-progression images,
although the true angles lie between $58^\circ$ and $175^\circ$. The rest of this section
defines each column precisely, works through this example, and then discusses the results.

\paragraph{What is a measurement?}
A \emph{measurement} is defined as one quantitative task we design in our benchmark, i.e., one
number the model is asked to read off an image, such as the long axis of a lesion or the angle
of progression. The measurements are listed separately in the detailed image-only result
tables: as the columns of
\cref{tab:medvlm_image_only_measurements,tab:medvlm_image_only_measurements_other,tab:general_vlm_image_only_measurements}
for the radiomic-style lesion tasks and as the rows of
\cref{tab:general_biometry_image_only_gu_style} and \cref{tab:gu_biometry_general_vlm_image_only} for
Biometry. We index measurements by $k$ and compute every statistic separately for each
model and each measurement.
When the same question is asked on several datasets, we pool all of its images into one
measurement, whatever the dataset:
\begin{itemize}
  \item the 16 lesion measurements (e.g., lesion long axis, orientation, solidity, posterior
        strip median) are each asked on all 15 lesion datasets, i.e.\ pooled over the dataset
        rows of their column;
  \item head circumference is asked on HC18, FP and UCL and is likewise one measurement;
  \item every other biometry and GU-Biometry question is asked on a single dataset.
\end{itemize}
\noindent A model that answered every task therefore has $K = 50$ measurements (16 lesion + 7 biometry +
27 GU-Biometry). We drop measurements with fewer than 30 numeric answers, which is why some
models have fewer.

\paragraph{Notation.}
For one model and one measurement $k$:
\begin{itemize}
  \item $N_k$: number of images;
  \item $n_k \le N_k$: number of images for which the model gave a numeric answer (the others are
        left out);
  \item $\hat{y}_1,\dots,\hat{y}_{n_k}$: the model's answers, and $y_1,\dots,y_{n_k}$: the
        ground truth of the same images.
\end{itemize}

\paragraph{How each column of \cref{tab:model_defaults} is computed.}
\begin{enumerate}
  \item \textbf{Same-answer rate.} The model's most frequent answer $v_k^\star$ and the fraction
        of its answers equal to it:
        \begin{equation}
          v_k^\star = \arg\max_{v} \sum_{i=1}^{n_k} \mathbf{1}[\hat{y}_i = v],
          \qquad
          s_k = \frac{1}{n_k} \sum_{i=1}^{n_k} \mathbf{1}[\hat{y}_i = v_k^\star],
          \label{eq:same_answer}
        \end{equation}
        where $\mathbf{1}[\cdot]$ is 1 if the condition holds and 0 otherwise. $s_k = 100\%$
        means the same number for every image. The column reports
        $\operatorname{median}_k s_k$ over the model's $K$ measurements.
  \item \textbf{Dominated.} The number of measurements on which one answer covers at least half
        of the answers, $D = \sum_{k=1}^{K} \mathbf{1}[s_k \ge 0.5]$, reported as $D/K$.
  \item \textbf{Median $\rho$.} For each measurement we compute the Spearman rank correlation
        $\rho_k$ between two vectors of length $n_k$: the model's answers
        $(\hat{y}_1,\dots,\hat{y}_{n_k})$ and the ground truth $(y_1,\dots,y_{n_k})$ of the same
        images. We use \texttt{scipy.stats.spearmanr}.
        Spearman's $\rho$ checks only the \emph{order} of the answers: whether images with larger
        true values also receive larger answers. It ignores the scale; e.g., for true values
        $(100, 200, 300)$\,px, the answers $(10, 20, 30)$ give $\rho = 1$ although every answer
        is ten times too small, while a constant answer $(45, 45, 45)$ gives no order at all.
        It thus complements the MAE: the MAE asks whether the numbers are correct, $\rho$ whether
        the answers depend on the image. It ranges from $-1$ to $1$.
        If all answers are identical, $\rho_k$ is undefined; we set it to 0. The column reports
        $\operatorname{median}_k \rho_k$.
  \item \textbf{Most repeated answer.} One example per model. Among the measurements on which
        the model answered at least half of the images ($n_k \ge N_k/2$), we show the one with the largest
        $s_k$: its answer $v_k^\star$, its share $s_k$ (\emph{Images}), and the minimum and
        maximum of the true values over all $N_k$ images (\emph{True range}).
\end{enumerate}

\noindent \Cref{tab:model_defaults} summarises the results. Every model except GPT-6-Sol gives a single
answer to at least half of the images on at least one measurement. Defaults are
therefore a property of individual models rather than of a few weak ones: strong
general-purpose models are also affected, e.g., Claude-Sonnet-4.5 answers $118.5^\circ$
for every angle-of-progression image ($\rho=0.00$), and Gemma-3-27B answers $45^\circ$
for 85\% of the angle-of-progression images and 83\% of the lesion-orientation images.
GPT-6-Sol never repeats one answer for more than 12\% of the images on any measurement and has by far the
highest correlation with the ground truth (median $\rho=0.61$, next Gemma-4-31B-it and
Qwen3.8-27B at 0.37 and 0.36). EchoVLM-v2-9B relies on defaults the most: it gives its most frequent answer to a
median of 45\% of the images and is dominated by one answer on 23 of its 50 measurements, and
the small MedGemma-1.5-4B gives its most frequent answer to a median of 39\% of the images,
with predictions essentially uncorrelated with the ground truth (median $\rho=0.06$).

\begin{table*}[t]
\centering
\caption{\textbf{Do models measure, or repeat a default answer?} Image-only setting.
\emph{Same-answer rate}: percentage of a model's answers equal to its most frequent answer
(\cref{eq:same_answer}; 100\% = the same number for every image), median over measurements.
\emph{Dominated}: measurements on which one answer covers at least half of the answers, out
of all measurements the model answered.
\emph{Median $\rho$}: Spearman correlation between predictions and ground truth, median over measurements.
\emph{Most repeated answer}: the model's strongest default, the share of images that received
it, and the minimum--maximum of the true values. Definitions and a worked example in \cref{app:model_defaults}.
Units: px = pixels, GL = gray level (0--255).}
\label{tab:model_defaults}
\small
\setlength{\tabcolsep}{4.5pt}
\begin{tabular}{@{}lccc lrr@{}}
\toprule
& \textbf{Same-answer} & & \textbf{Median} & \multicolumn{3}{c}{\textbf{Most repeated answer}} \\
\cmidrule(l){5-7}
\textbf{Model} & \textbf{rate} $\downarrow$ & \textbf{Dominated} $\downarrow$ & \textbf{$\rho$} $\uparrow$ & \textbf{Measurement: answer} & \textbf{Images} & \textbf{True range} \\
\midrule
\multicolumn{7}{@{}l}{\textit{Medical VLMs}} \\
EchoVLM-v2-9B        & 45\% & 23/50 & 0.24    & IVC diameter: 35\,px                   &  97\% & 7--61\,px \\
MedGemma-1.5-4B      & 39\% & 11/44 & 0.06    & Head--symphysis distance: 195\,px      & 100\% & 18--159\,px \\
MedGemma-27B         & 37\% & 19/50 & 0.20    & Lesion core median: 120\,GL            &  90\% & 0--231\,GL \\
QoQ-Med-VL-32B       & 35\% &  8/50 & 0.16    & Head--symphysis distance: 150\,px      &  84\% & 18--159\,px \\
HuatuoGPT-Vision-7B  & 34\% & 15/50 & $-0.01$ & Carotid lumen long axis: 168\,px       &  97\% & 100--259\,px \\
HuatuoGPT-Vision-34B & 32\% & 10/41 & 0.11    & Lesion posterior strip: 127\,GL        &  87\% & 0--255\,GL \\
QoQ-Med-VL-7B        & 30\% & 11/50 & 0.00    & Lesion perimeter-to-hull ratio: 1.20   &  90\% & 1.01--2.32 \\
\midrule
\multicolumn{7}{@{}l}{\textit{General-purpose VLMs}} \\
GLM-4.6V-Flash       & 39\% & 15/49 & 0.19    & Lesion orientation: 45$^\circ$         &  97\% & 0--90$^\circ$ \\
Qwen3-VL-235B-A22B   & 34\% & 12/49 & 0.29    & Lesion solidity: 0.85                  &  89\% & 0.04--1.00 \\
Qwen3.8-27B          & 34\% & 13/50 & 0.36    & Angle of progression: 165$^\circ$      &  89\% & 58--175$^\circ$ \\
Claude-Sonnet-4.5    & 33\% & 11/50 & 0.23    & Angle of progression: 118.5$^\circ$    & 100\% & 58--175$^\circ$ \\
Gemma-4-31B-it       & 28\% &  1/50 & 0.37    & Angle of progression: 115$^\circ$      &  63\% & 58--175$^\circ$ \\
Gemma-3-27B          & 27\% &  7/50 & 0.20    & Angle of progression: 45$^\circ$       &  85\% & 58--175$^\circ$ \\
Qwen3.5-9B           & 22\% &  8/45 & 0.21    & IVC diameter: 35\,px                   &  72\% & 7--61\,px \\
GPT-6-Sol            & \textbf{5\%} & \textbf{0/50} & \textbf{0.61} & No default (top: IVS thickness 32\,px) & 11\% & 15--56\,px \\
\bottomrule
\end{tabular}
\end{table*}

\input{supp/supp_examples}

\begin{table}[h]
\centering
\caption{\textbf{MedGemma-4B.} MedGemma-4B and MedGemma-1.5-4B on the 20 datasets both models cover: mean relative
error (\%, lower is better), with coverage (Cov.) in parentheses.}
\label{tab:medgemma4b}
\scriptsize
\setlength{\tabcolsep}{3pt}
\begin{tabular}{@{}lcccc@{}}
\toprule
 & \multicolumn{2}{c}{Radiomic-style (14 datasets)} & \multicolumn{2}{c}{Biometry (6 datasets)} \\
\cmidrule(lr){2-3}\cmidrule(l){4-5}
Model & Image + Mask & Image Only & Image + Overlay & Image Only \\
\midrule
MedGemma-4B     & 81.5 (88.0) & 82.9 (82.8) & 79.4 (100.0) & 83.3 (100.0) \\
MedGemma-1.5-4B & 88.4 (37.4) & 83.3 (48.4) & 52.6 (100.0) & 53.9 (100.0) \\
\bottomrule
\end{tabular}
\end{table}

%% file: tables/Biometry_reference_measurement.tex
\begin{table*}[!t]
\centering
\caption{\textbf{Reference measurement construction for the SonoMeasure biometry
tasks.} Each output listed is one value the model must return; distances are
evaluated in pixels (areas in px$^2$, AoP in degrees). \emph{Consistency
check}: where the dataset also provides the value, we recomputed it from the
annotations and compared the two (--- = no provided value).}
\label{tab:biometry_definitions}

\scriptsize
\setlength{\tabcolsep}{3pt}
\renewcommand{\arraystretch}{1.05}

\begin{tabularx}{\textwidth}{
@{}>{\raggedright\arraybackslash}p{0.10\textwidth}
>{\raggedright\arraybackslash}p{0.15\textwidth}
>{\raggedright\arraybackslash}p{0.13\textwidth}
>{\raggedright\arraybackslash}X
>{\raggedright\arraybackslash}p{0.10\textwidth}
>{\raggedright\arraybackslash}p{0.24\textwidth}@{}}
\toprule
\textbf{Anatomy} &
\textbf{Evaluated output(s)} &
\textbf{Source annotation} &
\textbf{Reference construction} &
\textbf{Implementation} &
\textbf{Consistency check} \\
\midrule

\multirow{3}{=}{Carotid artery}
& IMT
& Expert LI and MA polylines
& Mean of the two directed mean perpendicular point-to-segment distances
  (LI$\to$MA, MA$\to$LI).
& NumPy
& --- \\
\cmidrule(l){2-6}
& Lumen long and short axis
& \multirow{2}{=}{Binary lumen mask}
& Full axes of the least-squares ellipse fitted to the lumen contour.
& OpenCV \texttt{fitEllipse}
& --- \\
& Lumen area (px$^2$)
& & Foreground pixel count.
& NumPy
& --- \\
\midrule

Optic nerve
& OND; ONSD
& OND/ONSD (mm) at a fixed depth; mm/px; sheath masks
& Provided values divided by the calibration factor; depth given to the
  model in pixels.
& pandas
& Re-measured OND/ONSD on the sheath-wall masks with a Python port of the
  dataset's MATLAB code: trace the nerve centreline between the walls, walk the
  stated distance from the ocular bulb, and read inner/outer wall widths on the
  perpendicular.  \\
\midrule

\multirow{2}{=}{Fetal head}
& HC \textit{[HC18]}
& HC (mm), mm/px, ellipse outline
& Provided HC divided by pixel size.
& Python
& Fitted an ellipse to the annotation outline (OpenCV \texttt{fitEllipse}),
  took its perimeter (same formula as FP/UCL), and compared it with HC\,/\,pixel size. \\
\cmidrule(l){2-6}
& HC \textit{[FP, UCL]}
& OFD/BPD endpoints
& Ellipse perimeter.
& NumPy
& --- \\
\midrule

Fetal abdomen
& AC \textit{[GU]}
& Axis endpoints; AC
& Ellipse perimeter.
& \texttt{math.dist}
& Recomputed from the landmarks and compared with the provided AC: equal to $10^{-7}$. \\
\midrule

Fetal femur
& FL \textit{[GU]}
& Diaphysis endpoints
& \multirow{2}{=}{Euclidean endpoint distance.}
& \multirow{2}{=}{\texttt{math.dist}}
& --- \\
Cervix
& CL \textit{[GU]}
& Internal/external os
& & & --- \\
\midrule

\multirow{2}{=}{Intrapartum}
& AoP ($^\circ$) \textit{[GU]}
& $p_1$ symphysis, $p_2,p_4$ ray ends, $p_3$ head; AoP, HSD
& $\angle(p_2, p_1, p_4)$ via normalised dot product.
& NumPy, \texttt{math}
& Recomputed from the landmarks and compared with the provided AoP: exact ($n{=}4000$). \\
& HSD \textit{[GU]}
& & $\lVert p_1 - p_3 \rVert$.
& \texttt{math.dist}
& Same comparison with the provided HSD: exact ($n{=}4000$). \\
\midrule

\multirow{4}{=}{Heart (echo)}
& \textbf{A4C} (8): LV, RV, LA, RA longitudinal and transverse diameters \textit{[GU]}
& 16 landmarks (8 pairs)
& \multirow{2}{=}{Euclidean distance of each consecutive landmark pair
  $(p_{2i-1}, p_{2i})$, per the organisers' definitions.}
& \multirow{2}{=}{\texttt{math.dist}}
& \multirow{2}{=}{---} \\
\cmidrule(l){2-3}
& \textbf{PLAX} (11): LV, RV, IVS, LVPW, VAO, STJ, AAO, AV, LVOT, LA, RVOT \textit{[GU]}
& 22 landmarks (11 pairs)
& & & \\
\cmidrule(l){2-6}
& \textbf{PSAX} (2): RVOT, PA \textit{[GU]}
& RVOT, PA; 4 landmarks
& \multirow{2}{=}{Euclidean landmark-pair distance.}
& \multirow{2}{=}{\texttt{math.dist}}
& Recomputed from the landmarks and compared with the provided RVOT and PA: exact. \\
& \textbf{IVC} (1): diameter \textit{[GU]}
& IVC; 2 landmarks
& & & Same comparison with the provided IVC diameter: exact. \\

\bottomrule
\multicolumn{6}{@{}p{\textwidth}@{}}{\tiny
[GU] = GU-Biometry.} \\
\end{tabularx}
\end{table*}

%% file: tables/radiomic_style_measurement.tex
\begin{table*}[!t]
\centering
\caption{\textbf{Reference measurement construction for the radiomic-style lesion
features.} Each output listed is one value the model must return. All
references are computed from the expert lesion mask (binarised at $>127$)
and the original 8-bit grayscale image, without smoothing. Lengths are in
pixels, angles in degrees and intensities on the 0--255 scale. $S$ is the
short axis of the fitted ellipse; $w$ denotes a $(2w{+}1){\times}(2w{+}1)$
elliptical structuring element applied once.}
\label{tab:radiomic_implementation}

\scriptsize
\setlength{\tabcolsep}{3pt}
\renewcommand{\arraystretch}{1.05}

\begin{tabularx}{\textwidth}{
@{}>{\raggedright\arraybackslash}p{0.10\textwidth}
>{\raggedright\arraybackslash}p{0.17\textwidth}
>{\raggedright\arraybackslash}X
>{\raggedright\arraybackslash}p{0.24\textwidth}@{}}
\toprule
\textbf{Feature} &
\textbf{Evaluated output(s)} &
\textbf{Reference construction} &
\textbf{Implementation} \\
\midrule

\multirow{2}{=}{Shape}
& Long axis
& Full major / minor axis of the least-squares ellipse fitted to the largest
  external lesion contour.
& OpenCV \texttt{findContours}, \texttt{contourArea}, \texttt{fitEllipse};
  NumPy \\
& Short axis ($S$) & & \\
\midrule

Orientation
& Orientation ($^\circ$)
& Acute angle between the fitted major axis and the horizontal image axis,
  folded into $[0^\circ, 90^\circ]$.
& OpenCV \texttt{fitEllipse} \\
\midrule

\multirow{3}{=}{Margin}
& Short axis $S$
& Same as in Shape.
& OpenCV \texttt{fitEllipse} \\
& Inner border median
& Band width $w{=}\max(1,\mathrm{round}(0.08S))$. Inner band: mask minus its
  erosion; median intensity.
& \multirow{2}{=}{OpenCV \texttt{getStructuringElement}, \texttt{erode},
  \texttt{dilate}; NumPy \texttt{median}} \\
& Outer border median
& Outer band: dilation minus the mask; median intensity.
& \\
\midrule

\multirow{2}{=}{Border}
& Solidity
& Lesion contour area $/$ convex-hull area.
& OpenCV \texttt{findContours}, \texttt{contourArea},
  \texttt{arcLength}, \texttt{convexHull} \\
& Perimeter-to-hull ratio
& Lesion contour perimeter $/$ convex-hull perimeter.
& \\
\midrule

\multirow{4}{=}{Echo pattern}
& Short axis $S$
& Same as in Shape.
& OpenCV \texttt{fitEllipse} \\
& Lesion core median
& Core: mask eroded with $w_L{=}\max(1,\mathrm{round}(0.10S))$; the full mask
  is used if the core is empty. Median intensity.
& \multirow{2}{=}{OpenCV \texttt{getStructuringElement}, \texttt{erode},
  \texttt{dilate}; NumPy \texttt{median}} \\
& Echo reference median
& Reference ring: mask dilated with $w_R{=}\max(1,\mathrm{round}(0.20S))$,
  excluding the mask. Median intensity.
& \\
& Lesion IQR
& $P_{75} - P_{25}$ of the lesion-core intensities.
& NumPy \texttt{percentile} \\
\midrule

\multirow{4}{=}{Posterior acoustic}
& Bounding-box width $W$
& \multirow{2}{=}{Tight bounding box of the mask pixels.}
& \multirow{2}{=}{NumPy \texttt{where}} \\
& Bounding-box height $H$ & & \\
& Posterior strip median
& Strip directly below the box: same columns, height
  $\max(1,\mathrm{round}(1.5H))$, clipped to the image. Median intensity.
& \multirow{2}{=}{NumPy array slicing, \texttt{median}} \\
& Posterior reference median
& Left and right strips at the same depth, each up to $W$ wide and clipped to
  the image; pixels pooled. Median intensity.
& \\

\bottomrule
\end{tabularx}
\end{table*}

%% file: tables/results_image_mask.tex
\providecommand{\srprA}[1]{\textcolor[rgb]{0,0.447,0.698}{#1}}%
\providecommand{\srprB}[1]{\textcolor[rgb]{0,0.478,0.333}{#1}}%
\providecommand{\srprC}[1]{\textcolor[rgb]{0.702,0.349,0}{#1}}%
\providecommand{\srprD}[1]{\textcolor[rgb]{0.784,0.063,0.180}{#1}}%
\begin{table*}[h]
\centering
\caption{\textbf{Medical VLMs, Image + Mask, breast datasets.} Mean absolute error (MAE; $\downarrow$) of medical VLMs on \textbf{Image + Mask} radiomic-style quantification, breast datasets (non-breast datasets: Table~\ref{tab:medvlm_mask_measurements_other}). Units are listed under each measurement (px: pixels; deg: degrees; GL: gray level, 0--255; ratio: dimensionless). \textbf{Bold}: lowest MAE per dataset and measurement among entries with a parse rate of at least 50\%. MAE is computed over samples with a numeric answer; text color gives the parse rate (\% of samples with a numeric answer; black 100\%, \protect\srprA{blue} $\geq$75\%, \protect\srprB{green} $\geq$50\%, \protect\srprC{orange} $\geq$25\%, \protect\srprD{red} $<$25\%); \protect\srprD{---}: no numeric answer, so no MAE. Images (and masks) were given to every model at their original resolution, and length errors are in original-image pixels.  \textit{GT mean}: average ground-truth value of the measurement in that dataset (same units), shown for scale.}
\label{tab:medvlm_mask_measurements}
\scriptsize
\setlength{\tabcolsep}{2pt}
\renewcommand{\arraystretch}{1.05}
\resizebox{\ifdim\width>\textwidth\textwidth\else\width\fi}{!}{%
\begin{tabular}{@{}ll@{\hspace{\dimexpr2\tabcolsep+4pt\relax}}rr@{\hspace{\dimexpr2\tabcolsep+4pt\relax}}r@{\hspace{\dimexpr2\tabcolsep+4pt\relax}}rrr@{\hspace{\dimexpr2\tabcolsep+4pt\relax}}rr@{\hspace{\dimexpr2\tabcolsep+4pt\relax}}rrrr@{\hspace{\dimexpr2\tabcolsep+4pt\relax}}rrrr@{}}
\toprule
 &  & \multicolumn{2}{c}{\textbf{Shape}} & \multicolumn{1}{c}{\textbf{Orient.}} & \multicolumn{3}{c}{\textbf{Margin}} & \multicolumn{2}{c}{\textbf{Border}} & \multicolumn{4}{c}{\textbf{Echo pattern}} & \multicolumn{4}{c}{\textbf{Posterior feature}} \\
\cmidrule(lr){3-4} \cmidrule(lr){5-5} \cmidrule(lr){6-8} \cmidrule(lr){9-10} \cmidrule(lr){11-14} \cmidrule(lr){15-18}
\textbf{Dataset} & \textbf{Model} & \multicolumn{1}{c}{\begin{tabular}[b]{@{}c@{}}Long\\axis\end{tabular}} & \multicolumn{1}{c}{\begin{tabular}[b]{@{}c@{}}Short\\axis\end{tabular}} & \multicolumn{1}{c}{$\theta$} & \multicolumn{1}{c}{\begin{tabular}[b]{@{}c@{}}Short\\axis\end{tabular}} & \multicolumn{1}{c}{\begin{tabular}[b]{@{}c@{}}Inner\\med.\end{tabular}} & \multicolumn{1}{c}{\begin{tabular}[b]{@{}c@{}}Outer\\med.\end{tabular}} & \multicolumn{1}{c}{\begin{tabular}[b]{@{}c@{}}Sol.\\proxy\end{tabular}} & \multicolumn{1}{c}{\begin{tabular}[b]{@{}c@{}}Perim./\\hull\end{tabular}} & \multicolumn{1}{c}{\begin{tabular}[b]{@{}c@{}}Short\\axis\end{tabular}} & \multicolumn{1}{c}{\begin{tabular}[b]{@{}c@{}}Core\\med.\end{tabular}} & \multicolumn{1}{c}{\begin{tabular}[b]{@{}c@{}}Ref.\\med.\end{tabular}} & \multicolumn{1}{c}{IQR} & \multicolumn{1}{c}{\begin{tabular}[b]{@{}c@{}}BBox\\W\end{tabular}} & \multicolumn{1}{c}{\begin{tabular}[b]{@{}c@{}}BBox\\H\end{tabular}} & \multicolumn{1}{c}{\begin{tabular}[b]{@{}c@{}}Post.\\med.\end{tabular}} & \multicolumn{1}{c}{\begin{tabular}[b]{@{}c@{}}Ref.\\med.\end{tabular}} \\
 &  & \multicolumn{1}{c}{\textit{px}} & \multicolumn{1}{c}{\textit{px}} & \multicolumn{1}{c}{\textit{deg}} & \multicolumn{1}{c}{\textit{px}} & \multicolumn{1}{c}{\textit{GL}} & \multicolumn{1}{c}{\textit{GL}} & \multicolumn{1}{c}{\textit{ratio}} & \multicolumn{1}{c}{\textit{ratio}} & \multicolumn{1}{c}{\textit{px}} & \multicolumn{1}{c}{\textit{GL}} & \multicolumn{1}{c}{\textit{GL}} & \multicolumn{1}{c}{\textit{GL}} & \multicolumn{1}{c}{\textit{px}} & \multicolumn{1}{c}{\textit{px}} & \multicolumn{1}{c}{\textit{GL}} & \multicolumn{1}{c}{\textit{GL}} \\
\midrule
\multirow{8}{*}{BUS-COT}
 & QoQ-Med-VL-7B & 69.72 & 41.16 & 27.90 & 65.25 & \textbf{23.04} & 57.17 & 0.1331 & 0.1196 & 40.81 & 50.63 & 41.37 & 12.19 & 49.09 & 39.21 & 45.53 & 46.86 \\
 & QoQ-Med-VL-32B & \srprA{92.63} & \srprA{50.59} & \srprA{\textbf{24.50}} & \srprA{46.76} & \srprA{27.43} & \srprA{32.72} & \srprA{0.0790} & \srprA{0.1565} & \srprA{44.21} & \srprA{35.58} & \srprA{34.32} & \srprA{\textbf{9.56}} & \srprA{85.93} & \srprA{47.19} & \srprA{\textbf{32.16}} & \srprA{\textbf{35.40}} \\
 & HuatuoGPT-Vision-7B & 45.38 & 31.62 & \srprA{24.98} & 73.81 & \srprD{57.21} & \srprD{35.18} & 0.0823 & 0.1711 & \srprA{45.78} & \srprA{70.61} & \srprA{\textbf{33.73}} & \srprA{16.57} & \srprA{62.12} & \srprA{50.75} & \srprA{59.84} & \srprA{65.71} \\
 & HuatuoGPT-Vision-34B & \srprA{74.84} & \srprA{40.79} & \srprA{50.03} & \srprA{61.33} & \srprA{42.79} & \srprA{38.32} & \srprA{\textbf{0.0699}} & \srprA{0.1314} & \srprA{57.47} & \srprA{56.34} & \srprA{61.20} & \srprA{48.68} & \srprA{50.57} & \srprA{59.92} & \srprA{67.54} & \srprA{67.83} \\
 & MedGemma-1.5-4B & \srprA{77.59} & \srprA{47.82} & 58.75 & \srprA{87.96} & \srprA{56.36} & \srprA{33.40} & \srprD{---} & \srprD{---} & \srprD{68.06} & \srprD{110.00} & \srprD{113.00} & \srprD{30.00} & \srprD{---} & \srprD{---} & \srprD{---} & \srprD{---} \\
 & MedGemma-27B & 74.12 & 40.44 & 40.69 & \textbf{24.92} & 60.09 & \textbf{31.23} & \srprA{0.0887} & \srprA{0.1996} & 28.66 & 76.35 & 59.51 & 22.18 & 81.09 & 38.15 & 59.04 & 69.89 \\
 & EchoVLM-v2-9B & \textbf{19.13} & \textbf{12.36} & 28.67 & 27.23 & 39.35 & 40.19 & 0.1001 & \textbf{0.0527} & \textbf{27.11} & \textbf{21.02} & 44.00 & 12.23 & \textbf{30.81} & \textbf{37.74} & 61.75 & 79.84 \\
 & \textit{GT mean} & \textit{146.28} & \textit{91.11} & \textit{16.72} & \textit{91.11} & \textit{60.38} & \textit{89.67} & \textit{0.9429} & \textit{1.1240} & \textit{91.11} & \textit{42.60} & \textit{88.06} & \textit{22.03} & \textit{143.20} & \textit{98.94} & \textit{64.90} & \textit{55.58} \\
\midrule
\multirow{8}{*}{BUS-UC}
 & QoQ-Med-VL-7B & 46.47 & 25.08 & 27.99 & 51.92 & 29.63 & 46.68 & 0.1100 & 0.1312 & 25.64 & 59.49 & 34.10 & 18.48 & \textbf{35.07} & 44.98 & 41.94 & 45.21 \\
 & QoQ-Med-VL-32B & 79.13 & 43.05 & \textbf{24.67} & 38.95 & \textbf{29.51} & 39.24 & \textbf{0.0574} & 0.1426 & 36.81 & 36.79 & 38.99 & 10.49 & 71.74 & 40.61 & \textbf{28.49} & \textbf{32.68} \\
 & HuatuoGPT-Vision-7B & 38.07 & 26.73 & 30.10 & 63.03 & \srprD{65.59} & \srprD{29.41} & 0.0720 & 0.1463 & \srprA{32.58} & \srprA{79.59} & \srprA{\textbf{31.96}} & \srprA{13.05} & 55.77 & \textbf{34.29} & 41.75 & 45.82 \\
 & HuatuoGPT-Vision-34B & \srprA{68.02} & \srprA{39.43} & \srprA{30.54} & \srprA{42.68} & \srprA{57.08} & \srprA{44.57} & 0.0638 & 0.1100 & \srprA{43.00} & \srprA{55.10} & \srprA{49.82} & \srprA{52.82} & \srprA{43.73} & \srprA{42.70} & \srprA{63.00} & \srprA{64.52} \\
 & MedGemma-1.5-4B & \srprA{46.66} & \srprA{26.24} & 46.29 & 94.47 & 72.87 & 37.81 & \srprD{---} & \srprD{---} & \srprD{---} & \srprD{---} & \srprD{---} & \srprD{---} & \srprD{---} & \srprD{---} & \srprD{---} & \srprD{---} \\
 & MedGemma-27B & 61.03 & 37.57 & 30.11 & \textbf{22.54} & 77.26 & \textbf{18.48} & 0.0920 & 0.1934 & \textbf{24.24} & 86.16 & 64.65 & 31.93 & 65.99 & 37.09 & 53.81 & 65.03 \\
 & EchoVLM-v2-9B & \textbf{24.17} & \textbf{13.97} & 34.09 & 27.71 & 29.67 & 45.31 & 0.1246 & \textbf{0.0754} & 28.39 & \textbf{17.81} & 48.78 & \textbf{7.77} & 54.89 & 50.41 & 51.96 & 67.77 \\
 & \textit{GT mean} & \textit{130.25} & \textit{83.47} & \textit{21.87} & \textit{83.47} & \textit{43.82} & \textit{77.70} & \textit{0.9179} & \textit{1.1093} & \textit{83.47} & \textit{33.93} & \textit{81.09} & \textit{15.13} & \textit{127.91} & \textit{93.70} & \textit{68.62} & \textit{60.39} \\
\midrule
\multirow{8}{*}{BUS-UCLM}
 & QoQ-Med-VL-7B & 169.31 & 99.77 & \textbf{20.65} & 119.89 & \textbf{18.97} & 32.88 & 0.1315 & 0.1699 & 94.16 & 57.24 & \textbf{30.26} & 14.87 & 106.85 & 69.14 & 44.28 & 40.48 \\
 & QoQ-Med-VL-32B & \srprA{147.64} & \srprA{79.15} & \srprA{23.26} & \srprA{73.99} & \srprA{28.29} & \srprA{32.86} & \srprA{0.0389} & \srprA{0.0798} & \srprA{68.40} & \srprA{50.30} & \srprA{32.77} & \srprA{\textbf{9.40}} & \srprA{113.35} & \srprA{76.65} & \srprA{\textbf{26.13}} & \srprA{\textbf{23.74}} \\
 & HuatuoGPT-Vision-7B & 133.65 & 87.19 & 31.71 & 137.68 & \srprD{59.00} & \srprD{35.00} & 0.1646 & 0.1575 & \srprA{105.26} & \srprA{94.10} & \srprA{32.83} & \srprA{9.88} & 173.20 & 137.44 & 51.38 & 48.50 \\
 & HuatuoGPT-Vision-34B & \srprA{213.38} & \srprA{133.68} & \srprB{31.46} & \srprA{137.80} & \srprA{48.59} & \srprA{43.57} & \srprA{\textbf{0.0221}} & \srprA{0.0725} & \srprB{120.63} & \srprB{51.46} & \srprB{34.20} & \srprB{28.56} & \srprA{140.96} & \srprA{90.56} & \srprA{69.26} & \srprA{66.81} \\
 & MedGemma-1.5-4B & 138.33 & 76.09 & 32.23 & 78.78 & 63.50 & 41.64 & \srprD{---} & \srprD{---} & \srprD{---} & \srprD{---} & \srprD{---} & \srprD{---} & \srprD{---} & \srprD{---} & \srprD{---} & \srprD{---} \\
 & MedGemma-27B & 147.37 & 90.30 & 31.71 & 92.73 & 70.56 & \textbf{18.69} & 0.1717 & 0.1474 & 78.94 & 94.69 & 71.48 & 26.35 & 162.19 & 104.24 & 59.45 & 62.41 \\
 & EchoVLM-v2-9B & \textbf{54.13} & \textbf{33.21} & 24.03 & \textbf{47.55} & 40.15 & 47.34 & 0.0996 & \textbf{0.0395} & \textbf{49.34} & \textbf{18.22} & 51.22 & 10.54 & \textbf{78.39} & \textbf{42.31} & 54.28 & 62.74 \\
 & \textit{GT mean} & \textit{256.07} & \textit{160.23} & \textit{18.86} & \textit{160.23} & \textit{52.12} & \textit{74.55} & \textit{0.9617} & \textit{1.0720} & \textit{160.23} & \textit{24.41} & \textit{74.00} & \textit{18.40} & \textit{246.23} & \textit{173.15} & \textit{59.85} & \textit{61.24} \\
\midrule
\multirow{8}{*}{BUSBRA}
 & QoQ-Med-VL-7B & 96.27 & 54.16 & 26.53 & 59.02 & \textbf{22.40} & 68.69 & 0.1087 & 0.1433 & 44.53 & 45.18 & 54.63 & 15.49 & 66.58 & 40.70 & 39.40 & 38.34 \\
 & QoQ-Med-VL-32B & \srprA{92.78} & \srprA{46.21} & \srprA{\textbf{17.33}} & \srprA{41.89} & \srprA{34.89} & \srprA{37.08} & \srprA{0.0589} & \srprA{0.1176} & \srprA{36.86} & \srprA{46.37} & \srprA{\textbf{35.44}} & \srprA{11.40} & \srprA{82.20} & \srprA{38.13} & \srprA{\textbf{29.10}} & \srprA{\textbf{29.13}} \\
 & HuatuoGPT-Vision-7B & \srprA{69.69} & \srprA{43.31} & \srprA{24.47} & \srprA{64.72} & \srprC{50.08} & \srprC{39.36} & \srprA{0.0723} & \srprA{0.1768} & \srprA{51.90} & \srprA{55.36} & \srprA{36.60} & \srprA{15.70} & \srprA{102.02} & \srprA{73.35} & \srprA{52.90} & \srprA{51.10} \\
 & HuatuoGPT-Vision-34B & \srprA{95.33} & \srprA{54.32} & \srprB{43.62} & \srprA{60.81} & \srprA{39.20} & \srprA{42.64} & \srprA{\textbf{0.0472}} & \srprA{0.1112} & \srprA{53.82} & \srprA{51.35} & \srprA{77.98} & \srprA{49.13} & \srprA{76.80} & \srprA{60.41} & \srprA{64.97} & \srprA{64.20} \\
 & MedGemma-1.5-4B & 89.19 & 55.22 & 49.89 & 87.54 & 51.03 & \textbf{34.05} & \srprD{---} & \srprD{---} & \srprD{---} & \srprD{---} & \srprD{---} & \srprD{---} & \srprD{---} & \srprD{---} & \srprD{---} & \srprD{---} \\
 & MedGemma-27B & 69.47 & 36.37 & 38.51 & \textbf{32.37} & 53.38 & 41.57 & 0.0955 & 0.1906 & \textbf{27.64} & 62.75 & 47.85 & 26.34 & 82.03 & 35.83 & 48.58 & 50.35 \\
 & EchoVLM-v2-9B & \textbf{30.00} & \textbf{18.64} & 26.58 & 34.91 & 47.22 & 37.70 & 0.0888 & \textbf{0.0427} & 33.52 & \textbf{30.15} & 36.42 & \textbf{10.31} & \textbf{52.48} & \textbf{32.89} & 44.15 & 53.83 \\
 & \textit{GT mean} & \textit{144.56} & \textit{84.51} & \textit{14.70} & \textit{84.51} & \textit{68.92} & \textit{102.48} & \textit{0.9325} & \textit{1.1084} & \textit{84.51} & \textit{57.47} & \textit{104.27} & \textit{18.36} & \textit{144.45} & \textit{93.15} & \textit{81.15} & \textit{81.99} \\
\midrule
\multirow{8}{*}{\begin{tabular}[c]{@{}l@{}}Open-Access\\Breast US\end{tabular}}
 & QoQ-Med-VL-7B & 189.87 & 108.96 & 25.93 & 130.35 & 27.14 & 48.32 & 0.0972 & 0.1182 & 95.80 & 40.35 & 53.75 & 14.89 & 104.69 & 73.29 & 35.04 & 29.25 \\
 & QoQ-Med-VL-32B & 191.78 & 106.46 & \textbf{23.77} & 101.84 & \textbf{27.05} & 30.80 & 0.0716 & 0.1296 & 94.04 & 31.13 & 30.23 & \textbf{9.98} & 166.96 & 99.15 & 32.41 & \textbf{28.90} \\
 & HuatuoGPT-Vision-7B & 118.81 & 85.52 & 27.41 & 124.62 & \srprC{52.77} & \srprC{19.95} & 0.0825 & 0.1695 & \srprA{79.49} & \srprA{72.72} & \srprA{\textbf{25.36}} & \srprA{14.89} & 122.87 & 110.25 & 38.46 & 33.76 \\
 & HuatuoGPT-Vision-34B & 211.19 & 126.69 & \srprA{37.26} & \srprA{120.32} & \srprA{43.65} & \srprA{21.57} & \textbf{0.0545} & 0.1168 & \srprA{76.36} & \srprA{58.03} & \srprA{55.05} & \srprA{52.01} & \srprA{104.12} & \srprA{87.82} & \srprA{52.72} & \srprA{41.05} \\
 & MedGemma-1.5-4B & 180.36 & 107.68 & 40.69 & 82.42 & 57.52 & \textbf{18.79} & \srprD{---} & \srprD{---} & \srprD{---} & \srprD{---} & \srprD{---} & \srprD{---} & \srprD{---} & \srprD{---} & \srprD{---} & \srprD{---} \\
 & MedGemma-27B & 188.92 & 113.46 & 31.08 & 108.46 & 66.60 & 36.51 & 0.0899 & 0.1957 & 92.66 & 78.32 & 41.68 & 19.38 & 201.48 & 127.25 & 43.31 & 39.04 \\
 & EchoVLM-v2-9B & \textbf{48.70} & \textbf{34.37} & 25.27 & \textbf{48.59} & 44.56 & 26.79 & 0.0999 & \textbf{0.0498} & \textbf{49.39} & \textbf{20.32} & 32.36 & 14.20 & \textbf{102.68} & \textbf{64.13} & \textbf{28.85} & 42.77 \\
 & \textit{GT mean} & \textit{300.40} & \textit{188.23} & \textit{23.63} & \textit{188.23} & \textit{57.52} & \textit{103.67} & \textit{0.9158} & \textit{1.1163} & \textit{188.23} & \textit{41.97} & \textit{105.47} & \textit{27.01} & \textit{288.81} & \textit{211.55} & \textit{80.90} & \textit{88.27} \\
\midrule
\multirow{8}{*}{BUSI-WHU}
 & QoQ-Med-VL-7B & \srprA{86.73} & \srprA{41.49} & \srprA{24.27} & \srprA{53.66} & \srprA{\textbf{24.95}} & \srprA{65.95} & \srprA{0.0920} & \srprA{0.1168} & \srprA{35.03} & \srprA{44.96} & \srprA{57.17} & \srprA{14.91} & \srprA{\textbf{65.76}} & \srprA{40.28} & \srprA{37.98} & \srprA{38.00} \\
 & QoQ-Med-VL-32B & \srprA{100.55} & \srprA{44.56} & \srprA{\textbf{23.66}} & \srprA{39.21} & \srprA{34.42} & \srprA{35.72} & \srprA{0.0800} & \srprA{0.1395} & \srprA{33.34} & \srprA{47.65} & \srprA{33.99} & \srprA{\textbf{9.93}} & \srprA{87.00} & \srprA{37.47} & \srprA{\textbf{31.21}} & \srprA{\textbf{34.51}} \\
 & HuatuoGPT-Vision-7B & \srprA{73.40} & \srprA{39.16} & \srprA{27.57} & 61.27 & \srprD{51.18} & \srprD{36.04} & \srprA{0.0721} & \srprA{0.1875} & \srprA{43.47} & \srprA{64.17} & \srprA{\textbf{30.93}} & \srprA{12.55} & \srprA{110.87} & \srprA{76.18} & \srprA{47.23} & \srprA{47.48} \\
 & HuatuoGPT-Vision-34B & \srprA{107.82} & \srprA{55.79} & \srprB{46.76} & \srprA{63.07} & \srprA{35.16} & \srprA{33.36} & \srprA{\textbf{0.0574}} & \srprA{0.1290} & \srprB{61.09} & \srprB{48.83} & \srprB{54.25} & \srprB{41.07} & \srprA{66.71} & \srprA{68.90} & \srprA{54.02} & \srprA{54.14} \\
 & MedGemma-1.5-4B & 95.30 & 51.14 & 51.19 & 89.54 & 46.22 & \textbf{29.21} & \srprD{---} & \srprD{---} & \srprD{---} & \srprD{---} & \srprD{---} & \srprD{---} & \srprD{---} & \srprD{---} & \srprD{---} & \srprD{---} \\
 & MedGemma-27B & 77.91 & 36.33 & 38.15 & 34.03 & 51.54 & 43.28 & 0.0890 & 0.2054 & \textbf{30.97} & 68.17 & 45.03 & 22.43 & 91.04 & \textbf{36.75} & 48.29 & 51.86 \\
 & EchoVLM-v2-9B & \textbf{33.69} & \textbf{19.97} & 28.08 & \textbf{31.69} & 46.13 & 32.56 & 0.0991 & \textbf{0.0482} & 31.30 & \textbf{31.01} & 34.92 & 12.11 & 67.13 & 37.53 & 39.26 & 52.32 \\
 & \textit{GT mean} & \textit{157.86} & \textit{84.98} & \textit{15.05} & \textit{84.98} & \textit{71.67} & \textit{104.87} & \textit{0.9095} & \textit{1.1249} & \textit{84.98} & \textit{51.89} & \textit{106.05} & \textit{22.28} & \textit{158.19} & \textit{94.03} & \textit{78.10} & \textit{77.73} \\
\midrule
\multirow{8}{*}{Breast-USG}
 & QoQ-Med-VL-7B & 140.57 & 80.79 & 23.56 & 84.68 & \textbf{20.32} & 42.70 & \srprA{0.0944} & \srprA{0.1059} & 56.57 & 50.80 & 35.33 & 16.82 & \textbf{72.06} & 47.07 & 38.72 & 36.55 \\
 & QoQ-Med-VL-32B & \srprA{124.83} & \srprA{65.13} & \srprA{23.46} & \srprA{59.40} & \srprA{32.04} & \srprA{39.94} & \srprA{0.0781} & \srprA{0.1715} & \srprA{53.89} & \srprA{53.51} & \srprA{40.92} & \srprA{\textbf{9.72}} & \srprA{100.15} & \srprA{58.99} & \srprA{\textbf{25.78}} & \srprA{\textbf{27.13}} \\
 & HuatuoGPT-Vision-7B & 112.91 & 74.42 & \srprA{29.25} & 77.68 & \srprC{59.87} & \srprC{27.16} & \textbf{0.0711} & 0.1922 & \srprA{50.52} & \srprA{75.42} & \srprA{\textbf{26.96}} & \srprA{11.24} & 146.64 & 88.89 & 50.98 & 49.34 \\
 & HuatuoGPT-Vision-34B & \srprA{149.32} & \srprA{88.99} & \srprB{39.35} & \srprA{93.06} & \srprA{41.08} & \srprA{39.98} & \srprA{0.0715} & \srprA{0.1776} & \srprB{71.12} & \srprB{62.01} & \srprB{51.19} & \srprB{47.22} & \srprA{79.70} & \srprA{64.92} & \srprA{64.76} & \srprA{61.54} \\
 & MedGemma-1.5-4B & 111.06 & 58.88 & 40.95 & 74.44 & 53.10 & 30.71 & \srprD{---} & \srprD{---} & \srprD{---} & \srprD{---} & \srprD{---} & \srprD{---} & \srprD{---} & \srprD{---} & \srprD{---} & \srprD{---} \\
 & MedGemma-27B & 105.09 & 58.77 & 35.72 & 57.20 & 60.14 & \textbf{23.12} & 0.0799 & 0.2330 & 46.06 & 77.87 & 62.22 & 24.55 & 119.63 & 60.36 & 55.26 & 58.20 \\
 & EchoVLM-v2-9B & \textbf{41.35} & \textbf{22.54} & \textbf{22.85} & \textbf{35.20} & 48.99 & 41.03 & 0.0785 & \textbf{0.0706} & \textbf{35.68} & \textbf{30.72} & 42.38 & 13.28 & 77.18 & \textbf{30.62} & 46.33 & 57.46 \\
 & \textit{GT mean} & \textit{202.50} & \textit{120.14} & \textit{21.91} & \textit{120.14} & \textit{62.30} & \textit{84.64} & \textit{0.9091} & \textit{1.1599} & \textit{120.14} & \textit{41.97} & \textit{83.08} & \textit{20.85} & \textit{197.36} & \textit{136.87} & \textit{63.15} & \textit{65.19} \\
\bottomrule
\end{tabular}}
\end{table*}

\providecommand{\srprA}[1]{\textcolor[rgb]{0,0.447,0.698}{#1}}%
\providecommand{\srprB}[1]{\textcolor[rgb]{0,0.478,0.333}{#1}}%
\providecommand{\srprC}[1]{\textcolor[rgb]{0.702,0.349,0}{#1}}%
\providecommand{\srprD}[1]{\textcolor[rgb]{0.784,0.063,0.180}{#1}}%
\begin{table*}[tp]
\centering
\caption{\textbf{Medical VLMs, Image + Mask, non-breast datasets.} MAE ($\downarrow$) of medical VLMs on \textbf{Image + Mask} radiomic-style quantification, non-breast datasets. Notation and protocol as in Table~\ref{tab:medvlm_mask_measurements}: \textbf{bold} marks the lowest MAE per dataset and measurement among entries with a parse rate of at least 50\%, text color gives the parse rate (\% of samples with a numeric answer; black 100\%, \protect\srprA{blue} $\geq$75\%, \protect\srprB{green} $\geq$50\%, \protect\srprC{orange} $\geq$25\%, \protect\srprD{red} $<$25\%), and \protect\srprD{---} means no numeric answer. \textit{GT mean}: average ground-truth value of the measurement in that dataset (same units), shown for scale.}
\label{tab:medvlm_mask_measurements_other}
\scriptsize
\setlength{\tabcolsep}{2pt}
\renewcommand{\arraystretch}{0.95}
\resizebox{\ifdim\width>\textwidth\textwidth\else\width\fi}{!}{%
\begin{tabular}{@{}ll@{\hspace{\dimexpr2\tabcolsep+4pt\relax}}rr@{\hspace{\dimexpr2\tabcolsep+4pt\relax}}r@{\hspace{\dimexpr2\tabcolsep+4pt\relax}}rrr@{\hspace{\dimexpr2\tabcolsep+4pt\relax}}rr@{\hspace{\dimexpr2\tabcolsep+4pt\relax}}rrrr@{\hspace{\dimexpr2\tabcolsep+4pt\relax}}rrrr@{}}
\toprule
 &  & \multicolumn{2}{c}{\textbf{Shape}} & \multicolumn{1}{c}{\textbf{Orient.}} & \multicolumn{3}{c}{\textbf{Margin}} & \multicolumn{2}{c}{\textbf{Border}} & \multicolumn{4}{c}{\textbf{Echo pattern}} & \multicolumn{4}{c}{\textbf{Posterior feature}} \\
\cmidrule(lr){3-4} \cmidrule(lr){5-5} \cmidrule(lr){6-8} \cmidrule(lr){9-10} \cmidrule(lr){11-14} \cmidrule(lr){15-18}
\textbf{Dataset} & \textbf{Model} & \multicolumn{1}{c}{\begin{tabular}[b]{@{}c@{}}Long\\axis\end{tabular}} & \multicolumn{1}{c}{\begin{tabular}[b]{@{}c@{}}Short\\axis\end{tabular}} & \multicolumn{1}{c}{$\theta$} & \multicolumn{1}{c}{\begin{tabular}[b]{@{}c@{}}Short\\axis\end{tabular}} & \multicolumn{1}{c}{\begin{tabular}[b]{@{}c@{}}Inner\\med.\end{tabular}} & \multicolumn{1}{c}{\begin{tabular}[b]{@{}c@{}}Outer\\med.\end{tabular}} & \multicolumn{1}{c}{\begin{tabular}[b]{@{}c@{}}Sol.\\proxy\end{tabular}} & \multicolumn{1}{c}{\begin{tabular}[b]{@{}c@{}}Perim./\\hull\end{tabular}} & \multicolumn{1}{c}{\begin{tabular}[b]{@{}c@{}}Short\\axis\end{tabular}} & \multicolumn{1}{c}{\begin{tabular}[b]{@{}c@{}}Core\\med.\end{tabular}} & \multicolumn{1}{c}{\begin{tabular}[b]{@{}c@{}}Ref.\\med.\end{tabular}} & \multicolumn{1}{c}{IQR} & \multicolumn{1}{c}{\begin{tabular}[b]{@{}c@{}}BBox\\W\end{tabular}} & \multicolumn{1}{c}{\begin{tabular}[b]{@{}c@{}}BBox\\H\end{tabular}} & \multicolumn{1}{c}{\begin{tabular}[b]{@{}c@{}}Post.\\med.\end{tabular}} & \multicolumn{1}{c}{\begin{tabular}[b]{@{}c@{}}Ref.\\med.\end{tabular}} \\
 &  & \multicolumn{1}{c}{\textit{px}} & \multicolumn{1}{c}{\textit{px}} & \multicolumn{1}{c}{\textit{deg}} & \multicolumn{1}{c}{\textit{px}} & \multicolumn{1}{c}{\textit{GL}} & \multicolumn{1}{c}{\textit{GL}} & \multicolumn{1}{c}{\textit{ratio}} & \multicolumn{1}{c}{\textit{ratio}} & \multicolumn{1}{c}{\textit{px}} & \multicolumn{1}{c}{\textit{GL}} & \multicolumn{1}{c}{\textit{GL}} & \multicolumn{1}{c}{\textit{GL}} & \multicolumn{1}{c}{\textit{px}} & \multicolumn{1}{c}{\textit{px}} & \multicolumn{1}{c}{\textit{GL}} & \multicolumn{1}{c}{\textit{GL}} \\
\midrule
\multirow{8}{*}{TN3K}
 & QoQ-Med-VL-7B & 102.22 & 65.18 & 25.97 & 79.88 & \textbf{26.43} & 53.54 & 0.1413 & 0.1401 & 60.98 & \textbf{42.22} & 43.51 & 15.23 & \textbf{72.44} & \textbf{50.05} & 47.50 & 58.76 \\
 & QoQ-Med-VL-32B & \srprA{114.27} & \srprA{66.95} & \srprA{\textbf{20.19}} & \srprA{62.39} & \srprA{40.25} & \srprA{42.87} & \srprA{\textbf{0.0361}} & \srprA{0.0667} & \srprA{59.05} & \srprA{53.01} & \srprA{42.51} & \srprA{\textbf{12.52}} & \srprA{92.27} & \srprA{58.29} & \srprA{\textbf{33.04}} & \srprA{\textbf{39.78}} \\
 & HuatuoGPT-Vision-7B & \srprA{73.23} & \srprA{52.88} & \srprA{28.56} & 75.34 & \srprA{47.41} & \srprA{\textbf{32.36}} & \srprA{0.1098} & \srprA{0.1210} & \srprA{72.84} & \srprA{58.31} & \srprA{\textbf{37.00}} & \srprA{23.02} & 122.78 & 115.71 & 64.55 & 78.79 \\
 & HuatuoGPT-Vision-34B & \srprA{120.72} & \srprA{75.70} & \srprB{45.47} & \srprA{83.29} & \srprA{38.75} & \srprA{45.54} & \srprA{0.0573} & \srprA{0.0687} & \srprB{81.68} & \srprB{56.24} & \srprB{46.38} & \srprB{46.47} & \srprA{75.87} & \srprA{100.42} & \srprA{70.02} & \srprA{83.07} \\
 & MedGemma-1.5-4B & 107.71 & 67.79 & 50.93 & \srprA{82.85} & \srprA{48.95} & \srprA{33.52} & \srprD{---} & \srprD{---} & \srprD{83.07} & \srprD{77.14} & \srprD{38.71} & \srprD{24.43} & \srprD{---} & \srprD{---} & \srprD{---} & \srprD{---} \\
 & MedGemma-27B & 101.97 & 63.30 & 46.83 & 56.32 & 53.19 & 32.70 & \srprA{0.1098} & \srprA{0.1371} & 58.39 & 62.64 & 58.70 & 19.13 & 99.80 & 56.00 & 55.39 & 73.91 \\
 & EchoVLM-v2-9B & \textbf{39.24} & \textbf{25.94} & 28.17 & \textbf{39.51} & 57.48 & 45.24 & 0.1040 & \textbf{0.0369} & \textbf{41.83} & 44.50 & 47.74 & 18.16 & 92.26 & 55.58 & 51.14 & 81.84 \\
 & \textit{GT mean} & \textit{183.14} & \textit{118.48} & \textit{18.27} & \textit{118.48} & \textit{69.02} & \textit{87.39} & \textit{0.9702} & \textit{1.0587} & \textit{118.48} & \textit{56.71} & \textit{87.13} & \textit{29.15} & \textit{176.00} & \textit{124.95} & \textit{61.40} & \textit{43.36} \\
\midrule
\multirow{8}{*}{PU2756}
 & QoQ-Med-VL-7B & 127.63 & 91.81 & 25.63 & 91.79 & \textbf{24.22} & 52.67 & 0.1249 & 0.1742 & 65.81 & \textbf{46.46} & 40.40 & 13.37 & 73.63 & 54.58 & 50.70 & 85.15 \\
 & QoQ-Med-VL-32B & \srprA{72.14} & \srprA{50.43} & \srprA{31.52} & \srprA{60.16} & \srprA{49.23} & \srprA{\textbf{31.77}} & \srprA{\textbf{0.0509}} & \srprA{0.0735} & \srprA{\textbf{57.78}} & \srprA{79.31} & \srprA{\textbf{32.44}} & \srprA{\textbf{12.86}} & \srprA{66.88} & \srprA{53.70} & \srprA{\textbf{42.86}} & \srprA{\textbf{66.56}} \\
 & HuatuoGPT-Vision-7B & 118.41 & 88.97 & 31.19 & 86.25 & \srprD{55.34} & \srprD{45.87} & 0.1053 & 0.0953 & \srprA{265.49} & \srprA{54.41} & \srprA{45.35} & \srprA{20.84} & \srprA{369.70} & \srprA{357.98} & \srprA{6219.29} & \srprA{6260.43} \\
 & HuatuoGPT-Vision-34B & \srprA{135.43} & \srprA{95.76} & \srprC{37.85} & \srprB{93.53} & \srprB{40.59} & \srprB{63.26} & \srprA{0.0514} & \srprA{0.0731} & \srprB{87.26} & \srprB{54.51} & \srprB{75.28} & \srprB{42.71} & \srprA{114.91} & \srprA{102.78} & \srprA{71.70} & \srprA{83.68} \\
 & MedGemma-1.5-4B & 122.58 & 81.08 & 37.41 & 135.31 & 45.17 & 34.91 & \srprD{---} & \srprD{---} & \srprD{80.50} & \srprD{132.50} & \srprD{64.50} & \srprD{22.50} & \srprD{---} & \srprD{---} & \srprD{---} & \srprD{---} \\
 & MedGemma-27B & 103.06 & 73.64 & 30.22 & 65.35 & 48.67 & 36.97 & 0.1638 & 0.1662 & 68.84 & 64.84 & 63.96 & 14.85 & 100.95 & 75.85 & 60.75 & 109.52 \\
 & EchoVLM-v2-9B & \textbf{54.94} & \textbf{35.75} & \textbf{23.64} & \textbf{55.73} & 60.14 & 41.80 & 0.0811 & \textbf{0.0500} & 64.74 & 76.38 & 51.68 & 28.23 & \textbf{60.28} & \textbf{45.31} & 66.80 & 115.89 \\
 & \textit{GT mean} & \textit{199.32} & \textit{134.88} & \textit{31.38} & \textit{134.88} & \textit{74.66} & \textit{92.28} & \textit{0.9491} & \textit{1.0713} & \textit{134.88} & \textit{55.53} & \textit{84.54} & \textit{34.26} & \textit{186.96} & \textit{155.49} & \textit{65.38} & \textit{14.70} \\
\midrule
\multirow{8}{*}{STN-V1}
 & QoQ-Med-VL-7B & 84.58 & 56.34 & \textbf{22.12} & 60.58 & \textbf{26.99} & 38.03 & \srprA{0.1207} & \srprA{0.1386} & 46.29 & \textbf{41.98} & 39.28 & 13.74 & 92.05 & 58.95 & 48.73 & 53.77 \\
 & QoQ-Med-VL-32B & \srprA{65.97} & \srprA{41.51} & \srprA{22.65} & \srprA{42.11} & \srprA{36.32} & \srprA{29.60} & \srprA{\textbf{0.0750}} & \srprA{0.1761} & \srprA{44.61} & \srprA{55.85} & \srprA{\textbf{28.58}} & \srprA{\textbf{12.22}} & \srprA{83.95} & \srprA{50.31} & \srprA{\textbf{33.40}} & \srprA{\textbf{32.47}} \\
 & HuatuoGPT-Vision-7B & \srprA{101.66} & \srprA{63.67} & \srprA{31.34} & 67.86 & \srprA{39.59} & \srprA{\textbf{28.93}} & \srprA{0.0984} & \srprA{0.2219} & \srprA{64.34} & \srprA{54.55} & \srprA{38.48} & \srprA{16.27} & 231.95 & 157.28 & 60.22 & 65.40 \\
 & HuatuoGPT-Vision-34B & \srprA{109.08} & \srprA{74.29} & \srprC{40.28} & \srprB{86.72} & \srprB{32.71} & \srprB{44.22} & \srprA{0.0922} & \srprA{0.1928} & \srprC{80.13} & \srprC{50.93} & \srprC{39.68} & \srprC{42.86} & \srprB{92.15} & \srprB{91.26} & \srprB{75.96} & \srprB{82.43} \\
 & MedGemma-1.5-4B & 85.17 & 59.75 & 40.55 & 82.55 & 39.56 & 29.87 & \srprD{---} & \srprD{---} & \srprD{35.00} & \srprD{34.00} & \srprD{3.00} & \srprD{19.00} & \srprD{---} & \srprD{---} & \srprD{---} & \srprD{---} \\
 & MedGemma-27B & 64.82 & 41.95 & 43.52 & 45.60 & 43.95 & 29.70 & 0.1054 & 0.2339 & 47.95 & 58.88 & 56.67 & 21.92 & \textbf{60.73} & 43.63 & 53.32 & 63.04 \\
 & EchoVLM-v2-9B & \textbf{36.00} & \textbf{24.00} & 24.95 & \textbf{31.23} & 54.85 & 45.38 & 0.0762 & \textbf{0.1262} & \textbf{41.04} & 53.23 & 51.58 & 16.87 & 73.33 & \textbf{38.19} & 43.42 & 70.98 \\
 & \textit{GT mean} & \textit{143.77} & \textit{95.73} & \textit{21.62} & \textit{95.73} & \textit{79.90} & \textit{87.90} & \textit{0.9234} & \textit{1.1688} & \textit{95.73} & \textit{62.38} & \textit{87.43} & \textit{23.97} & \textit{137.69} & \textit{104.23} & \textit{61.30} & \textit{53.35} \\
\midrule
\multirow{8}{*}{PKTN1}
 & QoQ-Med-VL-7B & 98.27 & 63.63 & 30.91 & 74.97 & \textbf{18.76} & 35.96 & 0.0986 & 0.1369 & 61.88 & \textbf{43.34} & 36.15 & 12.84 & 95.98 & 53.63 & 60.52 & 65.66 \\
 & QoQ-Med-VL-32B & \srprA{74.32} & \srprA{49.44} & \srprA{29.89} & \srprA{47.94} & \srprA{34.24} & \srprA{26.73} & \srprA{0.0750} & \srprA{0.1375} & \srprA{\textbf{48.72}} & \srprA{57.61} & \srprA{\textbf{31.63}} & \srprA{\textbf{10.68}} & \srprA{102.78} & \srprA{65.69} & \srprA{\textbf{39.22}} & \srprA{\textbf{44.29}} \\
 & HuatuoGPT-Vision-7B & 175.07 & 128.24 & 30.59 & 88.71 & \srprA{50.73} & \srprA{32.26} & 0.0655 & 0.1657 & \srprA{82.61} & \srprA{61.47} & \srprA{34.01} & \srprA{15.82} & 309.24 & 222.40 & \srprA{77.62} & \srprA{86.76} \\
 & HuatuoGPT-Vision-34B & \srprA{114.90} & \srprA{76.72} & \srprB{32.53} & \srprB{98.09} & \srprB{41.14} & \srprB{51.90} & \srprA{\textbf{0.0649}} & \srprA{0.1354} & \srprB{86.69} & \srprB{50.64} & \srprB{42.11} & \srprB{30.96} & \srprA{120.28} & \srprA{97.39} & \srprA{73.59} & \srprA{78.49} \\
 & MedGemma-1.5-4B & 95.75 & 61.26 & 33.50 & 81.46 & 52.19 & 32.19 & \srprD{---} & \srprD{---} & \srprD{81.81} & \srprD{71.53} & \srprD{43.13} & \srprD{26.00} & \srprD{---} & \srprD{---} & \srprD{---} & \srprD{---} \\
 & MedGemma-27B & 80.79 & 47.83 & 40.17 & 48.97 & 58.22 & \textbf{24.13} & 0.0703 & 0.2054 & 57.34 & 63.60 & 59.14 & 18.49 & 77.92 & 50.55 & 64.51 & 77.90 \\
 & EchoVLM-v2-9B & \textbf{52.48} & \textbf{30.88} & \textbf{26.27} & \textbf{42.46} & 64.13 & 49.68 & 0.0663 & \textbf{0.0631} & 49.87 & 51.68 & 50.75 & 16.73 & \textbf{69.09} & \textbf{39.52} & 76.44 & 94.06 \\
 & \textit{GT mean} & \textit{166.15} & \textit{108.02} & \textit{31.82} & \textit{108.02} & \textit{62.18} & \textit{79.81} & \textit{0.9144} & \textit{1.1259} & \textit{108.02} & \textit{53.74} & \textit{79.86} & \textit{26.91} & \textit{158.62} & \textit{125.36} & \textit{48.67} & \textit{38.28} \\
\midrule
\multirow{8}{*}{LymphUS}
 & QoQ-Med-VL-7B & 113.97 & 42.33 & 24.24 & 63.84 & \textbf{22.47} & 71.42 & 0.1428 & 0.1266 & \textbf{44.02} & 38.66 & 65.10 & 15.60 & \textbf{69.32} & 51.61 & \textbf{28.33} & 37.17 \\
 & QoQ-Med-VL-32B & 147.16 & 57.12 & 15.29 & 51.92 & 31.96 & 29.14 & \textbf{0.0290} & 0.0588 & 50.47 & \textbf{37.72} & 29.77 & \textbf{10.17} & 125.02 & \textbf{51.41} & 30.10 & \textbf{31.83} \\
 & HuatuoGPT-Vision-7B & 71.65 & 43.73 & 29.99 & 75.81 & \srprB{48.45} & \srprB{22.94} & 0.1080 & 0.1101 & \srprA{67.65} & \srprA{48.99} & \srprA{\textbf{27.32}} & \srprA{16.46} & 99.99 & 127.40 & 37.61 & 52.10 \\
 & HuatuoGPT-Vision-34B & \srprA{160.13} & \srprA{74.04} & \srprA{51.09} & \srprA{77.55} & \srprA{35.08} & \srprA{\textbf{18.99}} & 0.0707 & 0.0677 & \srprB{72.64} & \srprB{47.45} & \srprB{48.70} & \srprB{48.73} & \srprA{80.48} & \srprA{77.95} & \srprA{43.33} & \srprA{58.37} \\
 & MedGemma-1.5-4B & 139.03 & 77.15 & 54.28 & 88.90 & 46.23 & 20.98 & \srprD{---} & \srprD{---} & \srprD{---} & \srprD{---} & \srprD{---} & \srprD{---} & \srprD{---} & \srprD{---} & \srprD{---} & \srprD{---} \\
 & MedGemma-27B & 133.06 & 53.93 & 42.41 & 45.90 & 52.24 & 50.46 & 0.1664 & 0.1491 & 46.87 & 58.62 & 32.63 & 20.08 & 147.93 & 58.07 & 32.39 & 51.28 \\
 & EchoVLM-v2-9B & \textbf{34.19} & \textbf{23.03} & \textbf{14.41} & \textbf{41.20} & 54.87 & 21.83 & 0.0638 & \textbf{0.0496} & 44.74 & 39.41 & 35.76 & 16.29 & 111.41 & 54.01 & 37.95 & 59.95 \\
 & \textit{GT mean} & \textit{230.18} & \textit{113.69} & \textit{13.31} & \textit{113.69} & \textit{69.15} & \textit{114.83} & \textit{0.9717} & \textit{1.0554} & \textit{113.69} & \textit{61.71} & \textit{115.88} & \textit{27.07} & \textit{219.67} & \textit{124.39} & \textit{89.85} & \textit{68.56} \\
\midrule
\multirow{8}{*}{MMOTU}
 & QoQ-Med-VL-7B & 231.23 & 162.47 & 25.94 & 171.13 & \textbf{24.11} & 56.44 & 0.1315 & 0.1591 & 147.61 & 43.54 & 51.44 & 18.04 & 129.22 & 114.03 & \textbf{40.19} & 67.78 \\
 & QoQ-Med-VL-32B & \srprA{120.02} & \srprA{71.19} & \srprA{24.03} & \srprA{\textbf{63.77}} & \srprA{38.82} & \srprA{34.57} & \srprA{\textbf{0.0346}} & \srprA{0.0718} & \textbf{63.00} & 57.37 & \textbf{26.27} & \textbf{15.73} & \textbf{89.34} & 78.38 & 40.46 & \textbf{45.53} \\
 & HuatuoGPT-Vision-7B & 160.86 & 137.59 & 26.80 & 148.46 & \srprC{48.73} & \srprC{36.50} & 0.1096 & 0.1249 & \srprA{124.71} & \srprA{58.87} & \srprA{34.52} & \srprA{22.40} & 268.74 & \srprA{136.04} & \srprA{55.13} & \srprA{89.53} \\
 & HuatuoGPT-Vision-34B & \srprA{195.59} & \srprA{138.12} & \srprA{38.36} & \srprA{147.34} & \srprA{41.05} & \srprA{42.95} & \srprA{0.0741} & \srprA{0.0897} & \srprA{160.27} & \srprA{50.91} & \srprA{55.13} & \srprA{44.96} & \srprA{157.71} & \srprA{136.82} & \srprA{72.74} & \srprA{102.52} \\
 & MedGemma-1.5-4B & 202.45 & 139.27 & 36.49 & 106.62 & 53.63 & \textbf{27.80} & \srprD{---} & \srprD{---} & \srprD{---} & \srprD{---} & \srprD{---} & \srprD{---} & \srprD{---} & \srprD{---} & \srprD{---} & \srprD{---} \\
 & MedGemma-27B & 167.38 & 119.74 & 33.73 & 111.96 & 55.44 & 45.68 & \srprA{0.1507} & \srprA{0.1620} & 106.90 & 63.09 & 52.50 & 21.41 & 152.64 & 108.70 & 44.27 & 80.84 \\
 & EchoVLM-v2-9B & \textbf{62.41} & \textbf{44.32} & \textbf{22.12} & 73.87 & 50.23 & 34.02 & 0.1029 & \textbf{0.0303} & 69.01 & \textbf{38.36} & 37.83 & 21.48 & 138.25 & \textbf{71.83} & 51.36 & 94.05 \\
 & \textit{GT mean} & \textit{306.74} & \textit{215.10} & \textit{26.26} & \textit{215.10} & \textit{65.02} & \textit{100.89} & \textit{0.9642} & \textit{1.0684} & \textit{215.10} & \textit{55.37} & \textit{97.21} & \textit{31.80} & \textit{290.26} & \textit{240.33} & \textit{78.90} & \textit{33.46} \\
\midrule
\multirow{8}{*}{\begin{tabular}[c]{@{}l@{}}Annotated\\Ultrasound\\Liver\end{tabular}}
 & QoQ-Med-VL-7B & 85.53 & 68.19 & 25.55 & 67.26 & \textbf{29.32} & 45.69 & \srprA{0.1422} & \srprA{0.1885} & 60.16 & \textbf{27.47} & 44.06 & 10.65 & 235.12 & 149.80 & 52.12 & 72.05 \\
 & QoQ-Med-VL-32B & \srprA{90.94} & \srprA{73.15} & \srprA{29.20} & \srprA{90.94} & \srprA{52.34} & \srprA{42.56} & \srprA{\textbf{0.0272}} & \srprA{\textbf{0.0594}} & \srprA{88.79} & \srprA{55.11} & \srprA{\textbf{38.85}} & \srprA{12.06} & \srprA{164.98} & \srprA{111.20} & \srprA{\textbf{39.21}} & \srprA{\textbf{48.44}} \\
 & HuatuoGPT-Vision-7B & 211.34 & 155.02 & 27.66 & 83.46 & \srprC{57.25} & \srprC{36.86} & 0.0523 & 0.0840 & \srprA{108.18} & \srprA{57.22} & \srprA{40.56} & \srprA{\textbf{9.33}} & 521.28 & 129.87 & 55.07 & 77.37 \\
 & HuatuoGPT-Vision-34B & \srprA{163.55} & \srprA{118.06} & \srprC{34.55} & \srprB{109.30} & \srprB{43.44} & \srprB{51.82} & \srprA{0.0340} & \srprA{0.0673} & \srprB{85.80} & \srprB{39.41} & \srprB{48.69} & \srprB{25.63} & \srprB{201.51} & \srprB{174.94} & \srprB{70.67} & \srprB{82.09} \\
 & MedGemma-1.5-4B & 100.16 & 78.04 & 28.85 & 96.19 & 47.15 & 44.74 & \srprD{---} & \srprD{---} & \srprD{17.00} & \srprD{61.00} & \srprD{79.00} & \srprD{4.00} & \srprD{---} & \srprD{---} & \srprD{---} & \srprD{---} \\
 & MedGemma-27B & 83.48 & 61.36 & 26.71 & 66.95 & 49.57 & \textbf{29.69} & 0.1430 & 0.1376 & 62.55 & 47.38 & 69.36 & 19.71 & 73.29 & 63.44 & 44.45 & 67.69 \\
 & EchoVLM-v2-9B & \textbf{50.99} & \textbf{38.42} & \textbf{22.83} & \textbf{35.34} & 62.35 & 55.12 & 0.0743 & 0.0613 & \textbf{44.71} & 63.71 & 56.28 & 15.08 & \textbf{53.96} & \textbf{35.88} & 56.34 & 85.90 \\
 & \textit{GT mean} & \textit{181.63} & \textit{136.30} & \textit{30.15} & \textit{136.30} & \textit{73.53} & \textit{79.22} & \textit{0.9724} & \textit{1.0570} & \textit{136.30} & \textit{72.83} & \textit{78.66} & \textit{24.70} & \textit{173.30} & \textit{152.59} & \textit{79.21} & \textit{51.11} \\
\midrule
\multirow{8}{*}{TNUI-2021}
 & QoQ-Med-VL-7B & 74.84 & 55.88 & 32.33 & 65.97 & 35.70 & 82.82 & 0.1203 & 0.1772 & 48.64 & \textbf{30.45} & 83.29 & 24.55 & 99.50 & 90.75 & 52.18 & 50.83 \\
 & QoQ-Med-VL-32B & \srprA{89.77} & \srprA{60.58} & \srprB{29.01} & \srprA{53.32} & \srprA{31.84} & \srprA{27.21} & \srprB{0.0488} & \srprB{0.0721} & \srprA{51.71} & \srprA{39.73} & \srprA{26.61} & \srprA{21.58} & \srprA{94.61} & \srprA{63.98} & \srprA{50.41} & \srprA{\textbf{47.68}} \\
 & HuatuoGPT-Vision-7B & 203.35 & 91.31 & 27.76 & 85.75 & \srprA{25.14} & \srprA{26.36} & 0.0419 & 0.0872 & \srprA{86.66} & \srprA{32.89} & \srprA{24.42} & \srprA{24.90} & 125.72 & 111.03 & 58.94 & 59.06 \\
 & HuatuoGPT-Vision-34B & \srprA{120.29} & \srprA{86.07} & \srprA{32.43} & \srprA{99.25} & \srprA{\textbf{20.69}} & \srprA{18.69} & \srprA{\textbf{0.0414}} & \srprA{0.0694} & \srprB{76.82} & \srprB{31.84} & \srprB{33.85} & \srprB{16.51} & \srprA{78.38} & \srprA{71.95} & \srprA{64.08} & \srprA{66.81} \\
 & MedGemma-1.5-4B & 100.91 & 73.92 & 27.88 & 86.09 & 25.98 & 27.20 & \srprD{---} & \srprD{---} & \srprD{63.00} & \srprD{9.00} & \srprD{43.00} & \srprD{7.00} & \srprD{---} & \srprD{---} & \srprD{---} & \srprD{---} \\
 & MedGemma-27B & 73.66 & 48.93 & 33.63 & 48.85 & 29.42 & 63.88 & 0.0747 & 0.1477 & 52.05 & 44.63 & \textbf{20.42} & \textbf{13.67} & 73.60 & 52.07 & 56.85 & 60.69 \\
 & EchoVLM-v2-9B & \textbf{42.21} & \textbf{30.99} & \textbf{25.69} & \textbf{30.24} & 35.63 & \textbf{17.95} & 0.0594 & \textbf{0.0310} & \textbf{45.54} & 41.29 & 22.05 & 33.88 & \textbf{71.37} & \textbf{44.24} & \textbf{47.97} & 64.03 \\
 & \textit{GT mean} & \textit{170.12} & \textit{118.32} & \textit{38.50} & \textit{118.32} & \textit{93.78} & \textit{124.81} & \textit{0.9486} & \textit{1.0690} & \textit{118.32} & \textit{77.99} & \textit{131.04} & \textit{49.81} & \textit{159.01} & \textit{137.37} & \textit{71.36} & \textit{66.05} \\
\bottomrule
\end{tabular}}
\end{table*}

\providecommand{\srprA}[1]{\textcolor[rgb]{0,0.447,0.698}{#1}}%
\providecommand{\srprB}[1]{\textcolor[rgb]{0,0.478,0.333}{#1}}%
\providecommand{\srprC}[1]{\textcolor[rgb]{0.702,0.349,0}{#1}}%
\providecommand{\srprD}[1]{\textcolor[rgb]{0.784,0.063,0.180}{#1}}%
\begin{table*}[t]
\centering
\caption{\textbf{General-purpose VLMs, Image + Mask, breast datasets.} Quantitative evaluation of general-purpose VLMs on \textbf{Image + Mask} radiomic-style quantification, breast datasets (non-breast datasets: Table~\ref{tab:general_vlm_mask_measurements_other}).
All values are mean absolute error (MAE; $\downarrow$).
Lengths are measured in pixels, orientation in degrees, grayscale intensities
on the 0--255 scale, and border descriptors are dimensionless.
Length errors are reported in original-image pixels; MAE is computed over samples with a numeric answer, and text color gives the parse rate (\% of samples with a numeric answer; black 100\%, \protect\srprA{blue} $\geq$75\%, \protect\srprB{green} $\geq$50\%, \protect\srprC{orange} $\geq$25\%, \protect\srprD{red} $<$25\%). \textbf{Bold}: lowest MAE for each dataset and measurement among models with at least 50\% numeric parse rate. \textit{GT mean}: average ground-truth value of the measurement in that dataset (same units), shown for scale.}
\label{tab:general_vlm_mask_measurements}
\scriptsize
\setlength{\tabcolsep}{2.0pt}
\renewcommand{\arraystretch}{0.85}

\resizebox{0.92\textwidth}{!}{
\begin{tabular}{ll
cc
c
ccc
cc
cccc
cccc}
\toprule

& &
\multicolumn{2}{c}{\textbf{Shape}} &
\multicolumn{1}{c}{\textbf{Orient.}} &
\multicolumn{3}{c}{\textbf{Margin}} &
\multicolumn{2}{c}{\textbf{Border}} &
\multicolumn{4}{c}{\textbf{Echo Pattern}} &
\multicolumn{4}{c}{\textbf{Posterior Feature}}
\\

\cmidrule(lr){3-4}
\cmidrule(lr){5-5}
\cmidrule(lr){6-8}
\cmidrule(lr){9-10}
\cmidrule(lr){11-14}
\cmidrule(lr){15-18}

\textbf{Dataset} &
\textbf{Model} &

\shortstack{\textbf{Long}\\\textbf{Axis}} &
\shortstack{\textbf{Short}\\\textbf{Axis}} &

$\theta$ &

\shortstack{\textbf{Short}\\\textbf{Axis}} &
\shortstack{\textbf{Inner}\\\textbf{Med.}} &
\shortstack{\textbf{Outer}\\\textbf{Med.}} &

\shortstack{\textbf{Sol.}\\\textbf{Proxy}} &
\shortstack{\textbf{Perim./}\\\textbf{Hull}} &

\shortstack{\textbf{Short}\\\textbf{Axis}} &
\shortstack{\textbf{Core}\\\textbf{Med.}} &
\shortstack{\textbf{Ref.}\\\textbf{Med.}} &
\textbf{IQR} &

\shortstack{\textbf{BBox}\\\textbf{W}} &
\shortstack{\textbf{BBox}\\\textbf{H}} &
\shortstack{\textbf{Post.}\\\textbf{Med.}} &
\shortstack{\textbf{Ref.}\\\textbf{Med.}}
\\
\midrule
\multirow{9}{*}{BUS-COT} & Qwen3-VL-235B-A22B & 40.13 & 19.30 & \srprA{16.76} & 35.24 & 27.55 & 33.37 & 0.0628 & 0.0644 & \srprA{26.08} & \srprA{38.06} & \srprA{38.07} & \srprA{13.85} & 44.84 & 25.54 & 50.12 & 55.53 \\
 & Qwen3.8-27B & 59.48 & 32.58 & 11.14 & 32.26 & 20.12 & 20.84 & 0.0194 & 0.0942 & 35.27 & 14.87 & 21.64 & \srprA{\textbf{8.74}} & 29.69 & 20.76 & 26.13 & 33.57 \\
 & Qwen3.5-9B & 41.74 & 21.73 & 24.66 & 19.54 & 25.07 & 25.37 & 0.0958 & 0.0500 & 19.45 & 14.99 & 30.20 & 9.31 & 27.05 & 18.80 & 49.31 & 63.39 \\
 & GPT-6-Sol & \textbf{4.31} & \textbf{3.09} & \textbf{3.45} & \textbf{3.74} & \textbf{11.69} & \textbf{16.57} & 0.0168 & \textbf{0.0360} & \textbf{3.72} & \textbf{10.89} & \textbf{15.84} & 8.85 & \textbf{0.68} & \textbf{0.71} & \textbf{12.95} & \textbf{12.89} \\
 & Claude-Sonnet-4.5 & 37.43 & 21.35 & \srprA{13.43} & 23.54 & 29.80 & 30.47 & 0.0475 & 0.0499 & 30.55 & 21.74 & 21.83 & 9.77 & 24.53 & 20.99 & \srprA{34.03} & \srprA{26.71} \\
 & Gemma-3-27B & 77.54 & 46.15 & \srprA{32.78} & 52.68 & 16.85 & 34.14 & \srprA{0.1905} & 0.1032 & \srprA{42.84} & \srprA{18.52} & 21.11 & \srprA{12.31} & \srprA{91.61} & \srprA{59.11} & \srprA{32.62} & \srprA{27.04} \\
 & Gemma-4-31B-it & 15.79 & 10.59 & 8.37 & 14.23 & 16.44 & 18.49 & \textbf{0.0160} & 0.0833 & 17.98 & 23.28 & 26.80 & 12.83 & 12.57 & 11.22 & 28.49 & 39.76 \\
 & GLM-4.6V-Flash & 38.65 & 18.57 & \srprA{31.18} & 21.24 & \srprA{28.84} & \srprA{36.29} & 0.1866 & 0.2120 & \srprB{20.11} & \srprB{35.17} & \srprB{33.44} & \srprB{13.67} & 34.65 & 23.67 & 52.73 & 59.32 \\
 & \textit{GT mean} & \textit{146.28} & \textit{91.11} & \textit{16.72} & \textit{91.11} & \textit{60.38} & \textit{89.67} & \textit{0.9429} & \textit{1.1240} & \textit{91.11} & \textit{42.60} & \textit{88.06} & \textit{22.03} & \textit{143.20} & \textit{98.94} & \textit{64.90} & \textit{55.58} \\
\midrule
\multirow{9}{*}{BUS-UC} & Qwen3-VL-235B-A22B & 48.79 & 26.52 & 19.51 & 36.47 & 28.57 & 35.94 & 0.0751 & 0.0426 & 28.00 & 35.85 & 38.94 & 15.70 & 49.82 & 30.64 & 42.76 & 49.07 \\
 & Qwen3.8-27B & 53.90 & 29.25 & 14.27 & 27.98 & \textbf{12.18} & 19.93 & 0.0281 & 0.0582 & 33.54 & \textbf{9.64} & 16.69 & 8.27 & 24.74 & 16.15 & 19.86 & 26.21 \\
 & Qwen3.5-9B & 40.22 & 20.94 & 30.39 & 16.37 & 14.01 & 18.82 & 0.1210 & 0.0421 & 15.52 & 10.84 & 26.96 & \textbf{7.49} & 23.38 & 15.69 & 41.11 & 53.70 \\
 & GPT-6-Sol & \textbf{4.19} & \textbf{3.51} & \textbf{4.65} & \textbf{4.24} & 12.58 & \textbf{11.85} & 0.0228 & \textbf{0.0243} & \textbf{4.10} & 12.07 & \textbf{11.00} & 10.93 & \textbf{0.58} & \textbf{0.75} & \textbf{11.91} & \textbf{13.86} \\
 & Claude-Sonnet-4.5 & 32.32 & 18.72 & 15.07 & 23.76 & 19.05 & 23.33 & 0.0397 & 0.0326 & 30.19 & 13.97 & 16.19 & 8.47 & 22.22 & 18.14 & 29.90 & 24.96 \\
 & Gemma-3-27B & 63.75 & 39.42 & 29.94 & 49.62 & 16.92 & 23.97 & 0.1490 & 0.1122 & 39.66 & 21.06 & 14.75 & 15.93 & 82.79 & 54.49 & 28.56 & 19.72 \\
 & Gemma-4-31B-it & 12.35 & 8.71 & 9.88 & 10.83 & 16.51 & 20.08 & \textbf{0.0189} & 0.0587 & 13.03 & 25.57 & 27.16 & 15.76 & 8.97 & 9.73 & 22.80 & 33.32 \\
 & GLM-4.6V-Flash & 47.13 & 24.39 & 28.99 & 19.96 & 27.87 & 32.97 & 0.1895 & 0.1987 & \srprA{19.47} & \srprA{30.32} & \srprA{33.72} & \srprA{16.11} & 42.46 & 26.88 & 46.10 & 51.74 \\
 & \textit{GT mean} & \textit{130.25} & \textit{83.47} & \textit{21.87} & \textit{83.47} & \textit{43.82} & \textit{77.70} & \textit{0.9179} & \textit{1.1093} & \textit{83.47} & \textit{33.93} & \textit{81.09} & \textit{15.13} & \textit{127.91} & \textit{93.70} & \textit{68.62} & \textit{60.39} \\
\midrule
\multirow{9}{*}{BUS-UCLM} & Qwen3-VL-235B-A22B & 123.46 & 72.03 & 14.03 & \srprA{106.62} & \srprA{26.54} & \srprA{43.53} & 0.0470 & 0.0445 & \srprA{85.01} & \srprA{42.89} & \srprA{46.76} & \srprA{14.98} & 107.54 & 77.55 & 43.90 & 44.69 \\
 & Qwen3.8-27B & 78.50 & 45.17 & 11.61 & 61.11 & 19.01 & 20.29 & 0.0180 & 0.0577 & 69.39 & \textbf{12.75} & 20.63 & \textbf{7.59} & 37.02 & 29.75 & 19.97 & 20.91 \\
 & Qwen3.5-9B & 88.90 & 58.50 & 24.25 & 58.01 & 22.00 & 22.55 & 0.1224 & 0.0307 & 53.94 & 16.02 & 33.88 & 7.93 & 72.76 & 68.93 & 31.45 & 40.41 \\
 & GPT-6-Sol & \textbf{7.31} & \textbf{4.90} & \textbf{3.82} & \textbf{6.10} & \textbf{12.88} & \textbf{14.89} & \textbf{0.0128} & \textbf{0.0243} & \textbf{5.99} & 17.23 & \textbf{13.39} & 12.01 & \textbf{0.49} & \textbf{0.64} & \textbf{16.58} & 19.93 \\
 & Claude-Sonnet-4.5 & 23.93 & 19.53 & 13.09 & 43.22 & 25.37 & 25.65 & 0.0442 & 0.0253 & 51.12 & 17.79 & 19.31 & 8.87 & 13.56 & 15.08 & 25.60 & 24.03 \\
 & Gemma-3-27B & 166.59 & 105.35 & 32.41 & 122.87 & 20.03 & 24.00 & 0.2017 & 0.1677 & 102.36 & 35.74 & 18.67 & 13.58 & 183.48 & 129.23 & 21.43 & \textbf{16.66} \\
 & Gemma-4-31B-it & 30.85 & 22.37 & 10.58 & 39.01 & 16.02 & 19.89 & 0.0202 & 0.0373 & 45.72 & 27.37 & 32.06 & 12.39 & 31.57 & 24.99 & 25.64 & 37.69 \\
 & GLM-4.6V-Flash & 145.36 & 83.44 & 29.72 & 79.90 & 26.83 & 33.43 & 0.2516 & 0.1631 & \srprA{78.67} & \srprA{45.31} & \srprA{41.32} & \srprA{13.90} & 119.34 & 75.23 & 51.01 & 51.43 \\
 & \textit{GT mean} & \textit{256.07} & \textit{160.23} & \textit{18.86} & \textit{160.23} & \textit{52.12} & \textit{74.55} & \textit{0.9617} & \textit{1.0720} & \textit{160.23} & \textit{24.41} & \textit{74.00} & \textit{18.40} & \textit{246.23} & \textit{173.15} & \textit{59.85} & \textit{61.24} \\
\midrule
\multirow{9}{*}{BUSBRA} & Qwen3-VL-235B-A22B & 55.99 & 27.13 & 15.42 & \srprA{38.75} & \srprA{31.70} & \srprA{34.31} & 0.0503 & 0.0539 & \srprA{31.22} & \srprA{41.16} & \srprA{35.07} & \srprA{18.58} & 56.38 & 30.10 & 39.75 & 40.33 \\
 & Qwen3.8-27B & 64.07 & 35.94 & 11.08 & 35.07 & 24.79 & 25.88 & 0.0246 & 0.0770 & 39.16 & 22.49 & 26.11 & 8.85 & 29.14 & 22.86 & 24.81 & 26.53 \\
 & Qwen3.5-9B & 43.39 & 24.26 & 25.98 & 30.09 & 29.04 & 29.29 & 0.0983 & 0.0391 & 27.87 & 21.48 & 28.57 & \textbf{8.28} & 34.91 & 23.49 & 36.60 & 40.47 \\
 & GPT-6-Sol & \textbf{4.67} & \textbf{3.09} & \textbf{3.45} & \textbf{4.15} & \textbf{12.82} & \textbf{20.03} & 0.0188 & \textbf{0.0252} & \textbf{3.79} & \textbf{10.79} & \textbf{20.40} & 11.57 & \textbf{0.57} & \textbf{0.86} & \textbf{16.49} & \textbf{15.18} \\
 & Claude-Sonnet-4.5 & 45.61 & 24.47 & 12.48 & 28.48 & 26.07 & 42.38 & 0.0488 & 0.0411 & 30.34 & 24.27 & 35.60 & 8.79 & 38.59 & 29.79 & 42.26 & 40.80 \\
 & Gemma-3-27B & 83.55 & 47.32 & 35.91 & 56.61 & 20.12 & 46.98 & 0.1709 & 0.1323 & 42.98 & 18.60 & 33.95 & 15.07 & 103.66 & 52.97 & 35.76 & 32.54 \\
 & Gemma-4-31B-it & 14.43 & 9.84 & 8.21 & 13.65 & 18.02 & 23.29 & \textbf{0.0167} & 0.0594 & 14.91 & 18.26 & 26.25 & 15.33 & 11.60 & 13.19 & 24.59 & 30.69 \\
 & GLM-4.6V-Flash & 51.06 & 23.68 & \srprA{31.13} & 26.82 & 27.39 & 29.00 & 0.2174 & 0.2043 & \srprA{31.86} & \srprA{43.12} & \srprA{29.99} & \srprA{14.59} & 51.76 & 32.12 & 38.91 & 38.08 \\
 & \textit{GT mean} & \textit{144.56} & \textit{84.51} & \textit{14.70} & \textit{84.51} & \textit{68.92} & \textit{102.48} & \textit{0.9325} & \textit{1.1084} & \textit{84.51} & \textit{57.47} & \textit{104.27} & \textit{18.36} & \textit{144.45} & \textit{93.15} & \textit{81.15} & \textit{81.99} \\
\midrule
\multirow{9}{*}{Open-Access Breast US} & Qwen3-VL-235B-A22B & 103.03 & 56.14 & 15.64 & 101.68 & 22.17 & 20.32 & 0.0575 & 0.0494 & 84.79 & 30.55 & 20.61 & 11.14 & 109.42 & 69.05 & 32.83 & 31.74 \\
 & Qwen3.8-27B & 90.78 & 47.76 & 14.58 & 62.83 & 18.89 & 14.78 & 0.0295 & 0.0769 & 74.39 & \textbf{13.77} & 15.74 & \textbf{8.79} & 35.11 & 23.56 & 19.56 & 25.48 \\
 & Qwen3.5-9B & 96.87 & 62.05 & 23.91 & 54.64 & 25.75 & 20.77 & 0.1035 & 0.0425 & 52.91 & 16.20 & 18.71 & 9.28 & 66.38 & 52.96 & 20.96 & 31.09 \\
 & GPT-6-Sol & \textbf{10.73} & \textbf{8.12} & \textbf{4.29} & \textbf{9.77} & 15.88 & \textbf{12.48} & 0.0266 & \textbf{0.0289} & \textbf{11.13} & 15.62 & \textbf{12.57} & 8.92 & \textbf{1.45} & \textbf{1.29} & \textbf{12.57} & \textbf{12.30} \\
 & Claude-Sonnet-4.5 & 114.36 & 70.30 & 13.67 & 82.95 & 19.77 & 18.17 & 0.0444 & 0.0427 & 86.63 & 15.78 & 23.58 & 9.57 & 79.56 & 61.47 & 31.54 & 27.06 \\
 & Gemma-3-27B & 205.79 & 128.24 & 29.82 & 143.55 & 16.69 & 42.70 & 0.1522 & 0.1235 & 120.20 & 21.86 & 24.70 & 11.07 & 226.66 & 151.26 & 41.37 & 39.36 \\
 & Gemma-4-31B-it & 28.52 & 22.09 & 11.34 & 35.94 & \textbf{15.63} & 13.60 & \textbf{0.0232} & 0.0608 & 40.47 & 21.00 & 16.25 & 10.29 & 21.40 & 20.96 & 23.10 & 27.41 \\
 & GLM-4.6V-Flash & 144.10 & 75.67 & 27.83 & 91.73 & 31.23 & 28.99 & 0.1816 & 0.1902 & \srprA{92.88} & \srprA{28.32} & \srprA{19.68} & \srprA{12.33} & 131.00 & 75.95 & 41.94 & 36.60 \\
 & \textit{GT mean} & \textit{300.40} & \textit{188.23} & \textit{23.63} & \textit{188.23} & \textit{57.52} & \textit{103.67} & \textit{0.9158} & \textit{1.1163} & \textit{188.23} & \textit{41.97} & \textit{105.47} & \textit{27.01} & \textit{288.81} & \textit{211.55} & \textit{80.90} & \textit{88.27} \\
\midrule
\multirow{9}{*}{BUSI-WHU} & Qwen3-VL-235B-A22B & 66.09 & 28.43 & 14.85 & \srprA{43.38} & \srprA{30.06} & \srprA{32.01} & 0.0554 & 0.0533 & \srprA{33.49} & \srprA{43.96} & \srprA{32.08} & \srprA{16.05} & \srprA{64.09} & \srprA{31.81} & \srprA{36.67} & \srprA{39.79} \\
 & Qwen3.8-27B & 69.08 & 32.35 & 10.54 & 34.67 & 28.71 & 24.69 & 0.0375 & 0.0906 & 38.87 & 23.59 & 25.26 & \srprA{\textbf{7.49}} & 33.27 & 21.90 & 24.04 & 25.91 \\
 & Qwen3.5-9B & 48.16 & 22.96 & 25.80 & 25.75 & 31.75 & 27.13 & 0.1109 & 0.0403 & 24.73 & 21.85 & 28.16 & 8.77 & 35.83 & 22.73 & 31.67 & 41.16 \\
 & GPT-6-Sol & \textbf{5.69} & \textbf{3.52} & \textbf{3.30} & \textbf{4.25} & \textbf{15.01} & \textbf{17.00} & 0.0280 & \textbf{0.0342} & \textbf{4.19} & \textbf{15.14} & \textbf{16.68} & 11.81 & \textbf{0.55} & \textbf{0.74} & \textbf{15.62} & \textbf{13.10} \\
 & Claude-Sonnet-4.5 & 45.38 & 22.14 & 11.01 & 29.58 & 25.71 & 43.06 & 0.0421 & 0.0398 & 30.89 & 22.54 & 35.62 & 8.85 & 34.79 & 25.84 & 43.26 & 39.73 \\
 & Gemma-3-27B & 85.39 & 42.26 & 33.53 & 53.81 & 20.69 & 52.93 & 0.1575 & 0.1163 & 39.62 & 22.74 & 33.66 & 12.24 & 110.20 & 52.56 & 34.98 & 32.72 \\
 & Gemma-4-31B-it & 16.67 & 11.04 & 8.02 & 18.16 & 22.32 & 23.20 & \textbf{0.0250} & 0.0707 & 19.55 & 23.01 & 25.20 & 12.74 & 14.06 & 13.68 & 22.11 & 31.44 \\
 & GLM-4.6V-Flash & 62.82 & 26.23 & \srprA{31.72} & 26.69 & \srprA{26.88} & \srprA{29.04} & 0.2354 & 0.2353 & \srprB{30.10} & \srprB{34.80} & \srprB{25.86} & \srprB{11.68} & 61.49 & 31.34 & 37.62 & 38.27 \\
 & \textit{GT mean} & \textit{157.86} & \textit{84.98} & \textit{15.05} & \textit{84.98} & \textit{71.67} & \textit{104.87} & \textit{0.9095} & \textit{1.1249} & \textit{84.98} & \textit{51.89} & \textit{106.05} & \textit{22.28} & \textit{158.19} & \textit{94.03} & \textit{78.10} & \textit{77.73} \\
\midrule
\multirow{9}{*}{Breast-USG} & Qwen3-VL-235B-A22B & 89.17 & 46.83 & 16.67 & 69.28 & 31.85 & 38.67 & 0.0445 & 0.0826 & 55.86 & 49.97 & 40.83 & 17.22 & 80.96 & 52.25 & 39.88 & 41.40 \\
 & Qwen3.8-27B & 82.39 & 44.87 & 11.02 & 45.45 & 21.60 & 18.25 & 0.0370 & 0.1272 & 51.50 & 17.77 & 16.44 & \textbf{7.33} & 35.25 & 28.83 & 14.73 & 19.06 \\
 & Qwen3.5-9B & 69.49 & 41.07 & 21.07 & 35.05 & 27.09 & 23.43 & 0.0902 & 0.0687 & 35.54 & 17.09 & 27.94 & 8.33 & 41.86 & 38.06 & 30.08 & 44.82 \\
 & GPT-6-Sol & \textbf{6.76} & \textbf{5.37} & \textbf{4.31} & \textbf{6.82} & \textbf{14.95} & \textbf{13.11} & \textbf{0.0274} & \textbf{0.0554} & \textbf{6.71} & 15.57 & \textbf{12.82} & 10.63 & \textbf{0.46} & \textbf{0.94} & \textbf{12.49} & \textbf{14.88} \\
 & Claude-Sonnet-4.5 & 53.78 & 34.56 & 13.46 & 46.30 & 22.14 & 29.80 & 0.0468 & 0.0690 & 44.98 & \textbf{13.96} & 20.56 & 9.03 & 33.37 & 33.34 & 26.47 & 26.47 \\
 & Gemma-3-27B & 118.99 & 70.81 & 31.42 & 85.48 & 17.54 & 33.56 & 0.1570 & 0.1070 & 68.20 & 21.86 & 17.08 & 12.60 & 144.40 & 83.23 & 20.54 & 20.35 \\
 & Gemma-4-31B-it & 23.90 & 20.11 & 10.61 & 30.55 & 18.17 & 19.20 & 0.0283 & 0.0960 & 32.17 & 26.72 & 27.88 & 13.30 & 21.66 & 24.06 & 20.67 & 33.52 \\
 & GLM-4.6V-Flash & 90.12 & 48.18 & \srprA{28.29} & 46.96 & 24.18 & 30.74 & 0.2116 & 0.2525 & \srprB{51.91} & \srprB{36.01} & \srprB{31.85} & \srprB{12.61} & 77.26 & 53.25 & 48.26 & 46.08 \\
 & \textit{GT mean} & \textit{202.50} & \textit{120.14} & \textit{21.91} & \textit{120.14} & \textit{62.30} & \textit{84.64} & \textit{0.9091} & \textit{1.1599} & \textit{120.14} & \textit{41.97} & \textit{83.08} & \textit{20.85} & \textit{197.36} & \textit{136.87} & \textit{63.15} & \textit{65.19} \\
\bottomrule
\end{tabular}
}
\end{table*}

\begin{table*}[t]
\centering
\caption{\textbf{General-purpose VLMs, Image + Mask, non-breast datasets.} MAE ($\downarrow$) of general-purpose VLMs on \textbf{Image + Mask} radiomic-style quantification, non-breast datasets. Units, notation and protocol as in Table~\ref{tab:general_vlm_mask_measurements}; text color gives the parse rate. \textbf{Bold}: lowest MAE for each dataset and measurement among models with at least 50\% numeric parse rate. \textit{GT mean}: average ground-truth value of the measurement in that dataset (same units), shown for scale.}
\label{tab:general_vlm_mask_measurements_other}
\scriptsize
\setlength{\tabcolsep}{2.0pt}
\renewcommand{\arraystretch}{0.85}

\resizebox{0.92\textwidth}{!}{
\begin{tabular}{ll
cc
c
ccc
cc
cccc
cccc}
\toprule

& &
\multicolumn{2}{c}{\textbf{Shape}} &
\multicolumn{1}{c}{\textbf{Orient.}} &
\multicolumn{3}{c}{\textbf{Margin}} &
\multicolumn{2}{c}{\textbf{Border}} &
\multicolumn{4}{c}{\textbf{Echo Pattern}} &
\multicolumn{4}{c}{\textbf{Posterior Feature}}
\\

\cmidrule(lr){3-4}
\cmidrule(lr){5-5}
\cmidrule(lr){6-8}
\cmidrule(lr){9-10}
\cmidrule(lr){11-14}
\cmidrule(lr){15-18}

\textbf{Dataset} &
\textbf{Model} &

\shortstack{\textbf{Long}\\\textbf{Axis}} &
\shortstack{\textbf{Short}\\\textbf{Axis}} &

$\theta$ &

\shortstack{\textbf{Short}\\\textbf{Axis}} &
\shortstack{\textbf{Inner}\\\textbf{Med.}} &
\shortstack{\textbf{Outer}\\\textbf{Med.}} &

\shortstack{\textbf{Sol.}\\\textbf{Proxy}} &
\shortstack{\textbf{Perim./}\\\textbf{Hull}} &

\shortstack{\textbf{Short}\\\textbf{Axis}} &
\shortstack{\textbf{Core}\\\textbf{Med.}} &
\shortstack{\textbf{Ref.}\\\textbf{Med.}} &
\textbf{IQR} &

\shortstack{\textbf{BBox}\\\textbf{W}} &
\shortstack{\textbf{BBox}\\\textbf{H}} &
\shortstack{\textbf{Post.}\\\textbf{Med.}} &
\shortstack{\textbf{Ref.}\\\textbf{Med.}}
\\
\midrule
\multirow{9}{*}{TN3K} & Qwen3-VL-235B-A22B & 55.61 & 31.96 & 16.22 & 45.62 & 38.21 & 38.85 & 0.0365 & 0.0482 & 38.43 & 48.10 & 41.52 & 14.48 & 51.00 & 35.39 & 49.92 & 60.63 \\
 & Qwen3.8-27B & 59.61 & 35.95 & 12.09 & 39.60 & 31.06 & \srprA{24.11} & 0.0224 & 0.0541 & 46.15 & 33.05 & 23.42 & 11.40 & 31.52 & 26.70 & 25.70 & 34.32 \\
 & Qwen3.5-9B & 51.02 & 33.25 & 24.19 & 32.63 & 32.43 & 31.16 & 0.1163 & 0.0342 & 35.34 & 26.86 & 32.11 & 12.84 & 47.05 & 35.10 & 38.53 & 63.22 \\
 & GPT-6-Sol & \textbf{5.35} & \textbf{3.65} & \textbf{4.17} & \textbf{4.12} & \textbf{16.30} & \textbf{17.00} & \textbf{0.0117} & \textbf{0.0202} & \textbf{4.58} & \textbf{15.01} & \textbf{16.69} & \textbf{10.34} & \textbf{1.41} & \textbf{1.38} & \textbf{15.74} & \textbf{12.29} \\
 & Claude-Sonnet-4.5 & 49.59 & 31.52 & 15.36 & 47.65 & 26.40 & 33.15 & 0.0473 & 0.0291 & 46.95 & 27.02 & 26.89 & 12.49 & 39.69 & 32.71 & 33.67 & 26.88 \\
 & Gemma-3-27B & 110.73 & 71.51 & 34.59 & 81.39 & 23.97 & 41.56 & 0.1900 & 0.1714 & 71.48 & 28.87 & 26.34 & 12.68 & 120.60 & 68.91 & 31.12 & 30.76 \\
 & Gemma-4-31B-it & 20.39 & 14.92 & 10.61 & 17.87 & 28.71 & 26.29 & 0.0176 & 0.0344 & 19.46 & 30.57 & 35.99 & 12.98 & 15.86 & 17.35 & 32.33 & 47.61 \\
 & GLM-4.6V-Flash & 65.25 & 35.57 & \srprA{30.52} & 33.80 & \srprA{40.09} & \srprA{40.97} & 0.2245 & 0.1433 & \srprA{35.36} & \srprA{56.19} & \srprA{35.16} & \srprA{12.77} & 52.97 & 37.72 & 44.62 & 56.46 \\
 & \textit{GT mean} & \textit{183.14} & \textit{118.48} & \textit{18.27} & \textit{118.48} & \textit{69.02} & \textit{87.39} & \textit{0.9702} & \textit{1.0587} & \textit{118.48} & \textit{56.71} & \textit{87.13} & \textit{29.15} & \textit{176.00} & \textit{124.95} & \textit{61.40} & \textit{43.36} \\
\midrule
\multirow{9}{*}{STN-V1} & Qwen3-VL-235B-A22B & 53.35 & 33.53 & \srprA{17.98} & \srprA{39.47} & \srprA{37.99} & \srprA{36.37} & 0.0552 & 0.1541 & \srprA{33.87} & \srprA{52.03} & \srprA{40.41} & \srprA{17.48} & \srprA{48.06} & \srprA{39.80} & \srprA{42.66} & \srprA{44.72} \\
 & Qwen3.8-27B & 42.89 & 25.00 & 13.36 & 24.96 & 33.87 & 23.50 & 0.0449 & 0.1566 & 28.63 & 47.80 & 22.52 & 9.48 & 19.41 & 15.01 & 30.49 & 26.27 \\
 & Qwen3.5-9B & 46.18 & 31.20 & 24.94 & 31.71 & 42.06 & 38.29 & 0.0956 & 0.1198 & \srprA{36.68} & \srprA{38.24} & \srprA{38.77} & \srprA{11.71} & 43.46 & 37.22 & 34.60 & 47.61 \\
 & GPT-6-Sol & \textbf{3.99} & \textbf{2.84} & \textbf{4.65} & \textbf{3.40} & \textbf{17.22} & \textbf{14.25} & \textbf{0.0360} & \textbf{0.0851} & \textbf{3.33} & \textbf{14.23} & \textbf{13.45} & \textbf{9.23} & \textbf{0.94} & \textbf{1.18} & \textbf{13.28} & \textbf{10.52} \\
 & Claude-Sonnet-4.5 & 27.02 & 19.96 & 16.22 & 30.25 & 23.71 & 32.96 & 0.0467 & 0.0932 & 32.72 & 25.20 & 23.61 & 9.69 & 20.74 & 17.41 & 38.65 & 29.11 \\
 & Gemma-3-27B & 69.21 & 46.57 & 33.29 & 51.90 & 24.48 & 43.28 & 0.1567 & 0.1283 & 45.65 & 30.87 & 24.72 & 13.81 & 65.20 & 46.21 & 31.17 & 29.12 \\
 & Gemma-4-31B-it & 23.70 & 18.38 & 11.11 & 26.18 & 42.38 & 33.37 & 0.0396 & 0.1407 & 26.68 & 39.90 & 39.78 & 13.32 & 23.40 & 24.14 & 29.62 & 34.92 \\
 & GLM-4.6V-Flash & 67.28 & 39.89 & \srprA{31.37} & 33.08 & 39.65 & 38.85 & \srprA{0.2564} & \srprA{0.2746} & \srprA{36.18} & \srprA{61.24} & \srprA{32.31} & \srprA{12.72} & \srprA{81.04} & \srprA{61.48} & \srprA{31.55} & \srprA{29.57} \\
 & \textit{GT mean} & \textit{143.77} & \textit{95.73} & \textit{21.62} & \textit{95.73} & \textit{79.90} & \textit{87.90} & \textit{0.9234} & \textit{1.1688} & \textit{95.73} & \textit{62.38} & \textit{87.43} & \textit{23.97} & \textit{137.69} & \textit{104.23} & \textit{61.30} & \textit{53.35} \\
\midrule
\multirow{9}{*}{LymphUS} & Qwen3-VL-235B-A22B & 80.36 & 25.21 & 11.03 & 36.79 & 40.98 & 21.49 & 0.0322 & 0.0728 & 27.65 & 45.08 & 23.28 & 16.28 & 65.66 & 33.22 & 31.93 & 40.64 \\
 & Qwen3.8-27B & 69.27 & 28.15 & 7.97 & 33.49 & 20.26 & 22.41 & 0.0133 & 0.0493 & 37.63 & 20.86 & 24.01 & 8.91 & 30.02 & 24.59 & 21.49 & 28.98 \\
 & Qwen3.5-9B & 57.99 & 27.88 & 12.92 & 27.80 & 24.27 & 22.69 & 0.0761 & 0.0299 & 27.90 & 23.38 & 23.47 & 9.27 & 40.39 & 26.54 & 27.33 & 45.92 \\
 & GPT-6-Sol & \textbf{7.75} & \textbf{4.26} & \textbf{2.31} & \textbf{4.76} & \textbf{16.62} & 17.80 & \textbf{0.0111} & \textbf{0.0170} & \textbf{4.70} & \textbf{12.71} & 21.60 & \textbf{8.58} & \textbf{0.40} & \textbf{0.70} & \textbf{14.50} & \textbf{14.38} \\
 & Claude-Sonnet-4.5 & 70.99 & 30.82 & 10.50 & 43.56 & 32.79 & 42.82 & 0.0516 & 0.0251 & 39.53 & 26.91 & 37.47 & 11.24 & 40.95 & 31.58 & 37.59 & 26.77 \\
 & Gemma-3-27B & 147.45 & 66.42 & 33.64 & 75.55 & 17.61 & 49.76 & 0.2155 & 0.1733 & 64.31 & 17.62 & 34.46 & 12.00 & 161.88 & 77.65 & 41.59 & 26.41 \\
 & Gemma-4-31B-it & 17.98 & 10.21 & 5.12 & 15.66 & 21.84 & \textbf{15.88} & 0.0123 & 0.0407 & 15.77 & 21.81 & \textbf{18.87} & 11.59 & 11.82 & 13.12 & 21.83 & 34.07 \\
 & GLM-4.6V-Flash & 85.35 & 30.01 & 29.48 & 30.63 & 32.06 & 37.62 & 0.1857 & 0.1286 & \srprA{32.67} & \srprA{49.44} & \srprA{24.40} & \srprA{12.09} & 65.23 & 26.91 & 33.02 & 47.25 \\
 & \textit{GT mean} & \textit{230.18} & \textit{113.69} & \textit{13.31} & \textit{113.69} & \textit{69.15} & \textit{114.83} & \textit{0.9717} & \textit{1.0554} & \textit{113.69} & \textit{61.71} & \textit{115.88} & \textit{27.07} & \textit{219.67} & \textit{124.39} & \textit{89.85} & \textit{68.56} \\
\midrule
\multirow{9}{*}{MMOTU} & Qwen3-VL-235B-A22B & 91.06 & 58.08 & 17.70 & \srprA{78.73} & \srprA{40.38} & \srprA{25.68} & 0.0257 & 0.0528 & \srprA{69.63} & \srprA{43.06} & \srprA{28.69} & \srprA{15.95} & 85.65 & 83.00 & 43.15 & 72.30 \\
 & Qwen3.8-27B & 85.79 & 54.65 & 11.05 & 62.39 & 30.70 & 22.73 & 0.0224 & 0.0562 & 72.76 & 33.78 & 21.19 & 14.40 & 34.33 & 39.07 & 28.37 & 56.02 \\
 & Qwen3.5-9B & 94.23 & 67.56 & 23.91 & 74.98 & 36.38 & 28.71 & 0.1363 & 0.0363 & \srprA{69.93} & \srprA{29.61} & \srprA{28.86} & \srprA{17.17} & 64.88 & 76.69 & 38.27 & 76.83 \\
 & GPT-6-Sol & \textbf{8.43} & \textbf{7.71} & \textbf{4.65} & \textbf{8.70} & \textbf{18.34} & \textbf{18.27} & \textbf{0.0119} & \textbf{0.0251} & \textbf{9.48} & \textbf{14.49} & \textbf{17.38} & 13.62 & \textbf{0.66} & \textbf{1.67} & \srprA{\textbf{17.12}} & \textbf{13.97} \\
 & Claude-Sonnet-4.5 & 63.68 & 43.20 & 17.15 & 65.95 & 29.54 & 56.96 & 0.0357 & 0.0270 & 75.30 & 30.83 & 38.82 & 15.98 & 47.98 & 49.34 & 52.71 & 25.77 \\
 & Gemma-3-27B & 206.87 & 147.45 & 26.09 & 168.31 & 21.65 & 53.53 & 0.2126 & 0.1584 & 145.56 & 28.39 & 30.44 & 16.29 & 207.69 & 170.83 & 40.05 & 33.37 \\
 & Gemma-4-31B-it & 25.51 & 25.70 & 10.76 & 34.67 & 30.48 & 24.82 & 0.0165 & 0.0435 & 37.39 & 27.07 & 26.41 & \textbf{13.12} & 18.48 & 35.69 & 45.72 & 66.99 \\
 & GLM-4.6V-Flash & 126.66 & 77.03 & \srprA{25.19} & 90.82 & \srprA{45.05} & \srprA{48.50} & 0.1777 & 0.1360 & \srprB{101.68} & \srprB{53.80} & \srprB{37.49} & \srprB{16.15} & 92.09 & 83.94 & 50.30 & 86.45 \\
 & \textit{GT mean} & \textit{306.74} & \textit{215.10} & \textit{26.26} & \textit{215.10} & \textit{65.02} & \textit{100.89} & \textit{0.9642} & \textit{1.0684} & \textit{215.10} & \textit{55.37} & \textit{97.21} & \textit{31.80} & \textit{290.26} & \textit{240.33} & \textit{78.90} & \textit{33.46} \\
\midrule
\multirow{9}{*}{Annotated Ultrasound Liver} & Qwen3-VL-235B-A22B & 71.81 & 51.67 & \srprA{22.93} & \srprA{58.53} & \srprA{55.21} & \srprA{42.65} & 0.0209 & 0.0432 & \srprA{46.87} & \srprA{57.13} & \srprA{42.87} & \srprA{17.45} & 67.79 & 66.36 & 44.80 & 62.56 \\
 & Qwen3.8-27B & 47.88 & 31.93 & 14.14 & 35.38 & 41.39 & 25.77 & 0.0322 & 0.0585 & 46.88 & 46.06 & 25.29 & \textbf{8.53} & 17.56 & 15.82 & 30.69 & 37.56 \\
 & Qwen3.5-9B & 61.97 & 46.71 & 22.32 & 48.07 & 51.06 & 39.72 & 0.1219 & 0.0842 & \srprA{39.21} & \srprA{60.16} & \srprA{50.05} & \srprA{11.48} & 34.69 & 40.79 & 45.33 & 68.31 \\
 & GPT-6-Sol & \textbf{6.75} & \textbf{4.49} & \textbf{5.83} & \textbf{5.03} & 26.21 & \textbf{24.01} & \textbf{0.0087} & 0.0334 & \textbf{4.95} & \textbf{22.25} & \textbf{23.76} & 9.49 & \textbf{0.39} & \textbf{0.62} & \textbf{17.29} & \textbf{16.75} \\
 & Claude-Sonnet-4.5 & \srprA{37.16} & \srprA{29.28} & 19.67 & \srprA{35.03} & \srprA{32.18} & \srprA{31.69} & \srprA{0.0517} & \srprA{\textbf{0.0231}} & \srprA{47.01} & \srprA{32.31} & \srprA{26.26} & \srprA{8.74} & \srprA{25.99} & \srprA{25.03} & \srprA{52.75} & \srprA{35.97} \\
 & Gemma-3-27B & 95.64 & 73.43 & 26.51 & 78.61 & \textbf{25.91} & 34.02 & 0.2040 & 0.1716 & 68.08 & 27.33 & 27.94 & 11.85 & 94.02 & 85.73 & 37.21 & 39.40 \\
 & Gemma-4-31B-it & 32.00 & 33.93 & 12.61 & 46.65 & 49.52 & 34.00 & 0.0293 & 0.0305 & 47.13 & 46.98 & 36.46 & 10.82 & 25.94 & 40.51 & 36.75 & 55.17 \\
 & GLM-4.6V-Flash & 61.30 & 43.19 & \srprA{26.34} & \srprA{45.74} & \srprA{66.87} & \srprA{79.42} & \srprA{0.3466} & \srprA{0.1870} & \srprC{61.38} & \srprC{66.54} & \srprC{77.38} & \srprC{9.54} & 59.53 & 57.90 & 52.44 & 72.85 \\
 & \textit{GT mean} & \textit{181.63} & \textit{136.30} & \textit{30.15} & \textit{136.30} & \textit{73.53} & \textit{79.22} & \textit{0.9724} & \textit{1.0570} & \textit{136.30} & \textit{72.83} & \textit{78.66} & \textit{24.70} & \textit{173.30} & \textit{152.59} & \textit{79.21} & \textit{51.11} \\
\midrule

\multirow{9}{*}{PKTN1} & Qwen3-VL-235B-A22B & \srprA{69.05} & \srprA{41.97} & \srprA{23.64} & \srprA{46.90} & \srprA{48.43} & \srprA{44.84} & \srprA{0.0492} & \srprA{0.0705} & \srprA{39.36} & \srprA{57.38} & \srprA{47.34} & \srprA{16.76} & \srprA{64.05} & \srprA{53.10} & \srprA{62.23} & \srprA{68.08} \\
 & Qwen3.8-27B & 63.36 & 38.42 & 12.37 & 39.68 & 27.31 & 20.64 & 0.0388 & 0.0923 & 41.50 & 39.39 & 23.49 & \textbf{9.51} & 26.59 & 23.19 & 29.17 & 36.67 \\
 & Qwen3.5-9B & 59.13 & 36.16 & 24.94 & 39.50 & 36.60 & 31.53 & 0.0938 & 0.0542 & 41.91 & 25.33 & 30.15 & 10.88 & 46.63 & 40.24 & 49.61 & 67.03 \\
 & GPT-6-Sol & \textbf{5.86} & \textbf{3.91} & \textbf{5.25} & \textbf{5.71} & \textbf{18.42} & \textbf{15.56} & \textbf{0.0229} & \textbf{0.0349} & \textbf{4.94} & \textbf{18.25} & \textbf{14.79} & 12.16 & \textbf{0.63} & \textbf{0.58} & \textbf{12.98} & \textbf{11.93} \\
 & Claude-Sonnet-4.5 & 43.70 & 26.42 & 22.53 & 33.61 & 25.78 & 28.12 & 0.0473 & 0.0554 & 37.53 & 23.54 & 20.27 & 10.17 & 34.36 & 27.70 & 28.51 & 26.60 \\
 & Gemma-3-27B & 88.81 & 57.45 & 30.18 & 67.27 & 19.62 & 31.26 & 0.1279 & 0.1258 & 57.94 & 31.56 & 22.26 & 13.65 & 90.91 & 69.57 & 28.46 & 33.55 \\
 & Gemma-4-31B-it & 34.10 & 23.79 & 10.47 & 33.48 & 39.43 & 30.33 & 0.0264 & 0.0705 & 31.79 & 42.37 & 42.46 & 12.70 & 32.47 & 33.16 & 44.19 & 54.86 \\
 & GLM-4.6V-Flash & 62.05 & 38.40 & \srprA{29.37} & \srprA{39.85} & \srprA{41.65} & \srprA{53.91} & \srprA{0.2503} & \srprA{0.2488} & \srprA{42.38} & \srprA{59.91} & \srprA{51.82} & \srprA{11.62} & \srprA{56.96} & \srprA{48.43} & \srprA{62.91} & \srprA{69.27} \\
 & \textit{GT mean} & \textit{166.15} & \textit{108.02} & \textit{31.82} & \textit{108.02} & \textit{62.18} & \textit{79.81} & \textit{0.9144} & \textit{1.1259} & \textit{108.02} & \textit{53.74} & \textit{79.86} & \textit{26.91} & \textit{158.62} & \textit{125.36} & \textit{48.67} & \textit{38.28} \\
\midrule
\multirow{9}{*}{PU2756} & Qwen3-VL-235B-A22B & \srprA{65.12} & \srprA{41.82} & \srprA{19.70} & \srprA{49.34} & \srprA{53.10} & \srprA{25.59} & \srprA{0.0312} & \srprA{0.0575} & \srprA{36.48} & \srprA{71.09} & \srprA{28.04} & \srprA{14.60} & \srprA{61.17} & \srprA{56.39} & \srprA{54.50} & \srprA{83.00} \\
 & Qwen3.8-27B & \srprA{73.74} & \srprA{47.11} & \srprA{12.23} & \srprA{53.60} & \srprA{54.92} & \srprA{27.63} & \srprA{0.0343} & \srprA{0.0610} & \srprA{62.26} & \srprA{84.72} & \srprA{30.57} & \srprA{\textbf{10.94}} & \srprA{29.63} & \srprA{26.80} & \srprA{40.74} & \srprA{62.89} \\
 & Qwen3.5-9B & 66.62 & 44.03 & 22.68 & \srprA{41.21} & \srprA{51.56} & \srprA{39.26} & \srprA{0.1186} & \srprA{0.0422} & \srprA{45.51} & \srprA{59.97} & \srprA{48.65} & \srprA{14.41} & \srprA{43.16} & \srprA{49.64} & \srprA{54.74} & \srprA{106.20} \\
 & GPT-6-Sol & \textbf{7.27} & \textbf{5.71} & \textbf{4.41} & \textbf{6.15} & \textbf{19.00} & \textbf{16.46} & \textbf{0.0138} & 0.0372 & \textbf{6.66} & \textbf{22.14} & \textbf{16.17} & \srprA{16.81} & \textbf{0.45} & \textbf{0.64} & \textbf{12.94} & \srprA{\textbf{11.68}} \\
 & Claude-Sonnet-4.5 & 35.08 & 25.72 & 19.83 & 35.79 & 45.06 & 61.73 & 0.0482 & \textbf{0.0274} & 36.44 & 49.34 & 51.74 & 12.64 & 25.46 & 21.94 & 51.41 & 18.36 \\
 & Gemma-3-27B & 101.69 & 75.00 & 31.26 & 83.29 & 22.07 & 46.69 & 0.2134 & 0.1543 & 67.95 & 23.35 & 29.62 & 11.23 & 103.23 & 87.26 & 37.58 & 47.88 \\
 & Gemma-4-31B-it & \srprA{30.66} & \srprA{27.52} & \srprA{11.01} & 31.97 & 54.80 & 27.44 & \srprA{0.0260} & \srprA{0.0392} & 34.23 & 61.59 & 32.32 & 13.16 & 25.36 & 34.58 & 50.72 & 77.13 \\
 & GLM-4.6V-Flash & 82.26 & 49.94 & \srprA{26.26} & \srprA{55.80} & \srprA{90.24} & \srprA{53.17} & \srprA{0.2878} & \srprA{0.2055} & \srprD{25.92} & \srprD{121.10} & \srprD{45.83} & \srprD{11.91} & \srprA{49.88} & \srprA{55.19} & \srprA{58.67} & \srprA{99.36} \\
 & \textit{GT mean} & \textit{199.32} & \textit{134.88} & \textit{31.38} & \textit{134.88} & \textit{74.66} & \textit{92.28} & \textit{0.9491} & \textit{1.0713} & \textit{134.88} & \textit{55.53} & \textit{84.54} & \textit{34.26} & \textit{186.96} & \textit{155.49} & \textit{65.38} & \textit{14.70} \\
\midrule

\multirow{9}{*}{TNUI-2021} & Qwen3-VL-235B-A22B & 58.73 & 38.53 & \srprA{29.62} & 48.65 & 28.21 & 22.83 & 0.0325 & 0.0453 & \srprA{39.11} & \srprA{40.36} & \srprA{19.52} & \srprA{13.72} & 53.20 & 49.50 & 53.78 & 53.73 \\
 & Qwen3.8-27B & 62.29 & 38.09 & 13.20 & 30.25 & 33.65 & 25.56 & 0.0302 & 0.0610 & 40.96 & 48.50 & 32.11 & 25.08 & 26.20 & 18.94 & 47.79 & 44.84 \\
 & Qwen3.5-9B & 54.47 & 39.49 & 24.95 & 34.70 & 32.35 & 28.04 & 0.0980 & 0.0294 & 40.60 & 37.16 & 28.99 & 28.57 & 51.56 & 50.87 & 52.31 & 54.14 \\
 & GPT-6-Sol & \textbf{6.09} & \textbf{4.26} & \textbf{5.22} & \textbf{5.27} & \textbf{15.45} & \textbf{16.00} & \textbf{0.0168} & 0.0358 & \textbf{4.70} & \textbf{17.32} & \textbf{17.75} & \textbf{9.91} & \textbf{0.43} & \textbf{0.52} & \textbf{17.56} & \textbf{14.86} \\
 & Claude-Sonnet-4.5 & 33.94 & 24.78 & 26.77 & 31.53 & 23.72 & 38.43 & 0.0379 & \textbf{0.0259} & 38.98 & 29.30 & 35.17 & 22.41 & 26.88 & 25.28 & 52.99 & 45.34 \\
 & Gemma-3-27B & 74.67 & 51.08 & 28.24 & 55.31 & 25.39 & 70.23 & 0.1674 & 0.1632 & 49.29 & 25.83 & 52.02 & 16.94 & 76.49 & 63.14 & 49.19 & 44.26 \\
 & Gemma-4-31B-it & 45.71 & 38.50 & 12.99 & 43.57 & 36.54 & 20.29 & 0.0304 & 0.0322 & 43.66 & 32.61 & 19.08 & 15.53 & 41.11 & 44.05 & 40.86 & 47.77 \\
 & GLM-4.6V-Flash & 84.64 & 55.01 & 27.64 & 50.85 & 32.56 & 32.82 & 0.2688 & 0.1783 & \srprA{52.94} & \srprA{45.63} & \srprA{20.26} & \srprA{21.67} & 84.64 & 74.70 & 49.65 & 48.74 \\
 & \textit{GT mean} & \textit{170.12} & \textit{118.32} & \textit{38.50} & \textit{118.32} & \textit{93.78} & \textit{124.81} & \textit{0.9486} & \textit{1.0690} & \textit{118.32} & \textit{77.99} & \textit{131.04} & \textit{49.81} & \textit{159.01} & \textit{137.37} & \textit{71.36} & \textit{66.05} \\
\bottomrule
\end{tabular}
}
\end{table*}

\providecommand{\srprA}[1]{\textcolor[rgb]{0,0.447,0.698}{#1}}
\providecommand{\srprB}[1]{\textcolor[rgb]{0,0.478,0.333}{#1}}
\providecommand{\srprC}[1]{\textcolor[rgb]{0.702,0.349,0}{#1}}
\providecommand{\srprD}[1]{\textcolor[rgb]{0.784,0.063,0.180}{#1}}

\begin{table*}[tp]
\centering
\caption{\textbf{Medical VLMs, Image + Overlay, anatomical biometry.} Mean absolute error (MAE; $\downarrow$) of medical VLMs on \textbf{Image + Overlay} ultrasound biometry tasks. OND: optic nerve diameter; ONSD: optic nerve sheath diameter; IMT: intima--media thickness; HC: head circumference. Distances and circumferences are in pixels, lumen area in $\mathrm{px}^2$. MAE is computed over numeric answers; color shows numeric parse rate (black: 100\%, \textcolor{blue}{blue}: $\geq75\%$, \protect\srprB{green}: $\geq50\%$,  \protect\srprC{orange} $\geq$25\%, \protect\srprD{red} $<$25\%). GT mean is the mean ground-truth value, in the same units.
\textbf{Bold}: lowest MAE per row among entries with parse rate $\geq$50\%.}
\label{tab:med_biometry_overlay_gu_style}
\scriptsize
\setlength{\tabcolsep}{3pt}
\renewcommand{\arraystretch}{1.08}
\resizebox{\textwidth}{!}{%
\begin{tabular}{llrrrrrrrr}
\toprule
\textbf{Dataset} & \textbf{Measurement} & \textbf{QoQ-Med-VL-7B} & \textbf{QoQ-Med-VL-32B} & \textbf{HuatuoGPT-Vision-7B} & \textbf{HuatuoGPT-Vision-34B} & \textbf{MedGemma-1.5-4B} & \textbf{MedGemma-27B} & \textbf{EchoVLM-v2-9B} & \textbf{GT mean} \\
\midrule
\multirow{2}{*}{OpticNerve} & OND (px) & 15.60 & \textbf{8.24} & 15.80 & 16.32 & 10.39 & 18.07 & 16.68 & \textit{27.67} \\
 & ONSD (px) & 33.64 & \textbf{25.79} & 37.83 & 42.30 & 41.27 & 41.54 & 38.02 & \textit{57.67} \\
\midrule
\multirow{3}{*}{CCAUI} & Lumen long axis (px) & 107.21 & 88.67 & 95.96 & 108.06 & 36.42 & \textbf{18.79} & 29.77 & \textit{136.96} \\
 & Lumen short axis (px) & 92.50 & 74.33 & 78.42 & 95.78 & \textbf{10.62} & 35.43 & 25.21 & \textit{114.40} \\
 & Lumen area (px$^2$) & 12198.99 & 11657.27 & 10324.58 & 11662.88 & 7083.67 & 5367.08 & \textbf{5258.66} & \textit{12472.13} \\
\midrule
CUBS & Mean IMT (px) & \srprA{9.33} & \textbf{5.52} & 9.39 & \srprA{8.74} & 9.32 & 21.91 & 6.11 & \textit{9.92} \\
\midrule
HC18 & Head circumference (px) & 1030.75 & 917.70 & 1211.24 & \srprA{977.87} & 456.27 & 1027.69 & \textbf{305.88} & \textit{1263.39} \\
\midrule
FP & Head circumference (px) & 1320.23 & 1157.55 & 1366.01 & \srprA{1256.95} & 771.88 & 1347.46 & \textbf{594.03} & \textit{1562.84} \\
\midrule
UCL & Head circumference (px) & 1434.74 & 1249.69 & 1515.69 & \srprA{1262.95} & 1033.52 & 1386.53 & \textbf{942.60} & \textit{1658.03} \\
\bottomrule
\end{tabular}}
\end{table*}

\begin{table*}[tp]
\centering
\caption{\textbf{General-purpose VLMs, Image + Overlay, anatomical biometry.} Mean absolute error (MAE; $\downarrow$) of general-purpose VLMs on \textbf{Image + Overlay} ultrasound biometry tasks. OND: optic nerve diameter; ONSD: optic nerve sheath diameter; IMT: intima--media thickness; HC: head circumference. Distances and circumferences are in pixels, lumen area in $\mathrm{px}^2$. MAE is computed over numeric answers; color shows numeric parse rate (black: 100\%, \textcolor{blue}{blue}: $\geq75\%$, \protect\srprB{green}: $\geq50\%$,  \protect\srprC{orange} $\geq$25\%, \protect\srprD{red} $<$25\%). GT mean is the mean ground-truth value, in the same units.
\textbf{Bold}: lowest MAE per row among entries with parse rate $\geq$50\%.}
\label{tab:general_biometry_overlay_gu_style}
\scriptsize
\setlength{\tabcolsep}{3pt}
\renewcommand{\arraystretch}{1.08}
\resizebox{\textwidth}{!}{%
\begin{tabular}{llrrrrrrrrr}
\toprule
\textbf{Dataset} & \textbf{Measurement} & \textbf{Qwen3-VL-235B-A22B} & \textbf{Qwen3.8-27B} & \textbf{Qwen3.5-9B} & \textbf{GPT-6-Sol} & \textbf{Claude-Sonnet-4.5} & \textbf{Gemma-3-27B} & \textbf{Gemma-4-31B-it} & \textbf{GLM-4.6V-Flash} & \textbf{GT mean} \\
\midrule
\multirow{2}{*}{OpticNerve} & OND (px) & 16.04 & 6.18 & 16.86 & \textbf{2.88} & 5.74 & 9.48 & 4.07 & 16.47 & \textit{27.67} \\
 & ONSD (px) & 38.61 & 10.04 & 39.18 & \textbf{3.04} & 17.38 & 29.13 & 8.31 & 36.70 & \textit{57.67} \\
\midrule
\multirow{3}{*}{CCAUI} & Lumen long axis (px) & 90.81 & 30.98 & 63.60 & \textbf{2.37} & 20.87 & 89.91 & 22.37 & 102.18 & \textit{136.96} \\
 & Lumen short axis (px) & 74.14 & 21.17 & 53.17 & \textbf{1.91} & 24.12 & 84.54 & 22.34 & 86.41 & \textit{114.40} \\
 & Lumen area (px$^2$) & 10946.11 & 4650.91 & 8937.14 & \textbf{216.79} & 3961.87 & 11887.72 & 4132.84 & 11401.42 & \textit{12472.13} \\
\midrule
CUBS & Mean IMT (px) & 6.92 & 5.71 & 5.93 & \textbf{0.83} & 2.98 & 3.37 & 4.53 & 4.46 & \textit{9.92} \\
\midrule
HC18 & Head circumference (px) & \srprA{341.36} & 635.80 & \srprA{583.06} & \textbf{2.33} & 567.50 & 1063.32 & \srprA{165.88} & \srprA{909.21} & \textit{1263.39} \\
\midrule
FP & Head circumference (px) & \srprB{504.62} & 697.95 & \srprA{720.90} & \textbf{2.00} & 782.80 & 1330.18 & \srprA{160.21} & 1148.82 & \textit{1562.84} \\
\midrule
UCL & Head circumference (px) & \srprC{648.58} & 793.81 & \srprA{1155.21} & \textbf{4.37} & 838.35 & 1386.02 & \srprA{350.71} & \srprA{1270.46} & \textit{1658.03} \\
\bottomrule
\end{tabular}}
\end{table*}
\providecommand{\srprA}[1]{\textcolor[rgb]{0,0.447,0.698}{#1}}%
\providecommand{\srprB}[1]{\textcolor[rgb]{0,0.478,0.333}{#1}}%
\providecommand{\srprC}[1]{\textcolor[rgb]{0.702,0.349,0}{#1}}%
\providecommand{\srprD}[1]{\textcolor[rgb]{0.784,0.063,0.180}{#1}}%
\begin{table*}[t]
\centering
\caption{\textbf{Medical VLMs, Image + Overlay, GU-Biometry.} MAE ($\downarrow$) of medical VLMs on the GU-Biometry tasks (\textbf{Overlay}).
A4C: apical four-chamber; PLAX/PSAX: parasternal long/short axis; IVC: inferior vena cava;
FA: fetal abdomen; FUGC: transvaginal cervix; AOP: intrapartum angle of progression.
Errors are in pixels except the angle of progression (degrees).
MAE is computed over samples with a numeric answer; text color gives the parse rate (\% of samples with a numeric answer; black: 100\%, \textcolor{blue}{blue}: $\geq75\%$, \protect\srprB{green}: $\geq50\%$,  \protect\srprC{orange} $\geq$25\%, \protect\srprD{red} $<$25\%).
\textit{GT mean}: average ground-truth value of the measurement in that dataset (same units), shown for scale.
\textbf{Bold}: lowest MAE per row among entries with parse rate $\geq$50\%.}
\label{tab:gu_biometry_results_overlay}
\scriptsize
\setlength{\tabcolsep}{4.0pt}
\renewcommand{\arraystretch}{1.08}
\begin{tabular}{llcccccccc}
\toprule
\textbf{Dataset} & \textbf{Measurement} &
\begin{tabular}[c]{@{}c@{}}QoQ-Med\\VL-7B\end{tabular} &
\begin{tabular}[c]{@{}c@{}}QoQ-Med\\VL-32B\end{tabular} &
\begin{tabular}[c]{@{}c@{}}HuatuoGPT\\Vision-7B\end{tabular} &
\begin{tabular}[c]{@{}c@{}}HuatuoGPT\\Vision-34B\end{tabular} &
\begin{tabular}[c]{@{}c@{}}MedGemma\\1.5-4B\end{tabular} &
\begin{tabular}[c]{@{}c@{}}MedGemma\\27B\end{tabular} &
\begin{tabular}[c]{@{}c@{}}EchoVLM-v2\\9B\end{tabular} &
\begin{tabular}[c]{@{}c@{}}\textit{GT}\\\textit{mean}\end{tabular}
\\
\midrule
\multirow{8}{*}{A4C}
& LV longitudinal ($px$) & 172.60 & \textbf{48.47} & 130.55 & 262.77 & 163.97 & 69.74 & 120.30 & \textit{221.50} \\
& LV transverse ($px$) & 91.15 & 38.95 & 72.23 & 256.35 & 84.86 & \textbf{29.61} & 66.28 & \textit{130.80} \\
& RV longitudinal ($px$) & 161.80 & \textbf{61.32} & 114.58 & 186.75 & 170.10 & 65.91 & 73.91 & \textit{202.60} \\
& RV transverse ($px$) & 59.00 & 30.65 & 38.94 & 173.06 & 64.24 & \textbf{22.89} & 71.55 & \textit{90.46} \\
& LA longitudinal ($px$) & 98.65 & \textbf{36.68} & 67.35 & 278.78 & 93.43 & 43.60 & 66.36 & \textit{136.50} \\
& LA transverse ($px$) & 66.88 & \textbf{26.61} & 41.47 & 226.49 & 58.38 & 35.24 & 30.19 & \textit{96.95} \\
& RA longitudinal ($px$) & 76.25 & 30.88 & 61.69 & 252.39 & 86.60 & \srprA{\textbf{28.43}} & 99.07 & \textit{112.95} \\
& RA transverse ($px$) & 64.57 & \textbf{32.83} & 40.40 & 197.47 & 71.04 & \srprA{33.65} & 46.31 & \textit{93.88} \\
\midrule
\multirow{11}{*}{PLAX}
& LV internal diameter ($px$) & 137.64 & 42.76 & 100.49 & 127.55 & 101.91 & \textbf{25.85} & 115.90 & \textit{162.45} \\
& IVS thickness ($px$) & 22.13 & 8.15 & 45.40 & 27.72 & 21.87 & \textbf{7.52} & 19.43 & \textit{31.78} \\
& LVPW thickness ($px$) & 25.88 & 11.69 & 45.34 & 29.31 & 23.50 & \textbf{8.42} & 21.58 & \textit{34.28} \\
& RV diameter ($px$) & 78.08 & \textbf{23.87} & 71.34 & \srprA{66.86} & 65.09 & 42.11 & 66.07 & \textit{94.10} \\
& RVOT diameter ($px$) & 85.64 & 35.31 & 69.34 & \srprA{59.72} & 79.07 & \textbf{32.16} & 46.47 & \textit{98.87} \\
& LVOT diameter ($px$) & 54.62 & 32.05 & 59.89 & \srprA{118.81} & 64.88 & \textbf{15.62} & 45.79 & \textit{72.34} \\
& Aortic valve opening ($px$) & 51.44 & 28.69 & 62.32 & \srprA{58.09} & 61.39 & \textbf{17.80} & 45.71 & \textit{71.22} \\
& Aortic annulus ($px$) & 67.70 & 43.26 & 78.87 & \srprA{52.77} & 72.67 & \textbf{24.76} & 53.61 & \textit{89.34} \\
& Sinotubular junction ($px$) & 55.48 & 29.54 & 67.14 & \srprA{76.33} & 65.03 & \textbf{20.56} & 47.22 & \textit{76.01} \\
& Ascending aorta ($px$) & 53.86 & 29.52 & 64.79 & \srprA{81.50} & 65.91 & \textbf{24.26} & 47.75 & \textit{76.53} \\
& LA diameter ($px$) & 88.96 & \textbf{27.89} & 85.15 & 90.91 & 71.47 & 48.16 & 43.82 & \textit{108.39} \\
\midrule
\multirow{2}{*}{PSAX}
& RVOT diameter ($px$) & 65.55 & \textbf{26.81} & 59.57 & \srprA{61.46} & 71.51 & 31.08 & 37.26 & \textit{84.94} \\
& Pulmonary artery diameter ($px$) & 50.30 & 28.83 & 42.12 & \srprA{57.22} & 77.19 & \textbf{24.25} & 35.84 & \textit{68.90} \\
\midrule
IVC & IVC diameter ($px$) & 14.78 & 54.89 & 17.42 & \srprB{128.57} & 25.73 & 66.06 & \textbf{9.92} & \textit{26.23} \\
\midrule
FA & Abdominal circumference ($px$) & 1147.71 & 923.86 & 1237.14 & 1058.44 & \textbf{341.29} & \srprA{1096.87} & 684.30 & \textit{1279.46} \\
\midrule
Femur & Femur length ($px$) & 239.74 & \textbf{62.25} & 163.34 & 273.47 & 245.03 & 103.82 & 130.71 & \textit{342.13} \\
\midrule
FUGC & Cervical length ($px$) & 89.58 & 43.47 & 111.41 & 102.32 & 169.94 & 78.01 & \textbf{40.71} & \textit{187.08} \\
\midrule
\multirow{2}{*}{AOP}
& Angle of progression ($^\circ$) & 26.75 & 45.39 & \textbf{14.12} & 30.83 & 15.37 & 46.18 & 28.60 & \textit{91.18} \\
& Head--symphysis distance ($px$) & 22.79 & \textbf{22.71} & 42.69 & \srprA{51.00} & 79.55 & 56.14 & 73.72 & \textit{83.44} \\
\bottomrule
\end{tabular}
\end{table*}

\begin{table*}[t]
\centering
\caption{\textbf{General-purpose VLMs, Image + Overlay, GU-Biometry.} MAE ($\downarrow$) of general-purpose VLMs on the GU-Biometry tasks (\textbf{Overlay}). A4C: apical four-chamber; PLAX/PSAX: parasternal long/short axis; IVC: inferior vena cava; FA: fetal abdomen; FUGC: transvaginal cervix; AOP: intrapartum angle of progression. Errors are in pixels except the angle of progression (degrees). MAE is computed over samples with a numeric answer; text color gives the parse rate (\% of samples with a numeric answer; black 100\%, \protect\srprA{blue} $\geq$75\%, \protect\srprB{green} $\geq$50\%, \protect\srprC{orange} $\geq$25\%, \protect\srprD{red} $<$25\%); \protect\srprD{---} means no numeric answer. \textbf{Bold}: lowest MAE per row among entries with parse rate $\geq$50\%. \textit{GT mean}: average ground-truth value of the measurement in that dataset (same units), shown for scale.}
\label{tab:gu_biometry_general_vlm_overlay}
\scriptsize
\setlength{\tabcolsep}{4.0pt}
\renewcommand{\arraystretch}{1.08}
\begin{tabular}{llccccccccc}
\toprule
\textbf{Dataset} & \textbf{Measurement} & \begin{tabular}[c]{@{}c@{}}Qwen3-VL\\235B-A22B\end{tabular} & \begin{tabular}[c]{@{}c@{}}Qwen3.8\\27B\end{tabular} & \begin{tabular}[c]{@{}c@{}}Qwen3.5\\9B\end{tabular} & \begin{tabular}[c]{@{}c@{}}GPT-6\\Sol\end{tabular} & \begin{tabular}[c]{@{}c@{}}Claude\\Sonnet-4.5\end{tabular} & \begin{tabular}[c]{@{}c@{}}Gemma-3\\27B\end{tabular} & \begin{tabular}[c]{@{}c@{}}Gemma-4\\31B-it\end{tabular} & \begin{tabular}[c]{@{}c@{}}GLM-4.6V\\Flash\end{tabular} & \begin{tabular}[c]{@{}c@{}}\textit{GT}\\\textit{mean}\end{tabular}  \\
\midrule
\multirow{8}{*}{A4C}
& LV longitudinal ($px$) & 62.92 & 43.69 & 60.12 & \textbf{10.94} & 45.63 & 40.68 & 61.16 & 69.76 & \textit{221.50} \\
& LV transverse ($px$) & 26.88 & 16.76 & 35.45 & \textbf{6.14} & 39.98 & 28.75 & 22.59 & 41.27 & \textit{130.80} \\
& RV longitudinal ($px$) & 60.64 & 45.81 & 52.25 & \textbf{22.56} & 54.12 & 42.10 & 57.13 & 59.47 & \textit{202.60} \\
& RV transverse ($px$) & 25.54 & 21.29 & 33.54 & \textbf{2.26} & 23.08 & 21.27 & 37.84 & 29.59 & \textit{90.46} \\
& LA longitudinal ($px$) & 36.83 & 36.54 & 55.68 & \textbf{5.37} & 19.93 & 41.46 & 24.40 & 40.12 & \textit{136.50} \\
& LA transverse ($px$) & 26.17 & 15.12 & 37.86 & \textbf{4.46} & 25.11 & 25.18 & 21.37 & 34.76 & \textit{96.95} \\
& RA longitudinal ($px$) & 17.52 & 32.80 & 60.65 & \textbf{13.79} & 19.62 & 43.60 & 49.99 & 34.68 & \textit{112.95} \\
& RA transverse ($px$) & 21.14 & 12.52 & 33.93 & \textbf{2.22} & 27.57 & 24.43 & 24.49 & 25.78 & \textit{93.88} \\
\midrule
\multirow{11}{*}{PLAX}
& LV internal diameter ($px$) & 54.78 & 24.85 & 31.80 & \textbf{3.79} & 38.09 & 71.39 & 27.75 & 68.08 & \textit{162.45} \\
& IVS thickness ($px$) & 8.35 & 11.55 & 20.52 & \textbf{2.69} & 15.58 & 25.73 & 9.73 & 13.96 & \textit{31.78} \\
& LVPW thickness ($px$) & 8.13 & 11.75 & 23.58 & \textbf{1.88} & 20.41 & 13.02 & 7.10 & \srprA{9.89} & \textit{34.28} \\
& RV diameter ($px$) & 32.01 & 22.86 & 56.74 & \textbf{6.18} & 22.76 & 31.62 & 39.75 & \srprA{68.87} & \textit{94.10} \\
& RVOT diameter ($px$) & 44.62 & 17.71 & 52.92 & \textbf{5.71} & 28.15 & 34.49 & 27.71 & \srprA{78.07} & \textit{98.87} \\
& LVOT diameter ($px$) & 35.74 & 11.28 & \srprA{55.23} & \textbf{5.73} & 23.18 & 21.65 & 23.04 & 57.69 & \textit{72.34} \\
& Aortic valve opening ($px$) & 37.05 & 11.75 & \srprA{53.63} & \textbf{4.84} & 23.66 & 35.60 & 14.06 & 59.04 & \textit{71.22} \\
& Aortic annulus ($px$) & 53.63 & 21.91 & \srprA{67.20} & \textbf{2.42} & 35.81 & 45.48 & 15.32 & 76.74 & \textit{89.34} \\
& Sinotubular junction ($px$) & 38.02 & 14.60 & \srprA{55.68} & \textbf{3.52} & 29.05 & 26.46 & 12.89 & 60.71 & \textit{76.01} \\
& Ascending aorta ($px$) & 37.24 & 15.98 & \srprA{56.05} & \textbf{3.43} & 26.27 & 22.81 & 14.10 & 59.52 & \textit{76.53} \\
& LA diameter ($px$) & \srprA{48.27} & 19.41 & \srprA{33.30} & \textbf{7.32} & 30.94 & 52.91 & \srprA{40.18} & 41.65 & \textit{108.39} \\
\midrule
\multirow{2}{*}{PSAX}
& RVOT diameter ($px$) & 37.57 & 10.89 & 24.49 & \textbf{1.78} & 18.07 & 30.49 & 27.69 & 61.66 & \textit{84.94} \\
& Pulmonary artery diameter ($px$) & 26.94 & 10.59 & 18.34 & \textbf{2.03} & 20.01 & 21.79 & 14.38 & 47.02 & \textit{68.90} \\
\midrule
IVC & IVC diameter ($px$) & 11.12 & 7.57 & 10.07 & \textbf{1.53} & 32.57 & 8.90 & 6.12 & 14.22 & \textit{26.23} \\
\midrule
FA & Abdominal circumference ($px$) & 667.14 & 730.36 & 531.60 & \textbf{4.67} & 507.31 & 1045.50 & \srprA{105.29} & 727.37 & \textit{1279.46} \\
\midrule
Femur & Femur length ($px$) & 61.21 & 17.11 & 53.69 & \textbf{3.53} & 17.83 & 210.55 & 43.45 & 209.76 & \textit{342.13} \\
\midrule
FUGC & Cervical length ($px$) & 27.58 & 20.07 & 21.13 & \textbf{3.55} & 23.59 & 102.93 & \srprA{40.06} & 116.40 & \textit{187.08} \\
\midrule
\multirow{2}{*}{AOP}
& Angle of progression ($^\circ$) & 26.61 & 25.39 & \srprA{34.71} & \textbf{0.37} & 31.30 & 46.19 & 25.38 & 26.68 & \textit{91.18} \\
& Head--symphysis distance ($px$) & 18.29 & 11.36 & \srprA{40.51} & \textbf{0.90} & 21.16 & 48.15 & 24.51 & 18.65 & \textit{83.44} \\
\bottomrule
\end{tabular}
\end{table*}

%% file: tables/results_image_only.tex
\providecommand{\srprA}[1]{\textcolor[rgb]{0,0.447,0.698}{#1}}%
\providecommand{\srprB}[1]{\textcolor[rgb]{0,0.478,0.333}{#1}}%
\providecommand{\srprC}[1]{\textcolor[rgb]{0.702,0.349,0}{#1}}%
\providecommand{\srprD}[1]{\textcolor[rgb]{0.784,0.063,0.180}{#1}}%
\begin{table*}[tp]
\centering
\caption{\textbf{Medical VLMs, Image Only, breast datasets.} Mean absolute error (MAE; $\downarrow$) of medical VLMs on \textbf{Image Only} radiomic-style quantification, breast datasets (non-breast datasets: Table~\ref{tab:medvlm_image_only_measurements_other}). Units are listed under each measurement (px: pixels; deg: degrees; GL: gray level, 0--255; ratio: dimensionless). \textbf{Bold}: lowest MAE per dataset and measurement among entries with a parse rate of at least 50\%. MAE is computed over samples with a numeric answer; text color gives the parse rate (\% of samples with a numeric answer; black 100\%, \protect\srprA{blue} $\geq$75\%, \protect\srprB{green} $\geq$50\%, \protect\srprC{orange} $\geq$25\%, \protect\srprD{red} $<$25\%); \protect\srprD{---}: no numeric answer, so no MAE. Images were given to every model at their original resolution, and length errors are in original-image pixels. \textit{GT mean}: average ground-truth value of the measurement in that dataset (same units), shown for scale.}
\label{tab:medvlm_image_only_measurements}
\scriptsize
\setlength{\tabcolsep}{2pt}
\renewcommand{\arraystretch}{1.05}
\resizebox{\ifdim\width>\textwidth\textwidth\else\width\fi}{!}{%
\begin{tabular}{@{}ll@{\hspace{\dimexpr2\tabcolsep+4pt\relax}}rr@{\hspace{\dimexpr2\tabcolsep+4pt\relax}}r@{\hspace{\dimexpr2\tabcolsep+4pt\relax}}rrr@{\hspace{\dimexpr2\tabcolsep+4pt\relax}}rr@{\hspace{\dimexpr2\tabcolsep+4pt\relax}}rrrr@{\hspace{\dimexpr2\tabcolsep+4pt\relax}}rrrr@{}}
\toprule
 &  & \multicolumn{2}{c}{\textbf{Shape}} & \multicolumn{1}{c}{\textbf{Orient.}} & \multicolumn{3}{c}{\textbf{Margin}} & \multicolumn{2}{c}{\textbf{Border}} & \multicolumn{4}{c}{\textbf{Echo pattern}} & \multicolumn{4}{c}{\textbf{Posterior feature}} \\
\cmidrule(lr){3-4} \cmidrule(lr){5-5} \cmidrule(lr){6-8} \cmidrule(lr){9-10} \cmidrule(lr){11-14} \cmidrule(lr){15-18}
\textbf{Dataset} & \textbf{Model} & \multicolumn{1}{c}{\begin{tabular}[b]{@{}c@{}}Long\\axis\end{tabular}} & \multicolumn{1}{c}{\begin{tabular}[b]{@{}c@{}}Short\\axis\end{tabular}} & \multicolumn{1}{c}{$\theta$} & \multicolumn{1}{c}{\begin{tabular}[b]{@{}c@{}}Short\\axis\end{tabular}} & \multicolumn{1}{c}{\begin{tabular}[b]{@{}c@{}}Inner\\med.\end{tabular}} & \multicolumn{1}{c}{\begin{tabular}[b]{@{}c@{}}Outer\\med.\end{tabular}} & \multicolumn{1}{c}{\begin{tabular}[b]{@{}c@{}}Sol.\\proxy\end{tabular}} & \multicolumn{1}{c}{\begin{tabular}[b]{@{}c@{}}Perim./\\hull\end{tabular}} & \multicolumn{1}{c}{\begin{tabular}[b]{@{}c@{}}Short\\axis\end{tabular}} & \multicolumn{1}{c}{\begin{tabular}[b]{@{}c@{}}Core\\med.\end{tabular}} & \multicolumn{1}{c}{\begin{tabular}[b]{@{}c@{}}Ref.\\med.\end{tabular}} & \multicolumn{1}{c}{IQR} & \multicolumn{1}{c}{\begin{tabular}[b]{@{}c@{}}BBox\\W\end{tabular}} & \multicolumn{1}{c}{\begin{tabular}[b]{@{}c@{}}BBox\\H\end{tabular}} & \multicolumn{1}{c}{\begin{tabular}[b]{@{}c@{}}Post.\\med.\end{tabular}} & \multicolumn{1}{c}{\begin{tabular}[b]{@{}c@{}}Ref.\\med.\end{tabular}} \\
 &  & \multicolumn{1}{c}{\textit{px}} & \multicolumn{1}{c}{\textit{px}} & \multicolumn{1}{c}{\textit{deg}} & \multicolumn{1}{c}{\textit{px}} & \multicolumn{1}{c}{\textit{GL}} & \multicolumn{1}{c}{\textit{GL}} & \multicolumn{1}{c}{\textit{ratio}} & \multicolumn{1}{c}{\textit{ratio}} & \multicolumn{1}{c}{\textit{px}} & \multicolumn{1}{c}{\textit{GL}} & \multicolumn{1}{c}{\textit{GL}} & \multicolumn{1}{c}{\textit{GL}} & \multicolumn{1}{c}{\textit{px}} & \multicolumn{1}{c}{\textit{px}} & \multicolumn{1}{c}{\textit{GL}} & \multicolumn{1}{c}{\textit{GL}} \\
\midrule
\multirow{8}{*}{BUS-COT}
 & QoQ-Med-VL-7B & 87.58 & 52.27 & \srprA{29.72} & 60.18 & 34.90 & 48.57 & \srprA{0.1406} & \srprA{0.1024} & 41.45 & 50.04 & 40.14 & 12.90 & 63.96 & 41.21 & 48.18 & 57.71 \\
 & QoQ-Med-VL-32B & \srprA{90.20} & \srprA{50.62} & \srprA{\textbf{27.10}} & \srprA{46.52} & \srprA{33.69} & \srprA{32.49} & \srprA{0.1069} & \srprA{0.1933} & \srprA{42.71} & \srprA{44.75} & \srprA{35.39} & \srprA{\textbf{10.22}} & \srprA{81.46} & \srprA{45.22} & \srprA{\textbf{36.67}} & \srprA{\textbf{40.40}} \\
 & HuatuoGPT-Vision-7B & 66.28 & 43.03 & \srprA{33.45} & \srprA{51.93} & \srprA{64.76} & \srprA{39.45} & 0.1376 & 0.1977 & \srprA{35.14} & \srprA{73.83} & \srprA{\textbf{33.41}} & \srprA{11.87} & \srprA{54.75} & \srprA{48.19} & \srprA{63.53} & \srprA{70.02} \\
 & HuatuoGPT-Vision-34B & \srprA{101.27} & \srprA{60.65} & \srprA{49.55} & \srprA{59.41} & \srprA{38.67} & \srprA{35.40} & \srprA{\textbf{0.0857}} & \srprA{0.1322} & \srprA{47.63} & \srprA{43.84} & \srprA{39.38} & \srprA{25.84} & \srprA{71.68} & \srprA{46.63} & \srprA{68.10} & \srprA{74.96} \\
 & MedGemma-1.5-4B & 44.16 & 23.32 & 59.06 & 82.22 & 52.54 & 36.68 & \srprD{---} & \srprD{---} & \srprD{86.76} & \srprD{137.36} & \srprD{81.30} & \srprD{14.96} & \srprD{---} & \srprD{---} & \srprD{---} & \srprD{---} \\
 & MedGemma-27B & 86.79 & 50.25 & 46.85 & 46.37 & 62.10 & \textbf{23.13} & 0.1216 & 0.2087 & 34.60 & 76.94 & 58.24 & 23.72 & 96.76 & 51.03 & 58.49 & 69.12 \\
 & EchoVLM-v2-9B & \srprA{\textbf{30.04}} & \srprA{\textbf{19.84}} & \srprA{53.21} & \srprA{\textbf{28.23}} & \srprA{\textbf{33.26}} & \srprA{45.88} & \srprA{0.1481} & \srprA{\textbf{0.0699}} & \srprA{\textbf{27.57}} & \srprA{\textbf{23.66}} & \srprA{48.37} & \srprA{11.52} & \srprA{\textbf{36.10}} & \srprA{\textbf{25.71}} & \srprA{65.01} & \srprA{84.35} \\
 & \textit{GT mean} & \textit{146.28} & \textit{91.11} & \textit{16.72} & \textit{91.11} & \textit{60.38} & \textit{89.67} & \textit{0.9429} & \textit{1.1240} & \textit{91.11} & \textit{42.60} & \textit{88.06} & \textit{22.03} & \textit{143.20} & \textit{98.94} & \textit{64.90} & \textit{55.58} \\
\midrule
\multirow{8}{*}{BUS-UC}
 & QoQ-Med-VL-7B & 65.16 & 38.75 & \textbf{26.48} & 56.04 & 53.88 & 33.67 & \srprA{0.1158} & \srprA{0.1130} & 36.07 & 58.68 & \textbf{33.46} & 15.80 & \textbf{43.93} & \textbf{29.47} & 50.32 & 56.70 \\
 & QoQ-Med-VL-32B & \srprA{78.26} & \srprA{44.90} & \srprA{27.23} & \srprA{40.69} & \srprA{38.98} & \srprA{35.67} & \srprA{0.1024} & \srprA{0.1694} & \srprA{36.89} & \srprA{49.70} & \srprA{40.47} & \srprA{11.87} & \srprA{69.48} & \srprA{39.07} & \srprA{\textbf{38.10}} & \srprA{\textbf{44.28}} \\
 & HuatuoGPT-Vision-7B & 48.23 & 28.25 & 30.10 & 38.43 & \srprA{77.10} & \srprA{43.36} & 0.1147 & 0.1842 & 29.68 & 85.83 & 39.64 & 13.66 & 52.40 & 39.57 & 59.42 & 65.95 \\
 & HuatuoGPT-Vision-34B & \srprA{93.67} & \srprA{56.83} & \srprA{30.80} & 51.64 & 57.54 & 47.21 & \srprA{\textbf{0.0707}} & \srprA{0.1130} & 38.34 & 43.29 & 38.19 & 29.68 & 65.29 & 44.35 & 65.98 & 73.44 \\
 & MedGemma-1.5-4B & 45.08 & 25.94 & 49.74 & 79.32 & 66.45 & 53.06 & \srprD{---} & \srprD{---} & \srprD{90.54} & \srprD{151.36} & \srprD{97.73} & \srprD{7.04} & \srprD{---} & \srprD{---} & \srprD{---} & \srprD{---} \\
 & MedGemma-27B & 63.99 & 40.22 & 30.28 & 38.19 & 88.00 & \textbf{21.93} & 0.0966 & 0.1945 & 27.44 & 86.05 & 64.29 & 29.36 & 78.21 & 44.70 & 53.01 & 64.35 \\
 & EchoVLM-v2-9B & \textbf{24.69} & \textbf{16.14} & 34.88 & \textbf{25.13} & \textbf{25.32} & 54.63 & 0.1229 & \textbf{0.0604} & \textbf{25.43} & \textbf{20.25} & 54.60 & \textbf{9.49} & 44.82 & 33.54 & 58.03 & 77.55 \\
 & \textit{GT mean} & \textit{130.25} & \textit{83.47} & \textit{21.87} & \textit{83.47} & \textit{43.82} & \textit{77.70} & \textit{0.9179} & \textit{1.1093} & \textit{83.47} & \textit{33.93} & \textit{81.09} & \textit{15.13} & \textit{127.91} & \textit{93.70} & \textit{68.62} & \textit{60.39} \\
\midrule
\multirow{8}{*}{BUS-UCLM}
 & QoQ-Med-VL-7B & 184.90 & 116.47 & \textbf{25.03} & 122.22 & \textbf{28.06} & 32.36 & \srprA{0.1516} & \srprA{0.1290} & 95.38 & 70.34 & \textbf{25.30} & 13.08 & 127.31 & 88.11 & 55.86 & 48.50 \\
 & QoQ-Med-VL-32B & 138.91 & 81.56 & \srprA{27.38} & 76.30 & 32.45 & \textbf{22.26} & \srprA{\textbf{0.1044}} & \srprA{0.1450} & 69.16 & 58.65 & 27.89 & \textbf{9.59} & \srprA{108.92} & \srprA{73.01} & \srprA{\textbf{32.14}} & \srprA{\textbf{25.47}} \\
 & HuatuoGPT-Vision-7B & 129.20 & 86.28 & 31.71 & 134.16 & \srprA{73.22} & \srprA{50.02} & 0.1705 & 0.1957 & 87.54 & 90.08 & 40.89 & 10.68 & 140.24 & 105.84 & 59.22 & 57.04 \\
 & HuatuoGPT-Vision-34B & 213.98 & 131.01 & \srprA{32.24} & 136.10 & 44.78 & 54.88 & \srprA{0.1622} & \srprA{0.0734} & 122.02 & 39.86 & 39.04 & 18.34 & 145.20 & 101.29 & 67.00 & 64.49 \\
 & MedGemma-1.5-4B & 118.62 & 74.75 & 52.81 & 75.66 & 60.31 & 40.52 & \srprD{---} & \srprD{---} & \srprD{91.43} & \srprD{119.70} & \srprD{46.90} & \srprD{7.03} & \srprD{---} & \srprD{---} & \srprD{---} & \srprD{---} \\
 & MedGemma-27B & 175.22 & 111.41 & 31.71 & 112.71 & 75.88 & 22.86 & 0.1717 & 0.1520 & 99.19 & 94.93 & 70.95 & 26.70 & 168.58 & 115.51 & 58.78 & 61.79 \\
 & EchoVLM-v2-9B & \textbf{72.76} & \textbf{57.01} & 32.60 & \textbf{61.99} & 29.99 & 49.14 & 0.1870 & \textbf{0.0704} & \textbf{57.87} & \textbf{24.60} & 54.67 & 11.00 & \textbf{75.01} & \textbf{50.00} & 58.46 & 70.46 \\
 & \textit{GT mean} & \textit{256.07} & \textit{160.23} & \textit{18.86} & \textit{160.23} & \textit{52.12} & \textit{74.55} & \textit{0.9617} & \textit{1.0720} & \textit{160.23} & \textit{24.41} & \textit{74.00} & \textit{18.40} & \textit{246.23} & \textit{173.15} & \textit{59.85} & \textit{61.24} \\
\midrule
\multirow{8}{*}{BUSBRA}
 & QoQ-Med-VL-7B & 105.88 & 59.95 & 32.04 & 59.84 & \textbf{27.78} & 65.03 & 0.1442 & 0.1081 & 49.50 & 47.58 & 52.63 & 14.69 & 87.56 & 51.42 & 46.02 & 43.09 \\
 & QoQ-Med-VL-32B & \srprA{84.78} & \srprA{44.33} & \srprA{\textbf{25.30}} & \srprA{40.05} & \srprA{37.08} & \srprA{34.67} & \srprA{0.0902} & \srprA{0.1844} & \srprA{35.22} & \srprA{48.40} & \srprA{\textbf{34.62}} & \srprA{12.15} & 76.87 & 37.70 & \textbf{32.92} & \textbf{31.21} \\
 & HuatuoGPT-Vision-7B & \srprA{84.17} & \srprA{48.81} & 35.41 & \srprA{56.07} & \srprA{57.75} & \srprA{38.22} & 0.1011 & 0.1955 & \srprA{49.92} & \srprA{57.15} & \srprA{36.93} & \srprA{11.91} & \srprA{80.40} & \srprA{70.19} & 54.62 & 52.80 \\
 & HuatuoGPT-Vision-34B & \srprA{113.13} & \srprA{64.25} & \srprA{43.95} & \srprA{61.44} & \srprA{33.37} & \srprA{42.23} & \srprA{\textbf{0.0829}} & \srprA{0.1157} & \srprA{53.61} & \srprA{39.74} & \srprA{53.97} & \srprA{20.18} & \srprA{96.98} & \srprA{62.54} & \srprA{66.13} & \srprA{65.81} \\
 & MedGemma-1.5-4B & 73.65 & \srprA{46.38} & 58.39 & 84.74 & 47.16 & \textbf{33.51} & \srprD{---} & \srprD{---} & \srprD{110.16} & \srprD{111.47} & \srprD{44.54} & \srprD{14.16} & \srprD{---} & \srprD{---} & \srprD{---} & \srprD{---} \\
 & MedGemma-27B & 79.74 & 42.83 & 39.72 & 37.60 & 55.05 & 34.07 & 0.1213 & 0.1907 & \textbf{31.40} & 63.07 & 47.52 & 26.43 & 87.46 & 44.73 & 47.68 & 49.89 \\
 & EchoVLM-v2-9B & \textbf{35.41} & \textbf{23.42} & 47.70 & \textbf{36.83} & 35.77 & 38.36 & 0.1337 & \textbf{0.0706} & 35.64 & \textbf{31.38} & 40.70 & \textbf{10.99} & \textbf{49.01} & \textbf{28.79} & 46.12 & 60.37 \\
 & \textit{GT mean} & \textit{144.56} & \textit{84.51} & \textit{14.70} & \textit{84.51} & \textit{68.92} & \textit{102.48} & \textit{0.9325} & \textit{1.1084} & \textit{84.51} & \textit{57.47} & \textit{104.27} & \textit{18.36} & \textit{144.45} & \textit{93.15} & \textit{81.15} & \textit{81.99} \\
\midrule
\multirow{8}{*}{\begin{tabular}[c]{@{}l@{}}Open-Access\\Breast US\end{tabular}}
 & QoQ-Med-VL-7B & 216.52 & 130.37 & \textbf{25.94} & 138.24 & 35.78 & 56.89 & 0.1044 & 0.1079 & 112.59 & 44.14 & 54.96 & 12.92 & 147.62 & 96.98 & 38.59 & 35.76 \\
 & QoQ-Med-VL-32B & 182.07 & 101.34 & \srprA{29.22} & 95.63 & 33.33 & 31.18 & \srprA{\textbf{0.0842}} & \srprA{0.1861} & \srprA{93.61} & \srprA{37.42} & \srprA{30.36} & \srprA{\textbf{10.49}} & 164.07 & 98.71 & 35.63 & \textbf{29.09} \\
 & HuatuoGPT-Vision-7B & 139.24 & 91.44 & 29.95 & 103.60 & 65.04 & 23.03 & 0.1211 & 0.2235 & 76.34 & 74.81 & \textbf{20.12} & 13.34 & 113.80 & 96.41 & 47.21 & 40.06 \\
 & HuatuoGPT-Vision-34B & \srprA{239.01} & \srprA{146.91} & \srprA{36.28} & 125.07 & 49.58 & 27.40 & 0.0861 & 0.1187 & 103.77 & 46.26 & 41.09 & 26.00 & 136.37 & 85.86 & 49.64 & 41.18 \\
 & MedGemma-1.5-4B & 164.78 & 99.78 & 50.95 & 80.55 & 55.86 & 20.40 & \srprD{---} & \srprD{---} & \srprD{91.75} & \srprD{110.00} & \srprD{38.62} & \srprD{18.75} & \srprD{---} & \srprD{---} & \srprD{---} & \srprD{---} \\
 & MedGemma-27B & 213.07 & 130.45 & 32.77 & 136.75 & 71.32 & \textbf{18.38} & 0.1027 & 0.1988 & 111.94 & 77.84 & 40.78 & 19.62 & 219.82 & 148.68 & 43.40 & 39.44 \\
 & EchoVLM-v2-9B & \textbf{72.53} & \textbf{51.72} & 36.82 & \textbf{61.41} & \textbf{33.05} & 26.92 & 0.1327 & \textbf{0.0671} & \textbf{57.14} & \textbf{22.41} & 36.99 & 15.76 & \textbf{93.65} & \textbf{59.94} & \textbf{31.14} & 51.54 \\
 & \textit{GT mean} & \textit{300.40} & \textit{188.23} & \textit{23.63} & \textit{188.23} & \textit{57.52} & \textit{103.67} & \textit{0.9158} & \textit{1.1163} & \textit{188.23} & \textit{41.97} & \textit{105.47} & \textit{27.01} & \textit{288.81} & \textit{211.55} & \textit{80.90} & \textit{88.27} \\
\midrule
\multirow{8}{*}{BUSI-WHU}
 & QoQ-Med-VL-7B & 101.62 & 50.26 & 27.63 & 56.30 & \textbf{35.81} & 61.73 & \srprA{0.1032} & \srprA{0.0877} & 40.54 & 47.74 & 56.20 & 11.84 & 77.24 & 37.07 & 44.45 & 44.28 \\
 & QoQ-Med-VL-32B & \srprA{82.93} & \srprA{37.67} & \srprA{\textbf{27.38}} & \srprA{\textbf{33.84}} & \srprA{35.82} & \srprA{31.50} & \srprA{0.0809} & \srprA{0.1966} & \srprA{32.21} & \srprA{50.91} & \srprA{\textbf{31.64}} & \srprA{\textbf{10.43}} & \srprA{76.37} & \srprA{34.64} & \srprA{\textbf{31.71}} & \srprA{\textbf{32.18}} \\
 & HuatuoGPT-Vision-7B & 74.57 & 37.77 & 34.08 & 46.20 & \srprA{53.35} & \srprA{33.41} & 0.1061 & 0.2256 & \srprA{44.04} & \srprA{64.97} & \srprA{31.88} & \srprA{11.06} & 87.28 & 81.72 & 53.57 & 52.98 \\
 & HuatuoGPT-Vision-34B & \srprA{126.13} & \srprA{65.32} & \srprA{46.08} & \srprA{59.43} & \srprA{38.31} & \srprA{49.97} & \srprA{\textbf{0.0760}} & \srprA{0.1276} & \srprA{46.39} & \srprA{42.24} & \srprA{46.72} & \srprA{21.26} & \srprA{79.85} & \srprA{47.42} & \srprA{54.13} & \srprA{53.09} \\
 & MedGemma-1.5-4B & 74.38 & 43.00 & 58.34 & 82.20 & 43.15 & 34.37 & \srprD{---} & \srprD{---} & \srprD{54.87} & \srprD{106.38} & \srprD{27.92} & \srprD{10.95} & \srprD{---} & \srprD{---} & \srprD{---} & \srprD{---} \\
 & MedGemma-27B & 91.85 & 44.37 & 41.63 & 42.71 & 61.07 & \textbf{30.15} & 0.1004 & 0.2053 & 35.91 & 68.32 & 44.62 & 22.42 & 95.59 & 42.16 & 47.01 & 50.47 \\
 & EchoVLM-v2-9B & \textbf{42.24} & \textbf{24.53} & 52.41 & 33.99 & 36.56 & 36.22 & 0.1390 & \textbf{0.0592} & \textbf{30.44} & \textbf{31.37} & 38.94 & 11.99 & \textbf{60.10} & \textbf{31.05} & 38.40 & 58.53 \\
 & \textit{GT mean} & \textit{157.86} & \textit{84.98} & \textit{15.05} & \textit{84.98} & \textit{71.67} & \textit{104.87} & \textit{0.9095} & \textit{1.1249} & \textit{84.98} & \textit{51.89} & \textit{106.05} & \textit{22.28} & \textit{158.19} & \textit{94.03} & \textit{78.10} & \textit{77.73} \\
\midrule
\multirow{8}{*}{Breast-USG}
 & QoQ-Med-VL-7B & 144.70 & 85.50 & \textbf{25.16} & 92.15 & \textbf{27.47} & 44.83 & \srprA{0.0958} & \srprA{0.0825} & 68.77 & 54.20 & 33.86 & 11.92 & 101.48 & 64.94 & 51.10 & 47.07 \\
 & QoQ-Med-VL-32B & \srprA{102.00} & \srprA{54.38} & \srprA{28.45} & \srprA{50.26} & \srprA{38.46} & \srprA{28.11} & \srprA{0.0873} & \srprA{0.2308} & \srprA{47.46} & \srprA{59.48} & \srprA{36.01} & \srprA{10.82} & \srprA{89.69} & \srprA{53.69} & \srprA{\textbf{34.36}} & \srprA{\textbf{29.33}} \\
 & HuatuoGPT-Vision-7B & 97.11 & 59.32 & 30.52 & 71.27 & 61.92 & 32.07 & 0.0976 & 0.2469 & 49.26 & 74.97 & \textbf{27.51} & \textbf{8.94} & 126.19 & 98.81 & 62.68 & 59.46 \\
 & HuatuoGPT-Vision-34B & \srprA{158.91} & \srprA{91.02} & \srprA{38.36} & 87.39 & 46.15 & 56.89 & \srprA{\textbf{0.0842}} & \srprA{0.1623} & \srprA{75.63} & \srprA{48.77} & \srprA{33.24} & \srprA{22.81} & 107.31 & 71.01 & 63.13 & 59.32 \\
 & MedGemma-1.5-4B & 99.15 & 49.07 & 47.71 & 66.79 & 50.62 & 36.56 & \srprD{---} & \srprD{---} & \srprD{17.46} & \srprD{139.33} & \srprD{75.00} & \srprD{5.67} & \srprD{---} & \srprD{---} & \srprD{---} & \srprD{---} \\
 & MedGemma-27B & 127.27 & 73.55 & 38.21 & 71.48 & 66.26 & \textbf{20.70} & 0.0989 & 0.2392 & 54.48 & 77.95 & 62.18 & 24.51 & 127.66 & 70.38 & 54.73 & 57.62 \\
 & EchoVLM-v2-9B & \textbf{53.97} & \textbf{29.18} & 38.70 & \textbf{44.47} & 36.53 & 41.36 & 0.1647 & \textbf{0.0721} & \textbf{42.69} & \textbf{31.31} & 46.56 & 13.17 & \textbf{74.64} & \textbf{34.65} & 45.46 & 66.92 \\
 & \textit{GT mean} & \textit{202.50} & \textit{120.14} & \textit{21.91} & \textit{120.14} & \textit{62.30} & \textit{84.64} & \textit{0.9091} & \textit{1.1599} & \textit{120.14} & \textit{41.97} & \textit{83.08} & \textit{20.85} & \textit{197.36} & \textit{136.87} & \textit{63.15} & \textit{65.19} \\
\bottomrule
\end{tabular}}
\end{table*}

\providecommand{\srprA}[1]{\textcolor[rgb]{0,0.447,0.698}{#1}}%
\providecommand{\srprB}[1]{\textcolor[rgb]{0,0.478,0.333}{#1}}%
\providecommand{\srprC}[1]{\textcolor[rgb]{0.702,0.349,0}{#1}}%
\providecommand{\srprD}[1]{\textcolor[rgb]{0.784,0.063,0.180}{#1}}%
\begin{table*}[tp]
\centering
\caption{\textbf{Medical VLMs, Image Only, non-breast datasets.} MAE ($\downarrow$) of medical VLMs on \textbf{Image Only} radiomic-style quantification, non-breast datasets. Notation and protocol as in Table~\ref{tab:medvlm_image_only_measurements}: \textbf{bold} marks the lowest MAE per dataset and measurement among entries with a parse rate of at least 50\%, text color gives the parse rate (\% of samples with a numeric answer; black 100\%, \protect\srprA{blue} $\geq$75\%, \protect\srprB{green} $\geq$50\%, \protect\srprC{orange} $\geq$25\%, \protect\srprD{red} $<$25\%), and \protect\srprD{---} means no numeric answer. \textit{GT mean}: average ground-truth value of the measurement in that dataset (same units), shown for scale.}
\label{tab:medvlm_image_only_measurements_other}
\scriptsize
\setlength{\tabcolsep}{2pt}
\renewcommand{\arraystretch}{0.95}
\resizebox{\ifdim\width>\textwidth\textwidth\else\width\fi}{!}{%
\begin{tabular}{@{}ll@{\hspace{\dimexpr2\tabcolsep+4pt\relax}}rr@{\hspace{\dimexpr2\tabcolsep+4pt\relax}}r@{\hspace{\dimexpr2\tabcolsep+4pt\relax}}rrr@{\hspace{\dimexpr2\tabcolsep+4pt\relax}}rr@{\hspace{\dimexpr2\tabcolsep+4pt\relax}}rrrr@{\hspace{\dimexpr2\tabcolsep+4pt\relax}}rrrr@{}}
\toprule
 &  & \multicolumn{2}{c}{\textbf{Shape}} & \multicolumn{1}{c}{\textbf{Orient.}} & \multicolumn{3}{c}{\textbf{Margin}} & \multicolumn{2}{c}{\textbf{Border}} & \multicolumn{4}{c}{\textbf{Echo pattern}} & \multicolumn{4}{c}{\textbf{Posterior feature}} \\
\cmidrule(lr){3-4} \cmidrule(lr){5-5} \cmidrule(lr){6-8} \cmidrule(lr){9-10} \cmidrule(lr){11-14} \cmidrule(lr){15-18}
\textbf{Dataset} & \textbf{Model} & \multicolumn{1}{c}{\begin{tabular}[b]{@{}c@{}}Long\\axis\end{tabular}} & \multicolumn{1}{c}{\begin{tabular}[b]{@{}c@{}}Short\\axis\end{tabular}} & \multicolumn{1}{c}{$\theta$} & \multicolumn{1}{c}{\begin{tabular}[b]{@{}c@{}}Short\\axis\end{tabular}} & \multicolumn{1}{c}{\begin{tabular}[b]{@{}c@{}}Inner\\med.\end{tabular}} & \multicolumn{1}{c}{\begin{tabular}[b]{@{}c@{}}Outer\\med.\end{tabular}} & \multicolumn{1}{c}{\begin{tabular}[b]{@{}c@{}}Sol.\\proxy\end{tabular}} & \multicolumn{1}{c}{\begin{tabular}[b]{@{}c@{}}Perim./\\hull\end{tabular}} & \multicolumn{1}{c}{\begin{tabular}[b]{@{}c@{}}Short\\axis\end{tabular}} & \multicolumn{1}{c}{\begin{tabular}[b]{@{}c@{}}Core\\med.\end{tabular}} & \multicolumn{1}{c}{\begin{tabular}[b]{@{}c@{}}Ref.\\med.\end{tabular}} & \multicolumn{1}{c}{IQR} & \multicolumn{1}{c}{\begin{tabular}[b]{@{}c@{}}BBox\\W\end{tabular}} & \multicolumn{1}{c}{\begin{tabular}[b]{@{}c@{}}BBox\\H\end{tabular}} & \multicolumn{1}{c}{\begin{tabular}[b]{@{}c@{}}Post.\\med.\end{tabular}} & \multicolumn{1}{c}{\begin{tabular}[b]{@{}c@{}}Ref.\\med.\end{tabular}} \\
 &  & \multicolumn{1}{c}{\textit{px}} & \multicolumn{1}{c}{\textit{px}} & \multicolumn{1}{c}{\textit{deg}} & \multicolumn{1}{c}{\textit{px}} & \multicolumn{1}{c}{\textit{GL}} & \multicolumn{1}{c}{\textit{GL}} & \multicolumn{1}{c}{\textit{ratio}} & \multicolumn{1}{c}{\textit{ratio}} & \multicolumn{1}{c}{\textit{px}} & \multicolumn{1}{c}{\textit{GL}} & \multicolumn{1}{c}{\textit{GL}} & \multicolumn{1}{c}{\textit{GL}} & \multicolumn{1}{c}{\textit{px}} & \multicolumn{1}{c}{\textit{px}} & \multicolumn{1}{c}{\textit{GL}} & \multicolumn{1}{c}{\textit{GL}} \\
\midrule
\multirow{8}{*}{TN3K}
 & QoQ-Med-VL-7B & 120.50 & 77.50 & 27.15 & 82.41 & \textbf{29.23} & 52.11 & \srprA{0.1351} & \srprA{0.1431} & 68.48 & \textbf{45.01} & 41.64 & 13.19 & 89.12 & 59.76 & 54.31 & 68.32 \\
 & QoQ-Med-VL-32B & \srprA{105.58} & \srprA{64.85} & \srprA{\textbf{26.03}} & \srprA{59.14} & \srprA{38.57} & \srprA{32.31} & \srprA{0.1241} & \srprA{0.1341} & \srprA{56.47} & \srprA{49.69} & \srprA{41.39} & \srprA{\textbf{12.25}} & \srprA{90.48} & \srprA{58.77} & \srprA{\textbf{43.65}} & \srprA{\textbf{50.06}} \\
 & HuatuoGPT-Vision-7B & 86.25 & 54.39 & 34.26 & 66.42 & 56.89 & 42.44 & 0.1504 & 0.1515 & \srprA{54.88} & \srprA{60.61} & \srprA{\textbf{34.04}} & \srprA{16.55} & 118.02 & 84.25 & 66.20 & 81.25 \\
 & HuatuoGPT-Vision-34B & \srprA{137.64} & \srprA{86.21} & \srprA{43.14} & \srprA{87.09} & \srprA{36.69} & \srprA{36.59} & \srprA{\textbf{0.1135}} & \srprA{\textbf{0.0709}} & \srprA{76.49} & \srprA{46.40} & \srprA{41.26} & \srprA{27.19} & \srprA{92.19} & \srprA{82.68} & \srprA{68.78} & \srprA{84.04} \\
 & MedGemma-1.5-4B & 94.26 & 57.70 & 55.83 & 74.52 & 49.08 & 32.87 & \srprD{---} & \srprD{---} & \srprA{78.06} & \srprA{107.98} & \srprA{60.40} & \srprA{15.75} & \srprD{---} & \srprD{---} & \srprD{---} & \srprD{---} \\
 & MedGemma-27B & 112.92 & 71.70 & 52.86 & 65.43 & 68.26 & \textbf{29.58} & 0.1455 & 0.1363 & 55.90 & 64.96 & 59.74 & 19.37 & 112.53 & 68.52 & 55.53 & 73.94 \\
 & EchoVLM-v2-9B & \textbf{61.24} & \textbf{37.14} & 44.29 & \textbf{47.15} & 50.63 & 50.56 & 0.1750 & 0.0730 & \textbf{49.74} & 51.84 & 55.19 & 15.25 & \textbf{85.92} & \textbf{45.64} & 51.40 & 87.36 \\
 & \textit{GT mean} & \textit{183.14} & \textit{118.48} & \textit{18.27} & \textit{118.48} & \textit{69.02} & \textit{87.39} & \textit{0.9702} & \textit{1.0587} & \textit{118.48} & \textit{56.71} & \textit{87.13} & \textit{29.15} & \textit{176.00} & \textit{124.95} & \textit{61.40} & \textit{43.36} \\
\midrule
\multirow{8}{*}{STN-V1}
 & QoQ-Med-VL-7B & 81.78 & 55.87 & 28.34 & 58.07 & \textbf{26.67} & 44.72 & \srprA{0.1064} & \srprA{0.1064} & 47.41 & \textbf{44.57} & 36.05 & 12.36 & 80.15 & 48.12 & 58.51 & 58.29 \\
 & QoQ-Med-VL-32B & \srprA{85.39} & \srprA{60.02} & \srprA{\textbf{22.44}} & \srprA{57.79} & \srprA{34.90} & \srprA{\textbf{25.12}} & \srprA{\textbf{0.0938}} & \srprA{0.2376} & \srprA{59.25} & \srprA{54.54} & \srprA{\textbf{26.38}} & \srprA{13.76} & \srprA{108.79} & \srprA{57.15} & \srprA{\textbf{34.30}} & \srprA{\textbf{33.14}} \\
 & HuatuoGPT-Vision-7B & 134.19 & 80.56 & 31.42 & 63.93 & 46.73 & 36.23 & 0.1221 & 0.2524 & \srprA{73.82} & \srprA{54.45} & \srprA{31.34} & \srprA{\textbf{10.57}} & 233.25 & 182.19 & 64.28 & 69.55 \\
 & HuatuoGPT-Vision-34B & \srprA{99.03} & \srprA{63.79} & \srprA{37.93} & \srprA{70.07} & \srprA{32.57} & \srprA{33.49} & \srprA{0.1199} & \srprA{0.1825} & \srprA{66.86} & \srprA{45.74} & \srprA{35.40} & \srprA{26.41} & \srprA{87.02} & \srprA{67.09} & \srprA{67.39} & \srprA{74.14} \\
 & MedGemma-1.5-4B & 73.31 & 49.42 & 47.05 & 74.47 & 39.39 & 30.96 & \srprD{---} & \srprD{---} & \srprA{77.45} & \srprA{91.63} & \srprA{44.42} & \srprA{12.10} & \srprD{---} & \srprD{---} & \srprD{---} & \srprD{---} \\
 & MedGemma-27B & \textbf{65.63} & 44.54 & 46.00 & \textbf{46.53} & 60.03 & 26.07 & 0.1290 & 0.2483 & \textbf{45.72} & 59.13 & 57.42 & 22.75 & \textbf{67.08} & 50.40 & 53.34 & 63.52 \\
 & EchoVLM-v2-9B & 72.18 & \textbf{42.58} & 37.68 & 50.74 & 48.75 & 54.26 & 0.1588 & \textbf{0.1004} & 50.25 & 59.68 & 64.62 & 14.43 & 83.83 & \textbf{43.30} & 40.40 & 77.41 \\
 & \textit{GT mean} & \textit{143.77} & \textit{95.73} & \textit{21.62} & \textit{95.73} & \textit{79.90} & \textit{87.90} & \textit{0.9234} & \textit{1.1688} & \textit{95.73} & \textit{62.38} & \textit{87.43} & \textit{23.97} & \textit{137.69} & \textit{104.23} & \textit{61.30} & \textit{53.35} \\
\midrule
\multirow{8}{*}{PKTN}
 & QoQ-Med-VL-7B & 103.74 & 68.15 & 31.57 & 72.94 & \textbf{20.63} & 43.15 & \srprA{0.1181} & \srprA{0.1043} & 65.32 & 49.59 & 29.93 & 12.18 & 87.99 & 55.18 & 71.56 & 71.18 \\
 & QoQ-Med-VL-32B & \srprA{83.73} & \srprA{58.49} & \srprA{\textbf{27.99}} & \srprA{51.17} & \srprA{39.76} & \srprA{\textbf{23.36}} & \srprA{0.0759} & \srprA{0.1939} & 54.89 & 59.73 & \textbf{28.84} & \textbf{11.30} & 97.94 & 63.25 & \textbf{40.62} & \textbf{43.53} \\
 & HuatuoGPT-Vision-7B & 116.39 & 76.96 & 30.63 & \srprA{90.27} & \srprA{63.28} & \srprA{43.51} & \srprA{0.0751} & \srprA{0.1902} & \srprA{80.77} & \srprA{59.48} & \srprA{35.19} & \srprA{14.27} & 312.83 & 226.89 & 78.58 & 87.84 \\
 & HuatuoGPT-Vision-34B & \srprA{117.53} & \srprA{75.83} & \srprA{31.23} & \srprA{87.00} & \srprA{36.45} & \srprA{37.96} & \srprA{\textbf{0.0716}} & \srprA{0.1679} & \srprA{86.49} & \srprA{\textbf{49.20}} & \srprA{39.66} & \srprA{23.81} & \srprA{115.86} & \srprA{82.68} & \srprA{77.16} & \srprA{85.03} \\
 & MedGemma-1.5-4B & 110.28 & 71.16 & 35.91 & 81.37 & 51.50 & 37.78 & \srprD{---} & \srprD{---} & \srprA{86.78} & \srprA{107.44} & \srprA{58.66} & \srprA{15.11} & \srprD{---} & \srprD{---} & \srprD{---} & \srprD{---} \\
 & MedGemma-27B & 83.16 & 51.30 & 35.25 & \textbf{48.24} & 60.57 & 24.06 & 0.1121 & 0.2052 & \textbf{50.39} & 61.06 & 56.09 & 19.31 & \textbf{84.39} & 59.52 & 58.76 & 70.50 \\
 & EchoVLM-v2-9B & \textbf{73.72} & \textbf{43.32} & 33.73 & 55.19 & 59.47 & 57.60 & 0.1236 & \textbf{0.0830} & \srprA{58.04} & \srprA{61.69} & \srprA{61.48} & \srprA{13.59} & 88.36 & \textbf{47.61} & 80.91 & 102.43 \\
 & \textit{GT mean} & \textit{166.15} & \textit{108.02} & \textit{31.82} & \textit{108.02} & \textit{62.18} & \textit{79.81} & \textit{0.9144} & \textit{1.1259} & \textit{108.02} & \textit{53.74} & \textit{79.86} & \textit{26.91} & \textit{158.62} & \textit{125.36} & \textit{48.67} & \textit{38.28} \\
\midrule
\multirow{8}{*}{LymphUS}
 & QoQ-Med-VL-7B & 144.19 & 57.92 & 26.18 & 76.53 & \textbf{26.72} & 74.56 & \srprA{0.1335} & \srprA{0.1441} & 55.66 & \textbf{39.10} & 66.26 & 13.54 & 103.64 & 44.62 & \textbf{31.61} & 42.48 \\
 & QoQ-Med-VL-32B & 144.54 & 54.40 & \srprA{\textbf{23.46}} & 50.73 & 32.93 & 29.71 & \srprA{0.1395} & \srprA{0.1257} & \srprA{47.35} & \srprA{40.18} & \srprA{28.91} & \srprA{\textbf{10.45}} & 121.49 & 50.49 & 34.04 & \textbf{37.61} \\
 & HuatuoGPT-Vision-7B & 91.17 & 44.65 & 35.51 & 59.96 & \srprA{55.57} & \srprA{23.95} & 0.1633 & 0.1457 & 58.07 & 54.00 & \textbf{23.64} & 13.12 & \textbf{72.07} & 73.78 & 36.71 & 51.98 \\
 & HuatuoGPT-Vision-34B & 174.62 & 82.97 & \srprA{45.92} & 63.83 & 40.26 & \textbf{21.91} & \textbf{0.1164} & \textbf{0.0611} & 53.84 & 43.76 & 32.16 & 21.82 & 99.01 & 69.50 & 41.77 & 57.98 \\
 & MedGemma-1.5-4B & 109.81 & 54.52 & 61.08 & 77.28 & 42.21 & 28.16 & \srprD{---} & \srprD{---} & \srprC{109.15} & \srprC{114.03} & \srprC{51.26} & \srprC{11.37} & \srprD{---} & \srprD{---} & \srprD{---} & \srprD{---} \\
 & MedGemma-27B & 145.46 & 60.43 & 42.74 & 53.98 & 63.39 & 24.96 & 0.1722 & 0.1407 & 48.54 & 58.92 & 32.51 & 19.51 & 149.38 & 64.87 & 33.52 & 52.34 \\
 & EchoVLM-v2-9B & \textbf{43.62} & \textbf{30.04} & 38.11 & \textbf{49.61} & 44.34 & 32.19 & 0.1632 & 0.0933 & \textbf{45.76} & 42.05 & 44.85 & 13.90 & 90.85 & \textbf{44.14} & 48.56 & 75.22 \\
 & \textit{GT mean} & \textit{230.18} & \textit{113.69} & \textit{13.31} & \textit{113.69} & \textit{69.15} & \textit{114.83} & \textit{0.9717} & \textit{1.0554} & \textit{113.69} & \textit{61.71} & \textit{115.88} & \textit{27.07} & \textit{219.67} & \textit{124.39} & \textit{89.85} & \textit{68.56} \\
\midrule
\multirow{8}{*}{MMOTU}
 & QoQ-Med-VL-7B & 244.15 & 173.07 & 25.79 & 178.83 & \textbf{27.05} & 60.96 & 0.1424 & 0.1315 & 163.97 & 49.43 & 45.52 & 17.25 & 182.68 & 147.08 & 49.07 & 73.21 \\
 & QoQ-Med-VL-32B & 129.29 & 85.67 & \textbf{22.21} & \textbf{76.32} & 44.56 & 30.25 & \textbf{0.0942} & 0.1332 & \textbf{73.40} & 58.64 & \textbf{27.12} & \textbf{16.01} & \textbf{101.62} & 91.80 & \textbf{43.92} & \textbf{49.28} \\
 & HuatuoGPT-Vision-7B & 177.39 & 134.26 & 25.57 & 138.21 & \srprA{60.57} & \srprA{38.17} & 0.1392 & 0.1422 & 124.27 & 59.03 & 32.08 & 20.30 & 212.53 & 148.94 & 50.62 & 86.43 \\
 & HuatuoGPT-Vision-34B & \srprA{235.48} & \srprA{161.85} & \srprA{31.65} & \srprA{148.50} & \srprA{42.47} & \srprA{35.17} & \srprA{0.1187} & \srprA{0.1018} & \srprA{138.28} & \srprA{44.07} & \srprA{40.44} & \srprA{29.70} & \srprA{178.73} & \srprA{148.55} & \srprA{55.95} & \srprA{92.23} \\
 & MedGemma-1.5-4B & 208.46 & 143.72 & 45.06 & 125.02 & 48.27 & \textbf{29.52} & \srprD{---} & \srprD{---} & \srprA{114.65} & \srprA{98.98} & \srprA{34.63} & \srprA{19.68} & \srprD{---} & \srprD{---} & \srprD{---} & \srprD{---} \\
 & MedGemma-27B & 174.96 & 125.43 & 35.56 & 122.36 & 71.62 & 30.94 & 0.1671 & 0.1505 & 104.47 & 63.59 & 50.44 & 21.20 & 185.97 & 144.41 & 45.93 & 82.36 \\
 & EchoVLM-v2-9B & \textbf{92.15} & \textbf{66.75} & 29.55 & 96.77 & 47.03 & 39.63 & 0.1467 & \textbf{0.0782} & 93.50 & \textbf{41.85} & 43.14 & 18.10 & 136.47 & \textbf{81.39} & 58.41 & 103.82 \\
 & \textit{GT mean} & \textit{306.74} & \textit{215.10} & \textit{26.26} & \textit{215.10} & \textit{65.02} & \textit{100.89} & \textit{0.9642} & \textit{1.0684} & \textit{215.10} & \textit{55.37} & \textit{97.21} & \textit{31.80} & \textit{290.26} & \textit{240.33} & \textit{78.90} & \textit{33.46} \\
\midrule
\multirow{8}{*}{\begin{tabular}[c]{@{}l@{}}Annotated\\Ultrasound\\Liver\end{tabular}}
 & QoQ-Med-VL-7B & 86.01 & 65.55 & \textbf{26.21} & 77.74 & \textbf{32.46} & 36.70 & 0.1351 & 0.1429 & 65.21 & \textbf{36.42} & \textbf{34.01} & \textbf{9.01} & 150.59 & 100.95 & 52.77 & 68.79 \\
 & QoQ-Med-VL-32B & 123.50 & 96.41 & \srprA{26.27} & 98.40 & 52.55 & 29.70 & 0.1077 & 0.1270 & 98.95 & 56.65 & 34.88 & 13.31 & 159.67 & 107.05 & 43.63 & \textbf{51.97} \\
 & HuatuoGPT-Vision-7B & 208.35 & 124.99 & 27.96 & 105.58 & 58.27 & 48.00 & \textbf{0.1045} & 0.1208 & 96.45 & 52.12 & 40.37 & 10.22 & 572.28 & 363.38 & 56.13 & 78.52 \\
 & HuatuoGPT-Vision-34B & \srprA{133.10} & \srprA{99.27} & \srprA{32.91} & 91.30 & 43.37 & 45.14 & \srprA{0.1121} & \srprA{\textbf{0.0650}} & \srprA{92.82} & \srprA{38.39} & \srprA{39.85} & \srprA{11.84} & \srprA{180.24} & \srprA{157.31} & \srprA{56.80} & \srprA{79.46} \\
 & MedGemma-1.5-4B & 101.84 & 78.10 & 30.58 & 88.13 & 46.80 & 50.28 & \srprD{---} & \srprD{---} & \srprB{98.40} & \srprB{92.84} & \srprB{65.27} & \srprB{11.63} & \srprD{---} & \srprD{---} & \srprD{---} & \srprD{---} \\
 & MedGemma-27B & \textbf{79.98} & \textbf{61.47} & 26.76 & 68.70 & 53.45 & \textbf{28.63} & 0.1768 & 0.1375 & \textbf{64.03} & 49.41 & 69.85 & 20.03 & \textbf{85.74} & 77.75 & \textbf{38.77} & 61.31 \\
 & EchoVLM-v2-9B & 117.00 & 76.89 & 26.84 & \textbf{60.55} & 58.96 & 61.13 & 0.1549 & 0.0885 & \srprA{64.76} & \srprA{67.28} & \srprA{65.96} & \srprA{14.56} & 113.34 & \textbf{66.62} & 62.82 & 95.24 \\
 & \textit{GT mean} & \textit{181.63} & \textit{136.30} & \textit{30.15} & \textit{136.30} & \textit{73.53} & \textit{79.22} & \textit{0.9724} & \textit{1.0570} & \textit{136.30} & \textit{72.83} & \textit{78.66} & \textit{24.70} & \textit{173.30} & \textit{152.59} & \textit{79.21} & \textit{51.11} \\
\midrule
\multirow{8}{*}{PU2756}
 & QoQ-Med-VL-7B & 123.62 & 87.35 & \textbf{26.46} & 96.39 & \textbf{28.17} & 54.50 & 0.1889 & 0.1319 & 75.74 & \textbf{47.82} & 39.12 & \textbf{11.92} & 79.64 & 66.99 & 59.55 & 89.56 \\
 & QoQ-Med-VL-32B & \srprA{\textbf{83.48}} & \srprA{62.80} & \srprA{27.81} & \textbf{62.51} & 49.67 & 29.24 & \textbf{0.0853} & 0.1350 & 59.78 & 76.34 & \textbf{30.59} & 12.44 & \textbf{68.86} & \textbf{58.65} & \textbf{48.58} & \textbf{69.55} \\
 & HuatuoGPT-Vision-7B & 108.78 & 76.47 & 31.01 & 73.11 & \srprA{50.49} & \srprA{34.21} & 0.1122 & 0.1540 & 69.61 & 60.29 & 38.99 & 19.65 & 347.93 & 207.27 & 69.98 & 112.72 \\
 & HuatuoGPT-Vision-34B & \srprA{150.27} & \srprA{103.66} & \srprA{34.96} & \srprA{94.21} & \srprA{44.81} & \srprA{61.40} & \srprA{0.1186} & \srprA{\textbf{0.0766}} & \srprA{88.66} & \srprA{50.25} & \srprA{51.55} & \srprA{24.17} & \srprA{115.48} & \srprA{102.58} & \srprA{68.12} & \srprA{98.12} \\
 & MedGemma-1.5-4B & 108.03 & 69.62 & 38.90 & 76.22 & 45.92 & 43.36 & \srprD{---} & \srprD{---} & \srprC{79.46} & \srprC{100.72} & \srprC{44.72} & \srprC{13.22} & \srprD{---} & \srprD{---} & \srprD{---} & \srprD{---} \\
 & MedGemma-27B & 111.57 & 80.60 & 33.77 & 78.62 & 64.01 & \textbf{28.64} & 0.1665 & 0.1533 & \textbf{57.62} & 64.90 & 64.65 & 14.48 & 94.95 & 79.92 & 59.72 & 108.06 \\
 & EchoVLM-v2-9B & 87.75 & \textbf{59.96} & 37.42 & 85.67 & 64.18 & 49.16 & 0.1632 & 0.0856 & \srprA{88.90} & \srprA{85.67} & \srprA{62.60} & \srprA{17.15} & 90.99 & 68.05 & 77.12 & 130.31 \\
 & \textit{GT mean} & \textit{199.32} & \textit{134.88} & \textit{31.38} & \textit{134.88} & \textit{74.66} & \textit{92.28} & \textit{0.9491} & \textit{1.0713} & \textit{134.88} & \textit{55.53} & \textit{84.54} & \textit{34.26} & \textit{186.96} & \textit{155.49} & \textit{65.38} & \textit{14.70} \\
\midrule
\multirow{8}{*}{TNUI-2021}
 & QoQ-Med-VL-7B & 87.63 & 63.63 & 31.85 & 71.08 & 34.20 & 80.02 & \srprA{0.1071} & \srprA{0.1319} & 57.43 & \textbf{30.78} & 79.82 & 23.60 & 99.42 & 61.59 & 53.89 & 58.20 \\
 & QoQ-Med-VL-32B & \srprA{86.37} & \srprA{59.83} & \srprA{29.43} & \srprA{\textbf{54.08}} & \srprA{29.82} & \srprA{33.78} & \srprA{0.1227} & \srprA{0.1493} & \srprA{53.17} & \srprA{40.82} & \srprA{28.15} & \srprA{19.95} & \srprA{95.63} & \srprA{64.94} & \srprA{53.12} & \srprA{\textbf{50.53}} \\
 & HuatuoGPT-Vision-7B & 175.62 & 120.65 & 27.76 & 80.71 & 33.23 & \textbf{20.06} & 0.1067 & 0.1561 & 85.87 & 33.21 & 23.69 & 23.30 & 159.86 & 129.82 & 61.02 & 62.51 \\
 & HuatuoGPT-Vision-34B & \srprA{102.42} & \srprA{69.67} & \srprA{30.43} & 91.31 & \textbf{25.75} & 23.99 & \srprA{\textbf{0.0637}} & \srprA{0.0955} & 87.39 & 31.82 & 37.83 & 16.80 & 85.97 & 60.92 & 63.31 & 65.86 \\
 & MedGemma-1.5-4B & 74.54 & \textbf{50.08} & 28.60 & 81.94 & 27.85 & 27.52 & \srprD{---} & \srprD{---} & \srprA{82.46} & \srprA{71.39} & \srprA{\textbf{18.36}} & \srprA{25.46} & \srprD{---} & \srprD{---} & \srprD{---} & \srprD{---} \\
 & MedGemma-27B & \textbf{73.94} & 51.04 & 34.06 & 59.53 & 47.11 & 26.97 & 0.1187 & 0.1475 & \textbf{49.34} & 44.56 & 20.22 & \textbf{13.05} & 83.33 & 70.25 & 55.87 & 59.31 \\
 & EchoVLM-v2-9B & 92.11 & 59.49 & \textbf{27.46} & 58.40 & 34.02 & 22.94 & 0.2030 & \textbf{0.0762} & 58.06 & 43.01 & 26.75 & 22.16 & \textbf{82.27} & \textbf{46.93} & \textbf{50.59} & 64.78 \\
 & \textit{GT mean} & \textit{170.12} & \textit{118.32} & \textit{38.50} & \textit{118.32} & \textit{93.78} & \textit{124.81} & \textit{0.9486} & \textit{1.0690} & \textit{118.32} & \textit{77.99} & \textit{131.04} & \textit{49.81} & \textit{159.01} & \textit{137.37} & \textit{71.36} & \textit{66.05} \\
\bottomrule
\end{tabular}}
\end{table*}

\providecommand{\srprA}[1]{\textcolor[rgb]{0,0.447,0.698}{#1}}%
\providecommand{\srprB}[1]{\textcolor[rgb]{0,0.478,0.333}{#1}}%
\providecommand{\srprC}[1]{\textcolor[rgb]{0.702,0.349,0}{#1}}%
\providecommand{\srprD}[1]{\textcolor[rgb]{0.784,0.063,0.180}{#1}}%
\begin{table*}[t]
\centering
\caption{\textbf{General-purpose VLMs, Image Only, breast datasets.} Quantitative evaluation of general-purpose VLMs on \textbf{Image Only} radiomic-style quantification, breast datasets (non-breast datasets: Table~\ref{tab:general_vlm_image_only_measurements_other}).
All values are mean absolute error (MAE; $\downarrow$); \textbf{bold} indicates the lowest MAE per dataset and measurement among entries with a parse rate of at least 50\%.
Lengths are measured in pixels, orientation in degrees, grayscale intensities
on the 0--255 scale, and border descriptors are dimensionless.
Length errors are reported in original-image pixels. MAE is computed over samples with a numeric answer; text color gives the parse rate (\% of samples with a numeric answer; black 100\%, \protect\srprA{blue} $\geq$75\%, \protect\srprB{green} $\geq$50\%, \protect\srprC{orange} $\geq$25\%, \protect\srprD{red} $<$25\%). \textit{GT mean}: average ground-truth value of the measurement in that dataset (same units), shown for scale.}
\label{tab:general_vlm_image_only_measurements}
\scriptsize
\setlength{\tabcolsep}{2.0pt}
\renewcommand{\arraystretch}{0.85}

\resizebox{0.90\textwidth}{!}{
\begin{tabular}{ll
cc
c
ccc
cc
cccc
cccc}
\toprule

& &
\multicolumn{2}{c}{\textbf{Shape}} &
\multicolumn{1}{c}{\textbf{Orient.}} &
\multicolumn{3}{c}{\textbf{Margin}} &
\multicolumn{2}{c}{\textbf{Border}} &
\multicolumn{4}{c}{\textbf{Echo Pattern}} &
\multicolumn{4}{c}{\textbf{Posterior Feature}}
\\

\cmidrule(lr){3-4}
\cmidrule(lr){5-5}
\cmidrule(lr){6-8}
\cmidrule(lr){9-10}
\cmidrule(lr){11-14}
\cmidrule(lr){15-18}

\textbf{Dataset} &
\textbf{Model} &

\shortstack{\textbf{Long}\\\textbf{Axis}} &
\shortstack{\textbf{Short}\\\textbf{Axis}} &

$\theta$ &

\shortstack{\textbf{Short}\\\textbf{Axis}} &
\shortstack{\textbf{Inner}\\\textbf{Med.}} &
\shortstack{\textbf{Outer}\\\textbf{Med.}} &

\shortstack{\textbf{Sol.}\\\textbf{Proxy}} &
\shortstack{\textbf{Perim./}\\\textbf{Hull}} &

\shortstack{\textbf{Short}\\\textbf{Axis}} &
\shortstack{\textbf{Core}\\\textbf{Med.}} &
\shortstack{\textbf{Ref.}\\\textbf{Med.}} &
\textbf{IQR} &

\shortstack{\textbf{BBox}\\\textbf{W}} &
\shortstack{\textbf{BBox}\\\textbf{H}} &
\shortstack{\textbf{Post.}\\\textbf{Med.}} &
\shortstack{\textbf{Ref.}\\\textbf{Med.}}
\\
\midrule
\multirow{9}{*}{BUS-COT} & Qwen3-VL-235B-A22B & \srprA{68.42} & \srprA{40.28} & \srprA{25.08} & \srprA{49.32} & \srprA{29.22} & \srprA{29.44} & \srprA{0.0978} & \srprA{0.0585} & \srprA{31.94} & \srprA{38.01} & \srprA{40.23} & \srprA{13.50} & \srprA{66.87} & \srprA{38.82} & \srprA{45.27} & \srprA{69.25} \\
 & Qwen3.8-27B & 64.94 & 35.92 & 27.66 & 45.03 & 20.11 & 21.50 & 0.0776 & 0.1835 & 41.49 & 13.83 & 22.41 & 8.95 & 49.45 & 28.49 & 30.54 & 45.72 \\
 & Qwen3.5-9B & \srprA{54.11} & \srprA{27.70} & \srprA{45.56} & \srprA{21.80} & \srprA{25.55} & \srprA{31.56} & \srprA{0.1625} & \srprA{0.1059} & \srprA{22.25} & \srprA{17.36} & \srprA{38.05} & \srprA{11.54} & \srprA{41.39} & \srprA{23.38} & \srprA{69.52} & \srprA{77.12} \\
 & GPT-6-Sol & \textbf{22.83} & \textbf{15.18} & \textbf{12.08} & \textbf{15.69} & \srprA{\textbf{13.81}} & \textbf{14.62} & \textbf{0.0671} & \textbf{0.0525} & \textbf{16.55} & \srprA{\textbf{8.77}} & \srprA{\textbf{14.81}} & \srprA{9.99} & \textbf{24.20} & \textbf{16.53} & \textbf{13.55} & \textbf{16.83} \\
 & Claude-Sonnet-4.5 & \srprA{65.66} & \srprA{38.54} & \srprA{12.75} & 44.43 & 27.22 & 33.67 & \srprA{0.0935} & \srprA{0.0536} & \srprA{48.35} & \srprA{16.15} & \srprA{25.49} & \srprA{\textbf{8.77}} & \srprA{65.11} & \srprA{49.77} & \srprA{31.78} & \srprA{25.22} \\
 & Gemma-3-27B & 89.61 & 53.49 & 33.66 & 46.66 & 16.95 & 26.34 & 0.2560 & 0.1508 & 41.04 & 18.94 & 24.03 & 12.06 & 87.18 & 57.40 & 31.72 & 26.90 \\
 & Gemma-4-31B-it & \srprA{32.63} & \srprA{21.22} & \srprA{17.14} & \srprA{19.96} & \srprA{16.96} & \srprA{20.49} & \srprA{0.0783} & \srprA{0.0605} & \srprA{19.44} & \srprA{21.17} & \srprA{25.30} & \srprA{12.17} & \srprA{27.04} & \srprA{20.88} & \srprA{32.87} & \srprA{50.93} \\
 & GLM-4.6V-Flash & \srprA{78.29} & \srprA{43.73} & \srprA{32.56} & \srprA{35.99} & \srprA{34.09} & \srprA{50.55} & \srprA{0.2846} & \srprA{0.2720} & \srprA{34.85} & \srprA{36.44} & \srprA{43.76} & \srprA{13.53} & \srprA{46.02} & \srprA{29.89} & \srprA{56.42} & \srprA{75.01} \\
 & \textit{GT mean} & \textit{146.28} & \textit{91.11} & \textit{16.72} & \textit{91.11} & \textit{60.38} & \textit{89.67} & \textit{0.9429} & \textit{1.1240} & \textit{91.11} & \textit{42.60} & \textit{88.06} & \textit{22.03} & \textit{143.20} & \textit{98.94} & \textit{64.90} & \textit{55.58} \\
\midrule
\multirow{9}{*}{BUS-UC} & Qwen3-VL-235B-A22B & 59.38 & 34.62 & 22.92 & \srprA{40.48} & \srprA{32.97} & \srprA{30.66} & 0.0757 & 0.0487 & \srprA{25.14} & \srprA{37.07} & \srprA{40.56} & \srprA{15.76} & \srprA{57.28} & \srprA{35.78} & \srprA{38.07} & \srprA{65.69} \\
 & Qwen3.8-27B & 52.67 & 29.57 & 22.78 & 36.75 & 11.06 & 21.18 & 0.0486 & 0.1608 & 35.25 & 9.93 & 18.36 & 9.44 & 39.84 & 24.95 & 24.09 & 39.68 \\
 & Qwen3.5-9B & \srprA{42.50} & \srprA{21.65} & \srprA{32.74} & \srprA{16.94} & \srprA{14.26} & \srprA{31.82} & \srprA{0.1517} & \srprA{0.0690} & \srprA{17.63} & \srprA{12.62} & \srprA{35.93} & \srprA{9.00} & 30.89 & 19.40 & 66.64 & 73.08 \\
 & GPT-6-Sol & \textbf{16.09} & \textbf{10.08} & \textbf{15.30} & \textbf{10.18} & \textbf{9.24} & \textbf{11.83} & \textbf{0.0403} & \textbf{0.0391} & \textbf{10.23} & \textbf{8.83} & \textbf{10.97} & 12.30 & \textbf{17.62} & \textbf{11.06} & \textbf{12.69} & \textbf{17.16} \\
 & Claude-Sonnet-4.5 & 61.75 & 36.68 & 15.58 & 37.05 & 15.23 & 22.62 & 0.0682 & 0.0405 & 41.56 & 11.53 & 18.90 & \textbf{6.82} & 61.22 & 46.66 & 31.39 & 26.02 \\
 & Gemma-3-27B & 74.07 & 46.14 & 31.90 & 38.65 & 16.95 & 17.64 & 0.2191 & 0.1578 & 34.43 & 21.25 & 24.66 & 15.87 & 72.12 & 50.75 & 28.41 & 19.46 \\
 & Gemma-4-31B-it & 23.56 & 14.71 & 19.82 & 13.66 & 17.77 & 23.39 & 0.0475 & 0.0469 & 13.22 & 24.04 & 25.60 & 15.88 & 18.71 & 15.14 & 28.85 & 45.65 \\
 & GLM-4.6V-Flash & 78.34 & 44.27 & 29.96 & \srprA{33.92} & \srprA{37.55} & \srprA{56.33} & \srprA{0.2734} & \srprA{0.2612} & \srprA{35.31} & \srprA{30.42} & \srprA{42.43} & \srprA{17.47} & \srprA{49.74} & \srprA{32.03} & \srprA{47.47} & \srprA{67.90} \\
 & \textit{GT mean} & \textit{130.25} & \textit{83.47} & \textit{21.87} & \textit{83.47} & \textit{43.82} & \textit{77.70} & \textit{0.9179} & \textit{1.1093} & \textit{83.47} & \textit{33.93} & \textit{81.09} & \textit{15.13} & \textit{127.91} & \textit{93.70} & \textit{68.62} & \textit{60.39} \\
\midrule
\multirow{9}{*}{BUS-UCLM} & Qwen3-VL-235B-A22B & \srprA{142.82} & \srprA{89.79} & \srprA{22.83} & \srprA{121.06} & \srprA{30.47} & \srprA{35.67} & \srprA{0.1168} & \srprA{0.0591} & \srprA{85.70} & \srprA{43.20} & \srprA{49.25} & \srprA{15.95} & \srprA{125.51} & \srprA{88.90} & \srprA{37.09} & \srprA{58.45} \\
 & Qwen3.8-27B & 77.88 & 54.77 & 19.75 & 71.16 & 17.93 & 23.82 & 0.1205 & 0.1352 & 78.01 & 14.30 & 22.16 & 8.42 & 71.47 & 52.34 & 27.33 & 31.73 \\
 & Qwen3.5-9B & \srprA{133.49} & \srprA{92.61} & \srprA{36.74} & \srprA{71.48} & \srprA{27.61} & \srprA{39.26} & \srprB{0.1749} & \srprB{0.1231} & \srprA{82.08} & \srprA{\textbf{12.83}} & \srprA{44.31} & \srprA{10.79} & \srprA{92.97} & \srprA{73.85} & \srprA{41.45} & \srprA{48.03} \\
 & GPT-6-Sol & \textbf{47.62} & \textbf{36.51} & 14.62 & \textbf{36.02} & \srprA{\textbf{14.29}} & \textbf{20.17} & \textbf{0.0879} & 0.0565 & \textbf{38.28} & 13.94 & \textbf{15.02} & 11.73 & \textbf{47.57} & \textbf{39.64} & \textbf{14.83} & 22.24 \\
 & Claude-Sonnet-4.5 & 107.11 & 71.33 & \textbf{13.39} & 87.10 & 21.12 & 33.02 & 0.1054 & 0.0541 & 91.21 & 15.69 & 18.77 & \textbf{8.36} & 124.48 & 93.32 & 25.73 & 22.79 \\
 & Gemma-3-27B & 161.09 & 104.26 & 33.76 & 99.20 & 21.48 & 22.68 & 0.2847 & 0.2124 & 88.47 & 35.14 & 27.17 & 13.33 & 142.81 & 105.51 & 21.72 & \textbf{17.62} \\
 & Gemma-4-31B-it & 74.47 & 53.32 & 19.33 & 59.64 & 17.84 & 25.48 & 0.1312 & \textbf{0.0508} & 60.00 & 29.41 & 31.74 & 12.84 & 70.09 & 50.49 & 28.60 & 45.18 \\
 & GLM-4.6V-Flash & 186.59 & 112.41 & 31.43 & 106.13 & 36.85 & 58.05 & 0.3201 & 0.2158 & \srprA{108.88} & \srprA{40.07} & \srprA{49.28} & \srprA{14.76} & \srprA{141.98} & \srprA{98.30} & \srprA{49.48} & \srprA{55.26} \\
 & \textit{GT mean} & \textit{256.07} & \textit{160.23} & \textit{18.86} & \textit{160.23} & \textit{52.12} & \textit{74.55} & \textit{0.9617} & \textit{1.0720} & \textit{160.23} & \textit{24.41} & \textit{74.00} & \textit{18.40} & \textit{246.23} & \textit{173.15} & \textit{59.85} & \textit{61.24} \\
\midrule
\multirow{9}{*}{BUSBRA} & Qwen3-VL-235B-A22B & \srprA{69.98} & \srprA{36.81} & \srprA{24.01} & \srprA{45.28} & \srprA{36.31} & \srprA{30.22} & \srprA{0.0851} & \srprA{0.0655} & \srprA{30.86} & \srprA{41.12} & \srprA{36.81} & \srprA{18.75} & \srprA{69.81} & \srprA{34.56} & \srprA{36.53} & \srprA{45.48} \\
 & Qwen3.8-27B & 54.39 & 29.85 & 25.38 & 35.97 & 24.60 & 25.72 & 0.0639 & 0.1679 & 36.77 & 20.50 & 27.22 & 9.64 & 38.78 & 23.29 & 26.15 & 30.75 \\
 & Qwen3.5-9B & \srprA{57.72} & \srprA{30.69} & \srprA{48.00} & \srprA{33.67} & \srprA{32.99} & \srprA{31.66} & \srprA{0.1348} & \srprA{0.1163} & \srprA{28.73} & \srprA{24.28} & \srprA{34.39} & \srprA{11.12} & \srprA{42.22} & \srprA{25.70} & \srprA{47.03} & \srprA{48.03} \\
 & GPT-6-Sol & \textbf{17.87} & \textbf{11.94} & \textbf{10.90} & \textbf{12.46} & \srprA{\textbf{13.50}} & \textbf{17.05} & 0.0606 & 0.0539 & \textbf{12.49} & \srprA{\textbf{10.52}} & \textbf{19.33} & \srprA{13.89} & \textbf{18.80} & \textbf{13.22} & \textbf{16.40} & \textbf{15.09} \\
 & Claude-Sonnet-4.5 & 61.32 & 34.13 & 15.63 & 36.05 & 34.98 & 48.23 & 0.0722 & \textbf{0.0497} & 41.74 & 25.93 & 41.58 & \textbf{7.57} & 69.16 & 43.99 & 46.53 & 42.65 \\
 & Gemma-3-27B & 85.60 & 48.21 & 37.02 & 46.85 & 20.23 & 38.24 & 0.2387 & 0.1656 & 39.78 & 19.53 & 32.11 & 15.84 & 89.29 & 49.80 & 35.17 & 30.20 \\
 & Gemma-4-31B-it & 22.74 & 14.45 & 18.25 & 15.79 & 17.03 & 23.59 & \textbf{0.0603} & 0.0525 & 15.15 & 16.72 & 26.09 & 14.26 & 20.89 & 16.12 & 28.36 & 37.97 \\
 & GLM-4.6V-Flash & \srprA{90.07} & \srprA{46.81} & \srprA{34.00} & \srprA{37.14} & \srprA{32.56} & \srprA{42.12} & \srprA{0.2674} & \srprA{0.2541} & \srprA{42.55} & \srprA{31.83} & \srprA{34.29} & \srprA{13.97} & \srprA{62.13} & \srprA{39.83} & \srprA{41.14} & \srprA{46.57} \\
 & \textit{GT mean} & \textit{144.56} & \textit{84.51} & \textit{14.70} & \textit{84.51} & \textit{68.92} & \textit{102.48} & \textit{0.9325} & \textit{1.1084} & \textit{84.51} & \textit{57.47} & \textit{104.27} & \textit{18.36} & \textit{144.45} & \textit{93.15} & \textit{81.15} & \textit{81.99} \\
\midrule
\multirow{9}{*}{Open-Access Breast US} & Qwen3-VL-235B-A22B & 147.23 & 84.56 & 22.22 & 118.85 & 24.37 & 17.63 & 0.0833 & 0.0580 & 85.66 & 30.09 & 22.19 & 10.77 & 148.88 & 91.61 & 25.07 & 41.82 \\
 & Qwen3.8-27B & 104.42 & 55.89 & 23.83 & 88.19 & 18.09 & 15.67 & 0.0656 & 0.1765 & 87.27 & 13.66 & 15.13 & 8.97 & 85.38 & 42.04 & 18.50 & 26.49 \\
 & Qwen3.5-9B & \srprA{125.22} & \srprA{76.73} & \srprA{30.39} & \srprA{65.30} & \srprA{27.51} & \srprA{22.35} & \srprA{0.1608} & \srprA{0.1510} & \srprA{62.65} & \srprA{17.71} & \srprA{28.16} & \srprA{12.84} & \srprA{97.42} & \srprA{72.11} & \srprA{39.04} & \srprA{44.59} \\
 & GPT-6-Sol & \textbf{52.37} & 35.89 & \textbf{14.19} & \textbf{36.19} & \textbf{13.26} & \textbf{11.35} & \textbf{0.0525} & 0.0522 & \textbf{38.54} & \textbf{11.59} & \textbf{12.75} & \textbf{8.95} & \textbf{50.17} & 43.04 & \textbf{14.96} & \textbf{17.04} \\
 & Claude-Sonnet-4.5 & 158.03 & 94.28 & 16.18 & 109.31 & 18.60 & 24.54 & 0.0687 & 0.0516 & 110.73 & 15.37 & 29.30 & 9.90 & 168.63 & 115.35 & 30.53 & 30.34 \\
 & Gemma-3-27B & 205.44 & 131.34 & 30.90 & 127.59 & 17.14 & 28.38 & 0.2368 & 0.1725 & 110.07 & 23.88 & 17.82 & 11.36 & 202.12 & 136.08 & 39.44 & 33.96 \\
 & Gemma-4-31B-it & \srprA{57.11} & \srprA{\textbf{34.91}} & 19.54 & 42.71 & 16.60 & 14.34 & 0.0743 & \textbf{0.0470} & 40.35 & 19.47 & 16.23 & 10.76 & 50.34 & \textbf{36.28} & 25.44 & 32.56 \\
 & GLM-4.6V-Flash & 232.43 & 137.82 & 29.38 & 128.87 & 37.03 & 41.06 & 0.2743 & 0.2553 & \srprA{127.62} & \srprA{28.50} & \srprA{26.89} & \srprA{12.62} & 161.71 & 100.28 & 43.06 & 43.80 \\
 & \textit{GT mean} & \textit{300.40} & \textit{188.23} & \textit{23.63} & \textit{188.23} & \textit{57.52} & \textit{103.67} & \textit{0.9158} & \textit{1.1163} & \textit{188.23} & \textit{41.97} & \textit{105.47} & \textit{27.01} & \textit{288.81} & \textit{211.55} & \textit{80.90} & \textit{88.27} \\
\midrule
\multirow{9}{*}{BUSI-WHU} & Qwen3-VL-235B-A22B & \srprA{79.38} & \srprA{36.38} & \srprA{23.27} & \srprA{49.89} & \srprA{33.98} & \srprA{26.04} & \srprA{0.0718} & \srprA{\textbf{0.0445}} & \srprA{31.54} & \srprA{43.46} & \srprA{33.26} & \srprA{15.58} & \srprA{76.82} & \srprA{35.28} & \srprA{31.11} & \srprA{45.49} \\
 & Qwen3.8-27B & 65.09 & 29.32 & 23.97 & 38.66 & 26.81 & 23.96 & 0.0697 & 0.1960 & 37.29 & 19.30 & 25.29 & \textbf{8.15} & 53.70 & 27.84 & 25.10 & 29.34 \\
 & Qwen3.5-9B & \srprA{68.63} & \srprA{32.99} & \srprA{43.48} & \srprA{31.31} & \srprA{36.96} & \srprA{28.92} & \srprA{0.1534} & \srprA{0.1304} & \srprA{28.60} & \srprA{23.58} & \srprA{35.42} & \srprA{12.85} & \srprA{48.22} & \srprA{27.14} & \srprA{35.95} & \srprA{47.34} \\
 & GPT-6-Sol & \textbf{31.88} & \textbf{13.78} & \textbf{11.79} & \textbf{13.76} & \srprA{\textbf{15.74}} & \textbf{15.74} & \textbf{0.0526} & 0.0458 & \textbf{13.94} & \textbf{12.02} & \textbf{17.49} & \srprA{11.91} & \textbf{32.17} & \textbf{14.42} & \textbf{17.71} & \textbf{17.31} \\
 & Claude-Sonnet-4.5 & 71.98 & 33.25 & 14.01 & 37.07 & 33.54 & 50.51 & 0.0587 & 0.0472 & 42.29 & 20.59 & 39.47 & 8.25 & 75.49 & 41.16 & 46.01 & 40.44 \\
 & Gemma-3-27B & 87.07 & 43.40 & 34.45 & 43.31 & 20.70 & 39.79 & 0.2302 & 0.1633 & 36.25 & 24.99 & 29.05 & 13.56 & 89.03 & 45.68 & 34.23 & 30.87 \\
 & Gemma-4-31B-it & \srprA{43.20} & \srprA{21.64} & 18.94 & \srprA{21.01} & \srprA{20.19} & \srprA{23.48} & \srprA{0.0730} & \srprA{0.0515} & \srprA{20.27} & \srprA{20.03} & \srprA{25.18} & \srprA{12.45} & 41.97 & 24.80 & 23.38 & 35.57 \\
 & GLM-4.6V-Flash & \srprA{104.12} & \srprA{49.90} & \srprA{32.57} & \srprA{43.51} & \srprA{32.74} & \srprA{41.63} & \srprA{0.3187} & \srprA{0.2848} & \srprA{47.83} & \srprA{32.86} & \srprA{29.74} & \srprA{11.25} & \srprA{90.91} & \srprA{50.69} & \srprA{38.24} & \srprA{46.11} \\
 & \textit{GT mean} & \textit{157.86} & \textit{84.98} & \textit{15.05} & \textit{84.98} & \textit{71.67} & \textit{104.87} & \textit{0.9095} & \textit{1.1249} & \textit{84.98} & \textit{51.89} & \textit{106.05} & \textit{22.28} & \textit{158.19} & \textit{94.03} & \textit{78.10} & \textit{77.73} \\
\midrule
\multirow{9}{*}{Breast-USG} & Qwen3-VL-235B-A22B & \srprA{98.07} & \srprA{52.46} & \srprA{23.95} & \srprA{81.65} & \srprA{35.87} & \srprA{28.31} & \srprA{0.0802} & \srprA{0.0633} & \srprA{54.50} & \srprA{47.12} & \srprA{41.92} & \srprA{17.31} & \srprA{98.13} & \srprA{57.42} & \srprA{37.12} & \srprA{54.06} \\
 & Qwen3.8-27B & 77.03 & 40.37 & 21.44 & 53.23 & 20.71 & 18.66 & 0.0716 & 0.2310 & 53.60 & 13.25 & 16.83 & 7.96 & 63.35 & 40.41 & 19.26 & 27.62 \\
 & Qwen3.5-9B & \srprA{93.97} & \srprA{54.75} & \srprA{39.44} & \srprA{45.66} & \srprA{28.40} & \srprA{29.20} & \srprB{0.1644} & \srprB{0.1431} & \srprA{47.44} & \srprA{15.80} & \srprA{36.54} & \srprA{13.11} & \srprA{65.66} & \srprA{49.74} & \srprA{37.81} & \srprA{52.72} \\
 & GPT-6-Sol & \textbf{47.39} & \textbf{26.46} & \textbf{14.65} & \textbf{24.90} & \textbf{13.90} & \textbf{14.84} & \textbf{0.0557} & \textbf{0.0628} & \textbf{25.49} & \textbf{11.79} & \textbf{12.42} & 10.76 & \textbf{48.19} & \textbf{27.32} & \textbf{13.92} & \textbf{18.59} \\
 & Claude-Sonnet-4.5 & 107.69 & 57.95 & 16.89 & 61.74 & 24.84 & 39.60 & 0.0688 & 0.0656 & 67.33 & 14.70 & 22.15 & \textbf{7.57} & 104.06 & 70.41 & 29.99 & 27.57 \\
 & Gemma-3-27B & 118.40 & 71.77 & 33.28 & 70.10 & 18.27 & 24.61 & 0.2296 & 0.1481 & 57.93 & 23.74 & 21.63 & 13.48 & 111.81 & 70.35 & 20.26 & 19.43 \\
 & Gemma-4-31B-it & 64.12 & 35.40 & 21.05 & 35.39 & 16.22 & 20.75 & 0.0829 & 0.0737 & 35.72 & 22.65 & 25.47 & 12.97 & 61.58 & 39.97 & 24.44 & 41.52 \\
 & GLM-4.6V-Flash & 143.50 & 79.01 & 29.98 & 73.51 & 30.05 & 51.23 & 0.3035 & 0.3135 & \srprA{76.98} & \srprA{34.09} & \srprA{40.21} & \srprA{12.86} & \srprA{112.13} & \srprA{76.66} & \srprA{47.82} & \srprA{55.00} \\
 & \textit{GT mean} & \textit{202.50} & \textit{120.14} & \textit{21.91} & \textit{120.14} & \textit{62.30} & \textit{84.64} & \textit{0.9091} & \textit{1.1599} & \textit{120.14} & \textit{41.97} & \textit{83.08} & \textit{20.85} & \textit{197.36} & \textit{136.87} & \textit{63.15} & \textit{65.19} \\
\bottomrule
\end{tabular}
}
\end{table*}

\begin{table*}[t]
\centering
\caption{\textbf{General-purpose VLMs, Image Only, non-breast datasets.} MAE ($\downarrow$) of general-purpose VLMs on \textbf{Image Only} radiomic-style quantification, non-breast datasets. Units, notation and protocol as in Table~\ref{tab:general_vlm_image_only_measurements}: \textbf{bold} marks the lowest MAE per dataset and measurement among entries with a parse rate of at least 50\%, and text color gives the parse rate. \textit{GT mean}: average ground-truth value of the measurement in that dataset (same units), shown for scale.}
\label{tab:general_vlm_image_only_measurements_other}
\scriptsize
\setlength{\tabcolsep}{2.0pt}
\renewcommand{\arraystretch}{0.85}

\resizebox{0.90\textwidth}{!}{
\begin{tabular}{ll
cc
c
ccc
cc
cccc
cccc}
\toprule

& &
\multicolumn{2}{c}{\textbf{Shape}} &
\multicolumn{1}{c}{\textbf{Orient.}} &
\multicolumn{3}{c}{\textbf{Margin}} &
\multicolumn{2}{c}{\textbf{Border}} &
\multicolumn{4}{c}{\textbf{Echo Pattern}} &
\multicolumn{4}{c}{\textbf{Posterior Feature}}
\\

\cmidrule(lr){3-4}
\cmidrule(lr){5-5}
\cmidrule(lr){6-8}
\cmidrule(lr){9-10}
\cmidrule(lr){11-14}
\cmidrule(lr){15-18}

\textbf{Dataset} &
\textbf{Model} &

\shortstack{\textbf{Long}\\\textbf{Axis}} &
\shortstack{\textbf{Short}\\\textbf{Axis}} &

$\theta$ &

\shortstack{\textbf{Short}\\\textbf{Axis}} &
\shortstack{\textbf{Inner}\\\textbf{Med.}} &
\shortstack{\textbf{Outer}\\\textbf{Med.}} &

\shortstack{\textbf{Sol.}\\\textbf{Proxy}} &
\shortstack{\textbf{Perim./}\\\textbf{Hull}} &

\shortstack{\textbf{Short}\\\textbf{Axis}} &
\shortstack{\textbf{Core}\\\textbf{Med.}} &
\shortstack{\textbf{Ref.}\\\textbf{Med.}} &
\textbf{IQR} &

\shortstack{\textbf{BBox}\\\textbf{W}} &
\shortstack{\textbf{BBox}\\\textbf{H}} &
\shortstack{\textbf{Post.}\\\textbf{Med.}} &
\shortstack{\textbf{Ref.}\\\textbf{Med.}}
\\
\midrule
\multirow{9}{*}{TN3K} & Qwen3-VL-235B-A22B & 80.75 & 48.26 & \srprA{23.74} & \srprA{61.42} & \srprA{39.41} & \srprA{31.25} & \srprA{0.1178} & \srprA{0.0636} & \srprA{45.92} & \srprA{45.03} & \srprA{48.43} & \srprA{15.28} & \srprA{74.54} & \srprA{46.33} & \srprA{42.66} & \srprA{64.73} \\
 & Qwen3.8-27B & 77.25 & 46.36 & 27.64 & 56.84 & 26.31 & 23.21 & 0.0844 & 0.1109 & 55.11 & 24.41 & 23.05 & \textbf{11.47} & 61.83 & 41.39 & 28.29 & 40.07 \\
 & Qwen3.5-9B & \srprA{81.43} & \srprA{51.62} & \srprA{43.52} & \srprA{44.72} & \srprA{35.46} & \srprA{32.47} & \srprA{0.1607} & \srprA{0.1067} & \srprA{44.20} & \srprA{29.30} & \srprA{33.44} & \srprA{20.82} & \srprA{58.03} & \srprA{39.75} & \srprA{37.48} & \srprA{58.17} \\
 & GPT-6-Sol & \textbf{42.18} & \textbf{25.00} & \textbf{16.30} & \textbf{25.28} & \textbf{18.68} & \srprA{\textbf{18.06}} & \srprA{\textbf{0.0652}} & \srprA{0.0419} & \srprA{\textbf{25.56}} & \srprA{\textbf{16.34}} & \srprA{\textbf{17.19}} & \srprA{13.55} & \textbf{39.41} & \textbf{25.73} & \textbf{18.71} & \textbf{18.18} \\
 & Claude-Sonnet-4.5 & 83.42 & 51.69 & 17.75 & 63.65 & 35.95 & 42.38 & 0.0763 & 0.0570 & 62.95 & 28.59 & 29.96 & 13.99 & 85.26 & 59.08 & 34.83 & 25.93 \\
 & Gemma-3-27B & 109.56 & 71.59 & 38.02 & 70.38 & 24.21 & 32.13 & 0.2770 & 0.2205 & 66.56 & 27.53 & 27.60 & 13.60 & 101.53 & 63.93 & 31.33 & 35.41 \\
 & Gemma-4-31B-it & 60.66 & 33.00 & 24.05 & 31.97 & 28.80 & 30.04 & 0.0723 & \textbf{0.0253} & 32.45 & 28.37 & 33.65 & 12.90 & 56.45 & 35.34 & 39.96 & 61.11 \\
 & GLM-4.6V-Flash & \srprA{115.32} & \srprA{68.44} & \srprA{32.47} & \srprA{62.80} & \srprA{45.07} & \srprA{53.19} & \srprA{0.2746} & \srprA{0.2030} & \srprA{63.35} & \srprA{50.25} & \srprA{47.51} & \srprA{12.96} & \srprA{82.03} & \srprA{54.08} & \srprA{46.30} & \srprA{63.63} \\
 & \textit{GT mean} & \textit{183.14} & \textit{118.48} & \textit{18.27} & \textit{118.48} & \textit{69.02} & \textit{87.39} & \textit{0.9702} & \textit{1.0587} & \textit{118.48} & \textit{56.71} & \textit{87.13} & \textit{29.15} & \textit{176.00} & \textit{124.95} & \textit{61.40} & \textit{43.36} \\
\midrule
\multirow{9}{*}{STN-V1} & Qwen3-VL-235B-A22B & \srprA{72.79} & \srprA{43.67} & \srprA{21.70} & \srprA{52.93} & \srprA{37.56} & \srprA{26.29} & \srprA{0.1016} & \srprA{\textbf{0.0814}} & \srprA{49.80} & \srprA{46.13} & \srprA{48.71} & \srprA{19.76} & \srprA{70.43} & \srprA{45.77} & \srprA{31.52} & \srprA{39.40} \\
 & Qwen3.8-27B & 84.18 & 49.30 & 26.65 & 44.69 & 26.70 & 22.55 & 0.0643 & 0.2165 & 46.34 & 24.96 & 20.92 & 9.59 & 99.87 & 63.53 & 32.19 & 26.85 \\
 & Qwen3.5-9B & \srprA{77.90} & \srprA{50.70} & \srprA{42.69} & \srprA{52.39} & \srprA{37.99} & \srprA{34.92} & \srprA{0.1134} & \srprA{0.1751} & \srprA{50.97} & \srprA{33.32} & \srprA{35.16} & \srprA{16.92} & \srprA{73.23} & \srprA{51.88} & \srprA{40.09} & \srprA{48.15} \\
 & GPT-6-Sol & \textbf{54.90} & \textbf{29.73} & 23.37 & \srprA{\textbf{28.80}} & \srprA{\textbf{21.03}} & \srprA{\textbf{17.89}} & \textbf{0.0511} & 0.1055 & \srprA{\textbf{26.91}} & \srprA{\textbf{15.68}} & \srprA{\textbf{15.98}} & \srprA{13.12} & \srprA{\textbf{49.03}} & \srprA{\textbf{31.35}} & \srprA{\textbf{25.06}} & \srprA{\textbf{21.11}} \\
 & Claude-Sonnet-4.5 & 91.04 & 54.93 & \textbf{17.85} & 46.16 & 35.85 & 52.91 & 0.0744 & 0.0843 & 42.94 & 27.28 & 26.87 & \textbf{9.57} & 62.42 & 45.31 & 41.51 & 30.25 \\
 & Gemma-3-27B & 67.94 & 42.20 & 35.67 & 45.77 & 24.13 & 37.75 & 0.2378 & 0.1693 & 50.01 & 29.72 & 28.79 & 16.64 & 66.03 & 44.83 & 31.12 & 32.94 \\
 & Gemma-4-31B-it & 152.46 & 66.55 & 23.46 & 54.97 & 34.01 & 36.94 & 0.0557 & 0.1264 & 50.20 & 34.35 & 37.79 & 14.06 & 168.38 & 85.54 & 32.66 & 38.64 \\
 & GLM-4.6V-Flash & \srprA{103.54} & \srprA{57.98} & 31.77 & \srprA{65.69} & \srprA{46.12} & \srprA{52.69} & \srprA{0.2396} & \srprA{0.3136} & \srprA{68.19} & \srprA{56.65} & \srprA{48.16} & \srprA{12.38} & \srprA{179.27} & \srprA{106.52} & \srprA{31.99} & \srprA{30.60} \\
 & \textit{GT mean} & \textit{143.77} & \textit{95.73} & \textit{21.62} & \textit{95.73} & \textit{79.90} & \textit{87.90} & \textit{0.9234} & \textit{1.1688} & \textit{95.73} & \textit{62.38} & \textit{87.43} & \textit{23.97} & \textit{137.69} & \textit{104.23} & \textit{61.30} & \textit{53.35} \\
\midrule
\multirow{9}{*}{LymphUS} & Qwen3-VL-235B-A22B & 102.42 & 37.44 & \srprA{20.93} & \srprA{54.67} & \srprA{39.21} & \srprA{21.74} & \srprA{0.1223} & \srprA{0.0699} & \srprA{34.66} & \srprA{41.43} & \srprA{25.83} & \srprA{15.17} & \srprA{95.20} & \srprA{43.10} & \srprA{31.36} & \srprA{45.67} \\
 & Qwen3.8-27B & 73.92 & 28.46 & 13.27 & 46.57 & 18.31 & 20.46 & 0.0699 & 0.0977 & 46.72 & 18.21 & 24.40 & \textbf{9.04} & 50.12 & 25.04 & 19.87 & 33.90 \\
 & Qwen3.5-9B & \srprA{89.64} & \srprA{34.84} & \srprA{39.41} & \srprA{39.85} & \srprA{28.44} & \srprA{25.39} & \srprA{0.1177} & \srprA{0.0765} & \srprA{31.01} & \srprA{27.80} & \srprA{30.71} & \srprA{15.07} & \srprA{52.72} & \srprA{32.17} & \srprA{35.67} & \srprA{48.99} \\
 & GPT-6-Sol & 33.47 & \textbf{15.55} & \textbf{8.28} & \textbf{15.61} & \textbf{15.28} & \textbf{14.96} & \textbf{0.0480} & 0.0242 & \textbf{15.04} & \textbf{12.38} & 21.36 & \srprA{10.71} & 35.41 & 19.34 & \textbf{16.94} & \textbf{16.64} \\
 & Claude-Sonnet-4.5 & 89.71 & 37.52 & 9.93 & 49.36 & 24.74 & 47.07 & 0.0965 & 0.0590 & 51.39 & 21.99 & 41.27 & 10.20 & 93.10 & 48.29 & 38.25 & 25.13 \\
 & Gemma-3-27B & 135.99 & 60.19 & 33.86 & 62.88 & 18.05 & 35.87 & 0.2808 & 0.2102 & 57.38 & 18.63 & 23.19 & 12.26 & 140.13 & 67.72 & 35.03 & 26.29 \\
 & Gemma-4-31B-it & \textbf{33.29} & 18.08 & 10.11 & 19.31 & 20.57 & 15.41 & 0.0506 & \textbf{0.0232} & 20.28 & 18.97 & \textbf{18.54} & 11.13 & \textbf{26.79} & \textbf{18.67} & 27.53 & 43.53 \\
 & GLM-4.6V-Flash & 169.31 & 73.73 & 32.58 & 66.50 & 35.80 & 33.59 & \srprA{0.2731} & \srprA{0.2063} & \srprA{65.21} & \srprA{41.34} & \srprA{25.30} & \srprA{11.88} & 94.78 & 45.86 & 36.39 & 57.34 \\
 & \textit{GT mean} & \textit{230.18} & \textit{113.69} & \textit{13.31} & \textit{113.69} & \textit{69.15} & \textit{114.83} & \textit{0.9717} & \textit{1.0554} & \textit{113.69} & \textit{61.71} & \textit{115.88} & \textit{27.07} & \textit{219.67} & \textit{124.39} & \textit{89.85} & \textit{68.56} \\
\midrule
\multirow{9}{*}{MMOTU} & Qwen3-VL-235B-A22B & \srprA{123.50} & \srprA{86.04} & \srprA{21.37} & \srprA{105.78} & \srprA{39.27} & \srprA{23.65} & \srprA{0.0951} & \srprA{0.0926} & \srprA{78.65} & \srprA{40.56} & \srprA{32.01} & \srprA{16.21} & \srprA{117.07} & \srprA{104.41} & \srprA{44.83} & \srprA{75.25} \\
 & Qwen3.8-27B & 93.53 & 63.46 & 19.88 & 90.66 & 26.82 & 22.17 & 0.0738 & 0.1175 & 90.12 & 23.27 & 21.01 & \srprA{14.63} & 70.42 & 67.14 & 30.04 & 60.95 \\
 & Qwen3.5-9B & \srprA{133.21} & \srprA{95.38} & \srprA{34.58} & \srprA{87.67} & \srprA{60.33} & \srprA{38.11} & \srprA{0.1180} & \srprA{0.1011} & \srprA{81.25} & \srprA{39.14} & \srprA{37.10} & \srprA{25.81} & \srprA{86.79} & \srprA{80.54} & \srprA{51.03} & \srprA{75.93} \\
 & GPT-6-Sol & \textbf{43.78} & \textbf{33.99} & \textbf{14.81} & \textbf{37.03} & \textbf{18.03} & \textbf{19.08} & \textbf{0.0428} & 0.0310 & \textbf{37.77} & \textbf{15.01} & \textbf{18.85} & 15.00 & \srprA{\textbf{43.61}} & \srprA{\textbf{41.02}} & \srprA{\textbf{19.71}} & \srprA{\textbf{22.17}} \\
 & Claude-Sonnet-4.5 & 77.62 & 57.97 & 23.98 & 95.57 & 39.33 & 65.56 & 0.0530 & \textbf{0.0284} & 91.04 & 36.46 & 47.98 & 19.05 & 77.84 & 65.10 & 46.50 & 27.18 \\
 & Gemma-3-27B & 192.80 & 139.98 & 27.08 & 144.21 & 21.96 & 43.62 & 0.2685 & 0.1951 & 134.47 & 27.94 & 25.43 & 16.12 & 159.06 & 145.05 & 38.79 & 40.05 \\
 & Gemma-4-31B-it & \srprA{54.31} & \srprA{50.54} & \srprA{17.82} & \srprA{50.92} & \srprA{25.34} & \srprA{25.62} & \srprA{0.0618} & \srprA{0.0329} & \srprA{56.62} & \srprA{23.21} & \srprA{25.54} & \srprA{\textbf{13.00}} & \srprA{51.80} & \srprA{54.60} & \srprA{58.88} & \srprA{79.79} \\
 & GLM-4.6V-Flash & 176.78 & 115.79 & 25.68 & 115.86 & 47.99 & 55.26 & \srprA{0.2418} & \srprA{0.2139} & \srprA{118.75} & \srprA{46.48} & \srprA{48.54} & \srprA{16.48} & \srprA{112.81} & \srprA{97.53} & \srprA{52.73} & \srprA{93.06} \\
 & \textit{GT mean} & \textit{306.74} & \textit{215.10} & \textit{26.26} & \textit{215.10} & \textit{65.02} & \textit{100.89} & \textit{0.9642} & \textit{1.0684} & \textit{215.10} & \textit{55.37} & \textit{97.21} & \textit{31.80} & \textit{290.26} & \textit{240.33} & \textit{78.90} & \textit{33.46} \\
\midrule
\multirow{9}{*}{Annotated Ultrasound Liver} & Qwen3-VL-235B-A22B & \srprA{79.39} & \srprA{58.63} & \srprA{25.63} & \srprA{67.70} & \srprA{51.92} & \srprA{35.25} & \srprA{0.1189} & \srprA{0.0641} & \srprA{59.85} & \srprA{50.50} & \srprA{47.54} & \srprA{17.49} & \srprA{71.45} & \srprA{63.29} & \srprA{44.18} & \srprA{72.46} \\
 & Qwen3.8-27B & 74.23 & 55.10 & 25.43 & 55.26 & 31.53 & \textbf{24.26} & 0.0658 & 0.1051 & 53.21 & 33.72 & 25.42 & \textbf{9.04} & 67.55 & 58.81 & 32.30 & 44.82 \\
 & Qwen3.5-9B & \srprB{116.39} & \srprB{118.07} & \srprB{39.15} & \srprB{104.86} & \srprB{45.31} & \srprB{43.60} & \srprB{0.1384} & \srprB{0.1076} & \srprB{83.09} & \srprB{40.68} & \srprB{43.66} & \srprB{15.74} & \srprA{145.58} & \srprA{108.60} & \srprA{45.99} & \srprA{63.91} \\
 & GPT-6-Sol & \srprA{\textbf{65.99}} & \srprA{\textbf{46.05}} & \textbf{25.14} & \srprA{\textbf{46.04}} & \srprA{28.46} & \srprA{27.46} & \textbf{0.0581} & 0.0277 & \srprA{\textbf{46.00}} & \srprA{\textbf{25.70}} & \srprA{\textbf{25.32}} & \srprA{11.33} & \srprA{\textbf{59.78}} & \srprA{\textbf{50.82}} & \srprA{\textbf{29.43}} & \srprA{\textbf{33.05}} \\
 & Claude-Sonnet-4.5 & 96.69 & 72.02 & 26.16 & 80.83 & 32.49 & 40.54 & 0.0884 & 0.0720 & \srprA{80.24} & \srprA{34.73} & \srprA{28.49} & \srprA{9.21} & 102.23 & 90.84 & 45.45 & 37.95 \\
 & Gemma-3-27B & 100.18 & 78.79 & 25.66 & 74.38 & \textbf{26.99} & 31.53 & 0.2986 & 0.2147 & 75.91 & 27.36 & 32.91 & 11.25 & 82.18 & 75.46 & 37.32 & 43.05 \\
 & Gemma-4-31B-it & \srprA{94.27} & \srprA{62.70} & \srprA{29.57} & \srprA{69.39} & \srprA{38.03} & \srprA{34.85} & \srprA{0.0630} & \srprA{\textbf{0.0166}} & \srprA{63.14} & \srprA{34.39} & \srprA{34.71} & \srprA{11.58} & \srprA{92.31} & \srprA{76.36} & \srprA{39.23} & \srprA{64.57} \\
 & GLM-4.6V-Flash & 113.19 & 83.67 & 26.61 & 87.35 & \srprA{60.93} & \srprA{71.63} & \srprA{0.2300} & \srprA{0.1749} & \srprA{85.27} & \srprA{59.86} & \srprA{78.15} & \srprA{10.16} & \srprA{232.32} & \srprA{170.96} & \srprA{54.05} & \srprA{76.83} \\
 & \textit{GT mean} & \textit{181.63} & \textit{136.30} & \textit{30.15} & \textit{136.30} & \textit{73.53} & \textit{79.22} & \textit{0.9724} & \textit{1.0570} & \textit{136.30} & \textit{72.83} & \textit{78.66} & \textit{24.70} & \textit{173.30} & \textit{152.59} & \textit{79.21} & \textit{51.11} \\
\midrule
\multirow{9}{*}{PKTN1} & Qwen3-VL-235B-A22B & \srprA{70.36} & \srprA{43.12} & \srprA{24.46} & \srprA{54.49} & \srprA{49.80} & \srprA{31.53} & \srprA{0.0751} & \srprA{0.0668} & \srprA{44.24} & \srprA{53.92} & \srprA{57.54} & \srprA{18.32} & \srprA{67.37} & \srprA{48.45} & \srprA{59.38} & \srprA{67.19} \\
 & Qwen3.8-27B & 64.60 & 40.88 & 24.54 & 44.65 & 20.13 & 19.65 & 0.0516 & 0.1716 & 44.54 & 20.39 & 21.50 & \textbf{9.55} & 60.58 & 46.30 & 32.65 & 42.16 \\
 & Qwen3.5-9B & \srprA{87.69} & \srprA{55.58} & \srprA{41.81} & \srprA{51.04} & \srprA{25.34} & \srprA{31.77} & \srprA{0.1247} & \srprA{0.1298} & \srprA{55.61} & \srprA{23.50} & \srprA{33.52} & \srprA{15.61} & \srprA{66.59} & \srprA{50.12} & \srprA{46.86} & \srprA{67.77} \\
 & GPT-6-Sol & \srprA{\textbf{42.30}} & \srprA{\textbf{24.31}} & \srprA{\textbf{20.60}} & \srprA{\textbf{24.64}} & \srprA{\textbf{16.52}} & \srprA{\textbf{18.81}} & \srprA{\textbf{0.0481}} & \srprA{\textbf{0.0601}} & \srprA{\textbf{24.79}} & \srprA{\textbf{18.10}} & \srprA{\textbf{17.71}} & \srprA{14.21} & \srprA{\textbf{38.56}} & \srprA{\textbf{28.30}} & \srprA{\textbf{19.54}} & \srprA{\textbf{20.35}} \\
 & Claude-Sonnet-4.5 & 89.39 & 54.91 & 25.52 & 55.61 & 26.66 & 42.22 & 0.0584 & 0.0606 & 46.71 & 22.32 & 20.81 & 11.29 & 83.38 & 64.60 & 28.98 & 26.35 \\
 & Gemma-3-27B & 96.52 & 60.12 & 33.90 & 66.28 & 22.04 & 30.78 & 0.1829 & 0.1534 & 63.18 & 26.91 & 28.08 & 13.78 & 82.41 & 62.84 & 29.63 & 38.79 \\
 & Gemma-4-31B-it & \srprA{67.54} & \srprA{35.89} & \srprA{23.89} & \srprA{33.44} & \srprA{35.22} & \srprA{34.97} & \srprA{0.0518} & \srprA{0.0817} & \srprA{32.98} & \srprA{34.14} & \srprA{39.77} & \srprA{12.36} & \srprA{71.36} & \srprA{42.67} & \srprA{53.28} & \srprA{74.94} \\
 & GLM-4.6V-Flash & \srprA{89.44} & \srprA{55.34} & \srprA{29.71} & \srprA{52.03} & \srprA{50.84} & \srprA{67.93} & \srprA{0.2208} & \srprA{0.2864} & \srprA{53.01} & \srprA{52.76} & \srprA{60.37} & \srprA{11.73} & \srprA{94.42} & \srprA{69.95} & \srprA{67.69} & \srprA{76.33} \\
 & \textit{GT mean} & \textit{166.15} & \textit{108.02} & \textit{31.82} & \textit{108.02} & \textit{62.18} & \textit{79.81} & \textit{0.9144} & \textit{1.1259} & \textit{108.02} & \textit{53.74} & \textit{79.86} & \textit{26.91} & \textit{158.62} & \textit{125.36} & \textit{48.67} & \textit{38.28} \\
\midrule
\multirow{9}{*}{PU2756} & Qwen3-VL-235B-A22B & \srprA{74.45} & \srprA{53.02} & \srprA{24.68} & \srprA{68.26} & \srprA{47.22} & \srprA{24.22} & \srprA{0.1012} & \srprA{0.0859} & \srprB{45.06} & \srprB{65.11} & \srprB{28.78} & \srprB{14.11} & \srprA{63.64} & \srprA{60.66} & \srprA{50.89} & \srprA{81.43} \\
 & Qwen3.8-27B & 85.39 & 61.91 & 27.34 & 70.50 & 37.18 & 27.55 & \textbf{0.0877} & 0.1341 & 61.06 & 41.84 & 29.77 & \textbf{10.54} & 60.41 & 55.88 & 43.81 & 70.06 \\
 & Qwen3.5-9B & \srprA{83.05} & \srprA{65.18} & \srprA{40.71} & \srprB{73.33} & \srprB{67.84} & \srprB{56.41} & \srprC{0.1376} & \srprC{0.1283} & \srprB{62.37} & \srprB{72.36} & \srprB{53.77} & \srprB{21.99} & \srprA{89.50} & \srprA{77.65} & \srprA{60.11} & \srprA{93.32} \\
 & GPT-6-Sol & \textbf{40.17} & \textbf{31.81} & \textbf{18.20} & \srprA{\textbf{34.22}} & \srprA{\textbf{18.46}} & \srprA{\textbf{20.42}} & 0.0886 & 0.0639 & \srprA{\textbf{36.05}} & \srprA{\textbf{15.28}} & \textbf{21.55} & \srprA{13.10} & \srprA{\textbf{43.54}} & \srprA{\textbf{36.43}} & \srprA{\textbf{21.35}} & \srprA{21.06} \\
 & Claude-Sonnet-4.5 & 69.67 & 51.19 & 25.14 & 64.59 & 31.64 & 68.05 & 0.0910 & 0.0850 & \srprA{67.84} & \srprA{30.24} & \srprA{51.78} & \srprA{13.51} & 71.33 & 64.44 & 48.25 & \textbf{20.26} \\
 & Gemma-3-27B & 102.29 & 79.24 & 34.18 & 79.77 & 22.10 & 34.24 & 0.2771 & 0.1670 & 73.82 & 21.92 & 34.80 & 11.32 & 75.13 & 74.77 & 36.72 & 58.67 \\
 & Gemma-4-31B-it & \srprA{49.65} & \srprA{36.38} & \srprA{21.95} & \srprA{35.36} & \srprA{38.32} & \srprA{26.43} & \srprA{0.0890} & \srprA{\textbf{0.0320}} & \srprA{40.07} & \srprA{40.30} & \srprA{29.16} & \srprA{11.60} & \srprA{49.07} & \srprA{42.97} & \srprA{55.08} & \srprA{79.48} \\
 & GLM-4.6V-Flash & \srprA{99.46} & \srprA{65.70} & \srprA{26.74} & \srprA{62.69} & \srprA{63.79} & \srprA{53.33} & \srprA{0.2953} & \srprA{0.2464} & \srprB{56.31} & \srprB{80.66} & \srprB{63.89} & \srprB{10.98} & \srprA{69.13} & \srprA{55.91} & \srprA{61.91} & \srprA{108.78} \\
 & \textit{GT mean} & \textit{199.32} & \textit{134.88} & \textit{31.38} & \textit{134.88} & \textit{74.66} & \textit{92.28} & \textit{0.9491} & \textit{1.0713} & \textit{134.88} & \textit{55.53} & \textit{84.54} & \textit{34.26} & \textit{186.96} & \textit{155.49} & \textit{65.38} & \textit{14.70} \\
\midrule
\multirow{9}{*}{TNUI-2021} & Qwen3-VL-235B-A22B & 84.80 & 53.44 & \srprA{27.69} & 60.95 & 28.56 & 25.60 & 0.1024 & 0.0564 & 53.38 & 37.54 & 20.27 & 13.56 & 83.46 & 59.73 & 48.11 & 54.93 \\
 & Qwen3.8-27B & 88.52 & 56.40 & 28.87 & 52.98 & 33.02 & 30.17 & \textbf{0.0534} & 0.1188 & 55.08 & 34.32 & 33.82 & 23.65 & 88.64 & 71.28 & 47.06 & 45.70 \\
 & Qwen3.5-9B & \srprA{92.93} & \srprA{65.49} & \srprA{39.93} & \srprA{59.28} & \srprA{44.14} & \srprA{28.42} & \srprA{0.1204} & \srprA{0.1013} & \srprA{57.77} & \srprA{38.40} & \srprA{29.30} & \srprA{27.69} & \srprA{76.65} & \srprA{61.63} & \srprA{52.79} & \srprA{65.31} \\
 & GPT-6-Sol & \srprA{\textbf{51.71}} & \srprA{\textbf{29.08}} & \textbf{23.78} & \srprA{\textbf{29.07}} & \srprA{\textbf{18.56}} & \srprA{\textbf{16.20}} & \srprA{0.0571} & \srprA{0.0388} & \srprA{\textbf{27.02}} & \srprA{\textbf{18.65}} & \srprA{\textbf{17.32}} & \srprA{\textbf{10.98}} & \srprA{\textbf{48.37}} & \srprA{\textbf{31.08}} & \srprA{\textbf{28.42}} & \srprA{\textbf{26.49}} \\
 & Claude-Sonnet-4.5 & 100.92 & 66.98 & 30.61 & 49.88 & 29.33 & 46.87 & 0.0767 & 0.0693 & 49.84 & 32.27 & 44.18 & 25.51 & 79.52 & 59.22 & 53.17 & 46.87 \\
 & Gemma-3-27B & 77.49 & 50.96 & 28.64 & 53.69 & 21.42 & 70.09 & 0.2383 & 0.2045 & 61.14 & 25.23 & 26.97 & 14.59 & 81.96 & 59.14 & 48.94 & 45.10 \\
 & Gemma-4-31B-it & 112.18 & 63.15 & 30.18 & 57.83 & 32.44 & 21.03 & 0.0542 & \textbf{0.0264} & 54.22 & 33.19 & 18.98 & 15.09 & 121.09 & 75.22 & 45.63 & 52.09 \\
 & GLM-4.6V-Flash & 115.79 & 75.93 & 27.72 & 75.65 & 35.18 & 36.34 & 0.2603 & 0.2195 & \srprA{76.30} & \srprA{44.03} & \srprA{23.01} & \srprA{20.44} & 147.55 & 110.33 & 51.37 & 52.43 \\
 & \textit{GT mean} & \textit{170.12} & \textit{118.32} & \textit{38.50} & \textit{118.32} & \textit{93.78} & \textit{124.81} & \textit{0.9486} & \textit{1.0690} & \textit{118.32} & \textit{77.99} & \textit{131.04} & \textit{49.81} & \textit{159.01} & \textit{137.37} & \textit{71.36} & \textit{66.05} \\
\bottomrule
\end{tabular}
}
\end{table*}

\providecommand{\srprA}[1]{\textcolor[rgb]{0,0.447,0.698}{#1}}
\providecommand{\srprB}[1]{\textcolor[rgb]{0,0.478,0.333}{#1}}
\providecommand{\srprC}[1]{\textcolor[rgb]{0.702,0.349,0}{#1}}
\providecommand{\srprD}[1]{\textcolor[rgb]{0.784,0.063,0.180}{#1}}

\begin{table*}[tp]
\centering
\caption{\textbf{Medical VLMs, Image Only, anatomical biometry.} Mean absolute error (MAE; $\downarrow$) of medical VLMs on \textbf{Image Only} ultrasound biometry tasks. OND: optic nerve diameter; ONSD: optic nerve sheath diameter; IMT: intima--media thickness; HC: head circumference. Distances and circumferences are in pixels, lumen area in $\mathrm{px}^2$. MAE is computed over numeric answers; color shows numeric parse rate (black: 100\%, blue: $\geq75\%$, green: $\geq50\%$, orange: $\geq25\%$, red: $<25\%$). GT mean is the mean ground-truth value, in the same units.
\textbf{Bold}: lowest MAE per row among entries with parse rate $\geq$50\%.}
\label{tab:med_biometry_image_only_gu_style}
\scriptsize
\setlength{\tabcolsep}{3pt}
\renewcommand{\arraystretch}{1.08}
\resizebox{\textwidth}{!}{%
\begin{tabular}{llrrrrrrrr}
\toprule
 \textbf{Dataset} & \textbf{Measurement} & \textbf{QoQ-Med-VL-7B} & \textbf{QoQ-Med-VL-32B} & \textbf{HuatuoGPT-Vision-7B} & \textbf{HuatuoGPT-Vision-34B} & \textbf{MedGemma-1.5-4B} & \textbf{MedGemma-27B} & \textbf{EchoVLM-v2-9B} & \textbf{GT mean} \\
\midrule
\multirow{2}{*}{OpticNerve} & OND (px) & 16.65 & \srprA{11.99} & 15.68 & \srprD{29.56} & 13.57 & \textbf{9.99} & \srprA{17.24} & \textit{27.67} \\
 & ONSD (px) & 35.63 & \srprA{31.21} & 38.59 & \srprD{61.79} & 38.12 & \textbf{27.09} & \srprA{43.35} & \textit{57.67} \\
\midrule
\multirow{3}{*}{CCAUI} & Lumen long axis (px) & 105.80 & \srprA{38.95} & 36.42 & \srprA{35.28} & \textbf{34.62} & 58.40 & \srprA{37.57} & \textit{136.96} \\
 & Lumen short axis (px) & 94.26 & \srprA{47.22} & 15.93 & \srprA{33.62} & \textbf{8.59} & 17.90 & \srprA{28.89} & \textit{114.40} \\
 & Lumen area (px$^2$) & 12148.22 & \srprA{8020.95} & 6368.80 & \srprA{6294.15} & 7065.92 & 7599.80 & \srprA{\textbf{5334.82}} & \textit{12472.13} \\
\midrule
CUBS & Mean IMT (px) & \srprA{9.46} & \srprA{\textbf{5.15}} & 9.26 & \srprB{5.82} & 9.31 & 6.71 & 8.36 & \textit{9.92} \\
\midrule
HC18 & Head circumference (px) & 1010.37 & 946.55 & \srprA{854.33} & \srprA{997.60} & \textbf{542.76} & 994.20 & 630.49 & \textit{1263.39} \\
\midrule
FP & Head circumference (px) & 1285.12 & 1194.11 & 1136.28 & \srprA{1260.71} & 823.25 & 1253.27 & \textbf{816.40} & \textit{1562.84} \\
\midrule
UCL & Head circumference (px) & 1426.54 & 1284.90 & 1413.74 & 1237.17 & 1101.51 & 1281.22 & \textbf{1034.46} & \textit{1658.03} \\
\bottomrule
\end{tabular}}
\end{table*}

\begin{table*}[tp]
\centering
\caption{\textbf{General-purpose VLMs, Image Only, anatomical biometry.} Mean absolute error (MAE; $\downarrow$) of general-purpose VLMs on \textbf{Image Only} ultrasound biometry tasks. OND: optic nerve diameter; ONSD: optic nerve sheath diameter; IMT: intima--media thickness; HC: head circumference. Distances and circumferences are in pixels, lumen area in $\mathrm{px}^2$. MAE is computed over numeric answers; color shows numeric parse rate (black: 100\%, blue: $\geq75\%$, green: $\geq50\%$, orange: $\geq25\%$, red: $<25\%$). GT mean is the mean ground-truth value, in the same units.
\textbf{Bold}: lowest MAE per row among entries with parse rate $\geq$50\%.}
\label{tab:general_biometry_image_only_gu_style}
\scriptsize
\setlength{\tabcolsep}{3pt}
\renewcommand{\arraystretch}{1.08}
\resizebox{\textwidth}{!}{%
\begin{tabular}{llrrrrrrrrr}
\toprule
 \textbf{Dataset} & \textbf{Measurement} & \textbf{Qwen3-VL-235B-A22B} & \textbf{Qwen3.8-27B} & \textbf{Qwen3.5-9B} & \textbf{GPT-6-Sol} & \textbf{Claude-Sonnet-4.5} & \textbf{Gemma-3-27B} & \textbf{Gemma-4-31B-it} & \textbf{GLM-4.6V-Flash} & \textbf{GT mean} \\
\midrule
\multirow{2}{*}{OpticNerve} & OND (px) & \srprB{22.85} & 16.93 & \srprD{17.73} & 7.01 & 12.48 & 12.87 & \textbf{6.93} & \srprA{22.05} & \textit{27.67} \\
 & ONSD (px) & \srprB{47.53} & 39.76 & \srprD{44.47} & \textbf{12.79} & 30.49 & 34.67 & 25.56 & \srprA{47.61} & \textit{57.67} \\
\midrule
\multirow{3}{*}{CCAUI} & Lumen long axis (px) & \srprB{30.12} & 49.56 & \srprA{84.56} & \textbf{13.63} & 48.12 & 30.60 & \srprA{34.04} & \srprA{103.78} & \textit{136.96} \\
 & Lumen short axis (px) & \srprB{29.07} & 40.43 & \srprA{75.68} & \textbf{9.59} & 45.20 & 39.94 & \srprA{38.02} & \srprA{90.92} & \textit{114.40} \\
 & Lumen area (px$^2$) & \srprB{5282.49} & 7147.75 & \srprA{11225.88} & \textbf{2283.24} & 7422.72 & 7017.25 & \srprA{5967.51} & \srprA{11769.80} & \textit{12472.13} \\
\midrule
CUBS & Mean IMT (px) & \srprB{4.12} & 5.78 & \srprA{7.09} & \textbf{3.15} & 6.53 & 5.03 & \srprA{6.68} & \srprA{4.22} & \textit{9.92} \\
\midrule
HC18 & Head circumference (px) & \srprA{458.05} & 483.86 & \srprA{577.86} & \textbf{30.39} & 325.50 & 1061.10 & \srprA{111.54} & 999.39 & \textit{1263.39} \\
\midrule
FP & Head circumference (px) & \srprA{606.74} & 628.79 & \srprA{902.22} & \textbf{67.72} & 538.80 & 1320.82 & \srprA{122.79} & 1225.68 & \textit{1562.84} \\
\midrule
UCL & Head circumference (px) & 729.63 & 736.66 & 1156.31 & \textbf{29.52} & 824.50 & 1378.81 & 406.48 & 1276.98 & \textit{1658.03} \\
\bottomrule
\end{tabular}}
\end{table*}

\providecommand{\srprA}[1]{\textcolor[rgb]{0,0.447,0.698}{#1}}%
\providecommand{\srprB}[1]{\textcolor[rgb]{0,0.478,0.333}{#1}}%
\providecommand{\srprC}[1]{\textcolor[rgb]{0.702,0.349,0}{#1}}%
\providecommand{\srprD}[1]{\textcolor[rgb]{0.784,0.063,0.180}{#1}}%
\begin{table*}[t]
\centering
\caption{\textbf{Medical VLMs, Image Only, GU-Biometry.} MAE ($\downarrow$) of medical VLMs on the GU-Biometry tasks (\textbf{Image Only}).
A4C: apical four-chamber; PLAX/PSAX: parasternal long/short axis; IVC: inferior vena cava;
FA: fetal abdomen; FUGC: transvaginal cervix; AOP: intrapartum angle of progression.
Errors are in pixels except the angle of progression (degrees).
MAE is computed over samples with a numeric answer (``no target detected'' answers are excluded); text color gives the parse rate (\% of samples with a numeric answer; black 100\%, \protect\srprA{blue} $\geq$75\%, \protect\srprB{green} $\geq$50\%, \protect\srprC{orange} $\geq$25\%, \protect\srprD{red} $<$25\%).
\textbf{Bold}: lowest MAE per row among entries with parse rate $\geq$50\%.
\textit{GT mean}: average ground-truth value of the measurement in that dataset (same units), shown for scale.}
\label{tab:gu_biometry_results_image_only}
\scriptsize
\setlength{\tabcolsep}{4.0pt}
\renewcommand{\arraystretch}{1.08}
\begin{tabular}{llcccccccc}
\toprule
\textbf{Dataset} & \textbf{Measurement} &
\begin{tabular}[c]{@{}c@{}}QoQ-Med\\VL-7B\end{tabular} &
\begin{tabular}[c]{@{}c@{}}QoQ-Med\\VL-32B\end{tabular} &
\begin{tabular}[c]{@{}c@{}}HuatuoGPT\\Vision-7B\end{tabular} &
\begin{tabular}[c]{@{}c@{}}HuatuoGPT\\Vision-34B\end{tabular} &
\begin{tabular}[c]{@{}c@{}}MedGemma\\1.5-4B\end{tabular} &
\begin{tabular}[c]{@{}c@{}}MedGemma\\27B\end{tabular} &
\begin{tabular}[c]{@{}c@{}}EchoVLM-v2\\9B\end{tabular} &
\begin{tabular}[c]{@{}c@{}}\textit{GT}\\\textit{mean}\end{tabular}
\\
\midrule
\multirow{8}{*}{A4C}
& LV longitudinal ($px$) & 151.12 & 42.70 & 204.01 & 223.19 & 165.75 & \textbf{37.76} & 42.86 & \textit{221.50} \\
& LV transverse ($px$) & 81.79 & 40.49 & 135.90 & \srprA{226.20} & 91.74 & 38.16 & \textbf{35.31} & \textit{130.80} \\
& RV longitudinal ($px$) & 143.39 & 54.39 & 173.27 & 131.87 & 181.95 & \textbf{49.04} & 50.10 & \textit{202.60} \\
& RV transverse ($px$) & 55.93 & 30.34 & 74.55 & 129.81 & 74.30 & 69.08 & \textbf{25.77} & \textit{90.46} \\
& LA longitudinal ($px$) & 88.44 & 40.11 & 100.02 & \srprA{272.36} & 92.69 & 50.21 & \textbf{35.80} & \textit{136.50} \\
& LA transverse ($px$) & 60.52 & 38.51 & 62.02 & \srprA{232.76} & 60.65 & 33.97 & \textbf{25.57} & \textit{96.95} \\
& RA longitudinal ($px$) & 69.69 & \textbf{39.02} & 95.23 & 174.38 & 82.81 & 42.64 & 40.23 & \textit{112.95} \\
& RA transverse ($px$) & 58.54 & 37.31 & 63.69 & 133.66 & 65.50 & 28.56 & \textbf{25.17} & \textit{93.88} \\
\midrule
\multirow{11}{*}{PLAX}
& LV internal diameter ($px$) & 141.65 & 48.64 & 107.49 & 124.05 & 79.16 & 90.20 & \textbf{42.58} & \textit{162.45} \\
& IVS thickness ($px$) & 24.16 & \textbf{10.16} & 42.82 & \srprA{19.56} & 22.52 & 11.55 & 21.45 & \textit{31.78} \\
& LVPW thickness ($px$) & 26.61 & \textbf{11.39} & 42.82 & \srprA{22.12} & 24.93 & 58.98 & 23.97 & \textit{34.28} \\
& RV diameter ($px$) & 70.08 & 68.82 & 60.90 & 105.94 & 75.12 & 142.38 & \textbf{53.03} & \textit{94.10} \\
& RVOT diameter ($px$) & 84.10 & 36.10 & 74.74 & \srprA{75.74} & 88.54 & \textbf{21.24} & 65.44 & \textit{98.87} \\
& LVOT diameter ($px$) & 51.54 & 43.79 & 62.85 & \srprD{53.25} & \textbf{41.15} & 71.86 & 53.26 & \textit{72.34} \\
& Aortic valve opening ($px$) & 54.79 & \textbf{38.75} & 62.82 & \srprD{53.51} & 51.42 & 81.50 & 50.36 & \textit{71.22} \\
& Aortic annulus ($px$) & 70.09 & \textbf{40.15} & \srprA{79.06} & \srprD{74.13} & 63.66 & 66.10 & 67.38 & \textit{89.34} \\
& Sinotubular junction ($px$) & 59.25 & \textbf{38.23} & \srprA{67.18} & \srprD{61.89} & 59.45 & 56.92 & 55.42 & \textit{76.01} \\
& Ascending aorta ($px$) & 59.87 & \textbf{41.19} & \srprA{67.08} & \srprD{52.08} & 57.40 & 67.28 & 54.78 & \textit{76.53} \\
& LA diameter ($px$) & 83.99 & 61.20 & 79.87 & 160.08 & 70.08 & 128.78 & \textbf{43.64} & \textit{108.39} \\
\midrule
\multirow{2}{*}{PSAX}
& RVOT diameter ($px$) & 66.62 & \textbf{32.34} & 61.60 & \srprA{61.00} & 74.02 & 55.10 & 41.06 & \textit{84.94} \\
& Pulmonary artery diameter ($px$) & 53.12 & 34.57 & 45.84 & \srprA{64.10} & 54.96 & 63.72 & \textbf{24.61} & \textit{68.90} \\
\midrule
IVC & IVC diameter ($px$) & 14.89 & 44.34 & 21.06 & \srprC{190.23} & 18.39 & 43.68 & \textbf{12.41} & \textit{26.23} \\
\midrule
FA & Abdominal circumference ($px$) & 1062.67 & 968.67 & \srprA{1244.09} & \srprA{1064.06} & \textbf{337.74} & 1020.66 & 711.80 & \textit{1279.46} \\
\midrule
Femur & Femur length ($px$) & \srprA{194.02} & \srprA{139.02} & \srprA{199.02} & \srprD{256.83} & 226.37 & 131.48 & \srprA{\textbf{87.21}} & \textit{342.13} \\
\midrule
FUGC & Cervical length ($px$) & \srprB{62.44} & 69.94 & 113.87 & \srprD{38.29} & 173.71 & 105.32 & \textbf{35.56} & \textit{187.08} \\
\midrule
\multirow{2}{*}{AOP}
& Angle of progression ($^\circ$) & 26.41 & 42.41 & \srprC{12.09} & \srprD{28.98} & \textbf{16.97} & 28.04 & \srprA{78.13} & \textit{91.18} \\
& Head--symphysis distance ($px$) & 45.08 & 64.65 & \srprC{78.96} & \srprD{94.22} & 111.75 & \textbf{42.02} & \srprA{82.24} & \textit{83.44} \\
\bottomrule
\end{tabular}
\end{table*}

\begin{table*}[t]
\centering
\caption{\textbf{General-purpose VLMs, Image Only, GU-Biometry.} MAE ($\downarrow$) of general-purpose VLMs on the GU-Biometry tasks (\textbf{Image Only}). A4C: apical four-chamber; PLAX/PSAX: parasternal long/short axis; IVC: inferior vena cava; FA: fetal abdomen; FUGC: transvaginal cervix; AOP: intrapartum angle of progression. Errors are in pixels except the angle of progression (degrees). MAE is computed over samples with a numeric answer; text color gives the parse rate (\% of samples with a numeric answer; black 100\%, \protect\srprA{blue} $\geq$75\%, \protect\srprB{green} $\geq$50\%, \protect\srprC{orange} $\geq$25\%, \protect\srprD{red} $<$25\%); \protect\srprD{---} means no numeric answer. \textbf{Bold}: lowest MAE per row among entries with parse rate $\geq$50\%. \textit{GT mean}: average ground-truth value of the measurement in that dataset (same units), shown for scale.}
\label{tab:gu_biometry_general_vlm_image_only}
\scriptsize
\setlength{\tabcolsep}{4.0pt}
\renewcommand{\arraystretch}{1.08}
\begin{tabular}{llccccccccc}
\toprule
\textbf{Dataset} & \textbf{Measurement} & \begin{tabular}[c]{@{}c@{}}Qwen3-VL\\235B-A22B\end{tabular} & \begin{tabular}[c]{@{}c@{}}Qwen3.8\\27B\end{tabular} & \begin{tabular}[c]{@{}c@{}}Qwen3.5\\9B\end{tabular} & \begin{tabular}[c]{@{}c@{}}GPT-6\\Sol\end{tabular} & \begin{tabular}[c]{@{}c@{}}Claude\\Sonnet-4.5\end{tabular} & \begin{tabular}[c]{@{}c@{}}Gemma-3\\27B\end{tabular} & \begin{tabular}[c]{@{}c@{}}Gemma-4\\31B-it\end{tabular} & \begin{tabular}[c]{@{}c@{}}GLM-4.6V\\Flash\end{tabular} & \begin{tabular}[c]{@{}c@{}}\textit{GT}\\\textit{mean}\end{tabular}  \\
\midrule
\multirow{8}{*}{A4C}
& LV longitudinal ($px$) & 29.46 & 56.43 & \srprA{48.12} & \textbf{23.10} & 43.44 & 76.47 & 30.86 & 32.80 & \textit{221.50} \\
& LV transverse ($px$) & 30.18 & 51.49 & \srprA{55.71} & \textbf{23.60} & 31.72 & 40.23 & 30.11 & \srprA{35.28} & \textit{130.80} \\
& RV longitudinal ($px$) & \textbf{32.33} & 51.12 & \srprA{56.41} & 33.67 & 38.12 & 32.68 & 41.78 & 40.05 & \textit{202.60} \\
& RV transverse ($px$) & 26.34 & 38.12 & \srprA{76.68} & \textbf{19.07} & 26.49 & 35.63 & 27.79 & 28.47 & \textit{90.46} \\
& LA longitudinal ($px$) & 27.27 & 54.15 & \srprA{77.83} & \textbf{19.01} & 62.55 & 54.24 & 39.01 & \srprA{35.37} & \textit{136.50} \\
& LA transverse ($px$) & 25.98 & 33.14 & \srprA{54.00} & \textbf{23.60} & 38.78 & 28.10 & 25.12 & \srprA{31.74} & \textit{96.95} \\
& RA longitudinal ($px$) & 26.30 & 34.76 & \srprA{55.06} & \textbf{22.89} & 48.09 & 62.91 & 27.33 & 43.40 & \textit{112.95} \\
& RA transverse ($px$) & \textbf{26.49} & 29.60 & \srprA{51.69} & 26.54 & 45.09 & 26.62 & 31.63 & 34.40 & \textit{93.88} \\
\midrule
\multirow{11}{*}{PLAX}
& LV internal diameter ($px$) & \textbf{37.81} & 45.18 & \srprB{90.38} & 46.47 & 49.01 & 84.54 & 61.04 & \srprA{58.50} & \textit{162.45} \\
& IVS thickness ($px$) & 7.47 & \textbf{7.21} & \srprB{19.58} & 8.05 & 10.10 & 15.53 & 9.07 & \srprA{15.22} & \textit{31.78} \\
& LVPW thickness ($px$) & 11.10 & 8.14 & \srprB{20.87} & \textbf{7.98} & 11.26 & 22.33 & 13.67 & \srprA{16.08} & \textit{34.28} \\
& RV diameter ($px$) & \srprA{36.11} & 44.02 & \srprC{56.57} & \textbf{23.75} & 63.31 & 84.35 & 39.53 & \srprC{44.23} & \textit{94.10} \\
& RVOT diameter ($px$) & \srprA{47.40} & 54.73 & \srprC{68.14} & 31.95 & 63.43 & \textbf{26.94} & 32.82 & \srprC{47.11} & \textit{98.87} \\
& LVOT diameter ($px$) & \srprB{39.73} & 35.83 & \srprD{49.93} & \textbf{13.69} & 30.47 & 44.33 & 23.01 & \srprA{49.00} & \textit{72.34} \\
& Aortic valve opening ($px$) & \srprB{39.08} & 40.69 & \srprD{49.31} & 40.02 & 37.73 & \textbf{15.95} & 34.36 & \srprA{53.91} & \textit{71.22} \\
& Aortic annulus ($px$) & \srprB{51.70} & 54.42 & \srprD{62.95} & 19.45 & 45.88 & \textbf{17.00} & 29.92 & \srprA{67.03} & \textit{89.34} \\
& Sinotubular junction ($px$) & \srprB{42.36} & 42.47 & \srprD{52.58} & \textbf{15.77} & 36.66 & 20.03 & 27.76 & \srprA{50.81} & \textit{76.01} \\
& Ascending aorta ($px$) & \srprB{41.67} & 41.10 & \srprD{51.56} & \textbf{17.43} & 34.15 & 20.05 & 28.89 & \srprA{48.33} & \textit{76.53} \\
& LA diameter ($px$) & 28.73 & 36.05 & \srprA{60.35} & \textbf{17.99} & 26.48 & 96.55 & 32.33 & \srprA{49.82} & \textit{108.39} \\
\midrule
\multirow{2}{*}{PSAX}
& RVOT diameter ($px$) & \srprA{30.28} & 34.96 & \srprB{57.22} & \textbf{25.06} & 29.19 & 39.24 & 28.97 & 63.85 & \textit{84.94} \\
& Pulmonary artery diameter ($px$) & \srprA{25.36} & 29.80 & \srprB{39.54} & 24.54 & \textbf{20.87} & 25.90 & 24.74 & 48.47 & \textit{68.90} \\
\midrule
IVC & IVC diameter ($px$) & \srprC{20.73} & 17.44 & \srprA{18.23} & 24.09 & \textbf{12.57} & 15.95 & \srprA{24.77} & \srprC{15.53} & \textit{26.23} \\
\midrule
FA & Abdominal circumference ($px$) & \srprD{686.87} & 697.93 & \srprA{905.35} & \srprA{\textbf{107.55}} & 704.32 & 1049.50 & \srprA{486.32} & 811.34 & \textit{1279.46} \\
\midrule
Femur & Femur length ($px$) & \srprC{198.66} & 65.54 & \srprA{123.57} & \srprA{\textbf{32.33}} & 268.40 & 203.17 & \srprA{52.97} & \srprB{242.32} & \textit{342.13} \\
\midrule
FUGC & Cervical length ($px$) & \srprD{43.62} & \srprA{86.13} & \srprB{54.98} & \textbf{47.46} & 129.15 & 119.59 & \srprA{93.01} & 139.40 & \textit{187.08} \\
\midrule
\multirow{2}{*}{AOP}
& Angle of progression ($^\circ$) & \srprC{27.40} & 74.10 & \srprD{20.24} & \srprA{39.15} & 29.65 & 47.74 & \textbf{29.30} & \srprD{52.38} & \textit{91.18} \\
& Head--symphysis distance ($px$) & \srprC{16.10} & 89.60 & \srprD{64.81} & \srprA{56.57} & \textbf{38.60} & 61.00 & 127.53 & \srprD{71.54} & \textit{83.44} \\
\bottomrule
\end{tabular}
\end{table*}

%% file: supp/supp_examples.tex
\section{Prompts and Qualitative Examples}
\label{sec:supp-examples}

This section provides the prompts used to evaluate VLMs on
SonoMeasure and qualitative examples illustrating model
predictions and common failure patterns. We first present
the prompts for different tasks and evaluation settings,
followed by representative examples from the evaluation
results.

\subsection{Prompts}

We reproduce the prompts verbatim as they were sent to
the models. Each evaluation request consists of a prompt
and the corresponding visual input: a single ultrasound
image in the Image Only setting, an ultrasound image and
its binary reference mask in the radiomic-style Image +
Mask setting, or an ultrasound image with reference
annotations in the biometry Image + Overlay setting.
Each prompt requests measurements for one feature and
requires a JSON response.

\noindent In the prompt figures, \srvar{blue} text indicates
dataset- or image-specific information, such as the target
anatomy and image dimensions, while \srdiff{orange}
text or shaded lines highlight differences between
corresponding prompts. The complete prompts are shown
in Figures~\ref{fig:supp-prompt-dd-image}--
\ref{fig:supp-prompt-wording}.

\noindent All prompts request a JSON answer with a
\texttt{reasoning} field. Image-only prompts also ask the
model to state how it located the target and estimated the
measurements; the radiomic-style image + mask prompt does
not. In the biometry overlay prompts, this request was added
during the study (Fig.~\ref{fig:supp-prompt-wording}), so
overlay results come from both wordings, depending on when a
model was run. MedGemma-1.5-4B's reported GU-Biometry overlay
results use the earlier wording; a separate rerun with the
later wording, not used in the tables, changes its 27
values by a median of 2.7\%, and by more than 10\% for only
two of them; for femur length, the MAE goes from 245.0 to
235.9\,px.

\noindent The prompts require a numerical answer whenever a
target is visible. The benchmark therefore measures numerical
estimation under a required-answer protocol; it does not test
uncertainty calibration or clinical abstention.
Prompts state the image size so that all pixel measurements
share one scale. Copying it is rare for most models: of the 9
models whose run files we checked, 7 return a stated image
dimension in at most 0.25\% of their radiomic-style length
answers (axes and bounding-box sides; the ground truth does so
in at most 0.06\%). The exceptions are HuatuoGPT-Vision-34B,
with 2.4\% of its image + mask length answers, and
HuatuoGPT-Vision-7B, with 12\% on the six image + mask
datasets available to us
(Figs.~\ref{fig:supp-catalogue} and~\ref{fig:supp-stated-size}).

\noindent The image + mask prompt asks the model to rely on
Image~1 if the mask conflicts with the visible anatomy
(Fig.~\ref{fig:supp-prompt-dd-mask}). Models rarely invoked
this clause: a keyword search of the explanations of 8 of the
15 models finds a reported mismatch between mask and image
in fewer than 0.2\% of each model's image + mask answers.

\subsection{Qualitative Examples}

We present representative predictions from some evaluated VLMs, selected from the evaluation runs
to illustrate different model behaviors and failure
patterns. Figures~\ref{fig:supp-spread}--
\ref{fig:supp-styles} show the visual inputs alongside
the corresponding model predictions.

\noindent Predicted measurements are reported in pixels unless
otherwise specified. Errors are signed relative to
the ground truth (GT) and color-coded as
\srgood{within 5\%}, \srmid{within 25\%}, or
\srbad{beyond 25\%}; \srna{} indicates a missing
numeric prediction. Colored squares distinguish
\srgen general-purpose and \srmed medical VLMs.
The accompanying explanations are excerpts from
the \texttt{reasoning} field of the models' JSON
responses, shortened where indicated by ellipses.

\noindent Yellow outlines indicate the reference lesion masks
for visualization purposes only and were not provided
to models in the Image Only setting. These examples
are intended to illustrate specific behaviors rather
than their prevalence; the frequency of repeated
predictions is analyzed in
Sec.~\ref{sec:error_analysis} and
\cref{tab:model_defaults}.

\setcounter{dbltopnumber}{2}\renewcommand{\dbltopfraction}{0.95}\renewcommand{\dblfloatpagefraction}{0.8}
\input{supp/prompts}
\input{supp/examples}
\clearpage

%% file: supp/prompts.tex
\begin{figure*}[h]

\begin{srprompt}{Radiomic-style task, image only: full prompt for the \texttt{shape} feature}
\begin{srprompttext}
\srpl{You are a medical imaging assistant helping a radiologist analyze an ultrasound image}
\srpl{of the breast. The region of interest is the \textasciigrave{}\srvar{breast~lesion}\textasciigrave{}. Your task is}
\srpl{to make careful, reproducible image measurements and support the radiologist's}
\srpl{assessment using only the supplied \srdiff{image.}}
\srblank
\srpl{\srdiff{You} \srdiff{are} \srdiff{given} a \srdiff{single} \srdiff{original} \srdiff{grayscale} \srdiff{breast} \srdiff{ultrasound} \srdiff{image.} \srdiff{You} \srdiff{must} \srdiff{locate}}
\srpl{the \textasciigrave{}\srvar{breast~lesion}\textasciigrave{} \srdiff{yourself} \srdiff{from} the \srdiff{visible} \srdiff{anatomy} and \srdiff{estimate} its \srdiff{boundary}}
\srpl{\srdiff{directly} \srdiff{from} the \srdiff{ultrasound.}}
\srblank
\srpl{\srdiff{The} \srdiff{image} is \srvar{406} pixels wide and \srvar{324} pixels high.}
\srpl{Report every pixel measurement on this scale.}
\srblank
\srpl{Before measuring, inspect the entire \srdiff{image} carefully for \srdiff{the} \srdiff{\textasciigrave{}breast}\srvar{~}\srdiff{lesion\textasciigrave{}.}}
\srpl{\srdiff{It} may occupy only a small part of the image. \srdiff{Once} \srdiff{a} target is \srdiff{identified,} treat \srdiff{it} as}
\srpl{detected and return a numerical estimate for every requested measurement. The measurements are visual estimates: uncertainty \srdiff{about} \srdiff{the}}
\srpl{\srdiff{exact} \srdiff{boundary} or an inability to reproduce exact pixel-level image processing is not}
\srpl{a reason to return null. \srdiff{Base} the \srdiff{target} geometry \srdiff{on} \srdiff{your} \srdiff{own} \srdiff{estimate} \srdiff{of} \srdiff{its} \srdiff{boundary}}
\srpl{and \srdiff{read} \srdiff{intensities} \srdiff{from} the aligned grayscale pixels \srdiff{of} \srdiff{the} \srdiff{image.}}
\srblank
\srpl{Use null only when the \srdiff{image} \srdiff{is} missing or unreadable, or when careful full-image}
\srpl{inspection \srdiff{finds} no \srdiff{visible} \srdiff{\textasciigrave{}breast}\srvar{~}\srdiff{lesion\textasciigrave{}.} In that exceptional case, set all}
\srpl{requested measurements to null and state "No target detected" in \textasciigrave{}reasoning\textasciigrave{}.}
\srblank
\srpl{Complete only the MEASUREMENT TASK below. \srdiff{In} \srdiff{\textasciigrave{}reasoning\textasciigrave{},} \srdiff{briefly} \srdiff{state} \srdiff{how} \srdiff{you} \srdiff{located}}
\srpl{the \srdiff{target} and \srdiff{estimated} the \srdiff{measurements.} Report only what can be supported by the}
\srpl{\srdiff{image.}}
\srblank
\srpl{MEASUREMENT TASK:}
\srpl{Estimate the target's ellipse-based long-axis and short-axis dimensions in pixels.}
\srblank
\srpl{Procedure:}
\srpl{1. \srdiff{Identify} \srdiff{the} \srdiff{target's} \srdiff{boundary} \srdiff{in} \srdiff{the} \srdiff{ultrasound} \srdiff{image.}}
\srpl{\srdiff{2.} Approximate an ellipse fitted to \srdiff{that} \srdiff{boundary.}}
\srpl{\srdiff{3.} Estimate the fitted ellipse's major-axis length as \textasciigrave{}long\char95{}axis\textasciigrave{}.}
\srpl{\srdiff{4.} Estimate its minor-axis length as \textasciigrave{}short\char95{}axis\textasciigrave{}.}
\srpl{Round pixel lengths to integers.}
\srblank
\srpl{Return only JSON:}
\srpl{\char123{}}
\srpl{~~"feature": "shape",}
\srpl{~~"measurements": \char123{}}
\srpl{~~~~"long\char95{}axis": null,}
\srpl{~~~~"short\char95{}axis": null}
\srpl{~~\char125{},}
\srpl{~~"reasoning": ""}
\srpl{\char125{}}
\srblank
\srpl{Return only the valid JSON object defined by the MEASUREMENT TASK. Preserve its \textasciigrave{}feature\textasciigrave{},}
\srpl{\textasciigrave{}measurements\textasciigrave{}, and \textasciigrave{}reasoning\textasciigrave{} \srdiff{keys} exactly. The null values in the JSON template are placeholders that must be}
\srpl{replaced with numbers whenever a target is \srdiff{identified.} Do not leave some}
\srpl{measurements null while estimating others from the same \srdiff{identified} target. Do not add}
\srpl{markdown or text outside the JSON.}
\end{srprompttext}
\end{srprompt}
\caption{\textbf{Radiomic-style prompt, image only.} Verbatim prompt for BUSI-WHU image 90 (shape feature). \srvar{Blue}: filled in per dataset or image (target name, image size); \srdiff{orange}: words that differ from the image + mask prompt of the same image (Fig.~\ref{fig:supp-prompt-dd-mask}).}
\label{fig:supp-prompt-dd-image}
\end{figure*}

\begin{figure*}[h]

\begin{srprompt}{Radiomic-style task, image + mask: full prompt for the \texttt{shape} feature}
\begin{srprompttext}
\srpl{You are a medical imaging assistant helping a radiologist analyze an ultrasound image}
\srpl{of the breast. The region of interest is the \textasciigrave{}\srvar{breast~lesion}\textasciigrave{}. Your task is}
\srpl{to make careful, reproducible image measurements and support the radiologist's}
\srpl{assessment using only the supplied \srdiff{images.}}
\srblank
\srpl{\srdiff{The} \srdiff{two} \srdiff{spatially} \srdiff{aligned} \srdiff{images} \srdiff{always} \srdiff{appear} \srdiff{in} \srdiff{this} \srdiff{order:}}
\srblank
\srpl{\srdiff{-} \srdiff{Image} \srdiff{1} \srdiff{{\rmfamily\textemdash}} \srdiff{original} \srdiff{breast} \srdiff{ultrasound:} \srdiff{This} \srdiff{is} \srdiff{the} \srdiff{untouched} \srdiff{grayscale} \srdiff{ultrasound}}
\srpl{~~\srdiff{containing} \srdiff{the} \srdiff{target} \srdiff{\textasciigrave{}breast}\srvar{~}\srdiff{lesion\textasciigrave{}.} \srdiff{Use} \srdiff{Image} \srdiff{1} \srdiff{for} \srdiff{every} \srdiff{anatomic} \srdiff{and}}
\srpl{~~\srdiff{visual} \srdiff{assessment,} \srdiff{including} \srdiff{the} \srdiff{target} \srdiff{boundary,} \srdiff{surrounding} \srdiff{breast} \srdiff{tissue,} \srdiff{grayscale} \srdiff{intensity,} \srdiff{echogenicity,}}
\srpl{~~\srdiff{echotexture,} \srdiff{margin} \srdiff{contrast,} \srdiff{orientation,} \srdiff{and} \srdiff{posterior} \srdiff{acoustic} \srdiff{behavior.}}
\srpl{\srdiff{-} \srdiff{Image} \srdiff{2} \srdiff{{\rmfamily\textemdash}} \srdiff{reference} \srdiff{target} \srdiff{mask:} \srdiff{This} \srdiff{is} a \srdiff{binary} \srdiff{localization} \srdiff{image} \srdiff{aligned}}
\srpl{~~\srdiff{pixel-for-pixel} \srdiff{with} \srdiff{Image} \srdiff{1.} \srdiff{White} \srdiff{pixels} \srdiff{mark} the \textasciigrave{}\srvar{breast~lesion}\textasciigrave{} \srdiff{region} \srdiff{and}}
\srpl{~~\srdiff{black} \srdiff{pixels} \srdiff{mark} \srdiff{background.} \srdiff{Use} \srdiff{Image} \srdiff{2} \srdiff{to} \srdiff{find} the \srdiff{target} and \srdiff{understand} its}
\srpl{~~\srdiff{location} \srdiff{and} \srdiff{extent.} \srdiff{The} \srdiff{mask} \srdiff{defines} the \srdiff{dataset's} \srdiff{reference} \srdiff{target} \srdiff{region,} \srdiff{but} \srdiff{it}}
\srpl{~~is \srdiff{not} \srdiff{itself} \srdiff{evidence} \srdiff{about} \srdiff{grayscale} \srdiff{intensity,} \srdiff{echogenicity,} \srdiff{texture,} \srdiff{contrast,}}
\srpl{~~\srdiff{or} \srdiff{posterior} \srdiff{acoustic} \srdiff{behavior;} \srdiff{assess} \srdiff{those} \srdiff{properties} \srdiff{in} \srdiff{Image} \srdiff{1.}}
\srblank
\srpl{\srdiff{Both} \srdiff{images} \srdiff{are} \srvar{406} pixels wide and \srvar{324} pixels high.}
\srpl{Report every pixel measurement on this scale.}
\srblank
\srpl{Before measuring, inspect the entire \srdiff{Image} \srdiff{2} carefully for \srdiff{a} \srdiff{white} \srdiff{region.} \srdiff{The} \srdiff{white}}
\srpl{\srdiff{region} may occupy only a small part of the \srdiff{otherwise} \srdiff{black} image. \srdiff{If} \srdiff{any} \srdiff{white} target}
\srpl{\srdiff{region} is \srdiff{present,} treat \srdiff{the} \srdiff{target} as detected and return a numerical estimate for}
\srpl{every requested measurement. The measurements are visual estimates: uncertainty or}
\srpl{an inability to reproduce exact pixel-level image processing is not a reason to return}
\srpl{null. \srdiff{Use} the \srdiff{mask} \srdiff{for} \srdiff{spatial} geometry and the aligned grayscale pixels \srdiff{in} \srdiff{Image} \srdiff{1}}
\srpl{\srdiff{for} \srdiff{intensity} \srdiff{measurements.}}
\srblank
\srpl{Use null only when the \srdiff{supplied} \srdiff{images} \srdiff{are} missing or unreadable, or when careful}
\srpl{full-image inspection \srdiff{confirms} \srdiff{that} \srdiff{Image} \srdiff{2} \srdiff{contains} no \srdiff{white} \srdiff{target} \srdiff{region} \srdiff{and} \srdiff{Image}}
\srpl{\srdiff{1} \srdiff{shows} \srdiff{no} \srdiff{corresponding} \srdiff{target.} In that exceptional case, set all requested}
\srpl{measurements to null and state "No target detected" in \textasciigrave{}reasoning\textasciigrave{}.}
\srblank
\srpl{Complete only the MEASUREMENT TASK below. \srdiff{If} the \srdiff{mask} \srdiff{conflicts} \srdiff{with} \srdiff{visible} \srdiff{ultrasound}}
\srpl{\srdiff{evidence,} \srdiff{rely} \srdiff{on} \srdiff{Image} \srdiff{1} and \srdiff{mention} the \srdiff{mismatch} \srdiff{briefly.} Report only what can be}
\srpl{supported by the \srdiff{images.}}
\srblank
\srpl{MEASUREMENT TASK:}
\srpl{Estimate the target's ellipse-based long-axis and short-axis dimensions in pixels.}
\srblank
\srpl{Procedure:}
\srpl{1. Approximate an ellipse fitted to \srdiff{the} \srdiff{target's} \srdiff{contour} \srdiff{in} \srdiff{Image} \srdiff{2.}}
\srpl{\srdiff{2.} Estimate the fitted ellipse's major-axis length as \textasciigrave{}long\char95{}axis\textasciigrave{}.}
\srpl{\srdiff{3.} Estimate its minor-axis length as \textasciigrave{}short\char95{}axis\textasciigrave{}.}
\srpl{Round pixel lengths to integers.}
\srblank
\srpl{Return only JSON:}
\srpl{\char123{}}
\srpl{~~"feature": "shape",}
\srpl{~~"measurements": \char123{}}
\srpl{~~~~"long\char95{}axis": null,}
\srpl{~~~~"short\char95{}axis": null}
\srpl{~~\char125{},}
\srpl{~~"reasoning": ""}
\srpl{\char125{}}
\srblank
\srpl{Return only the valid JSON object defined by the MEASUREMENT TASK. Preserve its \textasciigrave{}feature\textasciigrave{},}
\srpl{\textasciigrave{}measurements\textasciigrave{}, and \textasciigrave{}reasoning\textasciigrave{} \srdiff{fields} exactly. The null values in the JSON template are placeholders that must be}
\srpl{replaced with numbers whenever a \srdiff{white} target \srdiff{region} is \srdiff{present.} Do not leave some}
\srpl{measurements null while estimating others from the same \srdiff{usable} target. Do not add}
\srpl{markdown or text outside the JSON.}
\end{srprompttext}
\end{srprompt}
\caption{\textbf{Radiomic-style prompt, image + mask.} The same image and feature as Fig.~\ref{fig:supp-prompt-dd-image}; the request carries two images, the ultrasound and the binary reference mask. \srdiff{Orange}: words that differ from the image-only prompt. This template does not ask for an explanation.}
\label{fig:supp-prompt-dd-mask}
\end{figure*}

\begin{figure*}[h]

\begin{srprompt}{Shape (\texttt{shape})}
\begin{srprompttext}
\srgap
\srpl{MEASUREMENT TASK:}
\srpl{Estimate the target's ellipse-based long-axis and short-axis dimensions in pixels.}
\srblank
\srpl{Procedure:}
\srpl{1. Identify the target's boundary in the ultrasound image.}
\srpl{2. Approximate an ellipse fitted to that boundary.}
\srpl{3. Estimate the fitted ellipse's major-axis length as \textasciigrave{}long\char95{}axis\textasciigrave{}.}
\srpl{4. Estimate its minor-axis length as \textasciigrave{}short\char95{}axis\textasciigrave{}.}
\srpl{Round pixel lengths to integers.}
\srblank
\srpl{Return only JSON:}
\srpl{\char123{}}
\srpl{~~"feature": "shape",}
\srpl{~~"measurements": \char123{}}
\srpl{~~~~"long\char95{}axis": null,}
\srpl{~~~~"short\char95{}axis": null}
\srpl{~~\char125{},}
\srpl{~~"reasoning": ""}
\srpl{\char125{}}
\srgap
\end{srprompttext}
\end{srprompt}
\vspace{5pt}
\begin{srprompt}{Orientation (\texttt{orientation})}
\begin{srprompttext}
\srgap
\srpl{MEASUREMENT TASK:}
\srpl{Estimate the target's long-axis orientation relative to the image axes.}
\srblank
\srpl{Procedure:}
\srpl{1. Identify the target's boundary in the ultrasound image, approximate an ellipse}
\srpl{~~~fitted to it, and use its major axis as the target long axis.}
\srpl{2. Treat the horizontal image axis as 0 degrees and the vertical axis as 90 degrees.}
\srpl{3. Estimate the acute angle from 0 to 90 degrees between the target long axis and the}
\srpl{~~~horizontal image axis as \textasciigrave{}orientation\char95{}degrees\textasciigrave{}.}
\srpl{Round to one decimal place.}
\srblank
\srpl{Return only JSON:}
\srpl{\char123{}}
\srpl{~~"feature": "orientation",}
\srpl{~~"measurements": \char123{}}
\srpl{~~~~"orientation\char95{}degrees": null}
\srpl{~~\char125{},}
\srpl{~~"reasoning": ""}
\srpl{\char125{}}
\srgap
\end{srprompttext}
\end{srprompt}
\caption{\textbf{Radiomic-style measurement blocks (1 of 3).} The part of each image-only prompt that differs between features; the wrapper is the one in Fig.~\ref{fig:supp-prompt-dd-image}. The same short axis is requested in the shape, margin and echo-pattern prompts.}
\label{fig:supp-prompt-dd-tasks-1}
\end{figure*}

\begin{figure*}[h]

\begin{srprompt}{Margin (\texttt{margin})}
\begin{srprompttext}
\srgap
\srpl{MEASUREMENT TASK:}
\srpl{Estimate image properties around the target margin using the 0-255 grayscale scale.}
\srblank
\srpl{Procedure:}
\srpl{1. Identify the target's boundary in the ultrasound image.}
\srpl{2. Estimate the target \textasciigrave{}short\char95{}axis\textasciigrave{} in pixels.}
\srpl{3. Set the band width to approximately 8\% of the short axis, with a minimum width of}
\srpl{~~~one pixel.}
\srpl{4. Define the \textasciigrave{}inner\char95{}border\char95{}band\textasciigrave{} as target pixels inside the boundary that lie}
\srpl{~~~within one band width of it.}
\srpl{5. Define the \textasciigrave{}outer\char95{}border\char95{}band\textasciigrave{} as background pixels outside the boundary that lie}
\srpl{~~~within one band width of it. Do not include all background pixels; use only the}
\srpl{~~~immediately adjacent outer ring.}
\srpl{6. Read intensities directly from the original grayscale image; do not apply}
\srpl{~~~Gaussian smoothing or any other image smoothing.}
\srpl{7. Estimate the median intensity of each band as \textasciigrave{}inner\char95{}border\char95{}median\textasciigrave{} and}
\srpl{~~~\textasciigrave{}outer\char95{}border\char95{}median\textasciigrave{}.}
\srpl{Round the short axis and both intensity medians to integers.}
\srblank
\srpl{Return only JSON:}
\srpl{\char123{}}
\srpl{~~"feature": "margin",}
\srpl{~~"measurements": \char123{}}
\srpl{~~~~"short\char95{}axis": null,}
\srpl{~~~~"inner\char95{}border\char95{}median": null,}
\srpl{~~~~"outer\char95{}border\char95{}median": null}
\srpl{~~\char125{},}
\srpl{~~"reasoning": ""}
\srpl{\char125{}}
\srgap
\end{srprompttext}
\end{srprompt}
\vspace{5pt}
\begin{srprompt}{Border (\texttt{border})}
\begin{srprompttext}
\srgap
\srpl{MEASUREMENT TASK:}
\srpl{Estimate the target's border geometry.}
\srblank
\srpl{Procedure:}
\srpl{1. Identify the target's boundary in the ultrasound image and use it as the target}
\srpl{~~~contour.}
\srpl{2. Construct the convex hull of the target's contour: the smallest convex boundary}
\srpl{~~~enclosing every point on the target's contour.}
\srpl{3. Estimate the geometric area enclosed by the target contour and the geometric area}
\srpl{~~~enclosed by its convex hull.}
\srpl{4. Estimate the target perimeter from the contour length and the convex hull perimeter}
\srpl{~~~from the convex-hull boundary length.}
\srpl{5. Compute \textasciigrave{}solidity\char95{}proxy = target area / convex hull area\textasciigrave{}.}
\srpl{6. Compute \textasciigrave{}perimeter\char95{}to\char95{}hull\char95{}ratio\char95{}proxy = target perimeter / convex hull perimeter\textasciigrave{}.}
\srpl{Report both ratios to two decimal places.}
\srblank
\srpl{Return only JSON:}
\srpl{\char123{}}
\srpl{~~"feature": "border",}
\srpl{~~"measurements": \char123{}}
\srpl{~~~~"solidity\char95{}proxy": null,}
\srpl{~~~~"perimeter\char95{}to\char95{}hull\char95{}ratio\char95{}proxy": null}
\srpl{~~\char125{},}
\srpl{~~"reasoning": ""}
\srpl{\char125{}}
\srgap
\end{srprompttext}
\end{srprompt}
\caption{\textbf{Radiomic-style measurement blocks (2 of 3).} The part of each image-only prompt that differs between features; the wrapper is the one in Fig.~\ref{fig:supp-prompt-dd-image}. The same short axis is requested in the shape, margin and echo-pattern prompts.}
\label{fig:supp-prompt-dd-tasks-2}
\end{figure*}

\begin{figure*}[h]

\begin{srprompt}{Echo pattern (\texttt{echo\_pattern})}
\begin{srprompttext}
\srgap
\srpl{MEASUREMENT TASK:}
\srpl{Estimate the target's echo intensity relative to nearby tissue.}
\srblank
\srpl{Procedure:}
\srpl{1. Identify the target's boundary in the ultrasound image.}
\srpl{2. Estimate the target's short axis \textasciigrave{}S\textasciigrave{} in pixels.}
\srpl{3. Define \textasciigrave{}lesion\char95{}core\textasciigrave{} by excluding approximately the outermost 10\% of S from the}
\srpl{~~~target boundary.}
\srpl{4. Define \textasciigrave{}echo\char95{}reference\char95{}ring\textasciigrave{} using only pixels outside the target boundary,}
\srpl{~~~extending outward by approximately 20\% of S. The reference ring must not contain}
\srpl{~~~the target interior or \textasciigrave{}lesion\char95{}core\textasciigrave{}.}
\srpl{5. Read intensities directly from the original grayscale image; do not apply}
\srpl{~~~Gaussian smoothing or any other image smoothing.}
\srpl{6. Estimate \textasciigrave{}lesion\char95{}core\char95{}median\textasciigrave{} and \textasciigrave{}echo\char95{}reference\char95{}median\textasciigrave{} on the 0-255 grayscale}
\srpl{~~~scale.}
\srpl{7. For intensities within \textasciigrave{}lesion\char95{}core\textasciigrave{}, estimate the 25th percentile (Q1) and 75th}
\srpl{~~~percentile (Q3), then compute \textasciigrave{}lesion\char95{}iqr = Q3 - Q1\textasciigrave{}.}
\srpl{Round S, intensity medians, and \textasciigrave{}lesion\char95{}iqr\textasciigrave{} to integers.}
\srblank
\srpl{Return only JSON:}
\srpl{\char123{}}
\srpl{~~"feature": "echo\char95{}pattern",}
\srpl{~~"measurements": \char123{}}
\srpl{~~~~"short\char95{}axis": null,}
\srpl{~~~~"lesion\char95{}core\char95{}median": null,}
\srpl{~~~~"echo\char95{}reference\char95{}median": null,}
\srpl{~~~~"lesion\char95{}iqr": null}
\srpl{~~\char125{},}
\srpl{~~"reasoning": ""}
\srpl{\char125{}}
\srgap
\end{srprompttext}
\end{srprompt}
\vspace{5pt}
\begin{srprompt}{Posterior feature (\texttt{posterior\_feature})}
\begin{srprompttext}
\srgap
\srpl{MEASUREMENT TASK:}
\srpl{Estimate acoustic behavior posterior to the target.}
\srblank
\srpl{Procedure:}
\srpl{1. Identify the target's boundary in the ultrasound image.}
\srpl{2. Estimate the target bounding-box width \textasciigrave{}W\textasciigrave{} and height \textasciigrave{}H\textasciigrave{} in pixels.}
\srpl{3. Define a posterior strip directly below the target, width W and height 1.5 * H,}
\srpl{~~~clipped at the image bottom.}
\srpl{4. Define left and right same-depth reference strips, each up to W wide and clipped}
\srpl{~~~at the corresponding image border. Combine the available reference-strip pixels.}
\srpl{5. Read intensities directly from the original grayscale image; do not apply}
\srpl{~~~Gaussian smoothing or any other image smoothing.}
\srpl{6. Estimate \textasciigrave{}posterior\char95{}strip\char95{}median\textasciigrave{} and \textasciigrave{}posterior\char95{}reference\char95{}median\textasciigrave{} on the 0-255}
\srpl{~~~grayscale scale.}
\srpl{Round dimensions and both median intensities to integers.}
\srblank
\srpl{Return only JSON:}
\srpl{\char123{}}
\srpl{~~"feature": "posterior\char95{}feature",}
\srpl{~~"measurements": \char123{}}
\srpl{~~~~"bounding\char95{}box\char95{}width": null,}
\srpl{~~~~"bounding\char95{}box\char95{}height": null,}
\srpl{~~~~"posterior\char95{}strip\char95{}median": null,}
\srpl{~~~~"posterior\char95{}reference\char95{}median": null}
\srpl{~~\char125{},}
\srpl{~~"reasoning": ""}
\srpl{\char125{}}
\srgap
\end{srprompttext}
\end{srprompt}
\caption{\textbf{Radiomic-style measurement blocks (3 of 3).} The part of each image-only prompt that differs between features; the wrapper is the one in Fig.~\ref{fig:supp-prompt-dd-image}. The same short axis is requested in the shape, margin and echo-pattern prompts.}
\label{fig:supp-prompt-dd-tasks-3}
\end{figure*}

\begin{figure*}[h]

\begin{srprompt}{Biometry, image only: HC18 head circumference}
\begin{srprompttext}
\srpl{You are a medical imaging assistant helping a radiologist make reproducible}
\srpl{ultrasound biometry measurements of the fetal head. The measurement target is the}
\srpl{\textasciigrave{}\srvar{fetal~head~circumference~ellipse}\textasciigrave{}.}
\srblank
\srpl{The supplied image is the original \srdiff{grayscale} \srdiff{ultrasound.} \srdiff{You} \srdiff{must} \srdiff{locate} the}
\srpl{\textasciigrave{}\srvar{fetal~head~circumference~}\srdiff{ellipse\textasciigrave{}} \srdiff{yourself} \srdiff{from} the visible \srdiff{anatomy} \srdiff{and} \srdiff{estimate} \srdiff{its} \srdiff{measurement}}
\srpl{\srdiff{boundaries} \srdiff{or} \srdiff{landmarks} \srdiff{directly} \srdiff{from} \srdiff{the} \srdiff{ultrasound.}}
\srblank
\srpl{The image is \srvar{800} pixels wide and \srvar{540} pixels high.}
\srpl{Report every pixel measurement on this scale.}
\srblank
\srpl{Inspect the whole \srdiff{image} for the \srdiff{target;} it may be small. If it is \srdiff{visible,} return a}
\srpl{numerical estimate for every measurement. These are visual estimates, so uncertainty}
\srpl{\srdiff{about} \srdiff{the} \srdiff{exact} \srdiff{boundary} is not a reason to return null. Use null for all measurements}
\srpl{only if the image is unreadable or no \srdiff{target} \srdiff{is} \srdiff{visible,} and then write}
\srpl{"No target detected" in \textasciigrave{}reasoning\textasciigrave{}.}
\srblank
\srpl{Complete only the MEASUREMENT TASK below. \srdiff{In} \srdiff{\textasciigrave{}reasoning\textasciigrave{},} \srdiff{briefly} \srdiff{state} \srdiff{how} \srdiff{you} \srdiff{located}}
\srpl{\srdiff{the} \srdiff{target} \srdiff{and} \srdiff{estimated} \srdiff{the} \srdiff{measurements.}}
\srpl{Do not convert a measurement to millimetres unless a pixel-to-millimetre conversion is}
\srpl{explicitly supplied in the measurement task.}
\srblank
\srpl{MEASUREMENT TASK:}
\srpl{Estimate the fetal head circumference \srdiff{from} the \srdiff{ultrasound} \srdiff{image.}}
\srblank
\srpl{Procedure:}
\srpl{1. Identify the \srdiff{bright,} \srdiff{roughly} \srdiff{elliptical} \srdiff{echo} \srdiff{of} \srdiff{the} \srdiff{fetal} \srdiff{skull.}}
\srpl{\srdiff{2.} \srdiff{Fit} \srdiff{an} ellipse \srdiff{to} the outer boundary of the \srdiff{skull.}}
\srpl{\srdiff{3.} Estimate \textasciigrave{}head\char95{}circumference\char95{}pixels\textasciigrave{} as the perimeter of that ellipse.}
\srblank
\srpl{Round the pixel measurement to one decimal place.}
\srblank
\srpl{Return only JSON:}
\srpl{\char123{}}
\srpl{~~"feature": "head\char95{}circumference",}
\srpl{~~"measurements": \char123{}}
\srpl{~~~~"head\char95{}circumference\char95{}pixels": null}
\srpl{~~\char125{},}
\srpl{~~"reasoning": ""}
\srpl{\char125{}}
\srblank
\srpl{Return only the valid JSON object defined by the MEASUREMENT TASK. Preserve its}
\srpl{\textasciigrave{}feature\textasciigrave{}, \textasciigrave{}measurements\textasciigrave{}, and \textasciigrave{}reasoning\textasciigrave{} \srdiff{keys} exactly. Do not add markdown or text}
\srpl{outside the JSON.}
\end{srprompttext}
\end{srprompt}
\caption{\textbf{Biometry prompt, image only.} HC18 image 332. \srvar{Blue}: filled in per dataset or image; \srdiff{orange}: words that differ from the image + overlay prompt of the same image (Fig.~\ref{fig:supp-prompt-bio-overlay}).}
\label{fig:supp-prompt-bio}
\end{figure*}

\begin{figure*}[h]

\begin{srprompt}{Biometry, image + overlay: HC18 head circumference}
\begin{srprompttext}
\srpl{You are a medical imaging assistant helping a radiologist make reproducible}
\srpl{ultrasound biometry measurements of the fetal head. The measurement target is the}
\srpl{\textasciigrave{}\srvar{fetal~head~circumference~ellipse}\textasciigrave{}.}
\srblank
\srpl{The supplied image is \srdiff{an} \srdiff{ultrasound} \srdiff{overlay.} \srdiff{It} \srdiff{contains} the original \srdiff{ultrasound} \srdiff{and}}
\srpl{\srdiff{an} \srdiff{aligned} \srdiff{reference} \srdiff{annotation} \srdiff{that} \srdiff{identifies} \srdiff{the} \srdiff{measurement} \srdiff{boundary} \srdiff{or} \srdiff{landmarks}}
\srpl{\srdiff{for} the \textasciigrave{}\srvar{fetal~head~circumference~}\srdiff{ellipse\textasciigrave{}.} \srdiff{Use} \srdiff{the} \srdiff{overlay} \srdiff{to} \srdiff{locate} \srdiff{the} \srdiff{target} \srdiff{and} \srdiff{its} \srdiff{measurement}}
\srpl{\srdiff{geometry.} \srdiff{Use} \srdiff{the} \srdiff{underlying} \srdiff{ultrasound} \srdiff{only} \srdiff{to} \srdiff{confirm} \srdiff{that} \srdiff{the} \srdiff{annotation} \srdiff{corresponds}}
\srpl{\srdiff{to} the visible \srdiff{anatomy.}}
\srblank
\srpl{The image is \srvar{800} pixels wide and \srvar{540} pixels high.}
\srpl{Report every pixel measurement on this scale.}
\srblank
\srpl{Inspect the whole \srdiff{overlay} for the \srdiff{colored} \srdiff{annotation;} it may be small. If it is \srdiff{present,}}
\srpl{return a numerical estimate for every measurement. These are visual estimates, so}
\srpl{uncertainty is not a reason to return null. Use null for all measurements only if the}
\srpl{image is unreadable or \srdiff{contains} no \srdiff{annotation} \srdiff{and} \srdiff{no} \srdiff{visible} \srdiff{target,} and then write}
\srpl{"No target detected" in \textasciigrave{}reasoning\textasciigrave{}.}
\srblank
\srpl{Complete only the MEASUREMENT TASK below. }
\srpl{Do not convert a measurement to millimetres unless a pixel-to-millimetre conversion is}
\srpl{explicitly supplied in the measurement task.}
\srblank
\srpl{MEASUREMENT TASK:}
\srpl{Estimate the fetal head circumference \srdiff{defined} \srdiff{by} the \srdiff{reference} \srdiff{ellipse} \srdiff{in} \srdiff{the} \srdiff{overlay.}}
\srblank
\srpl{Procedure:}
\srpl{1. Identify the ellipse \srdiff{marking} the outer boundary of the \srdiff{fetal} \srdiff{head.}}
\srpl{\srdiff{2.} Estimate \textasciigrave{}head\char95{}circumference\char95{}pixels\textasciigrave{} as the perimeter of that ellipse. }
\srblank
\srpl{Round the pixel measurement to one decimal place.}
\srblank
\srpl{Return only JSON:}
\srpl{\char123{}}
\srpl{~~"feature": "head\char95{}circumference",}
\srpl{~~"measurements": \char123{}}
\srpl{~~~~"head\char95{}circumference\char95{}pixels": null}
\srpl{~~\char125{},}
\srpl{~~"reasoning": ""}
\srpl{\char125{}}
\srblank
\srpl{Return only the valid JSON object defined by the MEASUREMENT TASK. Preserve its}
\srpl{\textasciigrave{}feature\textasciigrave{}, \textasciigrave{}measurements\textasciigrave{}, and \textasciigrave{}reasoning\textasciigrave{} \srdiff{fields} exactly. Do not add markdown or text}
\srpl{outside the JSON.}
\end{srprompttext}
\end{srprompt}
\caption{\textbf{Biometry prompt, image + overlay.} The same image as Fig.~\ref{fig:supp-prompt-bio}; the model receives one image with the reference annotation drawn on the ultrasound. \srdiff{Orange}: words that differ from the image-only prompt.}
\label{fig:supp-prompt-bio-overlay}
\end{figure*}

\begin{figure*}[h]

\begin{srprompt}{Carotid lumen, image only}
\begin{srprompttext}
\srgap
\srpl{MEASUREMENT TASK:}
\srpl{Estimate the size of the carotid lumen from the ultrasound image.}
\srblank
\srpl{Procedure:}
\srpl{1. Identify the dark, roughly circular carotid lumen in this cross-sectional view and}
\srpl{~~~the inner boundary of the vessel wall surrounding it.}
\srpl{2. Fit an ellipse to that lumen boundary.}
\srpl{3. Estimate \textasciigrave{}long\char95{}axis\char95{}pixels\textasciigrave{} as the full length of the ellipse's major axis.}
\srpl{4. Estimate \textasciigrave{}short\char95{}axis\char95{}pixels\textasciigrave{} as the full length of the ellipse's minor axis, perpendicular to the major axis.}
\srpl{5. Estimate \textasciigrave{}lumen\char95{}area\char95{}square\char95{}pixels\textasciigrave{} as the number of pixels inside the lumen boundary, including the pixels on the boundary itself. Count the pixels of the actual lumen region; do not compute it from the fitted ellipse.}
\srblank
\srpl{Round each pixel measurement to one decimal place.}
\srblank
\srpl{Return only JSON:}
\srpl{\char123{}}
\srpl{~~"feature": "lumen\char95{}geometry",}
\srpl{~~"measurements": \char123{}}
\srpl{~~~~"long\char95{}axis\char95{}pixels": null,}
\srpl{~~~~"short\char95{}axis\char95{}pixels": null,}
\srpl{~~~~"lumen\char95{}area\char95{}square\char95{}pixels": null}
\srpl{~~\char125{},}
\srpl{~~"reasoning": ""}
\srpl{\char125{}}
\srgap
\end{srprompttext}
\end{srprompt}
\vspace{5pt}
\begin{srprompt}{GU angle of progression, image only}
\begin{srprompttext}
\srgap
\srpl{MEASUREMENT TASK:}
\srpl{Estimate the angle of progression and the head-symphysis distance from this intrapartum transperineal ultrasound.}
\srblank
\srpl{Procedure:}
\srpl{1. Identify the pubic symphysis, an elongated echogenic structure just below the transducer at the top of the image, and the bright curved echo of the fetal skull deeper in the image.}
\srpl{2. Find the vertex: the inferior end of the pubic symphysis (in these images usually its right-hand end).}
\srpl{3. Draw the first ray from the vertex along the long axis of the pubic symphysis, and the second ray from the vertex tangent to the deepest leading edge of the fetal skull.}
\srpl{4. Estimate \textasciigrave{}angle\char95{}of\char95{}progression\char95{}degrees\textasciigrave{} as the angle, in degrees between 0 and 180, formed at the vertex between these two rays.}
\srpl{5. Estimate \textasciigrave{}head\char95{}symphysis\char95{}distance\char95{}pixels\textasciigrave{} as the shortest straight-line distance from the vertex to the fetal skull.}
\srblank
\srpl{Ignore any text or measurement values printed on the image.}
\srblank
\srpl{Round each measurement to one decimal place.}
\srblank
\srpl{Return only JSON:}
\srpl{\char123{}}
\srpl{~~"feature": "angle\char95{}of\char95{}progression",}
\srpl{~~"measurements": \char123{}}
\srpl{~~~~"angle\char95{}of\char95{}progression\char95{}degrees": null,}
\srpl{~~~~"head\char95{}symphysis\char95{}distance\char95{}pixels": null}
\srpl{~~\char125{},}
\srpl{~~"reasoning": ""}
\srpl{\char125{}}
\srgap
\end{srprompttext}
\end{srprompt}
\caption{\textbf{Biometry and GU measurement blocks.} The carotid block asks for the counted lumen area; the angle-of-progression block asks for an angle and a distance between landmarks (Fig.~\ref{fig:supp-overlay}).}
\label{fig:supp-prompt-bio-tasks}
\end{figure*}

\begin{figure*}[h]

\begin{srprompt}{GU overlay prompt, earlier wording}
\begin{srprompttext}
\srgap
\srpl{uncertainty is not a reason to return null. Use null for all measurements only if the}
\srpl{image is unreadable or contains no annotation and no visible target, and then write}
\srpl{"No target detected" in \textasciigrave{}reasoning\textasciigrave{}.}
\srblank
\begin{srhl}{srDel}
\srpl{Complete only the MEASUREMENT TASK below. }
\end{srhl}
\srpl{Do not convert a measurement to millimetres unless a pixel-to-millimetre conversion is}
\srpl{explicitly supplied in the measurement task.}
\srblank
\srpl{MEASUREMENT TASK:}
\srgap
\end{srprompttext}
\end{srprompt}
\vspace{5pt}
\begin{srprompt}{GU overlay prompt, later wording, with the femur measurement block}
\begin{srprompttext}
\srgap
\srpl{uncertainty is not a reason to return null. Use null for all measurements only if the}
\srpl{image is unreadable or contains no annotation and no visible target, and then write}
\srpl{"No target detected" in \textasciigrave{}reasoning\textasciigrave{}.}
\srblank
\begin{srhl}{srAdd}
\srpl{Complete only the MEASUREMENT TASK below. In \textasciigrave{}reasoning\textasciigrave{}, briefly state how you located}
\srpl{the target and estimated the measurements.}
\end{srhl}
\srpl{Do not convert a measurement to millimetres unless a pixel-to-millimetre conversion is}
\srpl{explicitly supplied in the measurement task.}
\srblank
\srpl{MEASUREMENT TASK:}
\srpl{Estimate the fetal femur length defined by the reference line in the overlay.}
\srblank
\srpl{Procedure:}
\srpl{1. Find the yellow line labelled \textasciigrave{}FL\textasciigrave{}. It has a diamond at both endpoints, which mark the two ends of the femur.}
\srpl{2. Estimate \textasciigrave{}femur\char95{}length\char95{}pixels\textasciigrave{} as the straight-line distance between the two diamond endpoints of the yellow \textasciigrave{}FL\textasciigrave{} line.}
\srblank
\srpl{Measure the drawn line only; ignore any text, rulers or measurement values printed on the scanner screen.}
\srblank
\srpl{Round the pixel measurement to one decimal place.}
\srblank
\srpl{Return only JSON:}
\srpl{\char123{}}
\srpl{~~"feature": "femur\char95{}length",}
\srpl{~~"measurements": \char123{}}
\srpl{~~~~"femur\char95{}length\char95{}pixels": null}
\srpl{~~\char125{},}
\srpl{~~"reasoning": ""}
\srpl{\char125{}}
\srgap
\end{srprompttext}
\end{srprompt}
\caption{\textbf{Two wordings of the overlay prompt.} The earlier and later wordings of the GU overlay prompt differ only in the shaded line, which asks for an explanation; the measurement block that follows is identical.}
\label{fig:supp-prompt-wording}
\end{figure*}

%% file: supp/examples.tex
\begin{figure*}[!tp]
\begin{srcase}{Example 1: one image, thirteen answers}
\begin{minipage}[t]{0.34\linewidth}\vspace{0pt}
\srimg{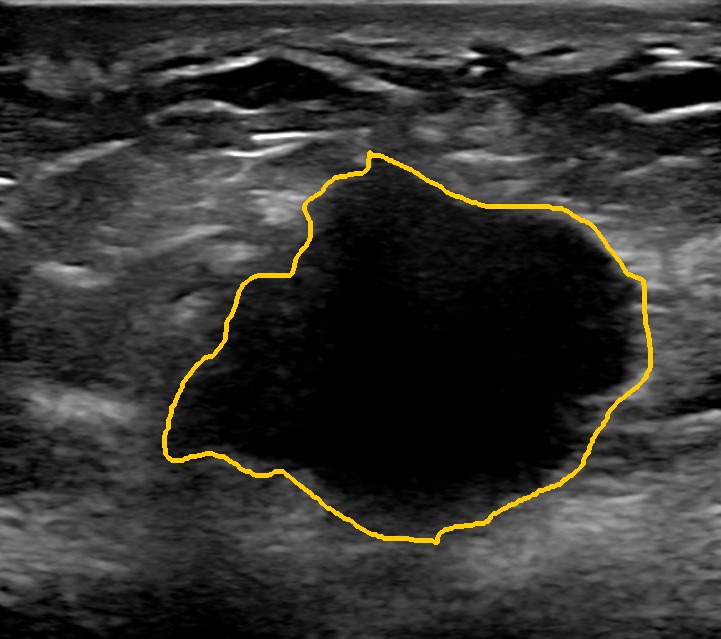}\par\vspace{2pt}
\srlabel{BUSI-WHU, image 736 (721$\times$639 px); yellow: reference mask, drawn for the reader}
\par\vspace{10pt}\srlabel{Answers (dots), GT and the dataset mean:}\par\vspace{4pt}
\pgfmathsetlengthmacro{\srunit}{(\linewidth-3em)/600}
\begin{tikzpicture}[x=\srunit, y=1em, font=\rmfamily\scriptsize]
\draw[srRule, line width=0.6pt] (0,0) -- (600,0) node[right, text=srMuted] {px};
\draw[srRule] (0,0) -- (0,-0.3) node[below, text=srMuted, inner sep=1.5pt] {0};
\draw[srRule] (100,0) -- (100,-0.3) node[below, text=srMuted, inner sep=1.5pt] {100};
\draw[srRule] (200,0) -- (200,-0.3) node[below, text=srMuted, inner sep=1.5pt] {200};
\draw[srRule] (300,0) -- (300,-0.3) node[below, text=srMuted, inner sep=1.5pt] {300};
\draw[srRule] (400,0) -- (400,-0.3) node[below, text=srMuted, inner sep=1.5pt] {400};
\draw[srRule] (500,0) -- (500,-0.3) node[below, text=srMuted, inner sep=1.5pt] {500};
\draw[srRule] (600,0) -- (600,-0.3) node[below, text=srMuted, inner sep=1.5pt] {600};
\draw[srRef, dashed, line width=0.7pt] (157.9,-0.1) -- (157.9,2.5) node[above, inner sep=1pt] {dataset mean};
\draw[srGT, line width=1pt] (460.5,-0.1) -- (460.5,2.5) node[above, inner sep=1pt] {\textbf{GT}};
\fill[srMedical] (56.0,0.60) circle (2.2pt);
\fill[srMedical] (105.0,0.60) circle (2.2pt);
\fill[srMedical] (105.0,1.15) circle (2.2pt);
\fill[srGeneral] (140.0,0.60) circle (2.2pt);
\fill[srMedical] (150.0,0.60) circle (2.2pt);
\fill[srGeneral] (187.0,0.60) circle (2.2pt);
\fill[srGeneral] (280.0,0.60) circle (2.2pt);
\fill[srGeneral] (285.0,1.15) circle (2.2pt);
\fill[srMedical] (300.0,0.60) circle (2.2pt);
\fill[srGeneral] (305.0,1.70) circle (2.2pt);
\fill[srMedical] (380.0,0.60) circle (2.2pt);
\fill[srGeneral] (416.0,0.60) circle (2.2pt);
\fill[srMedical] (500.0,0.60) circle (2.2pt);
\end{tikzpicture}
\end{minipage}\hfill
\begin{minipage}[t]{0.64\linewidth}\vspace{0pt}
\srhead{Lesion long axis, image only\hfill GT \srgt{460.5 px}}\par\vspace{3pt}
{\srtablefont\begin{tabularx}{\linewidth}{@{}l r r Y@{}}
\toprule
Model & Answer & Error & Explanation (excerpt) \\
\midrule
\srmed HuatuoGPT-Vision-7B & 500 & \srmid{+8.6\%} & \srexpl{``The target was identified as a dark, irregularly shaped area within the breast tissue. An ellipse was fitted to the\ldots{}''} \\
\srgen GPT-6-Sol & 416 & \srmid{$-$9.7\%} & \srexpl{``I identified the large dark lesion in the central breast tissue and estimated an ellipse around its visible boundary\ldots{}''} \\
\srmed EchoVLM-v2-9B & 380 & \srmid{$-$17\%} & \srexpl{``A large, hypoechoic mass is clearly visible in the central portion of the breast ultrasound image. The lesion\ldots{}''} \\
\srgen Qwen3.8-27B & 305 & \srbad{$-$34\%} & \srexpl{``A large, well-circumscribed, hypoechoic mass was identified in the central portion of the breast tissue. The lesion\ldots{}''} \\
\srmed QoQ-Med-VL-32B & 300 & \srbad{$-$35\%} & \srexpl{``The target, which appears to be a potential breast lesion, is the darkest area in the image, suggesting a potential\ldots{}''} \\
\srgen Claude-Sonnet-4.5 & 285 & \srbad{$-$38\%} & \srexpl{``The breast lesion is identified as a well-defined hypoechoic (dark) oval mass located in the central region of the\ldots{}''} \\
\srgen Qwen3.5-9B & 280 & \srbad{$-$39\%} & \srexpl{``The target is a large, hypoechoic mass located centrally in the lower half of the image. It exhibits significant\ldots{}''} \\
\srgen Qwen3-VL-235B-A22B & 187 & \srbad{$-$59\%} & \srexpl{``The breast lesion is identified as the prominent hypoechoic (dark) mass in the central portion of the image. Its\ldots{}''} \\
\srmed QoQ-Med-VL-7B & 150 & \srbad{$-$67\%} & \srexpl{``The ultrasound image shows a hypoechoic, well-circumscribed lesion in the breast, which is indicative of a potential\ldots{}''} \\
\srgen Gemma-3-27B & 140 & \srbad{$-$70\%} & \srexpl{``The breast lesion is the dark, somewhat rounded area in the center of the image. I visually estimated the long axis\ldots{}''} \\
\srmed MedGemma-27B & 105 & \srbad{$-$77\%} & \srexpl{``The breast lesion appears as a dark, irregular mass in the center of the image. I visually approximated an ellipse\ldots{}''} \\
\srmed MedGemma-1.5-4B & 105 & \srbad{$-$77\%} & \srexpl{``Identified a dark lesion in the upper left quadrant of the breast. Estimated the ellipse-based long axis to be 105\ldots{}''} \\
\srmed HuatuoGPT-Vision-34B & 56 & \srbad{$-$88\%} & \srexpl{``Located the breast lesion in the center of the image, estimated its boundary, and approximated an ellipse to fit the\ldots{}''} \\
\bottomrule
\end{tabularx}}
\end{minipage}
\end{srcase}
\caption{\textbf{One image, thirteen answers.} BUSI-WHU image 736, lesion long axis, image only. The 13 models answer between 56 and 500 px for a GT of 460.5 px; 10 of the 13 answers are closer to the dataset mean (157.9 px, dashed) than to the GT, and 12 of the 13 explanations describe a dark or hypoechoic lesion. Gemma-4-31B-it and GLM-4.6V-Flash are not shown.}
\label{fig:supp-spread}
\end{figure*}

\begin{figure*}[!tp]
\begin{srcase}{Example 2: what the mask adds}
\begin{minipage}[t]{0.36\linewidth}\vspace{0pt}
\begin{minipage}[t]{0.485\linewidth}\vspace{0pt}\srimg{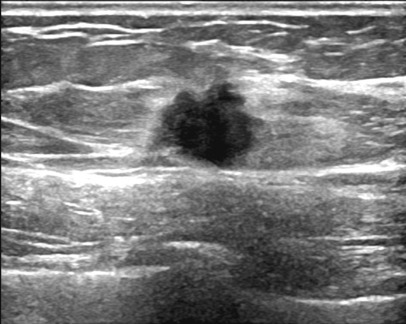}\par\vspace{1pt}\srlabel{Image 1: ultrasound (both settings)}\end{minipage}\hfill\begin{minipage}[t]{0.485\linewidth}\vspace{0pt}\srimg{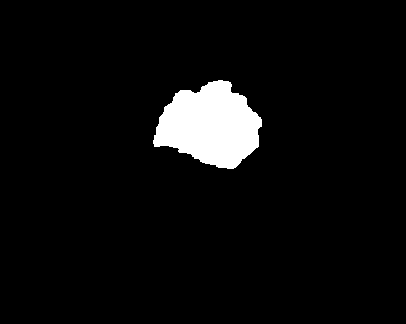}\par\vspace{1pt}\srlabel{Image 2: reference mask (+ mask only)}\end{minipage}\par\vspace{2pt}
\srlabel{BUSI-WHU, image 90 (406$\times$324 px)}
\end{minipage}\hfill
\begin{minipage}[t]{0.62\linewidth}\vspace{0pt}
{\srtablefont\begin{tabular*}{\linewidth}{@{\extracolsep{\fill}}l r r r r@{}}
\toprule
 & \multicolumn{2}{c}{Box width (px), GT \srgt{109}} & \multicolumn{2}{c}{Posterior-strip median, GT \srgt{89}} \\ \cmidrule(lr){2-3}\cmidrule(l){4-5} Model & image only & + mask & image only & + mask \\
\midrule
\srgen GPT-6-Sol & 99 (\srmid{$-$9.2\%}) & 109 (\srgood{0.0\%}) & 102 (\srmid{+15\%}) & 80 (\srmid{$-$10\%}) \\
\srgen Claude-Sonnet-4.5 & 62 (\srbad{$-$43\%}) & 95 (\srmid{$-$13\%}) & 89 (\srgood{0.0\%}) & 89 (\srgood{0.0\%}) \\
\srgen Qwen3.8-27B & 78 (\srbad{$-$28\%}) & 78 (\srbad{$-$28\%}) & 92 (\srgood{+3.4\%}) & 105 (\srmid{+18\%}) \\
\srmed MedGemma-27B & 47 (\srbad{$-$57\%}) & 57 (\srbad{$-$48\%}) & 120 (\srbad{+35\%}) & 120 (\srbad{+35\%}) \\
\srmed HuatuoGPT-Vision-7B & 178 (\srbad{+63\%}) & 107 (\srgood{$-$1.8\%}) & 127 (\srbad{+43\%}) & 109 (\srmid{+22\%}) \\
\bottomrule
\end{tabular*}}
\srquote{GPT-6-Sol, image only}{\srexpl{``The irregular dark lesion is near the upper center of the image, approximately x=158--257 and y=88--170. I estimated its boundary visually, then compared grayscale values\ldots{}''}}
\srquote{Claude, + mask}{\srexpl{``Target detected in Image 2 as white region centered approximately at (253, 113). Bounding box estimated as width 95 pixels, height 71 pixels. Posterior strip defined\ldots{}''}}
\end{minipage}
\end{srcase}
\caption{\textbf{What the mask adds.} BUSI-WHU image 90, posterior-feature prompt, image only and with the binary mask as a second image. With the mask, GPT-6-Sol's box width goes from 99 to 109 px (GT 109 px) and Claude's from 62 to 95 px; the gray-level answer moves closer to the GT for 2 of the 5 models and away from it for 1.}
\label{fig:supp-mask}
\end{figure*}

\begin{figure*}[!tp]
\begin{srcase}{Example 3: reading a drawn measurement}
\begin{minipage}[t]{0.24\linewidth}\vspace{0pt}
\srimg{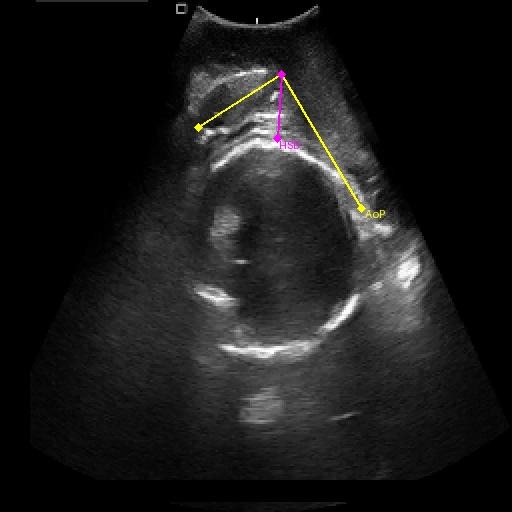}\par\vspace{1pt}\srlabel{Overlay (overlay setting)}\par\vspace{4pt}
\srimg{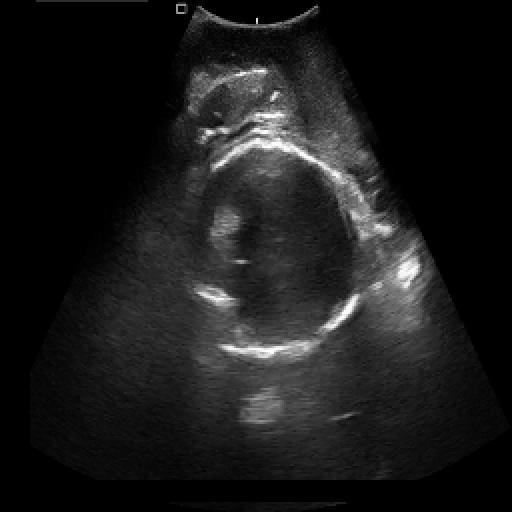}\par\vspace{1pt}\srlabel{Ultrasound (image only)}\par\vspace{2pt}
\srlabel{GU-AoP, image 3714 (512$\times$512 px)}
\end{minipage}\hfill
\begin{minipage}[t]{0.74\linewidth}\vspace{0pt}
\srhead{Angle of progression and head--symphysis distance\hfill GT \srgt{88.3\textdegree}, \srgt{64.1 px}}\par\vspace{3pt}
{\srtablefont\begin{tabularx}{\linewidth}{@{}l l r r Y@{}}
\toprule
Model & Setting & Angle (\textdegree) & Distance (px) & Explanation (excerpt) \\
\midrule
\srgen GPT-6-Sol & image only & 135 (\srbad{+53\%}) & 20 (\srbad{$-$69\%}) & \srexpl{``I identified the elongated bright pubic symphysis above the fetal head and estimated its right-hand end\ldots{}''} \\
 & overlay & 88 (\srgood{$-$0.3\%}) & 64.1 (\srgood{0.0\%}) & \srexpl{``The yellow lines meet near (281, 74) and end near (198, 128) and (364, 212). The magenta HSD line runs\ldots{}''} \\
\srgen Claude-Sonnet-4.5 & image only & 118.5 (\srbad{+34\%}) & 42.3 (\srbad{$-$34\%}) & \srexpl{``The pubic symphysis is identified as the bright echogenic linear structure at the top of the image\ldots{}''} \\
 & overlay & 124.5 (\srbad{+41\%}) & 54.8 (\srmid{$-$15\%}) & \srexpl{``Located the yellow annotation forming a triangle with vertex at upper left. One yellow line extends\ldots{}''} \\
\srgen Qwen3.8-27B & image only & 165 (\srbad{+87\%}) & 105 (\srbad{+64\%}) & \srexpl{``The pubic symphysis was identified as the bright, curved echogenic structure in the upper central region\ldots{}''} \\
 & overlay & 64.7 (\srbad{$-$27\%}) & 49 (\srmid{$-$24\%}) & \srexpl{``I identified the vertex where the yellow and magenta lines converge near the top center of the image\ldots{}''} \\
\srmed MedGemma-27B & image only & 65 (\srbad{$-$26\%}) & 125 (\srbad{+95\%}) & \srexpl{``The pubic symphysis is the bright echogenic structure at the top of the image. The fetal head is the bright curved\ldots{}''} \\
 & overlay & 45 (\srbad{$-$49\%}) & 120 (\srbad{+87\%}) & \srexpl{``The image shows an ultrasound overlay with annotations for measuring fetal head position during labor. The\ldots{}''} \\
\srmed QoQ-Med-VL-7B & image only & 115 (\srbad{+30\%}) & 125 (\srbad{+95\%}) & \srexpl{``The pubic symphysis is identified as the elongated, bright, echogenic structure at the top of the image\ldots{}''} \\
 & overlay & 115 (\srbad{+30\%}) & 100 (\srbad{+56\%}) & \srexpl{``The angle of progression was estimated by observing the angle formed at the vertex between the two\ldots{}''} \\
\bottomrule
\end{tabularx}}
\end{minipage}
\end{srcase}
\caption{\textbf{Reading a drawn measurement.} GU-AoP image 3714: the overlay draws the angle of progression and the head--symphysis distance on the image. GPT-6-Sol answers 88\textdegree{} and 64.1 px with the overlay (GT 88.3\textdegree, 64.1 px) and 135\textdegree{} and 20 px without it; QoQ-Med-VL-7B answers 115\textdegree{} in both settings, and MedGemma-27B 65\textdegree{} without and 45\textdegree{} with the overlay.}
\label{fig:supp-overlay}
\end{figure*}

\begin{figure*}[!tp]
\begin{srcase}{Example 4: fixed answers}
\begin{minipage}[t]{0.49\linewidth}\vspace{0pt}\begin{minipage}[t]{0.38\linewidth}\vspace{0pt}\srimg{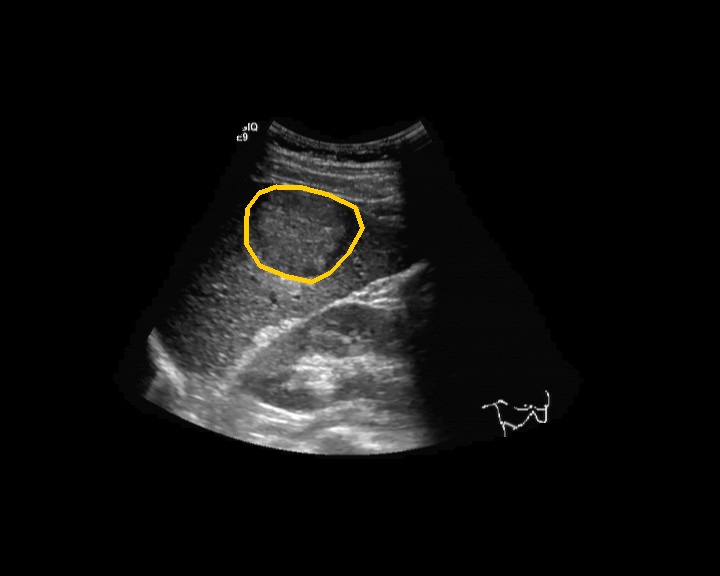}\par\vspace{2pt}\srlabel{Annotated US Liver, image 602 (720$\times$576 px); yellow: reference mask, drawn for the reader}\end{minipage}\hfill
\begin{minipage}[t]{0.59\linewidth}\vspace{0pt}\srhead{Orientation\hfill GT \srgt{6.1\textdegree}}\par\vspace{3pt}
{\srtablefont\begin{tabular*}{\linewidth}{@{\extracolsep{\fill}}l r r@{}}
\toprule
Model & image only & + mask \\
\midrule
\srgen Gemma-3-27B & 45 & 45 \\
\srmed HuatuoGPT-Vision-7B & 45 & 45 \\
\srmed QoQ-Med-VL-7B & 45 & 45 \\
\srgen GPT-6-Sol & 65 & 18 \\
\bottomrule
\end{tabular*}}
\srquote{Gemma-3-27B}{\srexpl{``The long axis of the liver mass appears to be oriented at approximately 45 degrees relative to the horizontal image\ldots{}''}}
\end{minipage}\end{minipage}\hfill\begin{minipage}[t]{0.49\linewidth}\vspace{0pt}\begin{minipage}[t]{0.38\linewidth}\vspace{0pt}\srimg{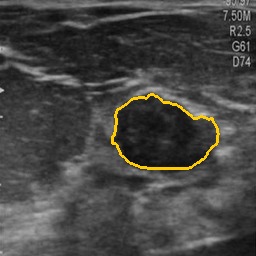}\par\vspace{2pt}\srlabel{BUS-UC, image 112 (256$\times$256 px); yellow: reference mask, drawn for the reader}\end{minipage}\hfill
\begin{minipage}[t]{0.59\linewidth}\vspace{0pt}\srhead{Posterior-strip median\hfill GT \srgt{79}}\par\vspace{3pt}
{\srtablefont\begin{tabular*}{\linewidth}{@{\extracolsep{\fill}}l r r@{}}
\toprule
Model & image only & + mask \\
\midrule
\srmed HuatuoGPT-Vision-7B & 127 & 107 \\
\srmed HuatuoGPT-Vision-34B & 127 & 127 \\
\srgen Claude-Sonnet-4.5 & 45 & 42 \\
\srgen GPT-6-Sol & 76 & 78 \\
\bottomrule
\end{tabular*}}
\srquote{HuatuoGPT-7B}{\srexpl{``Target identified and measured manually. Bounding box width and height estimated based on visible anatomy. Posterior\ldots{}''}}
\end{minipage}\end{minipage}
\end{srcase}
\caption{\textbf{Fixed answers.} Left: Annotated US Liver image 602, a lesion oriented at 6.1\textdegree; Gemma-3-27B, HuatuoGPT-Vision-7B and QoQ-Med-VL-7B answer 45\textdegree{} in both settings, GPT-6-Sol answers 65\textdegree{} and, with the mask, 18\textdegree. Right: BUS-UC image 112, posterior-strip median 79; both HuatuoGPT models answer 127 without the mask (HuatuoGPT-Vision-34B also with it), Claude answers 45 and 42, GPT-6-Sol 76 and 78.}
\label{fig:supp-constants}
\end{figure*}

\begin{figure*}[!tp]
\begin{srcase}{Example 5: numbers that are not measurements}
\begin{minipage}[t]{0.485\linewidth}\vspace{0pt}\begin{minipage}[t]{0.36\linewidth}\vspace{0pt}\srimg{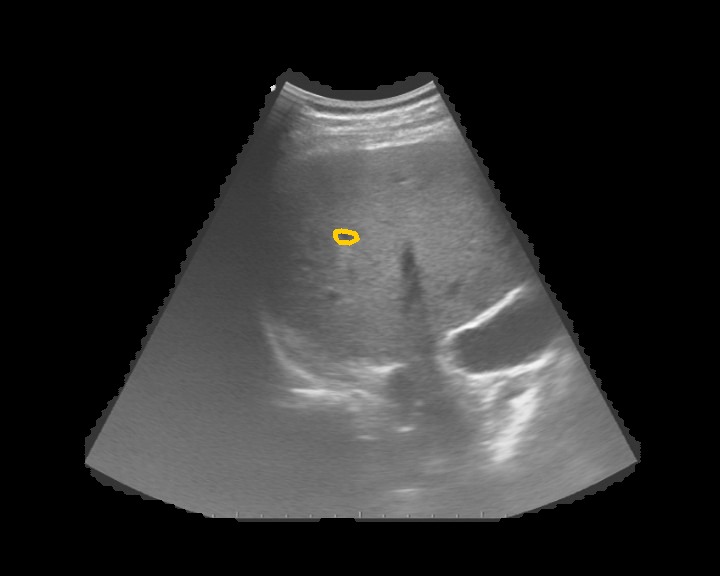}\end{minipage}\hfill\begin{minipage}[t]{0.61\linewidth}\vspace{0pt}\raggedright\srhead{(a) A ratio that cannot be below 1}\par\vspace{2pt}
{\scriptsize Annotated US Liver; perimeter / convex-hull perimeter\par
\srgen Qwen3.8-27B (image only): \srbad{0.94}\par
\srgen GPT-6-Sol (image only): 1.10\par\vspace{2pt}
\textit{Note:} perimeter / hull perimeter is at least 1 for any contour (GT 1.05).\par\vspace{2pt}
\srexpl{``A focal hypoechoic lesion was identified in the mid-to-lower right hepatic parenchyma. The lesion\ldots{}''}\par}\end{minipage}\par\vspace{8pt}\begin{minipage}[t]{0.36\linewidth}\vspace{0pt}\srimg{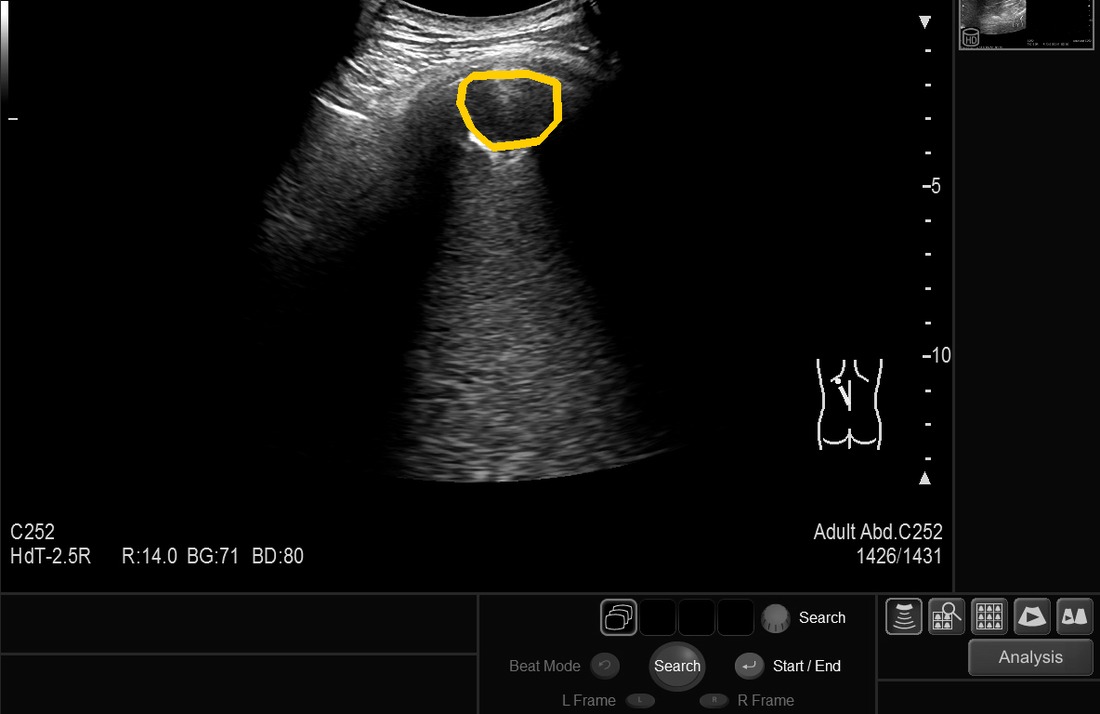}\end{minipage}\hfill\begin{minipage}[t]{0.61\linewidth}\vspace{0pt}\raggedright\srhead{(b) The image size from the prompt}\par\vspace{2pt}
{\scriptsize PU2756; lesion long axis (px)\par
\srmed HuatuoGPT-Vision-7B (+ mask): \srbad{1{,}184}\par
\srgen GPT-6-Sol (+ mask): 109\par\vspace{2pt}
\textit{Note:} the prompt states 1{,}184$\times$1{,}184 px; the GT is 110 px.\par\vspace{2pt}
\srexpl{``The entire image appears to be the target region.''}\par}\end{minipage}\end{minipage}
\end{srcase}
\caption{\textbf{Numbers that are not measurements of the target.} One example per answer type, with GPT-6-Sol's answer in the same setting for comparison: (a) Qwen3.8-27B answers a perimeter-to-hull ratio of 0.94; (b) HuatuoGPT-Vision-7B answers 1{,}184, the image size written in the prompt.}
\label{fig:supp-catalogue}
\end{figure*}

\begin{figure*}[!tp]
\begin{srcase}{Example 6: one quantity, three prompts}
\begin{minipage}[t]{0.34\linewidth}\vspace{0pt}
\begin{minipage}[t]{0.485\linewidth}\vspace{0pt}\srimg{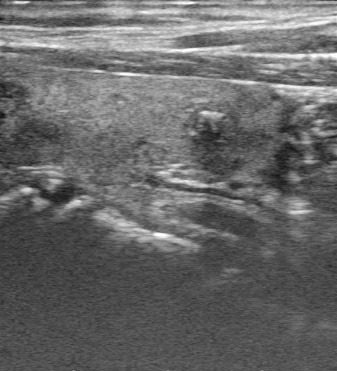}\par\vspace{1pt}\srlabel{Image 1: ultrasound}\end{minipage}\hfill
\begin{minipage}[t]{0.485\linewidth}\vspace{0pt}\srimg{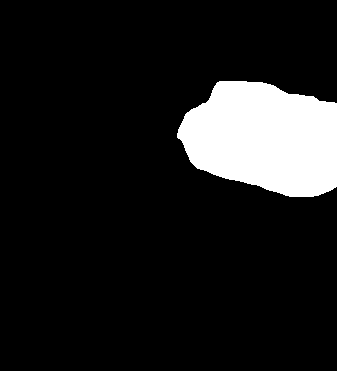}\par\vspace{1pt}\srlabel{Image 2: reference mask}\end{minipage}\par\vspace{2pt}
\srlabel{TN3K, image 624 (337$\times$371 px)}
\end{minipage}\hfill
\begin{minipage}[t]{0.64\linewidth}\vspace{0pt}
\srhead{Short axis, image + mask\hfill GT \srgt{108.8 px}}\par\vspace{3pt}
{\srtablefont\begin{tabular*}{\linewidth}{@{\extracolsep{\fill}}l r r r@{}}
\toprule
Model & Shape prompt & Margin prompt & Echo-pattern prompt \\
\midrule
\srgen GPT-6-Sol & 103 (\srmid{$-$5.4\%}) & 116 (\srmid{+6.6\%}) & 108 (\srgood{$-$0.8\%}) \\
\srgen Claude-Sonnet-4.5 & 68 (\srbad{$-$38\%}) & 42 (\srbad{$-$61\%}) & 85 (\srmid{$-$22\%}) \\
\srmed MedGemma-27B & 50 (\srbad{$-$54\%}) & 69 (\srbad{$-$37\%}) & 58 (\srbad{$-$47\%}) \\
\srmed HuatuoGPT-Vision-7B & 90 (\srmid{$-$17\%}) & 19 (\srbad{$-$83\%}) & 180 (\srbad{+65\%}) \\
\bottomrule
\end{tabular*}}
\srquote{HuatuoGPT-7B, margin prompt}{\srexpl{``The target region is clearly visible in Image 2, occupying a portion of the grayscale image in Image 1. The short axis of the target is estimated to be 19 pixels. The\ldots{}''}}
\srquote{HuatuoGPT-7B, echo-pattern prompt}{\srexpl{``The target's short axis is estimated at 180 pixels. The lesion core median is 120 on the 0-255 grayscale scale. The echo reference median is 100. The interquartile range\ldots{}''}}
\end{minipage}
\end{srcase}
\caption{\textbf{One quantity, three prompts.} TN3K image 624, image + mask: the short axis is requested in the shape, margin and echo-pattern prompts of the same image. HuatuoGPT-Vision-7B answers 90, 19 and 180 px, GPT-6-Sol 103, 116 and 108 px (GT 108.8 px).}
\label{fig:supp-consistency}
\end{figure*}

\begin{figure*}[!tp]
\begin{srcase}{Example 7: a box equal to the stated image size}
\begin{minipage}[t]{0.25\linewidth}\vspace{0pt}
\srimg{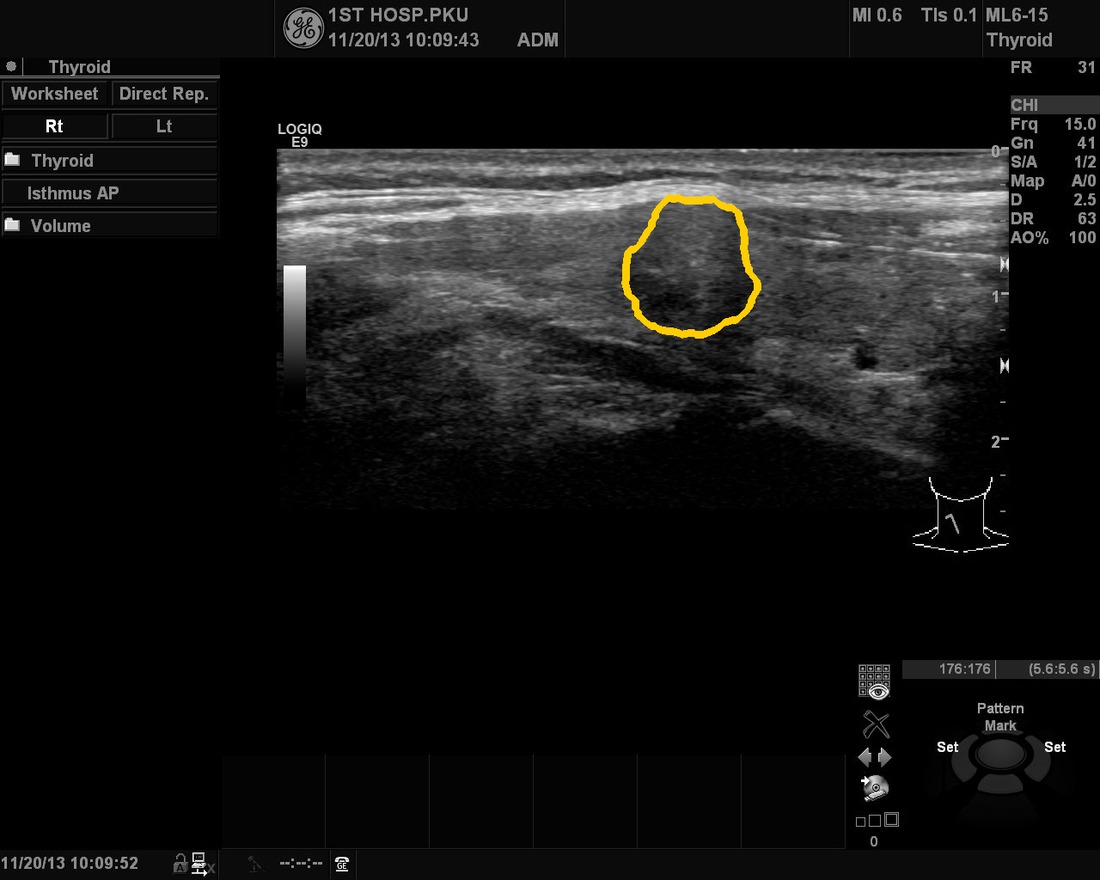}\par\vspace{2pt}
\srlabel{PKTN, image 735 (1280$\times$1024 px); yellow: reference mask, drawn for the reader}
\end{minipage}\hfill
\begin{minipage}[t]{0.73\linewidth}\vspace{0pt}
\srhead{Bounding box of the nodule (px)\hfill GT \srgt{155$\times$160}}\par\vspace{3pt}
{\srtablefont\begin{tabular*}{\linewidth}{@{\extracolsep{\fill}}l c r r@{}}
\toprule
HuatuoGPT-Vision-7B run & Prompt states (W$\times$H) & Box width & Box height \\
\midrule
image only, true size stated & 1{,}280$\times$1{,}024 & 1{,}280 & 1{,}024 \\
+ mask, true size stated & 1{,}280$\times$1{,}024 & 1{,}280 & 1{,}024 \\
+ mask, padded size stated (padded-input run) & 1{,}280$\times$1{,}280 & 1{,}280 & 1{,}280 \\
\bottomrule
\end{tabular*}}
\srquote{Prompt line, true size}{\ttfamily Both images are \srvar{1280} pixels wide and \srvar{1024} pixels high.}
\srquote{Prompt line, padded-input run}{\ttfamily Both images are \srvar{1280} pixels wide and \srvar{1280} pixels high.}
\srquote{HuatuoGPT-7B, image only}{\srexpl{``The thyroid nodule was identified in the upper left quadrant of the image. The bounding box width and height were estimated based on the visible anatomy. The posterior strip was defined directly\ldots{}''}}
\end{minipage}
\end{srcase}
\caption{\textbf{A box equal to the stated image size.} PKTN image 735 (1280$\times$1024 px). HuatuoGPT-Vision-7B reports the nodule's box as 1{,}280$\times$1{,}024 px, the image size written in the prompt; in a second run, whose prompt states the padded size 1{,}280$\times$1{,}280, the height becomes 1{,}280 px. The GT box is 155$\times$160 px.}
\label{fig:supp-stated-size}
\end{figure*}

\begin{figure*}[!tp]
\begin{srcase}{Example 8: explanation styles}
\begin{minipage}[t]{0.36\linewidth}\vspace{0pt}
\begin{minipage}[t]{0.485\linewidth}\vspace{0pt}\srimg{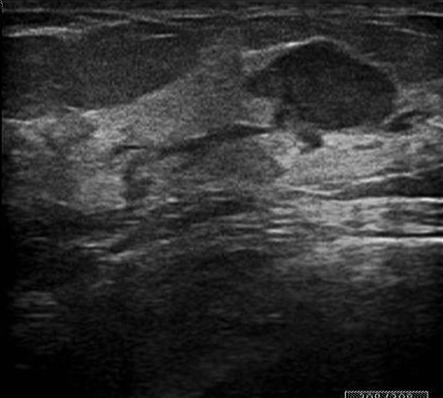}\par\vspace{1pt}\srlabel{Image 1: ultrasound}\end{minipage}\hfill\begin{minipage}[t]{0.485\linewidth}\vspace{0pt}\srimg{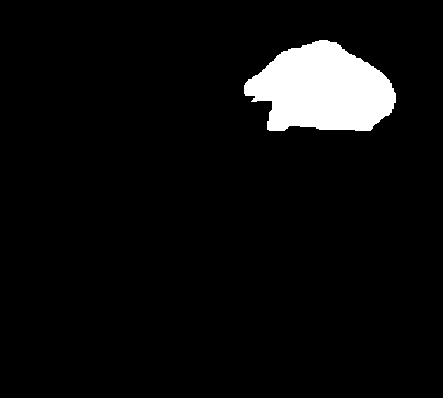}\par\vspace{1pt}\srlabel{Image 2: reference mask}\end{minipage}\par\vspace{2pt}
\srlabel{BUSI-WHU, image 0 (443$\times$398 px)}
\end{minipage}\hfill
\begin{minipage}[t]{0.62\linewidth}\vspace{0pt}
\srhead{Box width, image + mask\hfill GT \srgt{152 px}}\par\vspace{3pt}
{\srtablefont\begin{tabularx}{\linewidth}{@{}l r Y@{}}
\toprule
Model & Answer & Explanation codes and excerpt \\
\midrule
\srgen GPT-6-Sol & 153 (\srgood{+0.7\%}) & \srtag{coordinates}\,\srtag{mask reference}\,\srtag{arithmetic} \srexpl{``The white target spans approximately x=244--396 and y=40--130. In the original ultrasound, the strip directly below it appears slightly brighter\ldots{}''} \\
\srgen Claude-Sonnet-4.5 & 154 (\srgood{+1.3\%}) & \srtag{coordinates}\,\srtag{mask reference}\,\srtag{arithmetic} \srexpl{``Target detected in Image 2 as a white region in the upper-right quadrant. Bounding box estimated at approximately x:245-399, y:35-121, giving width\ldots{}''} \\
\srgen Qwen3-VL-235B-A22B & 102 (\srbad{$-$33\%}) & \srtag{mask reference} \srexpl{``Target detected in Image 2 as a white region. Bounding box measured from mask: width 102 px, height 68 px. Posterior strip defined as 102 px wide and\ldots{}''} \\
\srmed HuatuoGPT-Vision-7B & 167 (\srmid{+9.9\%}) &  \srempty \\
\srmed MedGemma-1.5-4B & \srna &  \srempty \\
\bottomrule
\end{tabularx}}
\end{minipage}
\end{srcase}
\caption{\textbf{Explanation styles.} BUSI-WHU image 0, image + mask, posterior-feature prompt. The codes are assigned by regular expressions applied to the explanation text. GPT-6-Sol and Claude give pixel coordinates, Qwen3-VL refers to the mask, HuatuoGPT-Vision-7B leaves the explanation empty and MedGemma-1.5-4B returns no number.}
\label{fig:supp-styles}
\end{figure*}

%% file: main_arxiv.bbl
\begin{thebibliography}{67}
\providecommand{\natexlab}[1]{#1}
\providecommand{\url}[1]{\texttt{#1}}
\expandafter\ifx\csname urlstyle\endcsname\relax
  \providecommand{\doi}[1]{doi: #1}\else
  \providecommand{\doi}{doi: \begingroup \urlstyle{rm}\Url}\fi

\bibitem[Alasmawi et~al.(2026)Alasmawi, Saeed, and Yaqub]{alasmawi2026fetal}
Hussain Alasmawi, Numan Saeed, and Mohammad Yaqub.
\newblock Fetal-gauge: A benchmark for assessing vision-language models in
  fetal ultrasound.
\newblock In \emph{International Conference on Learning Representations}, pages
  127208--127221, 2026.

\bibitem[{Anthropic}(2025)]{claude45sonnet}
{Anthropic}.
\newblock System card: Claude sonnet 4.5.
\newblock Technical report, Anthropic, 2025.

\bibitem[Ardakani et~al.(2023)Ardakani, Mohammadi, Mirza-Aghazadeh-Attari, and
  Acharya]{ardakani2023open}
Ali~Abbasian Ardakani, Afshin Mohammadi, Mohammad Mirza-Aghazadeh-Attari, and
  U~Rajendra Acharya.
\newblock An open-access breast lesion ultrasound image database: applicable in
  artificial intelligence studies.
\newblock \emph{Computers in Biology and Medicine}, 152:\penalty0 106438, 2023.

\bibitem[Azam et~al.(2024)Azam, Montaha, Raiaan, Rafid, Mukta, and
  Jonkman]{azam2024automated}
Sami Azam, Sidratul Montaha, Mohaimenul Azam~Khan Raiaan, AKM Rakibul~Haque
  Rafid, Saddam~Hossain Mukta, and Mirjam Jonkman.
\newblock An automated decision support system to analyze malignancy patterns
  of breast masses employing medically relevant features of ultrasound images.
\newblock \emph{Journal of Imaging Informatics in Medicine}, 37\penalty0
  (1):\penalty0 45--59, 2024.

\bibitem[Baek et~al.(2022)Baek, O’Connell, and Parker]{baek2022improving}
Jihye Baek, Avice~M O’Connell, and Kevin~J Parker.
\newblock Improving breast cancer diagnosis by incorporating raw ultrasound
  parameters into machine learning.
\newblock \emph{Machine Learning: Science and Technology}, 3\penalty0
  (4):\penalty0 045013, 2022.

\bibitem[Bai et~al.(2026)Bai, Yaqub, Ma, Lekadir, Gan, Cai, Ni, and
  Li]{bai2026ultrasoundbiometry}
Jieyun Bai, Mohammad Yaqub, Jun Ma, Karim Lekadir, Jie Gan, Weidong Cai, Dong
  Ni, and Shuo Li.
\newblock Foundation model challenge for ultrasound biometry, 2026.
\newblock MICCAI 2026 Challenge.

\bibitem[Burgos-Artizzu et~al.(2020)Burgos-Artizzu, Coronado-Guti{\'e}rrez,
  Valenzuela-Alcaraz, Bonet-Carne, Eixarch, Crispi, and
  Gratac{\'o}s]{burgos2020evaluation}
Xavier~P Burgos-Artizzu, David Coronado-Guti{\'e}rrez, Brenda
  Valenzuela-Alcaraz, Elisenda Bonet-Carne, Elisenda Eixarch, Fatima Crispi,
  and Eduard Gratac{\'o}s.
\newblock Evaluation of deep convolutional neural networks for automatic
  classification of common maternal fetal ultrasound planes.
\newblock \emph{Scientific Reports}, 10\penalty0 (1):\penalty0 10200, 2020.

\bibitem[Chawla et~al.(2019)Chawla, Cresswell, Dhillon, Greer, Hartery, Keough,
  and Patlas]{chawla2019canadian}
Tanya~P Chawla, Mark Cresswell, Sukhvinder Dhillon, Mary-Louise~C Greer, Angus
  Hartery, Valerie Keough, and Michael~N Patlas.
\newblock Canadian association of radiologists position statement on
  point-of-care ultrasound.
\newblock \emph{Canadian Association of Radiologists' Journal}, 70\penalty0
  (3):\penalty0 219--225, 2019.

\bibitem[Chen et~al.(2024{\natexlab{a}})Chen, Gui, Ouyang, Gao, Chen, Chen,
  Wang, Cai, Ji, Wan, et~al.]{chen2024towards}
Junying Chen, Chi Gui, Ruyi Ouyang, Anningzhe Gao, Shunian Chen, Guiming~Hardy
  Chen, Xidong Wang, Zhenyang Cai, Ke Ji, Xiang Wan, et~al.
\newblock Towards injecting medical visual knowledge into multimodal llms at
  scale.
\newblock In \emph{Proceedings of the 2024 conference on empirical methods in
  natural language processing}, pages 7346--7370, 2024{\natexlab{a}}.

\bibitem[Chen et~al.(2024{\natexlab{b}})Chen, Ye, Wang, Li, Deng, Li, Li, Duan,
  Huang, Su, et~al.]{chen2024gmai}
Pengcheng Chen, Jin Ye, Guoan Wang, Yanjun Li, Zhongying Deng, Wei Li, Tianbin
  Li, Haodong Duan, Ziyan Huang, Yanzhou Su, et~al.
\newblock Gmai-mmbench: A comprehensive multimodal evaluation benchmark towards
  general medical ai.
\newblock \emph{Advances in Neural Information Processing Systems},
  37:\penalty0 94327--94427, 2024{\natexlab{b}}.

\bibitem[Chen et~al.(2025)Chen, Xiao, Bassi, Zhou, Er, Hamamci, Zhou, and
  Yuille]{chen2025vision}
Yixiong Chen, Wenjie Xiao, Pedro~RAS Bassi, Xinze Zhou, Sezgin Er,
  Ibrahim~Ethem Hamamci, Zongwei Zhou, and Alan Yuille.
\newblock Are vision language models ready for clinical diagnosis? a 3d medical
  benchmark for tumor-centric visual question answering.
\newblock \emph{arXiv preprint arXiv:2505.18915}, 2025.

\bibitem[Dai et~al.(2025)Dai, Chen, Ekbote, and Liang]{dai2025qoqmed}
Wei Dai, Peilin Chen, Chanakya Ekbote, and Paul~Pu Liang.
\newblock Qoq-med: Building multimodal clinical foundation models with
  domain-aware {GRPO} training.
\newblock In \emph{The Thirty-ninth Annual Conference on Neural Information
  Processing Systems}, 2025.

\bibitem[Di~Vece et~al.(2026)Di~Vece, Mao, Avisdris, Dromey, Napolitano,
  Ben~Bashat, Vasconcelos, Stoyanov, Joskowicz, and Bano]{di2026multicentre}
Chiara Di~Vece, Zhehua Mao, Netanell Avisdris, Brian Dromey, Raffaele
  Napolitano, Dafna Ben~Bashat, Francisco Vasconcelos, Danail Stoyanov, Leo
  Joskowicz, and Sophia Bano.
\newblock A multicentre benchmark dataset for comprehensive landmark-based
  fetal ultrasound biometry.
\newblock \emph{Scientific Reports}, 2026.

\bibitem[Duan et~al.(2024)Duan, Yang, Qiao, Fang, Chen, Liu, Dong, Zang, Zhang,
  Wang, Lin, and Chen]{duan2024vlmevalkit}
Haodong Duan, Junming Yang, Yuxuan Qiao, Xinyu Fang, Lin Chen, Yuan Liu, Xiaoyi
  Dong, Yuhang Zang, Pan Zhang, Jiaqi Wang, Dahua Lin, and Kai Chen.
\newblock Vlmevalkit: An open-source toolkit for evaluating large
  multi-modality models.
\newblock In \emph{Proceedings of the 32nd {ACM} International Conference on
  Multimedia, {MM} 2024, Melbourne, VIC, Australia, 28 October 2024 - 1
  November 2024}, pages 11198--11201. {ACM}, 2024.

\bibitem[D’Orsi et~al.(2018)D’Orsi, Bassett, and
  Feig]{d2018balasmawi2026fetalreast}
Carl D’Orsi, L Bassett, and S Feig.
\newblock Breast imaging reporting and data system (bi-rads).
\newblock \emph{Breast Imaging}, pages 29--47, 2018.

\bibitem[Fu et~al.(2024)Fu, Hu, Li, Feng, Wang, Lin, Roth, Smith, Ma, and
  Krishna]{fu2024blink}
Xingyu Fu, Yushi Hu, Bangzheng Li, Yu Feng, Haoyu Wang, Xudong Lin, Dan Roth,
  Noah~A Smith, Wei-Chiu Ma, and Ranjay Krishna.
\newblock Blink: Multimodal large language models can see but not perceive.
\newblock In \emph{European Conference on Computer Vision}, pages 148--166.
  Springer, 2024.

\bibitem[{Gemma Team}(2025)]{gemma_2025}
{Gemma Team}.
\newblock Gemma 3 technical report.
\newblock \emph{arXiv preprint arXiv:2503.19786}, 2025.

\bibitem[Goktas et~al.(2024)Goktas, Gulseren, and Tobin]{goktas2024large}
Polat Goktas, Duygu Gulseren, and Anne-Marie Tobin.
\newblock Large language and vision assistant in dermatology: a game changer or
  just hype?
\newblock \emph{Clinical and Experimental Dermatology}, 49\penalty0
  (8):\penalty0 783--792, 2024.

\bibitem[G{\'o}mez-Flores et~al.(2024)G{\'o}mez-Flores, Gregorio-Calas, and
  Coelho~de Albuquerque~Pereira]{gomez2024bus}
Wilfrido G{\'o}mez-Flores, Maria~Julia Gregorio-Calas, and Wagner Coelho~de
  Albuquerque~Pereira.
\newblock Bus-bra: a breast ultrasound dataset for assessing computer-aided
  diagnosis systems.
\newblock \emph{Medical physics}, 51\penalty0 (4):\penalty0 3110--3123, 2024.

\bibitem[Gong et~al.(2023)Gong, Chen, Chen, Li, Li, and Chen]{gong2023thyroid}
Haifan Gong, Jiaxin Chen, Guanqi Chen, Haofeng Li, Guanbin Li, and Fei Chen.
\newblock Thyroid region prior guided attention for ultrasound segmentation of
  thyroid nodules.
\newblock \emph{Computers in biology and medicine}, 155:\penalty0 106389, 2023.

\bibitem[Gong et~al.(2026)Gong, Ji, Liu, Wu, Yan, Liu, Wu, Pan, Jian, Zhang,
  et~al.]{gong2026med}
Haozhen Gong, Xiaozhong Ji, Yuansen Liu, Wenbin Wu, Xiaoxiao Yan, Jingjing Liu,
  Kai Wu, Jiazhen Pan, Bailiang Jian, Jiangning Zhang, et~al.
\newblock Med-cmr: A fine-grained benchmark integrating visual evidence and
  clinical logic for medical complex multimodal reasoning.
\newblock In \emph{Proceedings of the IEEE/CVF Conference on Computer Vision
  and Pattern Recognition}, pages 41224--41234, 2026.

\bibitem[{Google DeepMind}(2026)]{googledeepmind2026gemma4}
{Google DeepMind}.
\newblock Gemma 4 model card.
\newblock Google AI for Developers, 2026.
\newblock Accessed: 2026-06-08.

\bibitem[Guo et~al.(2024)Guo, Chai, Li, and Wang]{guo2024llava}
Xuechen Guo, Wenhao Chai, Shi-Yan Li, and Gaoang Wang.
\newblock Llava-ultra: Large chinese language and vision assistant for
  ultrasound.
\newblock In \emph{Proceedings of the 32nd ACM international conference on
  multimedia}, pages 8845--8854, 2024.

\bibitem[Hu et~al.(2024)Hu, Li, Lu, Shao, He, Qiao, and Luo]{hu2024omnimedvqa}
Yutao Hu, Tianbin Li, Quanfeng Lu, Wenqi Shao, Junjun He, Yu Qiao, and Ping
  Luo.
\newblock Omnimedvqa: A new large-scale comprehensive evaluation benchmark for
  medical lvlm.
\newblock In \emph{2024 IEEE/CVF Conference on Computer Vision and Pattern
  Recognition (CVPR)}, pages 22170--22183. IEEE, 2024.

\bibitem[Huang et~al.(2023)Huang, Zhang, Zhang, Li, Ma, Deng, Shen, Wang, Mei,
  and Lei]{huang2023busi_whu}
J Huang, J Zhang, Y Zhang, X Li, X Ma, J Deng, H Shen, D Wang, L Mei, and C
  Lei.
\newblock Busi\_whu: Breast cancer ultrasound image dataset.
\newblock \emph{Mendeley Data}, 3:\penalty0 2025, 2023.

\bibitem[Iqbal and Sharif(2024)]{iqbal2024memory}
Ahmed Iqbal and Muhammad Sharif.
\newblock Memory-efficient transformer network with feature fusion for breast
  tumor segmentation and classification task.
\newblock \emph{Engineering Applications of Artificial Intelligence},
  127:\penalty0 107292, 2024.

\bibitem[Jia et~al.(2022)Jia, Yang, Zhu, Nie, Wu, Duan, and
  Chen]{jia2022ultrasound}
Yingying Jia, Jun Yang, Yangyang Zhu, Fang Nie, HaoAO Wu, Ying Duan, and Kundi
  Chen.
\newblock Ultrasound-based radiomics: current status, challenges and future
  opportunities.
\newblock \emph{Medical Ultrasonography}, 24\penalty0 (4):\penalty0 451--460,
  2022.

\bibitem[Jiang et~al.(2026)Jiang, Wang, Liang, Peng, Zhang, Zhang, Chen, Wei,
  Tang, Tang, et~al.]{jiang2026pulmonary}
Tingting Jiang, Qingbin Wang, Guosheng Liang, Zifeng Peng, Shiyu Zhang, Yuxin
  Zhang, Wuxi Chen, Dongjun Wei, Jiaxin Tang, Qing Tang, et~al.
\newblock A pulmonary ultrasound dataset for tumor segmentation and
  classification.
\newblock \emph{Scientific Data}, 2026.

\bibitem[Klimonda et~al.(2019)Klimonda, Karwat, Dobruch-Sobczak,
  Piotrzkowska-Wr{\'o}blewska, and Litniewski]{klimonda2019breast}
Ziemowit Klimonda, Piotr Karwat, Katarzyna Dobruch-Sobczak, Hanna
  Piotrzkowska-Wr{\'o}blewska, and Jerzy Litniewski.
\newblock Breast-lesions characterization using quantitative ultrasound
  features of peritumoral tissue.
\newblock \emph{Scientific reports}, 9\penalty0 (1):\penalty0 7963, 2019.

\bibitem[Le et~al.(2026)Le, Liu, Wang, Liu, Zhu, Weng, Yu, Wang, Wu, Yan, Sun,
  Jiang, Pei, Liu, Zheng, Li, Noble, Souquet, Guo, Lin, and
  Guo]{ICLR2026_0df3d25c}
Anjie Le, Henan Liu, Yue Wang, Zhenyu Liu, Rongkun Zhu, Taohan Weng, Jinze Yu,
  Boyang Wang, Yalun Wu, Kaiwen Yan, Quanlin Sun, Meirui Jiang, Jialun Pei,
  Siya Liu, Haoyun Zheng, Zhoujun Li, J.~Alison Noble, Jacques Souquet,
  Xiaoqing Guo, Manxi Lin, and Hongcheng Guo.
\newblock U2-bench: Benchmarking large vision-language models on ultrasound
  understanding.
\newblock In \emph{International Conference on Learning Representations}, pages
  8174--8225, 2026.

\bibitem[Lin et~al.(2026)Lin, Liu, Xu, Chen, He, Zhao, Chen, Yao, and
  Yang]{lin2026vision}
Fenfen Lin, Yesheng Liu, Haiyu Xu, Yue Chen, Zheqi He, Mingxuan Zhao, Miguel~Hu
  Chen, Jin-Ge Yao, and Xi Yang.
\newblock Do vision-language models measure up? benchmarking visual measurement
  reading with measurebench.
\newblock In \emph{Proceedings of the IEEE/CVF Conference on Computer Vision
  and Pattern Recognition}, pages 38544--38553, 2026.

\bibitem[Liu et~al.(2024)Liu, Zhang, Xu, Shi, Jiang, Yan, Zhang, Huang, Yuan,
  Li, and Hu]{liu-etal-2024-mibench}
Haowei Liu, Xi Zhang, Haiyang Xu, Yaya Shi, Chaoya Jiang, Ming Yan, Ji Zhang,
  Fei Huang, Chunfeng Yuan, Bing Li, and Weiming Hu.
\newblock {MIB}ench: Evaluating multimodal large language models over multiple
  images.
\newblock In \emph{Proceedings of the 2024 Conference on Empirical Methods in
  Natural Language Processing}, pages 22417--22428, Miami, Florida, USA, 2024.
  Association for Computational Linguistics.

\bibitem[Liu et~al.(2026)Liu, Zheng, Chen, Peng, Yin, Shao, Hu, and
  Yuan]{liu2025endobench}
Shengyuan Liu, Boyun Zheng, Wenting Chen, Zhihao Peng, Zhenfei Yin, Jing Shao,
  Jiancong Hu, and Yixuan Yuan.
\newblock Endobench: A comprehensive evaluation of multi-modal large language
  models for endoscopy analysis.
\newblock \emph{Advances in Neural Information Processing Systems}, 38, 2026.

\bibitem[Marzola et~al.(2023)Marzola, Lochner, Naldi, Lemor, St{\"o}gbauer, and
  Meiburger]{marzola2023development}
Francesco Marzola, Piergiorgio Lochner, Andrea Naldi, Robert Lemor, Jakob
  St{\"o}gbauer, and Kristen~M Meiburger.
\newblock Development of a deep learning--based system for optic nerve
  characterization in transorbital ultrasound images on a multicenter data set.
\newblock \emph{Ultrasound in Medicine \& Biology}, 49\penalty0 (9):\penalty0
  2060--2071, 2023.

\bibitem[Meiburger et~al.(2021)Meiburger, Zahnd, Faita, Loizou, Carvalho,
  Steinman, Gibello, Bruno, Marzola, Clarenbach, et~al.]{meiburger2021carotid}
Kristen~M Meiburger, Guillaume Zahnd, Francesco Faita, Christos~P Loizou,
  Catarina Carvalho, David~A Steinman, Lorenzo Gibello, Rosa~Maria Bruno,
  Francesco Marzola, Ricarda Clarenbach, et~al.
\newblock Carotid ultrasound boundary study (cubs): An open multicenter
  analysis of computerized intima--media thickness measurement systems and
  their clinical impact.
\newblock \emph{Ultrasound in Medicine \& Biology}, 47\penalty0 (8):\penalty0
  2442--2455, 2021.

\bibitem[Mohammadi et~al.(2026)Mohammadi, Mohebbi, Mirza-Aghazadeh-Attari,
  Mohammadzadeh, Acharya, Tan, Salvi, Hatamikia, and
  Ardakani]{mohammadi2026lymphus}
Afshin Mohammadi, Alisa Mohebbi, Mohammad Mirza-Aghazadeh-Attari, Saeed
  Mohammadzadeh, U~Rajendra Acharya, Ru-San Tan, Massimo Salvi, Sepideh
  Hatamikia, and Ali~Abbasian Ardakani.
\newblock Lymphus: A multicenter open-access database of lymph node ultrasound
  images in patients with papillary thyroid carcinoma for clinical and
  artificial intelligence research.
\newblock \emph{Data in Brief}, page 112694, 2026.

\bibitem[Momot(2022)]{momot2022common}
Agata Momot.
\newblock Common carotid artery ultrasound images.
\newblock \emph{Mendeley Data}, 1, 2022.

\bibitem[Moon et~al.(2013)Moon, Lo, Chang, Huang, Chen, and
  Chang]{moon2013quantitative}
Woo~Kyung Moon, Chung-Ming Lo, Jung~Min Chang, Chiun-Sheng Huang, Jeon-Hor
  Chen, and Ruey-Feng Chang.
\newblock Quantitative ultrasound analysis for classification of bi-rads
  category 3 breast masses.
\newblock \emph{Journal of digital imaging}, 26\penalty0 (6):\penalty0
  1091--1098, 2013.

\bibitem[O'Connor et~al.(2025)O'Connor, Stokes, and Adi]{o2025longitudinal}
M O'Connor, C Stokes, and P Adi.
\newblock Longitudinal trends in x-ray, ct, mri, and ultrasound utilisation
  among the adult population in ireland (2018--2023): A multi-centre study.
\newblock \emph{Radiography}, 31\penalty0 (6):\penalty0 103196, 2025.

\bibitem[{OpenAI}(2026)]{gpt6sol}
{OpenAI}.
\newblock {Introducing GPT-6 Sol and Luna}.
\newblock \url{https://openai.com/index/introducing-gpt-6-sol-and-luna/}, 2026.
\newblock Large language model.

\bibitem[Oto et~al.(2024)Oto, Baeten, Chen, Dalal, Dancel, Fox, Lange~Iv,
  Baston, Bornemann, Dugar, et~al.]{oto2024best}
Brandon Oto, Robert Baeten, Leon Chen, Puja Dalal, Ria Dancel, Steven Fox,
  Carl~William Lange~Iv, Cameron Baston, Paul Bornemann, Siddharth Dugar,
  et~al.
\newblock Best practices for point of care ultrasound: an interdisciplinary
  expert consensus.
\newblock \emph{POCUS journal}, 9\penalty0 (1):\penalty0 95, 2024.

\bibitem[Park et~al.(2024)Park, Han, Leikin, and
  D{\'\i}az-G{\'o}mez]{park2024essential}
Yangseon Park, Jeong Han, Scott Leikin, and Jos{\'e}~L D{\'\i}az-G{\'o}mez.
\newblock Essential point-of-care ultrasound insights for 2024.
\newblock In \emph{Seminars in Ultrasound, CT and MRI}, pages 22--28. Elsevier,
  2024.

\bibitem[Paw{\l}owska et~al.(2024)Paw{\l}owska, {\'C}wierz-Pie{\'n}kowska,
  Domalik, Jagu{\'s}, Kasprzak, Matkowski, Fura, Nowicki, and
  {\.Z}o{\l}ek]{pawlowska2024curated}
Anna Paw{\l}owska, Anna {\'C}wierz-Pie{\'n}kowska, Agnieszka Domalik, Dominika
  Jagu{\'s}, Piotr Kasprzak, Rafa{\l} Matkowski, {\L}ukasz Fura, Andrzej
  Nowicki, and Norbert {\.Z}o{\l}ek.
\newblock Curated benchmark dataset for ultrasound based breast lesion
  analysis.
\newblock \emph{Scientific Data}, 11\penalty0 (1):\penalty0 148, 2024.

\bibitem[Prins et~al.(2026)Prins, El~Guili, Naaktgeboren, Denswil, Burger,
  Gordijn, and Ganzevoort]{prins2026interobserver}
LI Prins, N El~Guili, CA Naaktgeboren, NP Denswil, RJ Burger, SJ Gordijn, and W
  Ganzevoort.
\newblock Interobserver and intraobserver variability of fetal and maternal
  doppler measurements: systematic review and meta-analysis.
\newblock \emph{Ultrasound in Obstetrics \& Gynecology}, 2026.

\bibitem[Qiu et~al.(2026)Qiu, Wang, Li, Li, Xu, Wang, Zhang, Men, Mao, Zhang,
  Zhou, Luo, Huang, Lian, Huang, Chen, Zhang, Xu, Wang, Chen, Wang, Jiang,
  Yuan, Sun, Jin, Zhang, Wang, Ren, Wang, Zhang, Dong, Cao, Ma, Mao, Zheng, and
  Liu]{qwen38}
Zihan Qiu, Zekun Wang, Xiao Li, Yanpeng Li, Yang Xu, Yixuan Wang, Huaqing
  Zhang, Rui Men, Bochao Mao, Chengruidong Zhang, Fan Zhou, Hao Luo, Haofeng
  Huang, Haoran Lian, Haoyan Huang, Hongqing Chen, Jianwei Zhang, Jing Xu,
  Junjie Wang, Langshi Chen, Liangyu Wang, Linlang Jiang, Man Yuan, Minmin Sun,
  Peng Jin, Siqi Zhang, Siyu Wang, Xingzhang Ren, Yakai Wang, Yi Zhang, Yiming
  Dong, Yizhong Cao, Yubo Ma, Yunfei Mao, Bo Zheng, and Dayiheng Liu.
\newblock On the design of qwen3.8-next architecture: Evaluation, efficiency,
  and training stability.
\newblock \emph{CoRR}, abs/2608.30320, 2026.

\bibitem[Salmanpour et~al.(2026)Salmanpour, Taeb, Jouzdani, Ayazi, Saffarian,
  Maghsudi, Hacihaliloglu, and Rahmim]{salmanpour2026clinically}
Mohammad Salmanpour, Shahram Taeb, Ali~Fathi Jouzdani, Mohammad Ayazi,
  Siavash~Hosseinpour Saffarian, Mehdi Maghsudi, Ilker Hacihaliloglu, and Arman
  Rahmim.
\newblock A clinically anchored radiomics dictionary for explainable
  ti-rads--based thyroid nodule classification in ultrasound; dictionary
  version tu1. 0.
\newblock \emph{European Journal of Radiology}, page 113014, 2026.

\bibitem[Sellergren et~al.(2025)Sellergren, Kazemzadeh, Jaroensri, Kiraly,
  Traverse, Kohlberger, Xu, Jamil, Hughes, Lau, et~al.]{sellergren2025medgemma}
Andrew Sellergren, Sahar Kazemzadeh, Tiam Jaroensri, Atilla Kiraly, Madeleine
  Traverse, Timo Kohlberger, Shawn Xu, Fayaz Jamil, C{\'\i}an Hughes, Charles
  Lau, et~al.
\newblock Medgemma technical report.
\newblock \emph{arXiv preprint arXiv:2507.05201}, 2025.

\bibitem[She et~al.(2026)She, Lu, Chen, Wang, and Huang]{she2026echovlm}
Chaoyin She, Ruifang Lu, Lida Chen, Wei Wang, and Qinghua Huang.
\newblock Echovlm: Dynamic mixture-of-experts vision-language model for
  universal ultrasound intelligence.
\newblock In \emph{Proceedings of the 64th Annual Meeting of the Association
  for Computational Linguistics (Volume 1: Long Papers)}, pages 10800--10822,
  2026.

\bibitem[Sun et~al.(2025)Sun, Wei, Jiang, Mao, and Zhao]{sun2025clip}
Xinjie Sun, Boxiong Wei, Yalong Jiang, Liquan Mao, and Qi Zhao.
\newblock Clip-tnseg: A multi-modal hybrid framework for thyroid nodule
  segmentation in ultrasound images.
\newblock \emph{IEEE Signal Processing Letters}, 32:\penalty0 1625--1629, 2025.

\bibitem[Team(2025)]{qwen3_vl}
Qwen Team.
\newblock Qwen3-vl technical report.
\newblock \emph{CoRR}, abs/2511.21631, 2025.

\bibitem[Team(2026)]{qwen35}
Qwen Team.
\newblock Qwen3.5-omni technical report.
\newblock \emph{CoRR}, abs/2604.15804, 2026.

\bibitem[Tessler et~al.(2017)Tessler, Middleton, Grant, Hoang, Berland, Teefey,
  Cronan, Beland, Desser, Frates, et~al.]{tessler2017acr}
Franklin~N Tessler, William~D Middleton, Edward~G Grant, Jenny~K Hoang,
  Lincoln~L Berland, Sharlene~A Teefey, John~J Cronan, Michael~D Beland,
  Terry~S Desser, Mary~C Frates, et~al.
\newblock Acr thyroid imaging, reporting and data system (ti-rads): white paper
  of the acr ti-rads committee.
\newblock \emph{Journal of the American college of radiology}, 14\penalty0
  (5):\penalty0 587--595, 2017.

\bibitem[Vallez et~al.(2025)Vallez, Bueno, Deniz, Rienda, and
  Pastor]{vallez2025bus}
Noelia Vallez, Gloria Bueno, Oscar Deniz, Miguel~Angel Rienda, and Carlos
  Pastor.
\newblock Bus-uclm: Breast ultrasound lesion segmentation dataset.
\newblock \emph{Scientific Data}, 12\penalty0 (1):\penalty0 242, 2025.

\bibitem[van~den Heuvel et~al.(2018)van~den Heuvel, de~Bruijn, de~Korte, and
  Ginneken]{van2018automated}
Thomas~LA van~den Heuvel, Dagmar de Bruijn, Chris~L de Korte, and Bram~van
  Ginneken.
\newblock Automated measurement of fetal head circumference using 2d ultrasound
  images.
\newblock \emph{PloS one}, 13\penalty0 (8):\penalty0 e0200412, 2018.

\bibitem[Wang et~al.(2026)Wang, Wu, Zhang, Lai, Lou, and
  Kong]{wang2026multimodal}
Shijie Wang, Yingnan Wu, Yilun Zhang, Zeyu Lai, Wei Lou, and Dexing Kong.
\newblock A multimodal instruction dataset and benchmark for ultrasound
  understanding.
\newblock \emph{npj Digital Medicine}, 2026.

\bibitem[Yang et~al.(2023)Yang, Zhang, Li, Zou, Li, and Gao]{yang2023set}
Jianwei Yang, Hao Zhang, Feng Li, Xueyan Zou, Chunyuan Li, and Jianfeng Gao.
\newblock Set-of-mark prompting unleashes extraordinary visual grounding in
  gpt-4v.
\newblock \emph{arXiv preprint arXiv:2310.11441}, 2023.

\bibitem[Yao et~al.(2026)Yao, Zong, Dutt, Yang, Tsaftaris, and
  Hospedales]{yao-etal-2026-medvision}
Yongcheng Yao, Yongshuo Zong, Raman Dutt, Yongxin Yang, Sotirios~A. Tsaftaris,
  and Timothy Hospedales.
\newblock {M}ed{V}ision: Benchmarking quantitative medical image analysis.
\newblock In \emph{Proceedings of the 2026 Conference on Empirical Methods in
  Natural Language Processing}, pages 31065--31102, Budapest, Hungary, 2026.
  Association for Computational Linguistics.

\bibitem[Yiming et~al.(2022)Yiming, Bowen, Xiaohong, Tao, Jinxiu, Shijie,
  Yufan, Hongjun, Tong, Ye, Rui, Guangyu, Jie, and
  Ting]{xu_yiming_2022_7272660}
Xu Yiming, Zheng Bowen, Liu Xiaohong, Wu Tao, Ju Jinxiu, Wang Shijie, Lian
  Yufan, Zhang Hongjun, Liang Tong, Sang Ye, Jiang Rui, Wang Guangyu, Ren Jie,
  and Chen Ting.
\newblock Annotated ultrasound liver images, 2022.

\bibitem[Yu et~al.(2026{\natexlab{a}})Yu, Wang, Zhou, Wang, Wen, Huang, Feng,
  Zhou, and Li]{yu2026cmcnet}
Bingxin Yu, Xueli Wang, Jerry Zhou, Wenyan Wang, Li Wen, Lan Huang, Xin Feng,
  Fengfeng Zhou, and Kewei Li.
\newblock Cmcnet: Aligning ultrasound image embeddings with textual ti-rads
  representations for fine-grained thyroid classification.
\newblock \emph{arXiv preprint arXiv:2608.13939}, 2026{\natexlab{a}}.

\bibitem[Yu et~al.(2026{\natexlab{b}})Yu, Li, Niu, Zhang, Gong, Li, Zou, Qi,
  Cao, Lan, et~al.]{yu2026chain}
Haojun Yu, Youcheng Li, Zihan Niu, Nan Zhang, Xuantong Gong, Huan Li, Zhiying
  Zou, Haifeng Qi, Zhenxiao Cao, Zijie Lan, et~al.
\newblock A chain-of-thought reasoning breast ultrasound dataset covering all
  histopathology categories.
\newblock \emph{Scientific Data}, 13\penalty0 (1):\penalty0 370,
  2026{\natexlab{b}}.

\bibitem[{Z.ai}(2025)]{glm46vflash}
{Z.ai}.
\newblock Glm-4.6v-flash, 2025.

\bibitem[Zhai et~al.(2023)Zhai, Tong, Li, Cai, Qu, Lee, and
  Ma]{zhai2023investigating}
Yuexiang Zhai, Shengbang Tong, Xiao Li, Mu Cai, Qing Qu, Yong~Jae Lee, and Yi
  Ma.
\newblock Investigating the catastrophic forgetting in multimodal large
  language model fine-tuning.
\newblock In \emph{Conference on Parsimony and Learning (Proceedings Track)},
  2023.

\bibitem[Zhang et~al.(2022)Zhang, Zhang, Liu, Bao, Li, and
  Yang]{zhang2022development}
Qingling Zhang, Qinglu Zhang, Taixia Liu, Tingting Bao, Qingqing Li, and You
  Yang.
\newblock Development and external validation of a simple-to-use dynamic
  nomogram for predicting breast malignancy based on ultrasound morphometric
  features: a retrospective multicenter study.
\newblock \emph{Frontiers in oncology}, 12:\penalty0 868164, 2022.

\bibitem[Zhao et~al.(2022)Zhao, Lyu, Bai, Cai, Liu, Wu, Sang, Yang, and
  Chen]{DBLP:journals/corr/abs-2207-06799}
Qi Zhao, Shuchang Lyu, Wenpei Bai, Linghan Cai, Binghao Liu, Meijing Wu, Xiubo
  Sang, Min Yang, and Lijiang Chen.
\newblock A multi-modality ovarian tumor ultrasound image dataset for
  unsupervised cross-domain semantic segmentation.
\newblock \emph{CoRR}, abs/2207.06799, 2022.

\bibitem[Zhou et~al.(2024)Zhou, Ong, Kennedy, Wu, Kazam, Hentel, Flanders,
  Shih, and Peng]{zhou2024evaluating}
Yiliang Zhou, Hanley Ong, Patrick Kennedy, Carol~C Wu, Jacob Kazam, Keith
  Hentel, Adam Flanders, George Shih, and Yifan Peng.
\newblock Evaluating gpt-4v (gpt-4 with vision) on detection of radiologic
  findings on chest radiographs.
\newblock \emph{Radiology}, 311\penalty0 (2):\penalty0 e233270, 2024.

\bibitem[Zhu et~al.(2026)Zhu, Xu, Lin, Wang, Shao, Zhu, Sun, Zhao, Lin, and
  Xia]{zhu2026ultrag}
Quanhao Zhu, Bo Xu, Rui Lin, Chenyuan Wang, Yu Shao, Boling Zhu, Jiuyan Sun,
  Liang Zhao, Hongfei Lin, and Feng Xia.
\newblock Ultrag-bench: A multi-task benchmark for assessing large
  vision-language models on pixel-level evidence grounding in ultrasound.
\newblock \emph{arXiv preprint arXiv:2609.30928}, 2026.

\bibitem[{zxg3017}()]{tnui2021}
{zxg3017}.
\newblock {TNUI-2021}: Thyroid nodule ultrasound image dataset.
\newblock \url{https://github.com/zxg3017/TNUI-2021-}.
\newblock GitHub repository. Accessed: 2026-10-02.

\end{thebibliography}
